\documentclass[10pt,twocolumn,letterpaper]{article}

\usepackage[pagenumbers]{wacv} % To force page numbers, e.g. for an arXiv version

\usepackage[utf8]{inputenc} % allow utf-8 input
\usepackage[T1]{fontenc}    % use 8-bit T1 fonts
\usepackage{url}            % simple URL typesetting
\usepackage{booktabs}       % professional-quality tables
\usepackage{amsfonts}       % blackboard math symbols
\usepackage{nicefrac}       % compact symbols for 1/2, etc.
\usepackage{microtype}      % microtypography
\usepackage{xcolor}         % colors
\usepackage{graphicx}
\usepackage{dsfont}
\usepackage{multirow}
\usepackage{tabularx}
\usepackage{url}
\usepackage{amsmath}

\usepackage[accsupp]{axessibility}  % Improves PDF readability for those with disabilities.

\definecolor{wacvblue}{rgb}{0.21,0.49,0.74}
\usepackage[pagebackref,breaklinks,colorlinks,allcolors=wacvblue]{hyperref}

\def\wacvPaperID{47} % *** Enter the WACV Paper ID here
\def\confName{WACV}
\def\confYear{2027}

\title{Pix2Plan: A Set Prediction Approach for End-to-End Wireframe Parsing using Two-Level Polygon-Junction Matching}

\author{Yeshwanth Kumar Adimoolam\\
University of Cyprus\\
{\tt\footnotesize adimoolam.yeshwanth-kumar@ucy.ac.cy}
\and
Charalambos Poullis\\
Concordia University\\
{\tt\footnotesize charalambos@poullis.org}
\and
Melinos Averkiou\\
CYENS Centre of Excellence\\
{\tt\footnotesize m.averkiou@cyens.org.cy}
}

\begin{document}
\maketitle
\begin{abstract}
  Extracting accurate wireframes of built environments from remotely sensed data is essential for several tasks, such as urban reconstruction, mapping, indoor floorplan extraction, and building roof extraction. Despite significant progress in the area, extracting accurate tight-layout wireframes from remotely sensed data remains an open problem. In this paper, we introduce Pix2Plan, a single-stage end-to-end set prediction transformer for wireframe parsing using two-level polygon queries and junction matching. Pix2Plan employs a DETR-style encoder-decoder transformer to predict a set of two-level polygon queries and a global set of junction vertices. The polygon vertex proposals are matched to the predicted junctions in the scene to obtain a wireframe as a planar graph. Thus, Pix2Plan can retrieve the building roof / indoor room polygons in the wireframe in a tight layout. Evaluation on several challenging planar graph datasets demonstrates that Pix2Plan achieves the best roof IoU and corner and angle F1 scores for building roof wireframe extraction, while remaining competitive with existing single-stage methods for indoor floorplan extraction. Source code is available at \url{https://github.com/yeshwanth95/Pix2Plan}.
\end{abstract}

\section{Introduction}
\label{sec:intro}

Extracting accurate wireframes of built environments from remotely sensed data is an essential task in scene understanding, building roof modelling, indoor floorplan extraction, etc. Developing automatic methods to extract building wireframes and indoor floorplans is crucial since these are difficult to obtain and laborious to annotate manually. Such methods have several applications in downstream tasks such as urban reconstruction, architecture, cultural heritage digitization, and building information modeling.

Recently, several works in computer vision address wireframe parsing, and these methods can be broadly grouped as (i) graph-based and (ii) polygon-based methods. 
Graph-based methods follow a bottom-up approach, \ie extracting floorplans by detecting a set of corner vertices and line segments connecting the vertices \cite{floornet_eccv18, chen2022heat, repolyworld_zorzi}. This results in a planar graph whose vertices, edges, and faces represent the corners, walls/ridges, and rooms/roof segments of the floorplan/roof wireframe, respectively. Such bottom-up graph learning approaches have the advantage of being able to directly predict tight-layout wireframes as planar graphs from which both line-level and polygon-level components can be inferred. However, a disadvantage of such methods is that they are often characterized by complex architectures and multi-stage training pipelines. Furthermore, these methods can be sensitive to the noisy nature of the input data formats, such as 3D point clouds, depth maps, and density images, leading to incomplete wireframe predictions.

Polygon-based methods on the other hand approach this as a top-down detection problem \cite{cjc2019floorsp, montefloor, yue2023roomformer, polyroom_eccv24, Xu2024FRINetFR, NEURIPS2023_SLIBOnet}, \ie they model the task as detecting a set of separate room/roof-level polygons which are then aggregated to form the final floorplan/roof wireframe. These top-down methods have the advantage of being able to leverage powerful and robust transformer architectures that excel at detection tasks \cite{DETR_eccv20, iclr21_defDETR_ZhuSLLWD21}. However, top-down approaches have the major limitation of not being able to directly make wall/ridge-level predictions. The walls/ridges in the floorplans/roof wireframe are simply obtained from the edges of the room/roof polygons, leading to duplicate wall/ridge segments. Obtaining tight-layout floorplans and roof wireframes from such polygons often requires non-trivial post-processing that may be error-prone.

In this paper, we propose \textbf{Pix2Plan}, an end-to-end attention-based approach that extracts polygonal wireframes as planar graphs from top-down depth/density maps of 3D scans where face polygons and junctions are predicted using multi-level queries. Our method adopts the two-level queries approach of recent polygon-based methods \cite{yue2023roomformer, polyroom_eccv24} to predict polygons while also following the planar graph learning approach of bottom-up methods \cite{chen2022heat}. This allows Pix2Plan to have strong polygon-level detection performance while also being able to extract high-quality wireframes in a tight layout without complex post-processing.

We evaluate our method on three challenging wireframe parsing datasets: (i) the Building3D dataset \cite{building3d_iccv23}, (ii) the Structured3D floorplan dataset \cite{Structured3D}, and (iii) the SceneCAD floorplan dataset \cite{avetisyan2020scenecad}. Pix2Plan achieves the best roof IoU and corner and angle F1 scores for building roof extraction and remains competitive with single-stage methods for floorplan extraction, while producing tight-layout wireframes.

In summary, we make the following novel contributions in this paper:
\begin{enumerate}
    \item We propose Pix2Plan, a deep neural network that can predict high-quality building roofs and indoor floorplans as planar graphs with high-detection performance.
    \item We propose a novel scene-level junction decoder capable of predicting junction coordinates of the roof/room polygons in the scene. The polygon vertices predicted by the network are aligned to these predicted junctions to ensure completeness in the predicted planar graph.
\end{enumerate}

Evaluations across three datasets, together with ablations of the junction decoder and vertex-junction matching, show that Pix2Plan predicts accurate, tight-layout wireframes in an end-to-end fashion.

\section{Related Works}
\label{sec:related_works}

Floorplan reconstruction is the task of extracting accurate indoor floorplans in vector data formats from remotely sensed data such as indoor LiDAR scans, density maps, multi-view images, etc. Similarly, building roof extraction is the task of predicting accurate building roof wireframes from LiDAR scans, aerial images, etc. Several early methods use a host of classical image processing and graph-based techniques to extract such wireframes from remotely sensed data \cite{adan_huber_2011_3drecon, liados1997_subgraph_isomorph, MonszpartEtAl:RAPter:2015, ikehataICCV2015_structured_indoor}. More recently, deep learning has been applied successfully in place of classical methods. Recent wireframe parsing methods can be broadly grouped into (i) graph-based and (ii) polygon-based methods.\\

\noindent
\textbf{Graph-based methods} tend to work in a bottom-up fashion where building roofs and indoor floorplans are modeled as planar graphs and neural networks are employed to learn the vertices and edges of these planar graphs.
FloorNet \cite{floornet_eccv18} uses a triple-branch pipeline to directly consume multimodal inputs, followed by an integer programming formulation to reconstruct floorplans from intermediate predictions. In Floorplan-Jigsaw \cite{floorplan_jigsaw}, the authors estimate initial local floorplans from a set of partial scene inputs, followed by posed optimal placement and refinement to reconstruct the complete floorplan. Among recent wireframe detection methods, HAWP \cite{HAWP, HAWP-journal} employs vertex and edge detection modules followed by matching between the predicted vertices and edges to reconstruct the final indoor scene wireframe as a planar graph. Similarly, in HEAT \cite{chen2022heat}, the authors propose an end-to-end pipeline that first detects all corners in the input image and uses transformer decoders to detect if an edge is present for all possible corner pairs.

Bottom-up methods can directly predict wireframes as tight-layout planar graphs, with rich part-level information. Such floorplans are more suitable for downstream CAD workflows, requiring accurate edge/wall level annotations. However, a common limitation of these approaches is that they often require extensive post-processing to retrieve the final planar graph from the intermediate part-level predictions. Also, the quality of the final planar graphs can be adversely affected by undetected corners or edges.\\

\noindent
\textbf{Polygon-based methods}, on the other hand, reconstruct indoor floorplans by directly predicting roof/room-level polygons in a top-down fashion without any intermediate steps.
In Floor-SP \cite{cjc2019floorsp}, the authors use a standard Mask-RCNN \cite{maskrcnn} to detect room segments from a top-down density image of indoor RGBD scans, followed by a room-wise coordinate descent to optimize the vectorized room polygon coordinates. Finally, Floor-SP adopts a heuristic-based post-processing simplification to recover the final vector floorplans. MonteFloor \cite{montefloor} also uses a Mask-RCNN detector to detect room segment proposals from a top-down density image, followed by a Monte Carlo Tree Search to select the true positive room segments. The room segments are then refined using a metric network that measures how well the predicted floorplan fits the input density map.

More recently, attention-based transformer architectures have shown great potential for several vision tasks such as object detection \cite{DETR_eccv20, iclr21_defDETR_ZhuSLLWD21}, instance segmentation \cite{cheng2021maskformer, xie2021segformer}, tracking \cite{trackformer2022}, etc. Also, DETR-style networks \cite{DETR_eccv20, iclr21_defDETR_ZhuSLLWD21} have also shown significant potential for several primitive detection tasks such as line segment detection \cite{Xu_2021_CVPR_LETR}, plane detection \cite{tan2021planeTR}, etc.
Due to the simple training objective of polygon-based top-down methods, recent approaches have successfully leveraged efficient DETR-style architectures for floorplan reconstruction, resulting in a much simpler model architecture and training pipeline compared to previous heuristic-based top-down methods.
In RoomFormer \cite{yue2023roomformer}, the authors use multi-level polygon queries to predict room polygons as a set of ordered sequences of vertices. The multi-level queries used in this approach allow RoomFormer to use a DETR-style decoder to predict arbitrary-length room polygons.
In PolyRoom \cite{polyroom_eccv24}, the authors use an alternate uniform sampling representation where each room polygon query has a fixed number of vertices. These initial polygon queries obtained from a pre-trained segmentation network are then passed to a DETR-style decoder to obtain the refined room polygons. Finally, non-corner vertices are suppressed to obtain the final simplified floorplans.

Polygon-based floorplan extraction methods predict floorplans as a set of room polygons, allowing them to leverage simpler and robust DETR-style transformer architectures. However, in such polygon-based methods, the lack of edge-level reasoning results in errors at room corners and walls. Also, these methods still require heuristic post-processing to recover tight-layout floorplans, which is error-prone.

More recently, some \textbf{hybrid approaches} have also been proposed to address some of these aforementioned limitations. SLIBO-Net \cite{NEURIPS2023_SLIBOnet} uses a slicing-box representation for floorplans, allowing for efficient representation of complex floorplans. The authors employ a room center regression network and a slicing box detection network, from which the final floorplans are recovered by clustering the slicing boxes based on the predicted room centers. 
Also, in FRI-Net \cite{Xu2024FRINetFR}, the authors represent each room polygon as a set of parametric lines and use an encoder-decoder network to predict the occupancy of a set of query points. The occupancy codes of parametric lines are merged to recover room polygons and, in turn, the complete floorplan.

\textbf{Training strategy.} In addition to the above classification, present state-of-the-art methods for building roof and floorplan extraction can be further categorized based on the training pipeline as (i) single-stage methods and (ii) two-stage methods. Methods such as HAWP \cite{HAWP, HAWP-journal}, HEAT \cite{chen2022heat}, and RoomFormer \cite{yue2023roomformer} can be categorized as \textbf{single-stage methods} since these methods can be trained in an end-to-end fashion without the need for any pretraining steps. On the other hand, \textbf{two-stage methods} involve an extensive pretraining stage to generate initial wireframe/floorplan proposals, which are then refined by the second stage of training. In FRI-Net \cite{Xu2024FRINetFR}, the authors use a pretrained RoomFormer \cite{yue2023roomformer} to generate initial room polygon proposals, which are further refined as parametric lines. Similarly, PolyRoom \cite{polyroom_eccv24} uses a pretrained segmentation network to predict initial room polygons, which are also refined in the second stage of training. Single-stage methods have the advantage of being much more efficient to train and extend to new tasks. Two-stage methods, on the other hand, trade off the extensibility of the models for higher performance on a specific task. 

Compared with these previous methods, Pix2Plan reconstructs building roofs and floorplans in a single-stage hybrid fashion, aiming to combine the advantages of both bottom-up and top-down methods.

\section{Methodology}
\label{sec:methodology}

\subsection{Wireframe Representation}

Extracting indoor floorplans and roof wireframes from remotely sensed data is, in essence, a detection problem. Depending upon the learning approach used, wireframes are commonly represented in two ways in recent literature.

Bottom-up and graph-based methods treat wireframes as a combination of geometric primitives, i.e., corners, edges, and polygons \cite{floornet_eccv18, floorplan_jigsaw, chen2022heat}. Such methods can extract wireframes as a planar graph that can be readily used in downstream CAD applications. However, these methods are also characterized by multi-stage training pipelines and heuristic post-processing.
On the other hand, top-down polygon-based methods treat wireframes as simply a set of polygons and do not directly represent the edges and corners in the scene \cite{yue2023roomformer, polyroom_eccv24}. Instead, they rely on the polygon vertices to implicitly encode edge and corner information. This allows these methods to leverage simple and robust architectures since the problem is essentially reduced to predicting a set of room/roof polygons in a scene. However, these methods have the limitation of not being able to predict walls/edges in the wireframe directly. To overcome this, these methods employ heuristic-based post-processing to recover edges from the negative spacing between predicted room polygons, which is error-prone.

In our proposed method, we represent a wireframe in a bottom-up fashion, i.e., as a combination of polygons and corners. However, to overcome the limitations of bottom-up representations, we employ the two-level queries proposed in \cite{yue2023roomformer} to ensure dense supervision for the primitive detection tasks. Thus, we employ dedicated decoders for polygons \& corner junctions and treat each task as a primitive set prediction task.

\subsection{Pix2Plan: Architecture}

\begin{figure*}
  \centering
  \includegraphics[width=\textwidth]{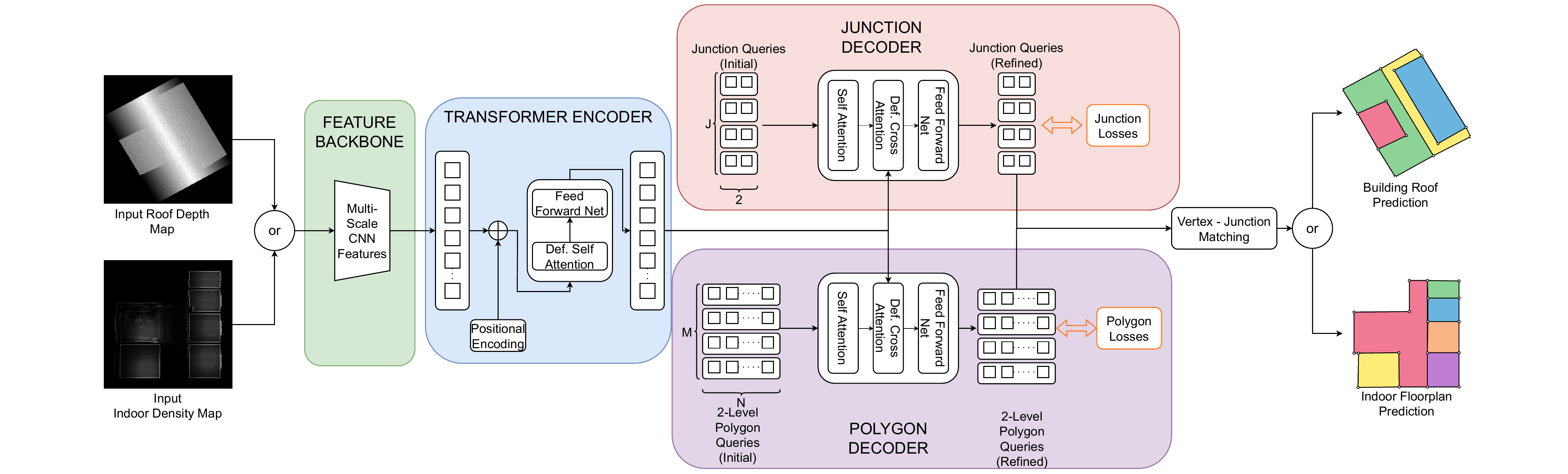}
  \hfill
  \caption{\textbf{Overall architecture of Pix2Plan.} The input to the networks are either top-down depth maps for building roof extraction or density maps from terrestrial LiDAR for indoor floorplan extraction. The input density or depth map is passed to a ResNet-50 \cite{resnet50} feature backbone followed by a transformer encoder. The encoded sequence features are then passed to dedicated polygon and junction decoders with corresponding polygon and junction queries respectively. The polygon/junction decoders predict polygon/junction vertex coordinates. The predicted polygon and junction vertices are then passed to the Vertex-Junction matching module to predict high-quality tight-layout building roof and indoor floorplan wireframes.}
  \label{fig:pix2plan_overall}
\end{figure*}

We illustrate the overall architecture of Pix2Plan in Figure \ref{fig:pix2plan_overall}. First, for floorplans, the indoor scene point cloud is projected from the top-down view to a fixed image size, resulting in the input density map, which is the input to the network. Similarly, top-down depth maps are used as input for building roofs; in our Building3D experiments these are rasterized from the 3D roof wireframes (Section~\ref{sec:datasets_used}), while results with depth maps derived from raw point clouds are reported in the supplementary. Next, a CNN backbone extracts multi-scale features from the density/depth map. These features are aggregated, patched, and passed to a transformer encoder along with positional information to obtain refined features. Then, two dedicated transformer decoders, namely the Junction Decoder and the Polygon Decoder, detect corner junctions and room/roof-segment polygons in the scene, using two-level queries. Finally, the polygon vertices are matched to the predicted set of junctions to obtain the indoor floorplan and building roof wireframe in a planar graph format.

\noindent
\textbf{Feature Backbone:} We use a standard ResNet-50 \cite{resnet50} network to extract pixel-level features from the input density/depth map $I_d \in \mathbb{R}^{H \times W}$. Following \cite{iclr21_defDETR_ZhuSLLWD21}, we use the multi-scale feature maps from all $l$ layers of the backbone to ensure learning of robust local and global level features for accurate prediction of vertices. Then, we flatten all feature maps and add sinusoidal positional encodings. These flattened feature maps with positional information are then passed to the transformer encoder.

\noindent
\textbf{Transformer Encoder:} The multi-scale feature maps with positional encodings from the CNN backbone are passed to a transformer encoder to compute the refined features. As in \cite{iclr21_defDETR_ZhuSLLWD21}, we use a multi-scale deformable self-attention module and a feed-forward network in each encoder layer.

\noindent
\textbf{Polygon Decoder:} For predicting the roof faces/room polygons from the encoded features, we use a transformer decoder where each layer consists of a self-attention module, a multi-scale deformable cross-attention module, and a feed-forward network. Inspired by \cite{yue2023roomformer}, the polygon queries are modeled as two-level polygon queries with one level representing the set of polygons in the scene and the other level directly representing each polygon's vertices. The two-level polygon queries are of the form $P_Q \in \mathbb{R}^{M \times N \times 2}$, where $M$ is the maximum number of polygons in a scene and $N$ is the number of vertices in each polygon. The final decoder layer predicts both the polygon vertex coordinates and a class label $c$ for each vertex, indicating if a vertex is valid.

\noindent
\textbf{Junction Decoder:} In addition to the polygon decoder, we use a dedicated transformer decoder to detect the corner junctions of walls/roof segments in the scene from the encoded features. The Junction decoder uses the same type of decoder layers as in the Polygon decoder. For decoding junctions, we use a standard junction query representation $J_Q \in \mathbb{R}^{J \times 2}$. The final decoder layer predicts both the junction coordinates and class labels for each junction.

\noindent
\textbf{Vertex-Junction Matching:} Once both sets of polygons and junctions in an image are predicted, we perform a distance-based matching between the junctions and polygon vertices. For each polygon vertex, we match it to the nearest corner in the set of junctions predicted by the junction decoder. This results in a tight-layout roof/floorplan wireframe as a planar graph. It can be noted that Pix2Plan can recover tight-layout roof wireframes and floorplans directly from the input density/depth images without the need for a separate optimization or refinement stage.

\subsection{Losses}

We use the standard set prediction loss formulation used in DETR-style networks \cite{DETR_eccv20, iclr21_defDETR_ZhuSLLWD21}, where each prediction is optimally matched to the ground truth objects via the Hungarian matching algorithm to compute losses.

\noindent
\textbf{Polygon Losses:} Once the two-level polygon predictions from the polygon decoder are optimally matched with the ground truth polygons, we compute the classification, coordinates, and rasterized polygon losses following \cite{yue2023roomformer}.
For classifying each label, we use the binary cross-entropy loss:
\begin{equation}
\mathcal{L}^m_{P_\text{cls}} = -\frac{1}{N}\sum_{n=1}^{N}c_n\cdot\text{log}(\hat{c_n}) - (1-c_n)\cdot\text{log}(1-\hat{c_n})
\end{equation}
where $c_n$ and $\hat{c_n}$ are the ground truth and predicted polygon vertex logits. $N$ is the total number of polygon vertices. Non-matched vertices are assigned to the no-object class in the above equation.

Similarly, we use the L1 distance error as the loss for regressing the polygon vertex coordinates: 
\begin{equation}
\mathcal{L}^m_{P_\text{coord}} = \frac{1}{N_{m}} \mathds{1}_{\left \{ m\leq M^\text{gt} \right \}} d(P_{m}, \hat{P}_{m})
\end{equation}
where $N_m$ is the maximum number of vertices in the ground truth polygons and $M^\text{gt}$ is the number of ground-truth polygon instances. Also, $d$ measures the L1 distance between the ground truth polygon vertices $P_{m}$ and the predicted polygon vertices $\hat{P}_{m}$, which is sliced to the same length as $P_{m}$.

Additionally, we also compute the Dice loss between the rasterized predicted polygons and ground truth polygon masks as follows:
\begin{equation}
\mathcal{L}_{P_\text{ras}}^{m} = \mathds{1}_{\left \{ m\leq M^\text{gt} \right \}} \text{Dice}(R(P_{m}), R(\hat{P}_{m}))
\end{equation}
where $R(.)$ is the differentiable rasterizer \cite{Lazarow_2022_CVPR} used to rasterize a given polygon.

\noindent
\textbf{Junction Losses:} In addition to the above polygon losses, we also supervise the junction decoder with the junction classification and junction coordinates regression losses. We use a standard binary cross-entropy loss for classifying each junction logit:
\begin{equation}
\mathcal{L}^m_{J_{\text{cls}}} = -\frac{1}{N_j}\sum_{n=1}^{N_j}c_{n_j}\cdot\text{log}(\hat{c_{n_j}}) - (1-c_{n_j})\cdot\text{log}(1-\hat{c_{n_j}})
\end{equation}
where $c_{n_j}$ and $\hat{c}_{n_j}$ are the ground truth and predicted junction vertex logits. $N_j$ is the maximum number of junction vertices in a scene.

Similar to the polygon coordinate regression, we also use the L1 distance loss for regressing junction coordinates:
\begin{equation}
\mathcal{L}_{J_{\text{coord}}}^{m} = \mathds{1}_{\left \{ m\leq M^\text{gt}_j \right \}} d(J_{m}, \hat{J}_{m})
\end{equation}
where $M^\text{gt}_j$ is the number of ground truth junction instances. $J_m$ and $\hat{J}_m$ are the ground truth and predicted junction coordinates, respectively. The total loss is then calculated as:
\begin{multline}
  \mathcal{L} = \lambda_{P_\text{cls}}\mathcal{L}^m_{P_\text{cls}} + \lambda_{P_\text{coord}}\mathcal{L}^m_{P_\text{coord}} + \lambda_{P_\text{ras}}\mathcal{L}^m_{P_\text{ras}} + \lambda_{J_\text{cls}}\mathcal{L}^m_{J_\text{cls}} \\ + \lambda_{J_\text{coord}}\mathcal{L}^m_{J_\text{coord}}
\end{multline}

\section{Experiments}
\label{sec:experiments}

In this section, we report the quantitative and qualitative results of evaluations conducted on the Building3D \cite{building3d_iccv23}, Structured3D \cite{Structured3D}, and the SceneCAD \cite{avetisyan2020scenecad} datasets.

\noindent
\textbf{Implementation Details:} The input density/depth images were resized to $256 \times 256$. We use a ResNet-50 backbone as in HEAT \cite{chen2022heat}. For the transformer encoder and decoder in Pix2Plan, we used 6 layers each. The deformable attention module contains 8 heads and 4 feature levels.
We employ the AdamW optimizer with a weight decay of $1 \times 10^{-4}$. For the loss weights, we used $\lambda_{P_\text{cls}} = 2$, $\lambda_{P_\text{coord}} = 5$, $\lambda_{P_\text{ras}} = 1$, $\lambda_{J_\text{cls}} = 2$, and $\lambda_{J_\text{coord}} = 5$. Following \cite{yue2023roomformer},  we used an initial learning rate of $2 \times 10^{-4}$ for the Building3D and Structured3D experiments. For the SceneCAD experiments, we used an initial learning rate of $5 \times 10^{-5}$. Pix2Plan was trained for 100 epochs on the Building3D dataset, 500 epochs on the Structured3D dataset, and 400 epochs on the SceneCAD dataset. Following \cite{yue2023roomformer}, we decay the learning rate by a factor of 0.1 after 80\% epochs. All experiments were conducted on a single RTX A5000 GPU with 24GB of VRAM.

\subsection{Datasets}
\label{sec:datasets_used}

\noindent
\textbf{Building3D:} The Building3D dataset \cite{building3d_iccv23} is an urban-scale dataset consisting of aerial LiDAR point clouds of nearly 160,000 buildings spanning across 16 cities in Estonia. Each building point cloud is accompanied by high-quality 3D meshes and wireframe models. The dataset contains buildings across 60 different roof types, allowing for high intra-class variance. In our experiments, we used the Tallinn subset of the dataset, consisting of 32,618 training samples and 3,472 test samples. Since the official test samples do not have publicly available annotations, we further divided the official train split into 80/10/10\% splits for 26,093 training, 3,261 validation, and 3,263 testing samples, respectively. For each building, we generate the input top-down roof depth map by projecting and rasterizing its 3D wireframe, providing a controlled, best-case setting that isolates wireframe parsing from sensor noise. All baselines in Table~\ref{tab:quant_b3d_results} were retrained and evaluated on the same split and inputs using their official implementations and default hyperparameters. In the supplementary material, we additionally train and evaluate RoomFormer, CAGE, and Pix2Plan on noisier depth maps derived directly from the raw point clouds, where Pix2Plan again achieves the best roof precision, recall, and F1, but trails on roof IoU.

\noindent
\textbf{Structured3D:} Structured3D \cite{Structured3D} is a large-scale dataset consisting of indoor LiDAR scans of 3500 houses. We adopt the official splits of 3000 training samples, 250 validation samples, and 250 testing samples. We follow the procedure adopted by \cite{chen2022heat, montefloor, yue2023roomformer} to convert the registered multi-view RGB-D scans to top-down density images of size $256 \times 256$.

\noindent
\textbf{SceneCAD:} SceneCAD \cite{avetisyan2020scenecad} is a collection of real-world RGB-D scans consisting of 3D room layout annotations. The layout annotations are converted to floorplan polygons using the procedure adopted by \cite{yue2023roomformer}. Again, we follow the same preprocessing steps as in Structured3D to convert the RGB-D scans to top-down density images.

\subsection{Evaluation Metrics}

Following \cite{chen2022heat, montefloor, yue2023roomformer}, we report precision, recall, \& F1 scores at three different levels: roof/room polygons, corners, and angles. For each roof/room polygon in the ground truth, we iterate over the predictions, retrieve the predicted polygon with the best IoU, and compute the above metrics.

\subsection{Results}
\label{subsec:results}

\begin{table*}[t]
\caption{\textbf{Quantitative evaluation results on Building3D~\cite{building3d_iccv23} dataset.} All methods were retrained on our split with identical inputs; results are from a single training run (see the supplementary material for seeded runs of Pix2Plan). \textbf{Bold} and \underline{underlined} indicate best and $2^{nd}$ best scores respectively.}
\setlength{\tabcolsep}{6pt}
\centering
{
\begin{tabular}{@{}llllllllllll@{}}
\toprule
{} & {} &  \multicolumn{4}{c}{Roof}                   & \multicolumn{3}{c}{Corner}                 & \multicolumn{3}{c}{Angle}                   \\ \cmidrule(l){3-6} \cmidrule(l){7-9} \cmidrule(l){10-12}
Type & Method  & IoU & Prec.        & Rec.         & F1           & Prec.        & Rec.         & F1           & Prec.        & Rec.         & F1           \\ \midrule
\multirow{2}{*}{Single stage} & RoomFormer~\cite{yue2023roomformer}   & 59.9         & 42.1         & 56.5         & 48.2         & 41.2         & 55.4        & 47.2         & 36.1         & 47.0         & 40.8         \\ 

 & CAGE~\cite{liu2026cage}   & \underline{64.6}         & 45.0         & \textbf{67.4}         & \textbf{54.0}         & \underline{42.4}         & \textbf{66.8}        & \underline{51.9}         & \underline{37.2}         & \underline{54.1}         & \underline{44.1}         \\

 & Pix2Plan (ours)   & \textbf{65.0}         & \underline{45.4}         & \underline{66.6}         & \textbf{54.0}         & \textbf{43.8}         & \underline{65.6}        & \textbf{52.5}         & \textbf{38.7}         & \textbf{54.9}         & \textbf{45.4}         \\ \midrule

\multirow{2}{*}{Two stage} & FRI-Net~\cite{Xu2024FRINetFR}   & 34.5         & \textbf{58.3}         & 44.4         & \underline{50.4}         & 19.7         & 30.6        & 23.9         & 4.9         & 7.3         & 5.9         \\ 
 & PolyRoom~\cite{polyroom_eccv24}   & 62.6         & 42.0         & 58.9         & 49.1         & 40.1         & 58.4        & 47.6         & 35.0         & 48.7         & 40.7         \\ \bottomrule

\end{tabular}}
\label{tab:quant_b3d_results}
\end{table*}

\begin{figure*}[ht!]
\centering
\resizebox{0.9\textwidth}{!}{
\begin{tabular}{ccccccc}

\includegraphics[width=0.15\linewidth]{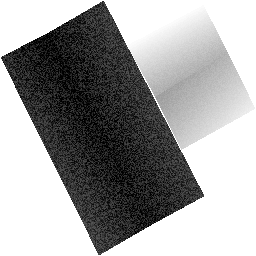} &
\includegraphics[width=0.15\linewidth]{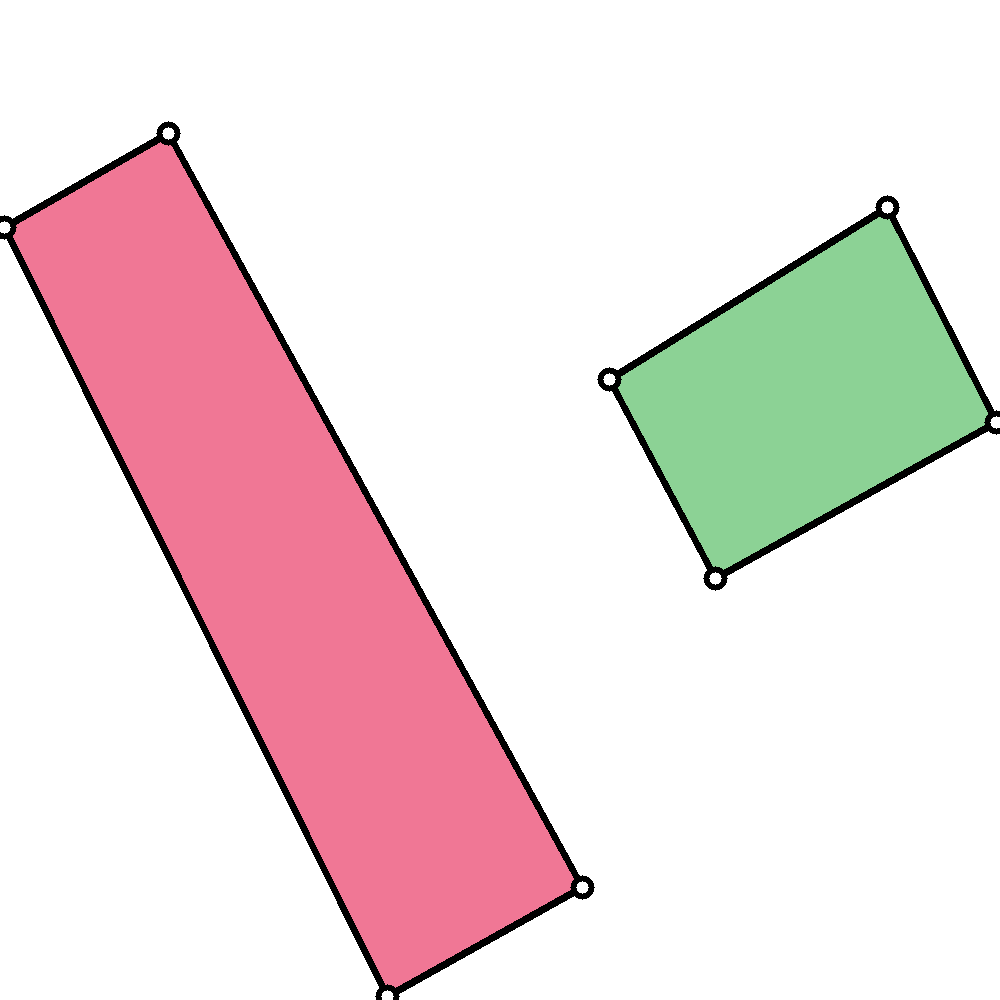} &
\includegraphics[width=0.15\linewidth]{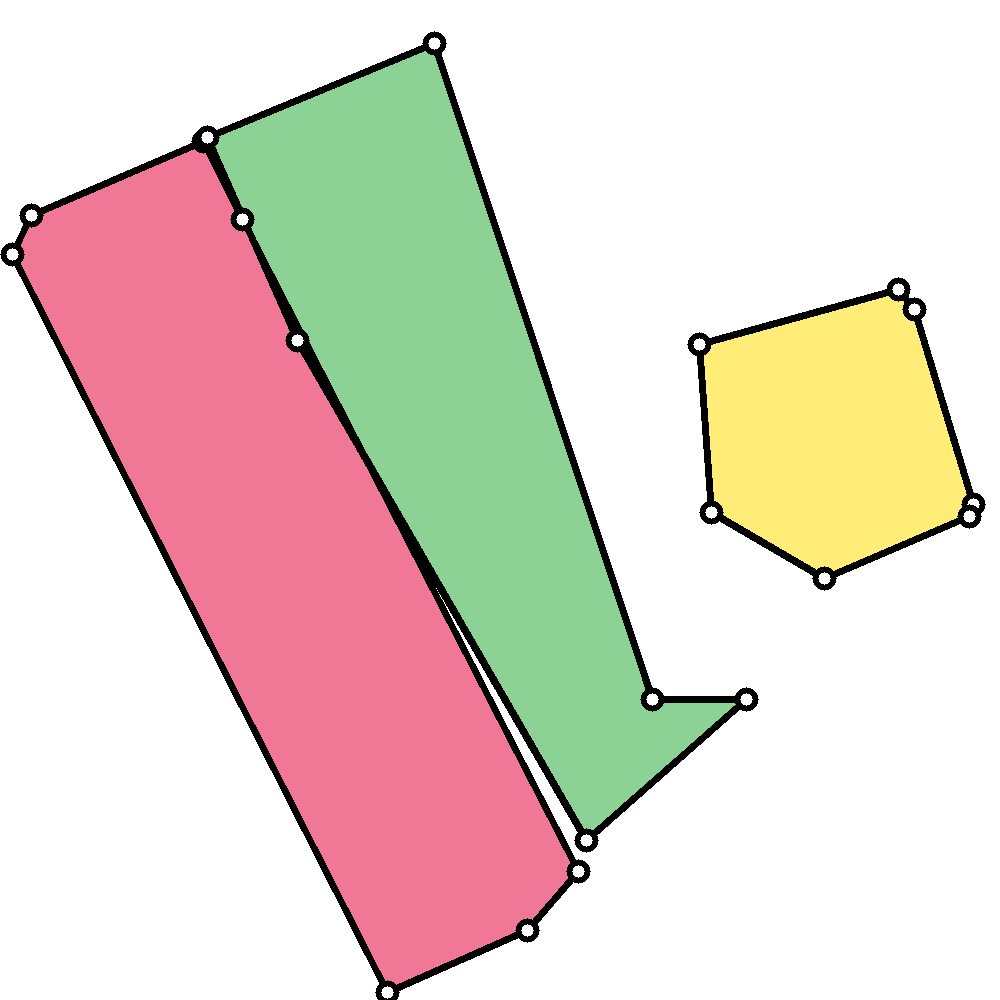} &
\includegraphics[width=0.15\linewidth]{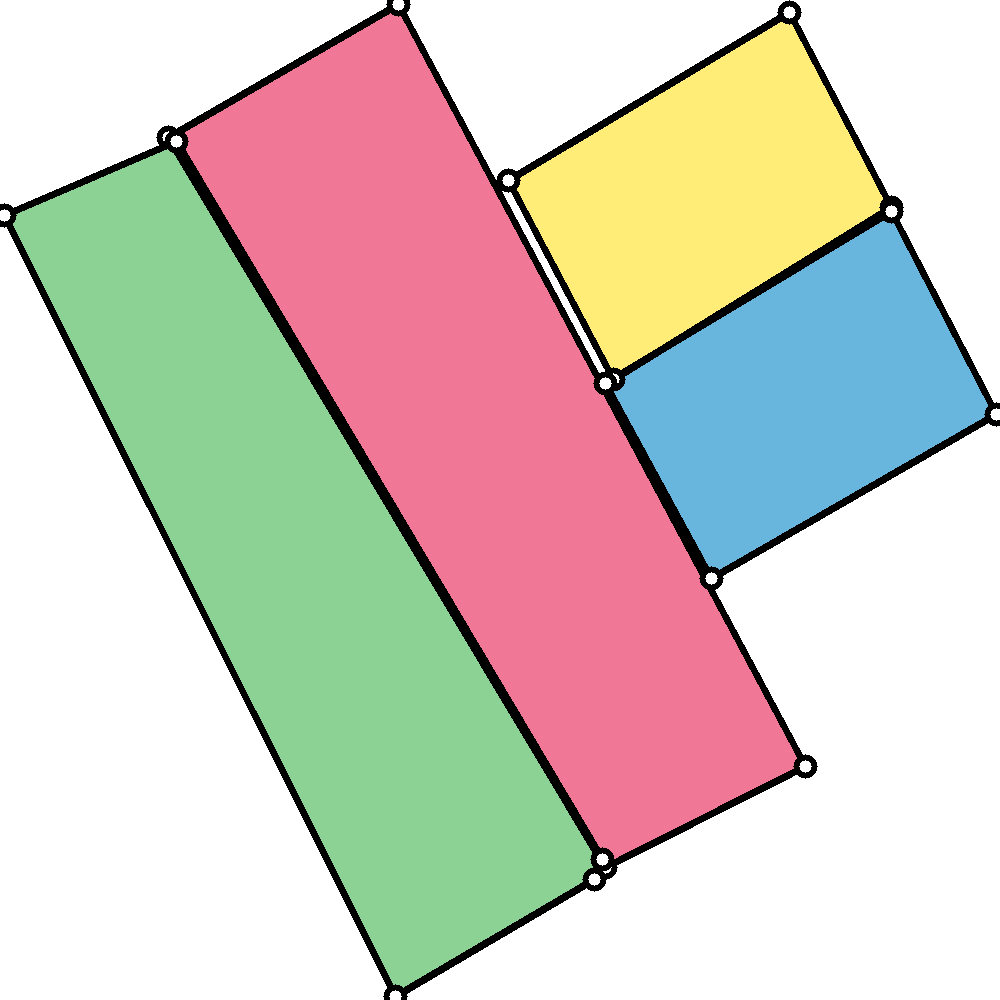} &
\includegraphics[width=0.15\linewidth]{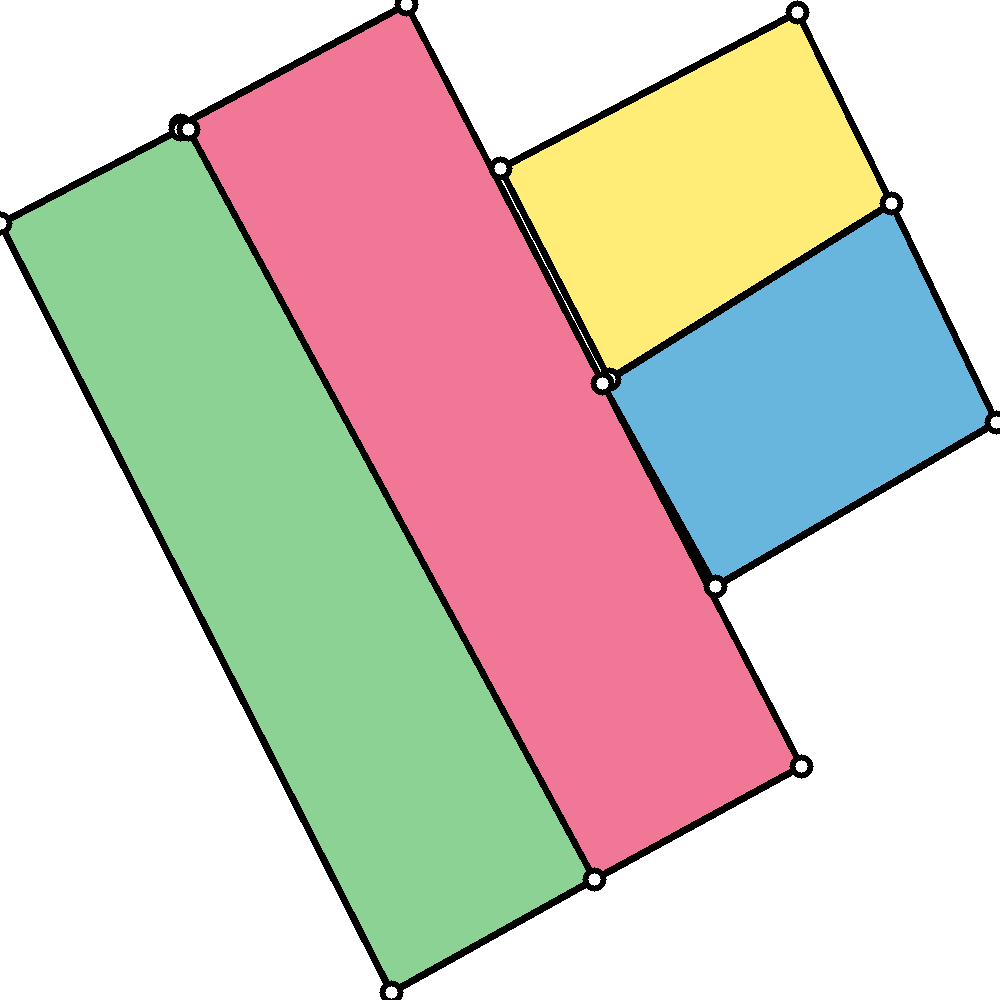} &
\includegraphics[width=0.15\linewidth]{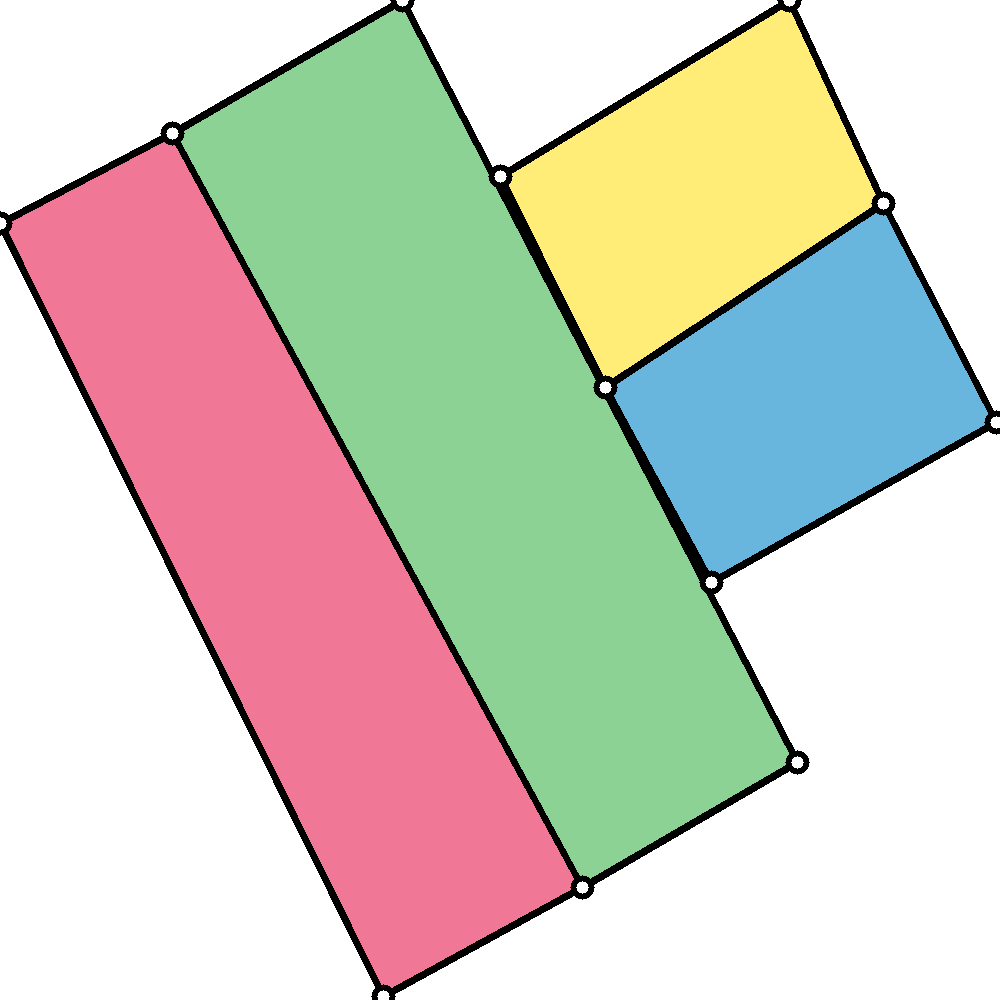} &
\includegraphics[width=0.15\linewidth]{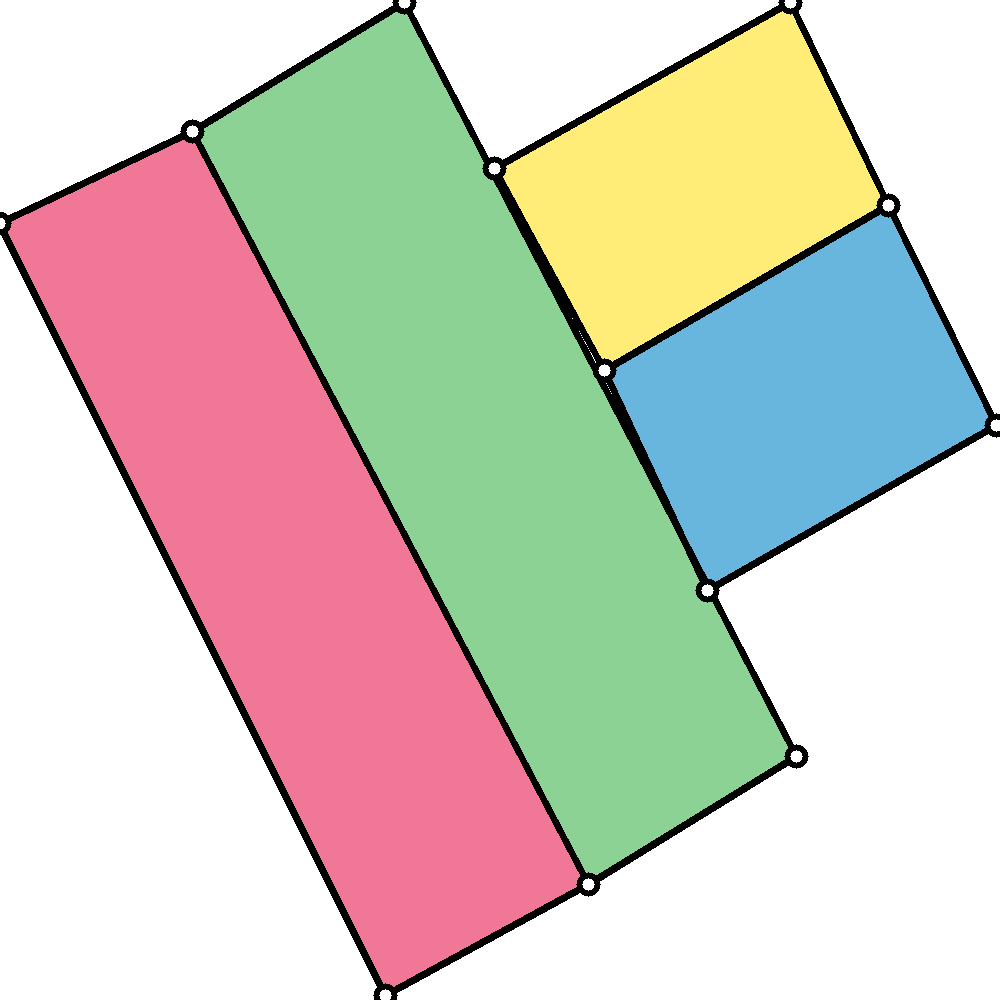} \\

\includegraphics[width=0.15\linewidth]{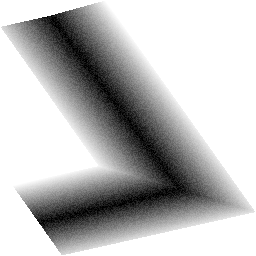} &
\includegraphics[width=0.15\linewidth]{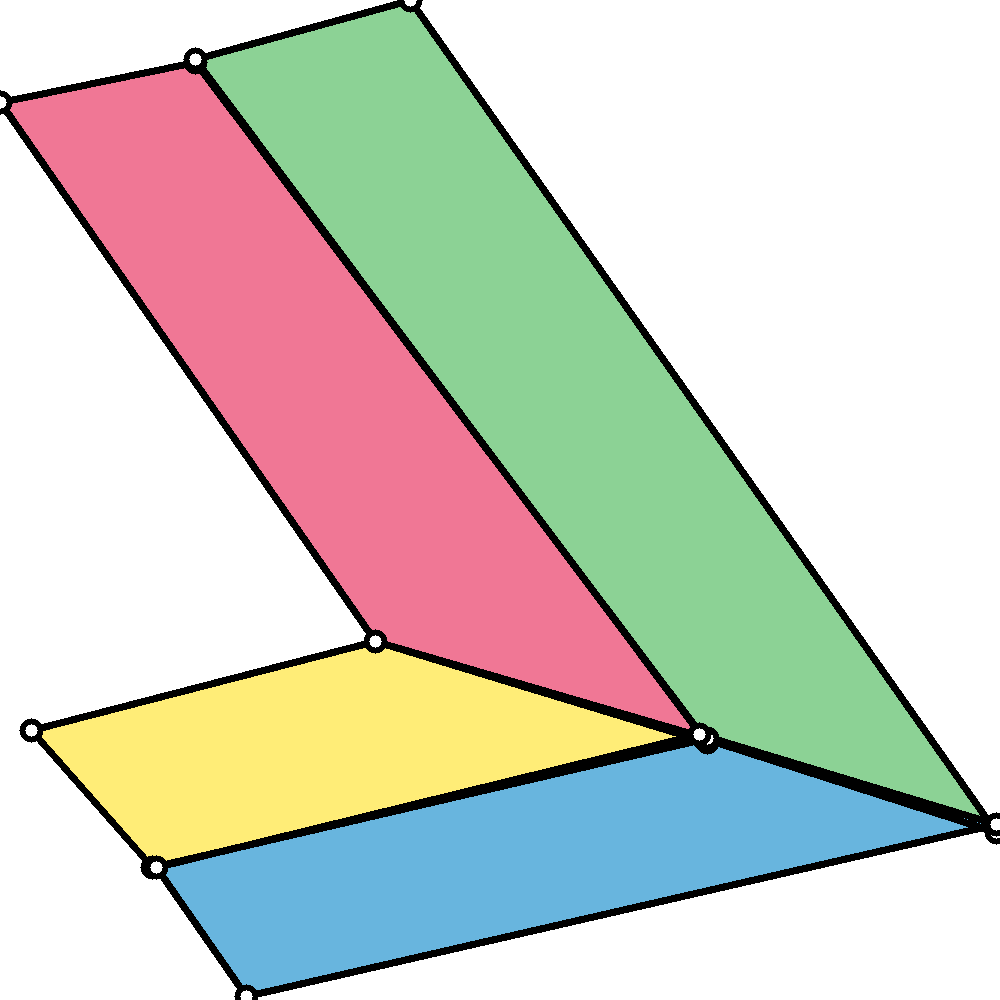} &
\includegraphics[width=0.15\linewidth]{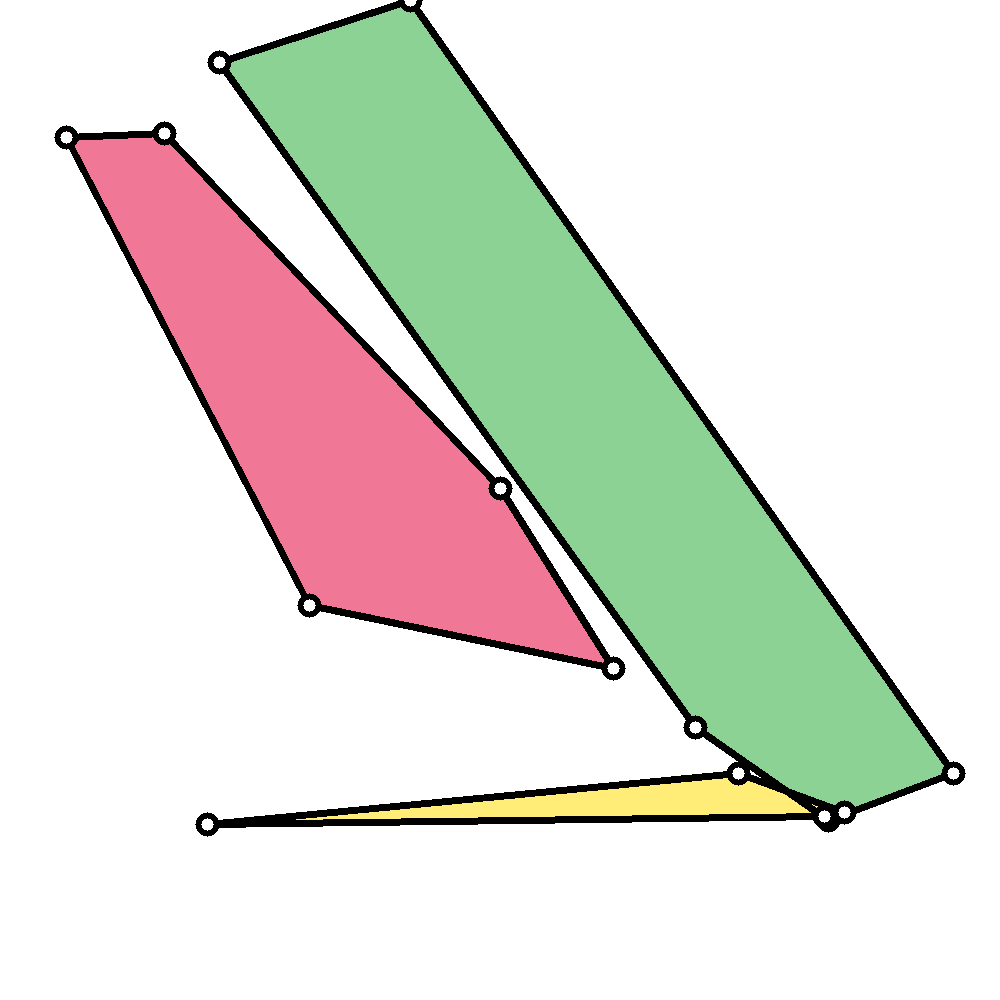} &
\includegraphics[width=0.15\linewidth]{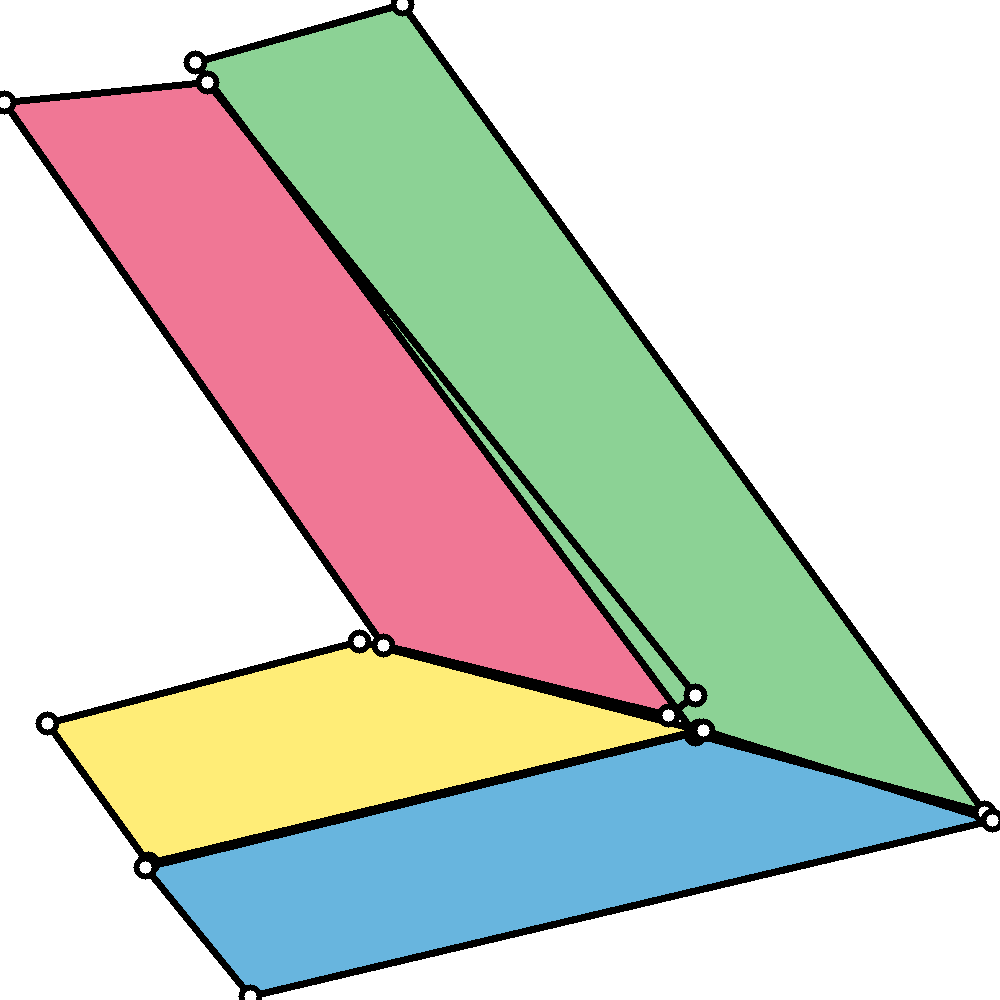} &
\includegraphics[width=0.15\linewidth]{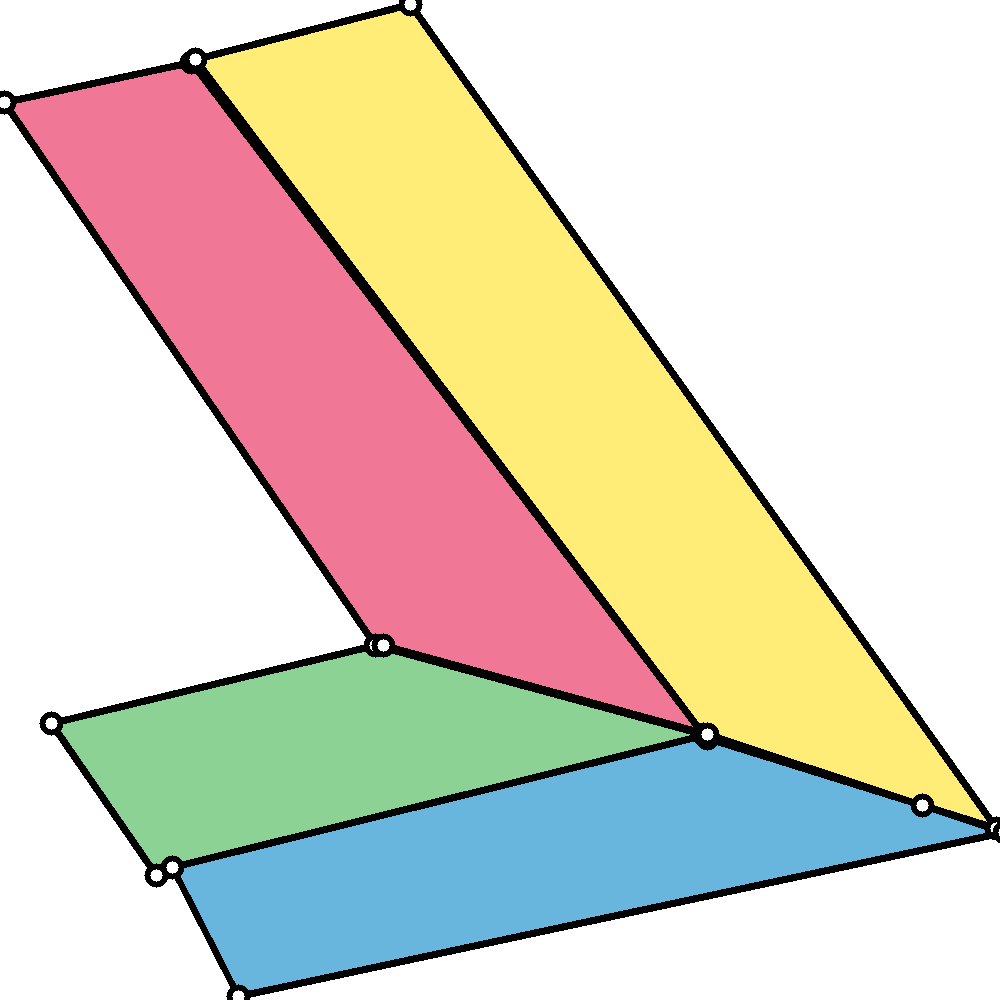} &
\includegraphics[width=0.15\linewidth]{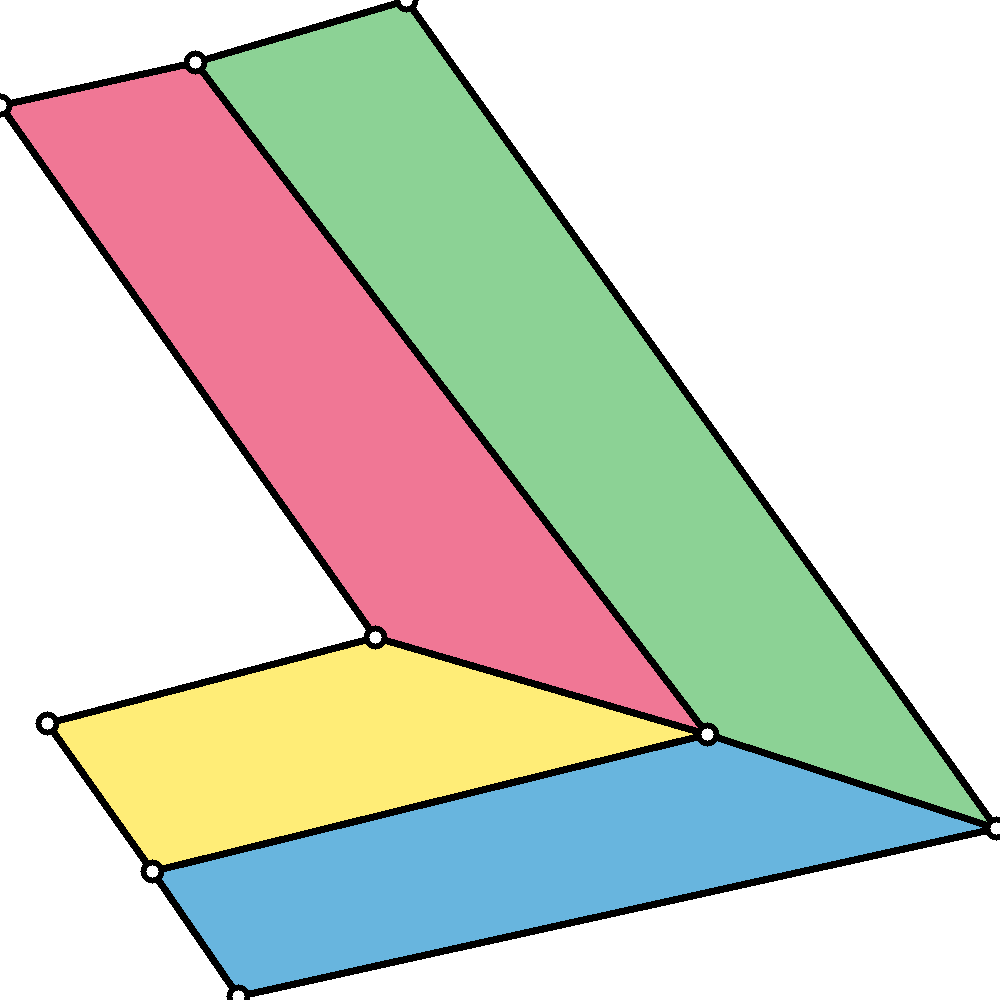} &
\includegraphics[width=0.15\linewidth]{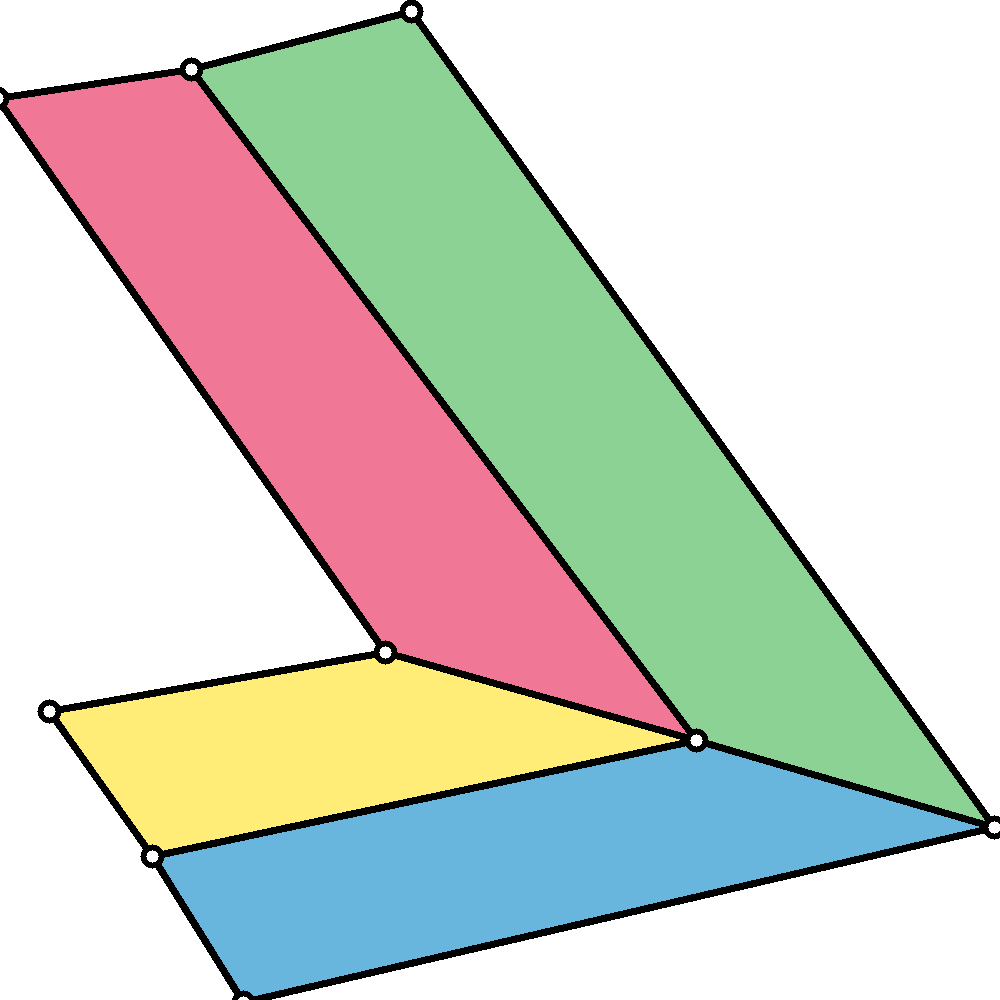} \\

\includegraphics[width=0.15\linewidth]{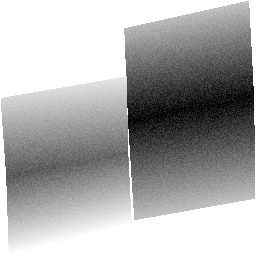} &
\includegraphics[width=0.15\linewidth]{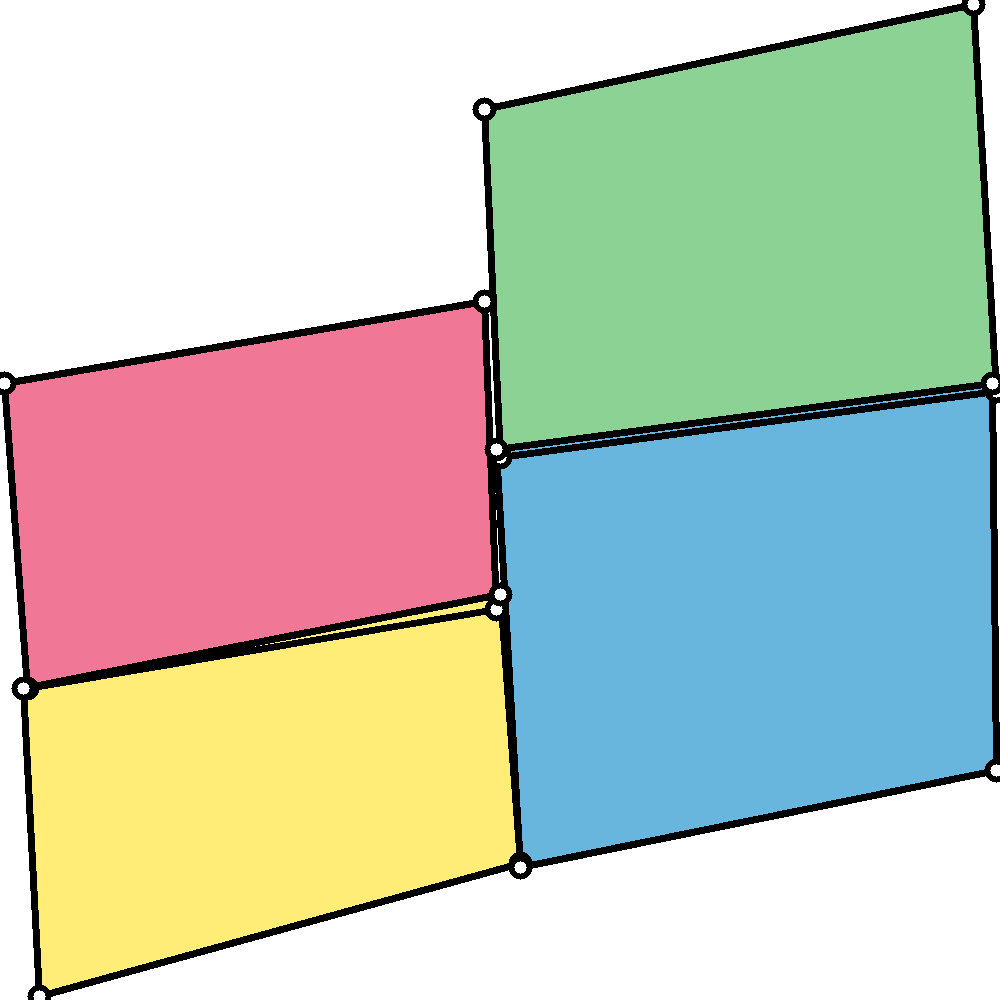} &
\includegraphics[width=0.15\linewidth]{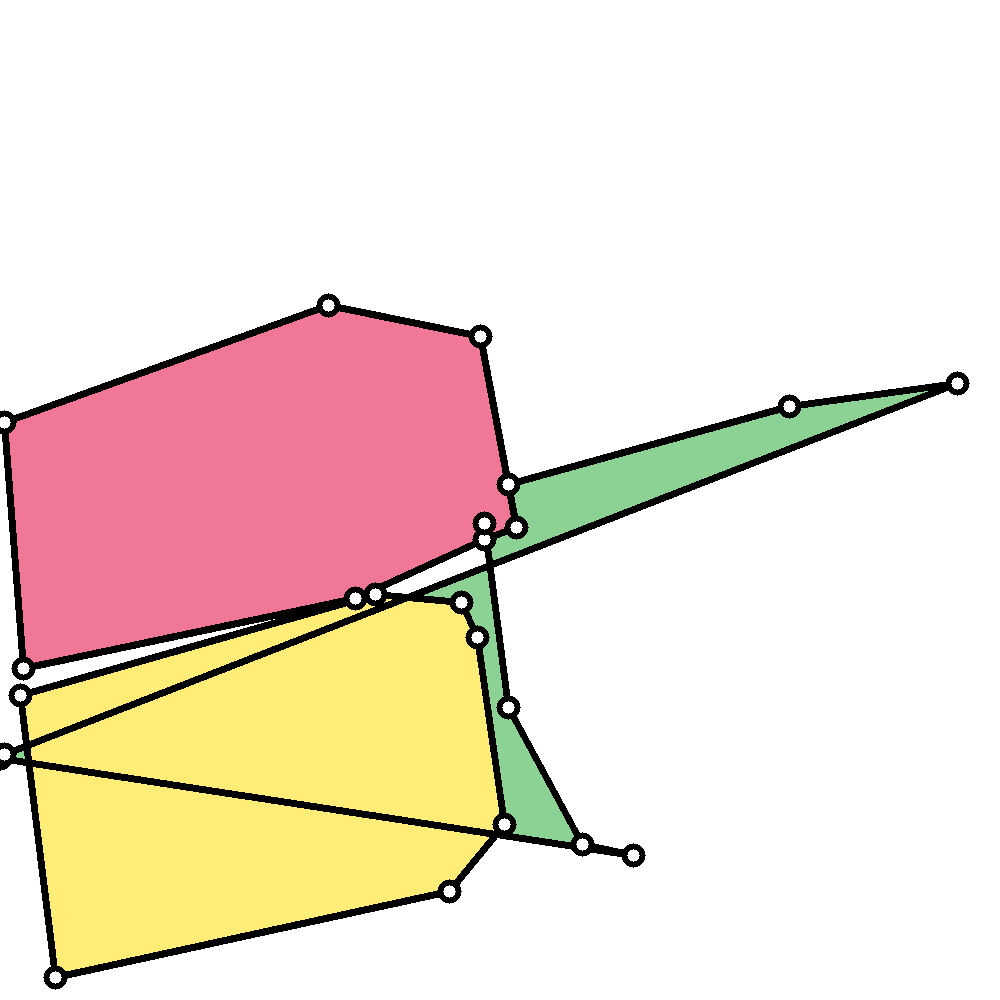} &
\includegraphics[width=0.15\linewidth]{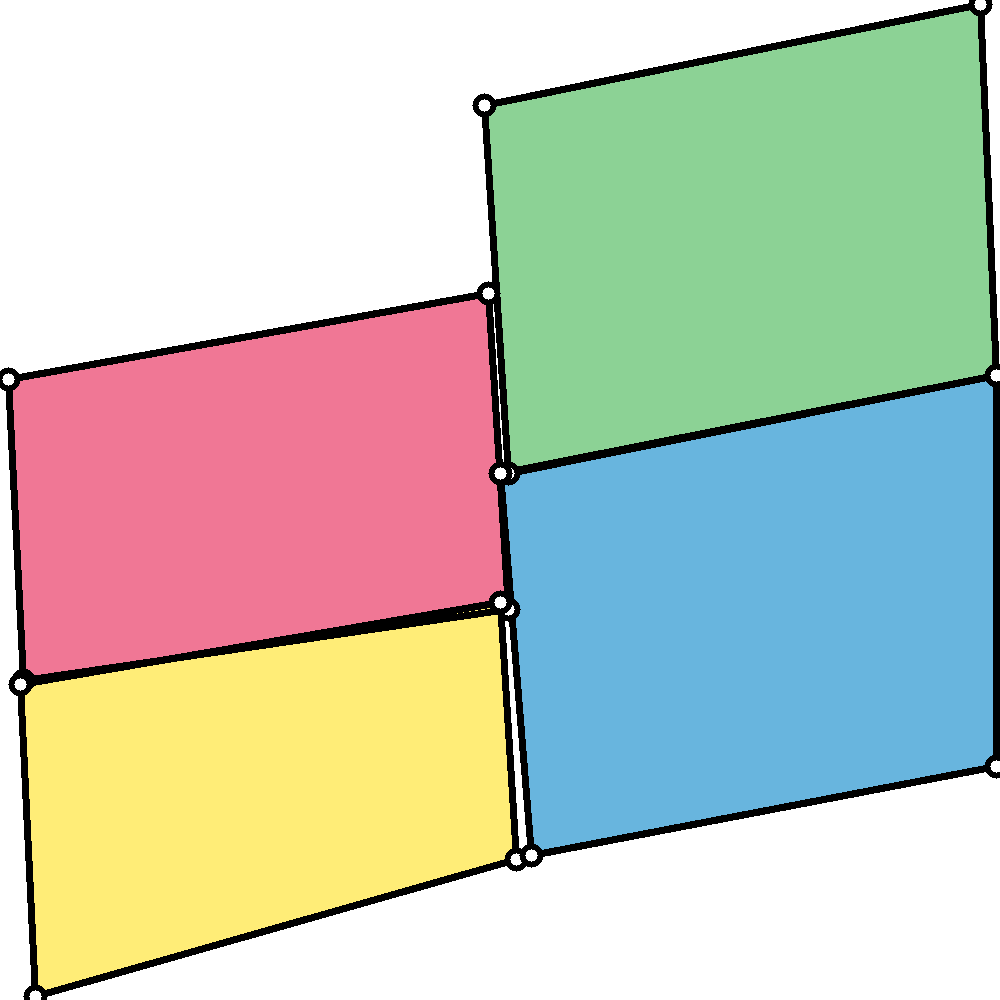} &
\includegraphics[width=0.15\linewidth]{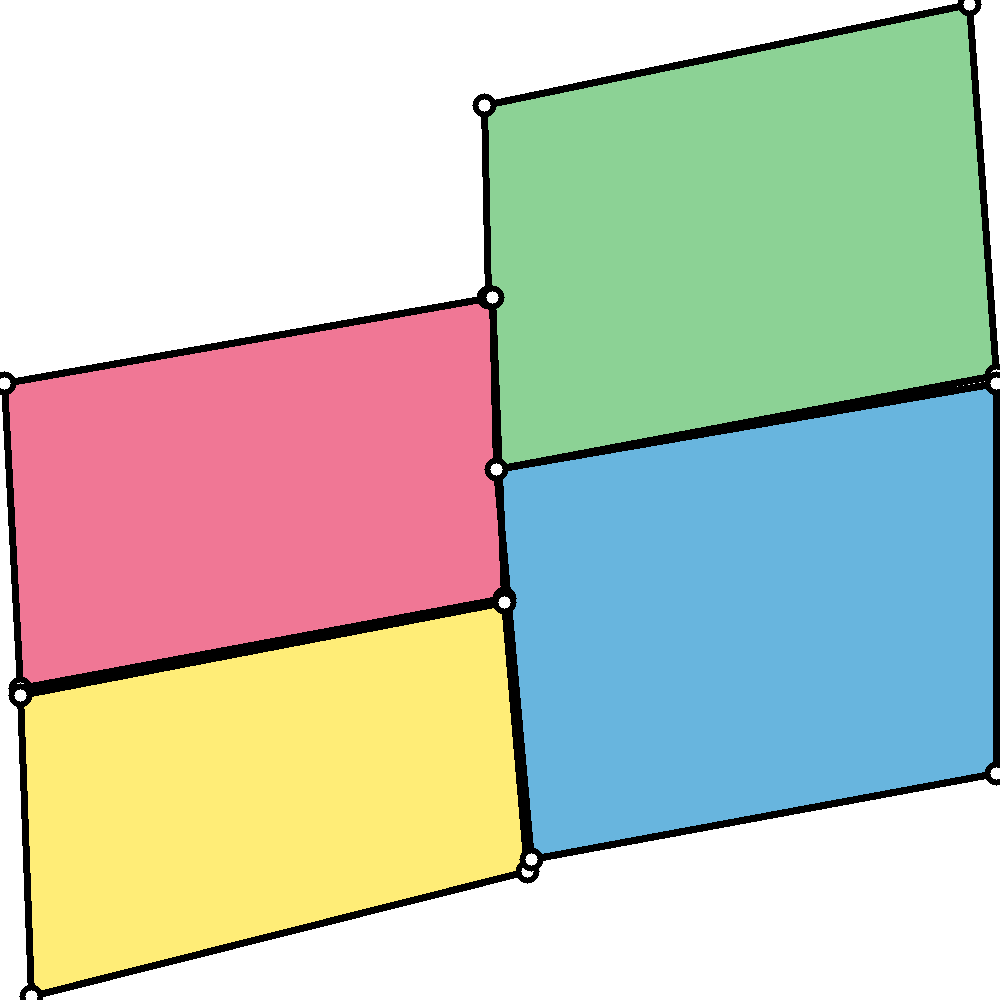} &
\includegraphics[width=0.15\linewidth]{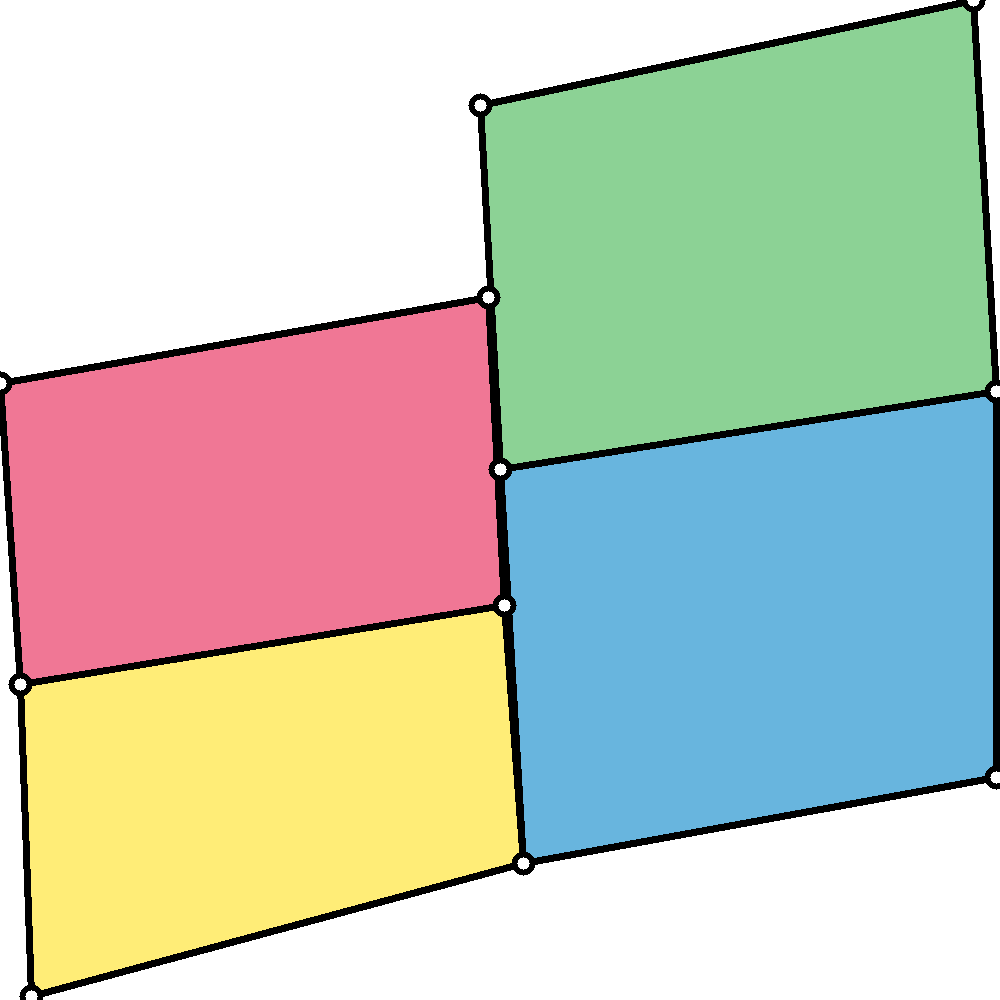} &
\includegraphics[width=0.15\linewidth]{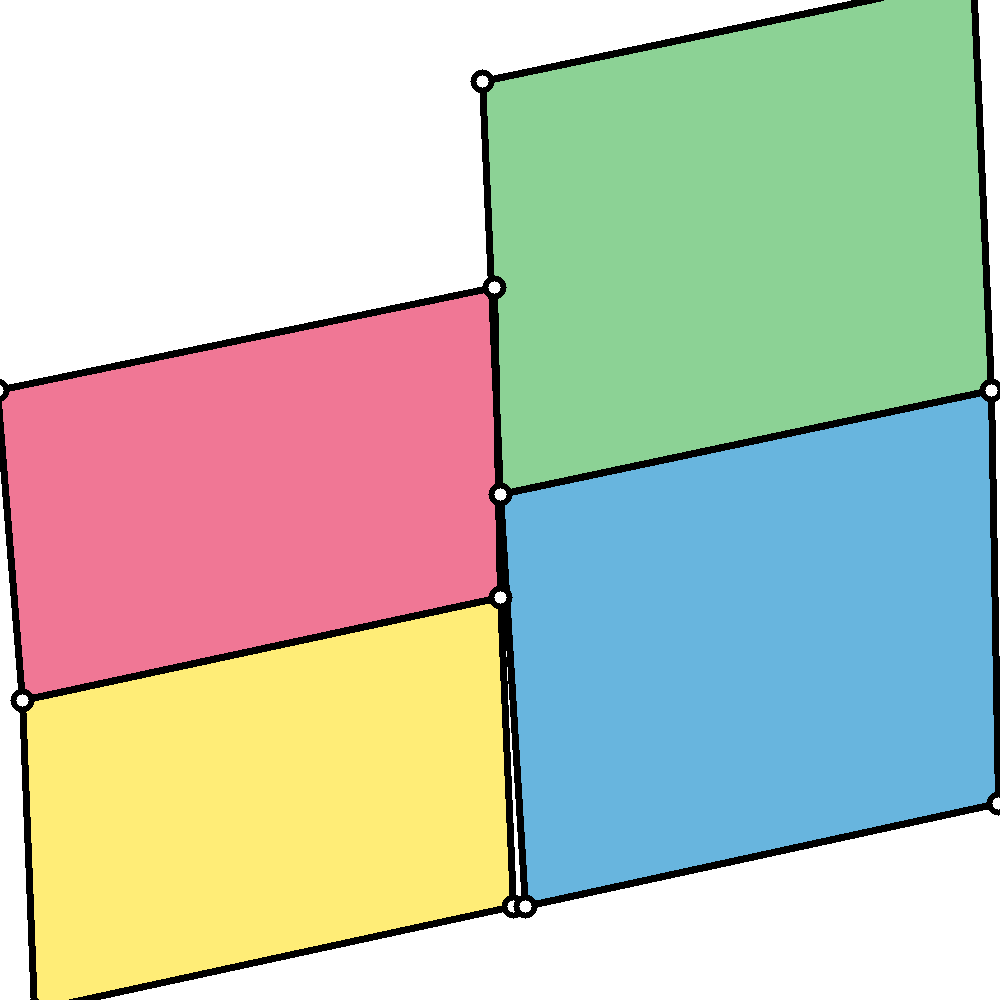} \\

\includegraphics[width=0.15\linewidth]{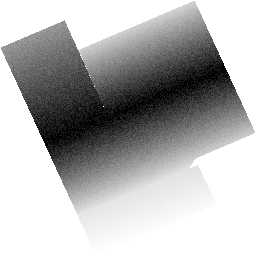} &
\includegraphics[width=0.15\linewidth]{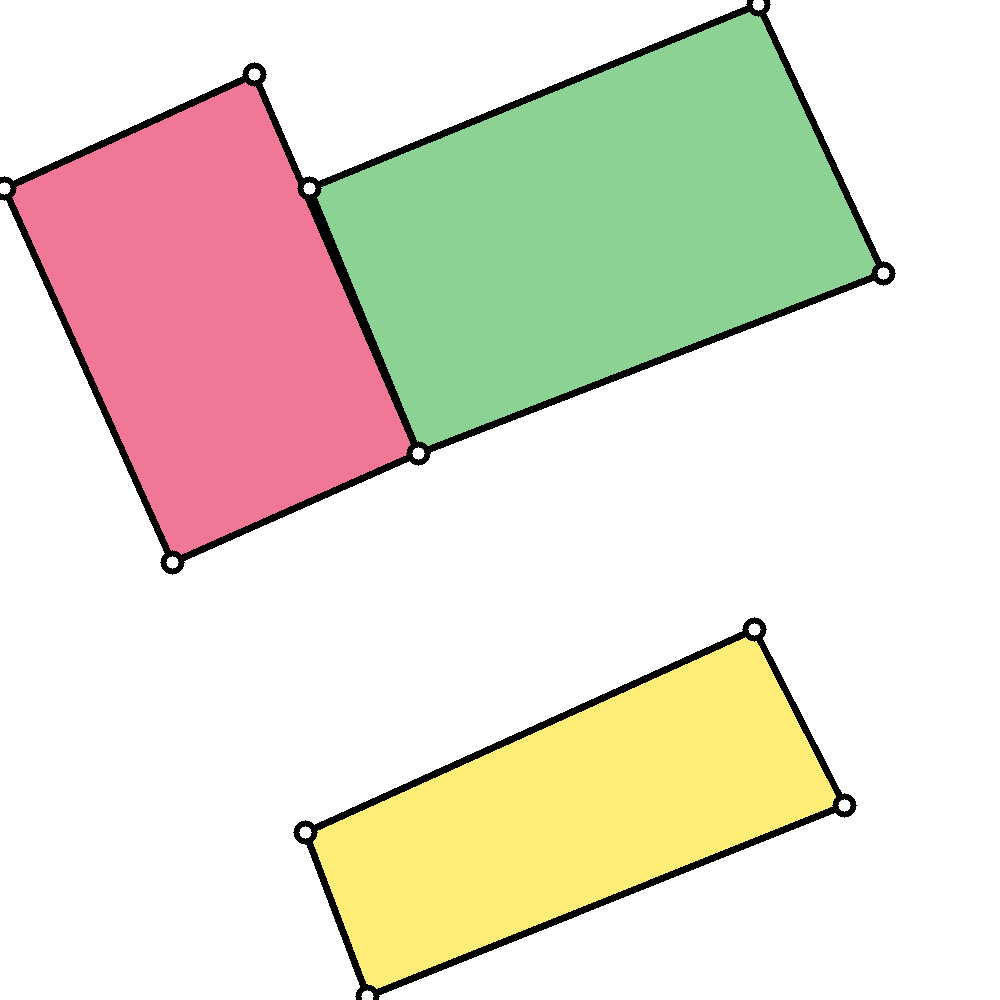} &
\includegraphics[width=0.15\linewidth]{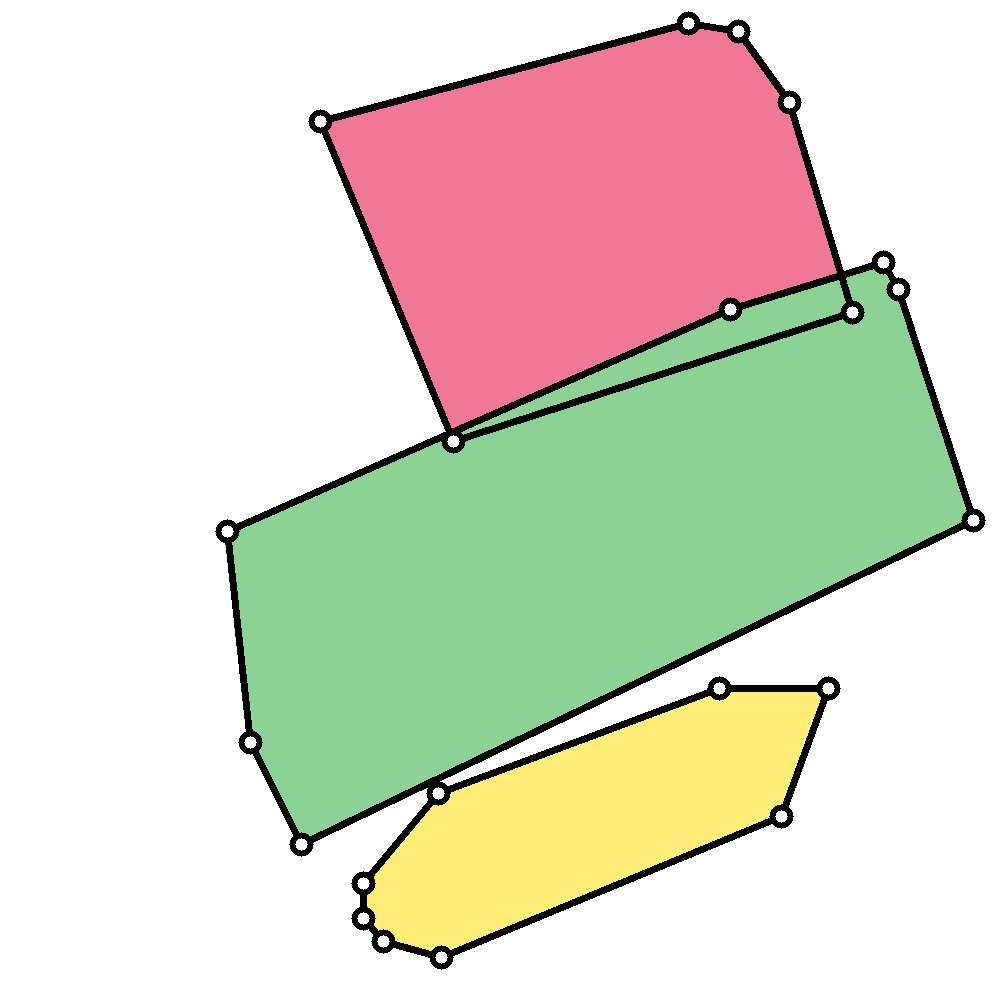} &
\includegraphics[width=0.15\linewidth]{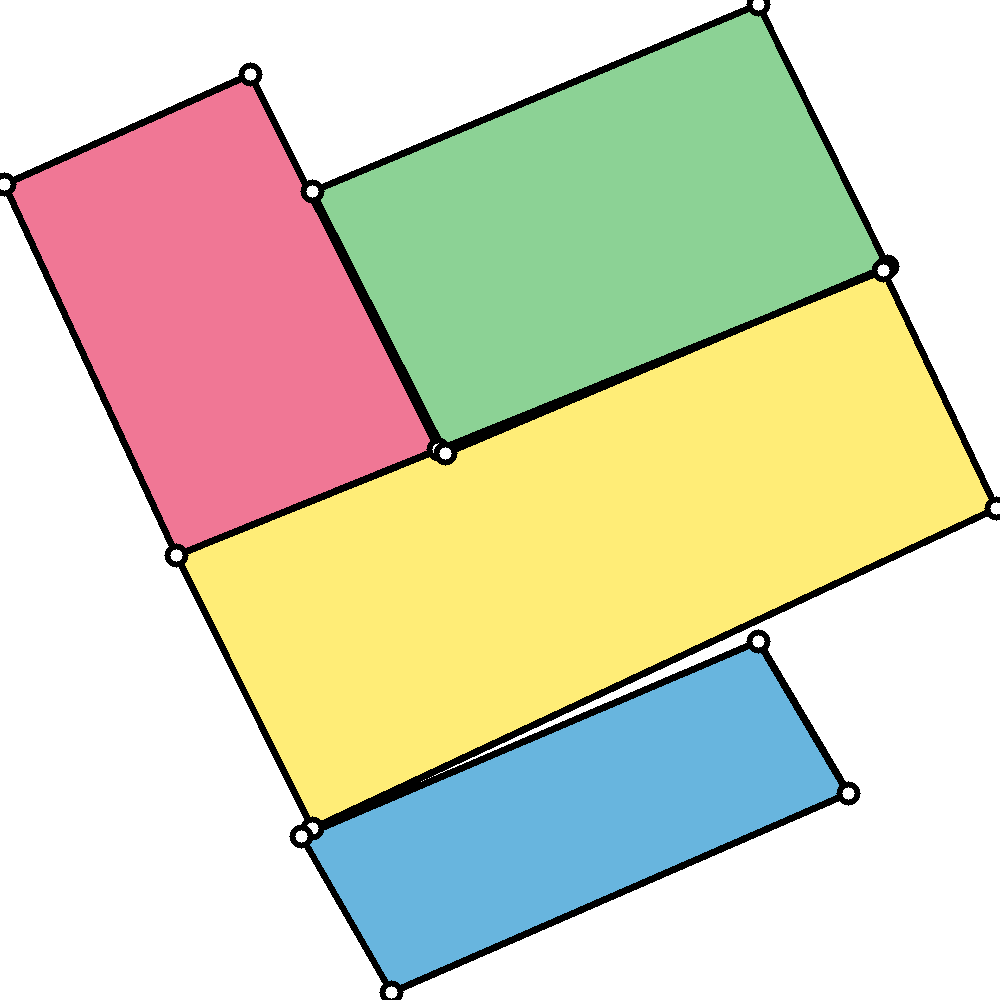} &
\includegraphics[width=0.15\linewidth]{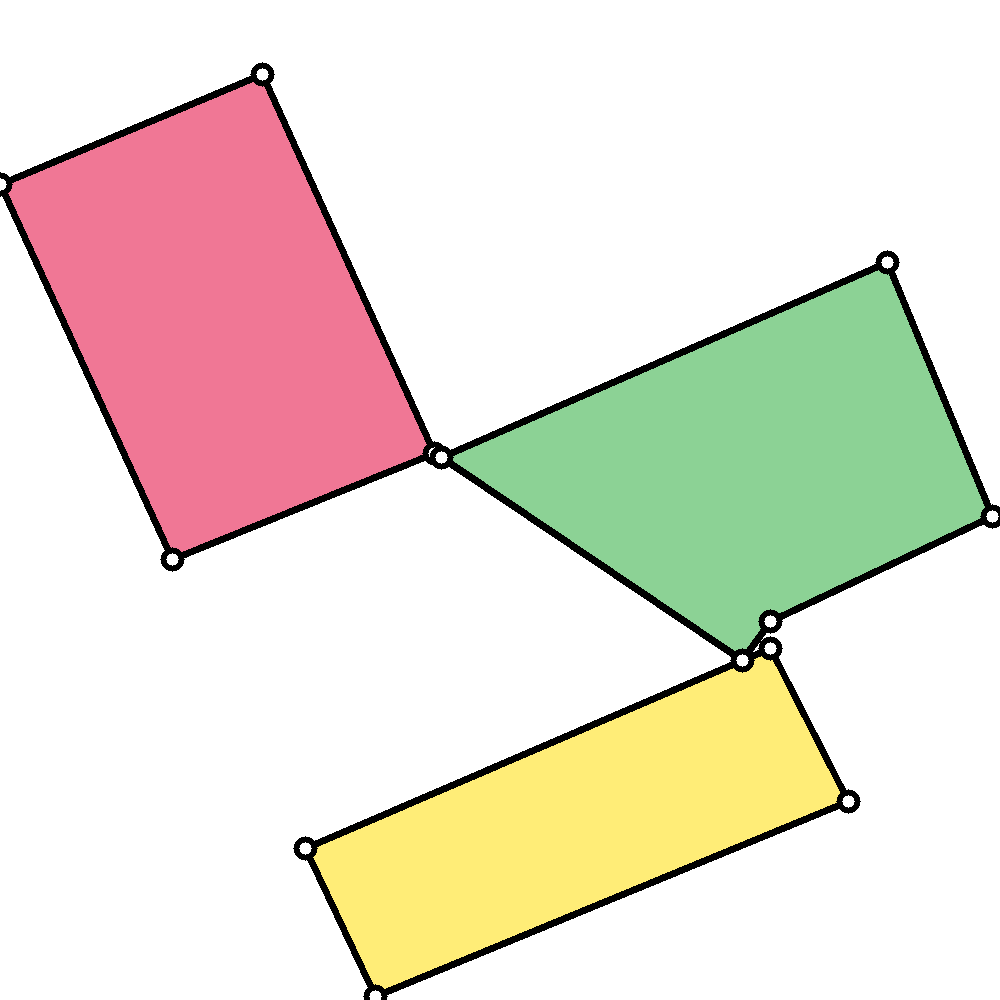} &
\includegraphics[width=0.15\linewidth]{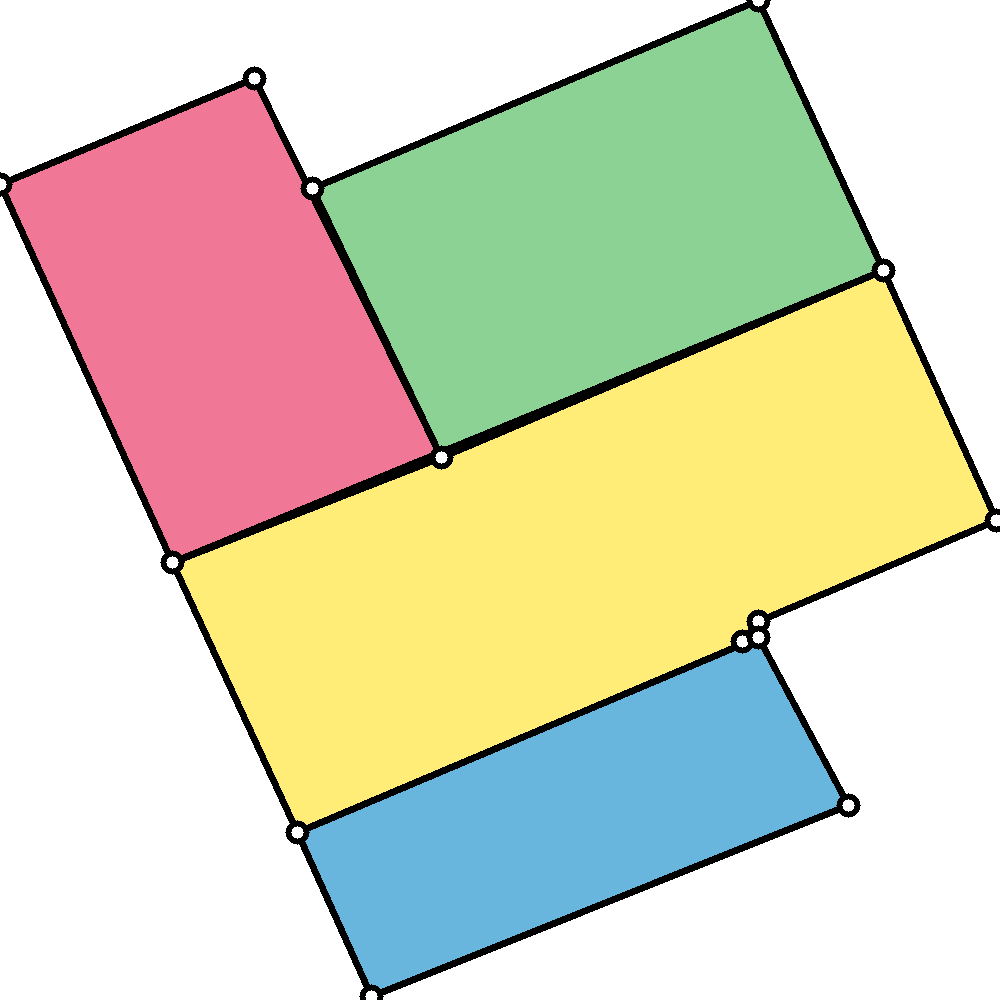} &
\includegraphics[width=0.15\linewidth]{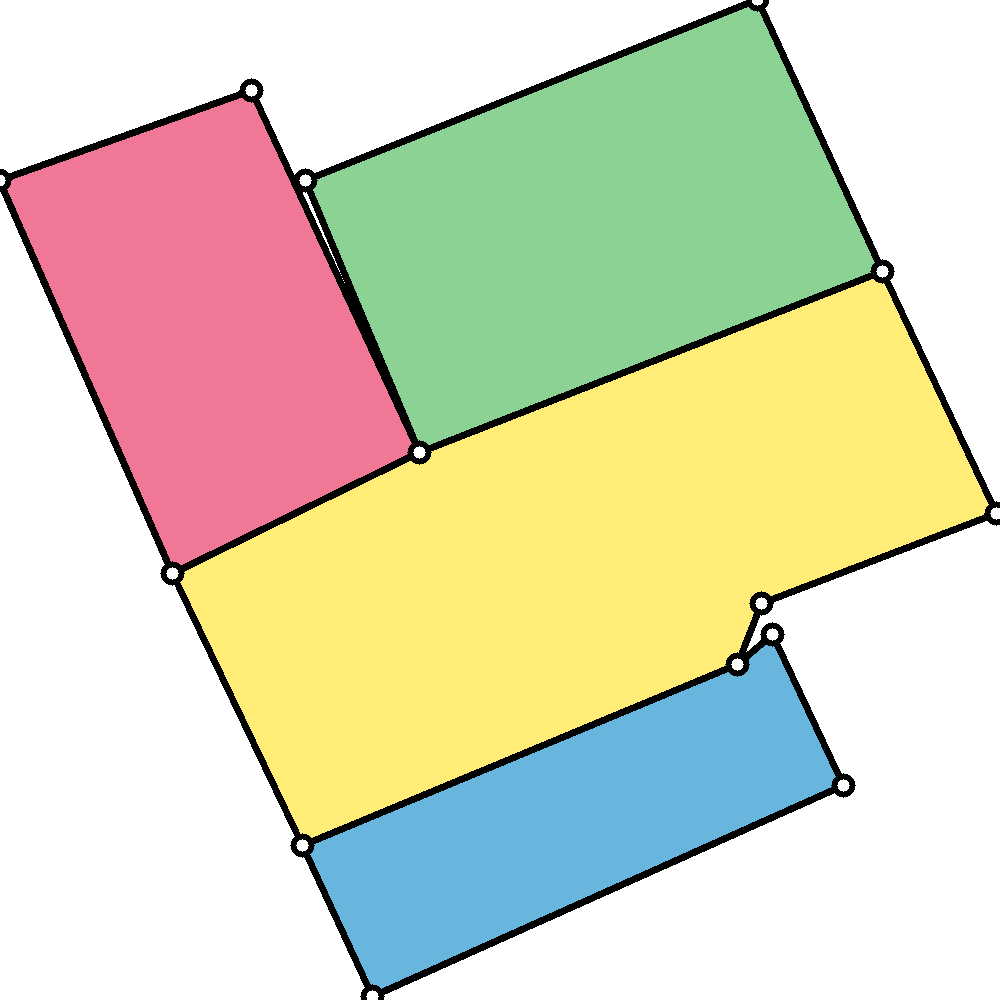} \\

\includegraphics[width=0.15\linewidth]{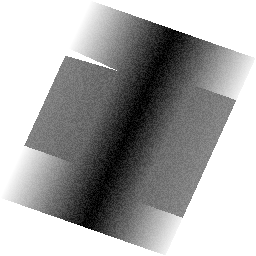} &
\includegraphics[width=0.15\linewidth]{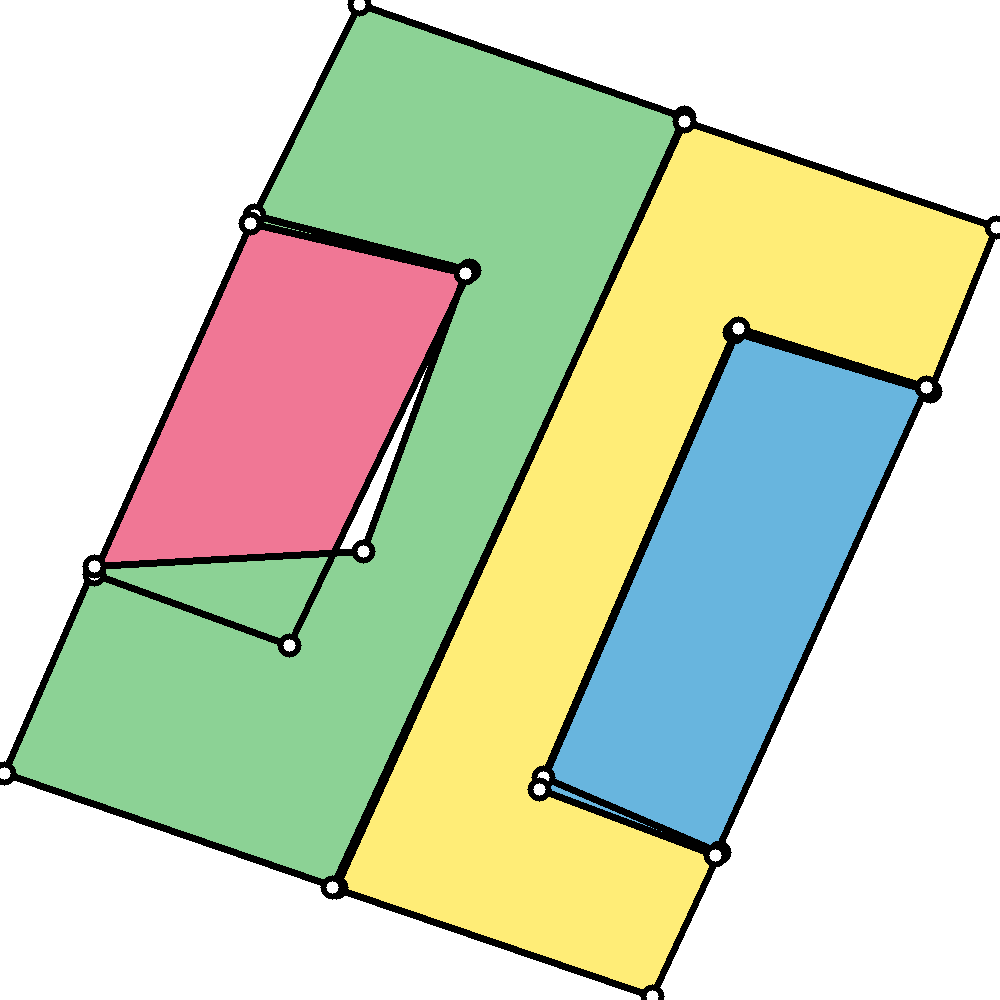} &
\includegraphics[width=0.15\linewidth]{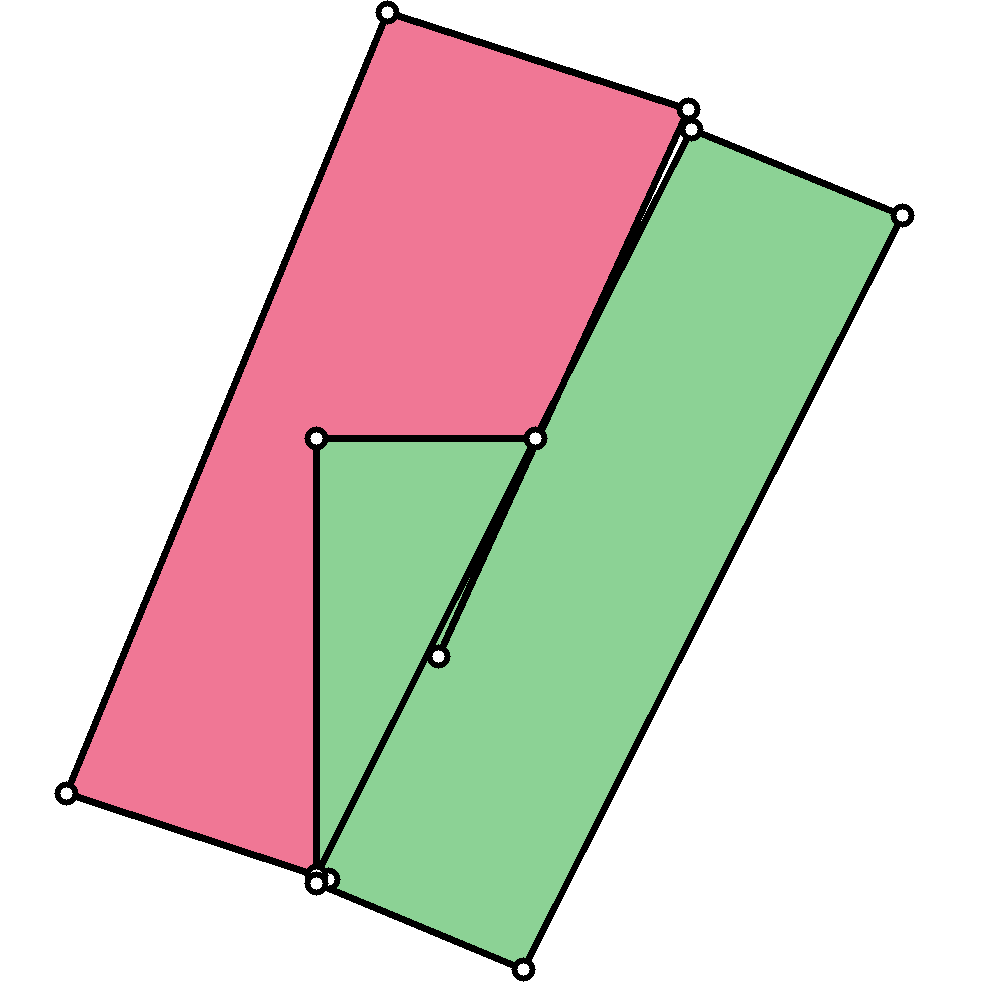} &
\includegraphics[width=0.15\linewidth]{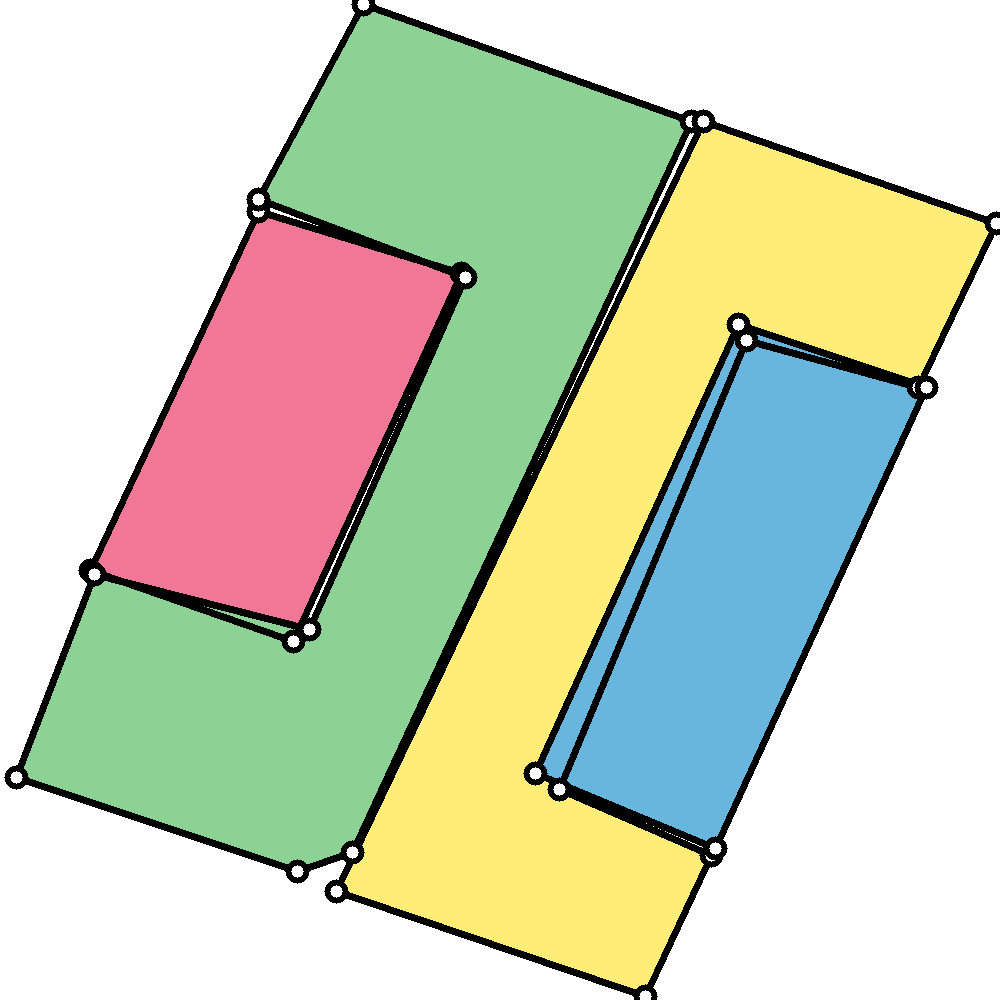} &
\includegraphics[width=0.15\linewidth]{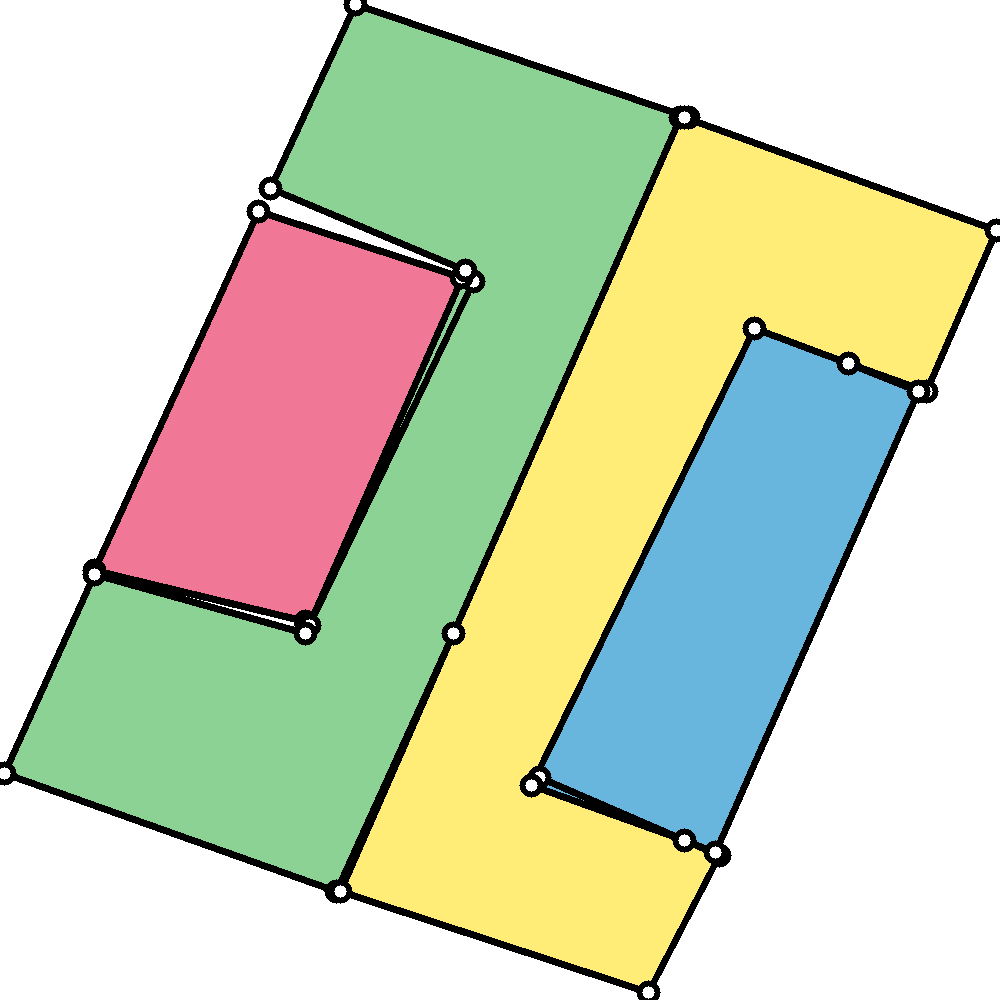} &
\includegraphics[width=0.15\linewidth]{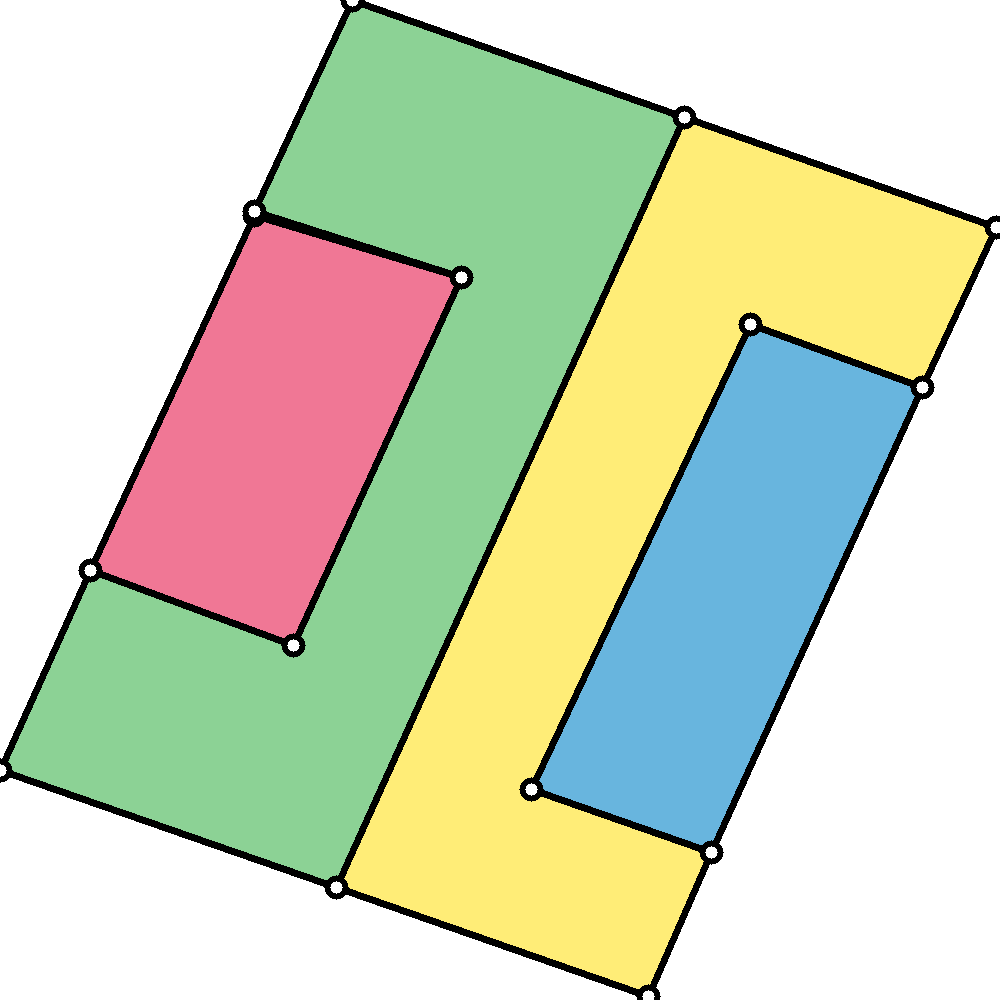} &
\includegraphics[width=0.15\linewidth]{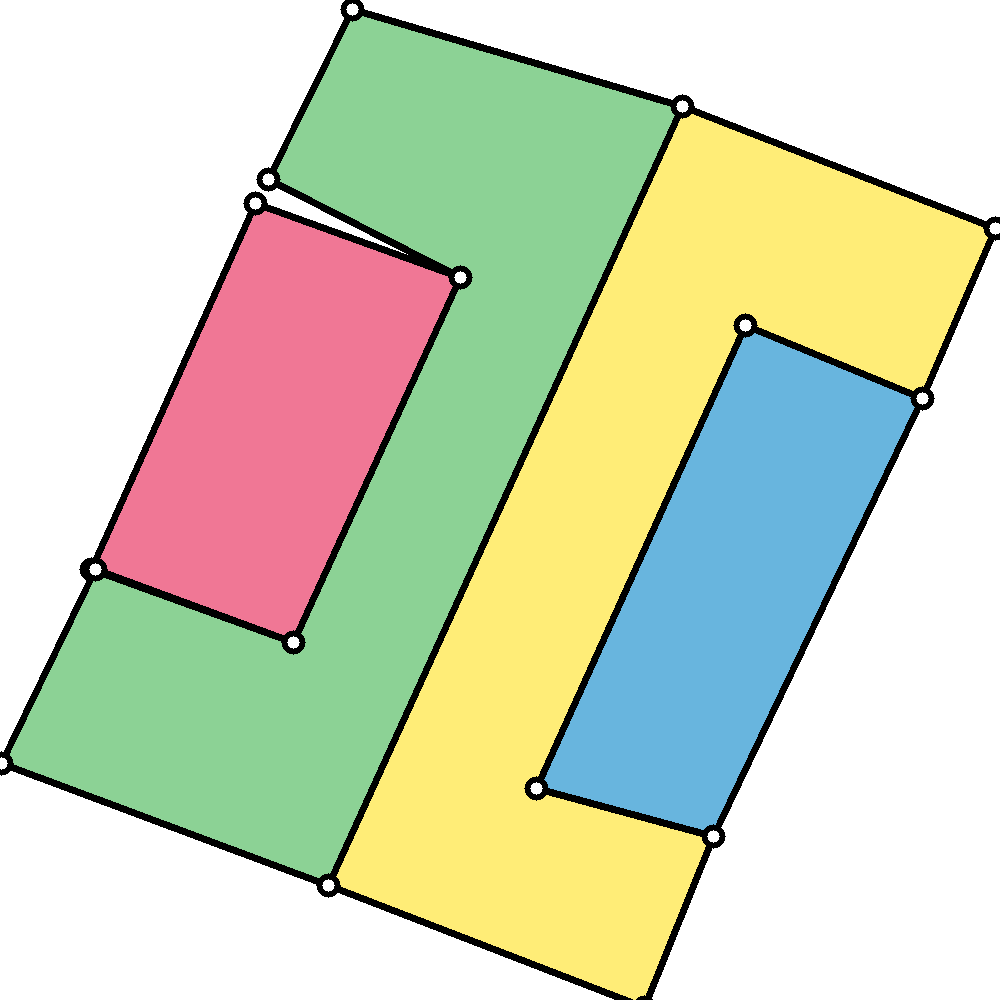} \\

\includegraphics[width=0.15\linewidth]{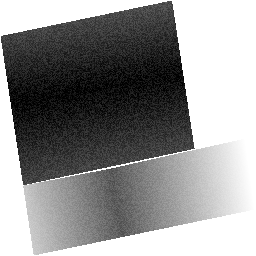} &
\includegraphics[width=0.15\linewidth]{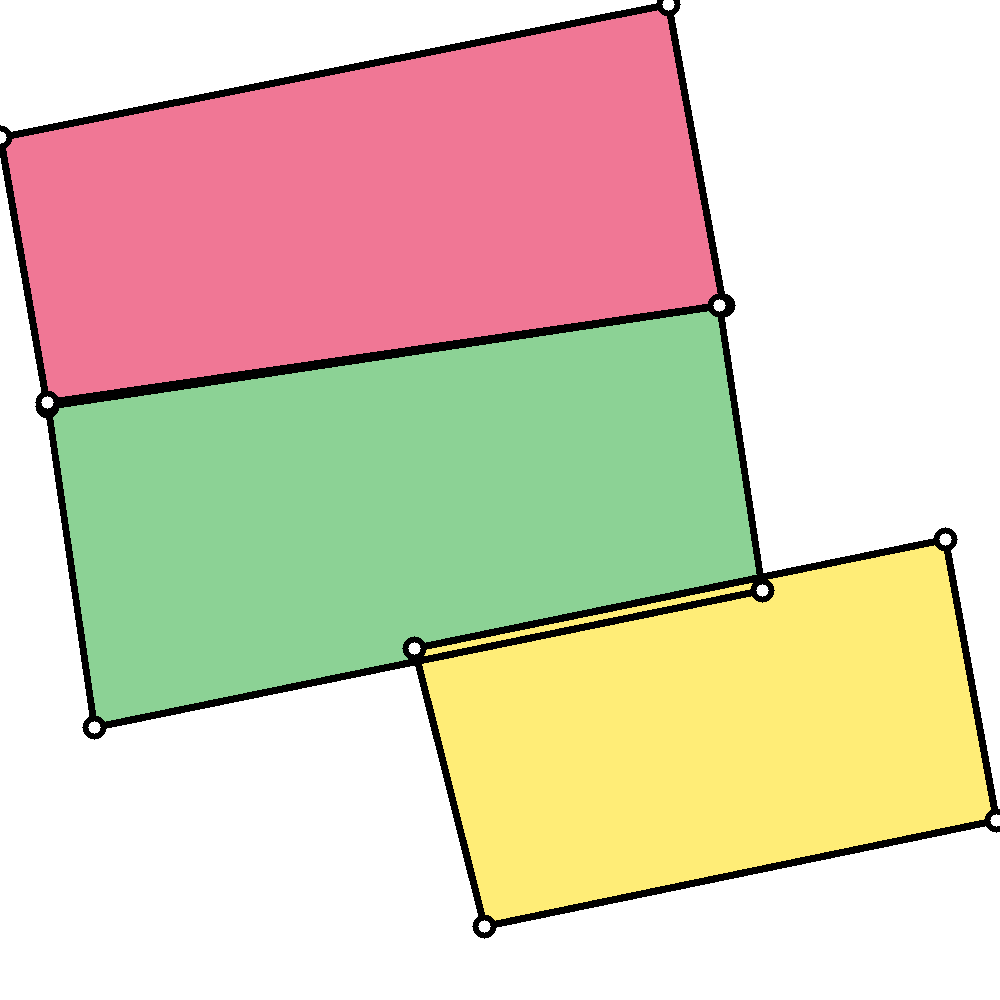} &
\includegraphics[width=0.15\linewidth]{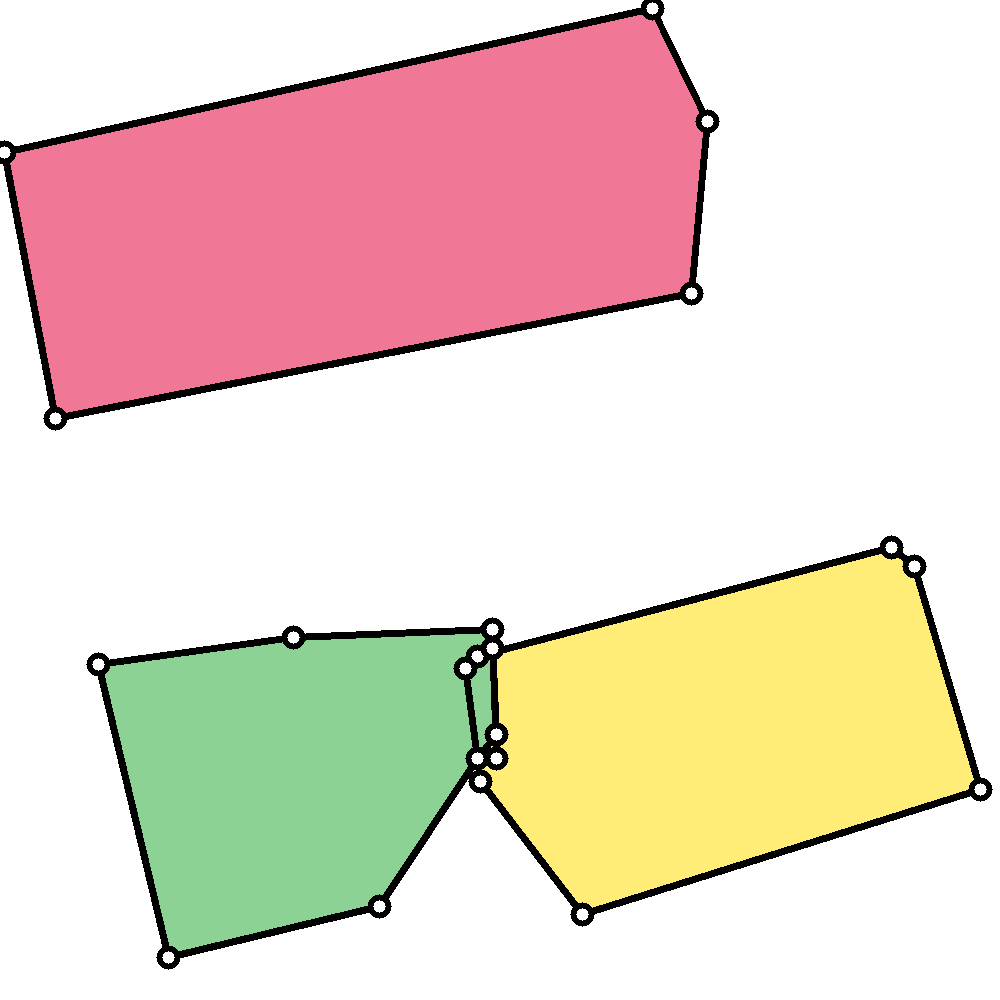} &
\includegraphics[width=0.15\linewidth]{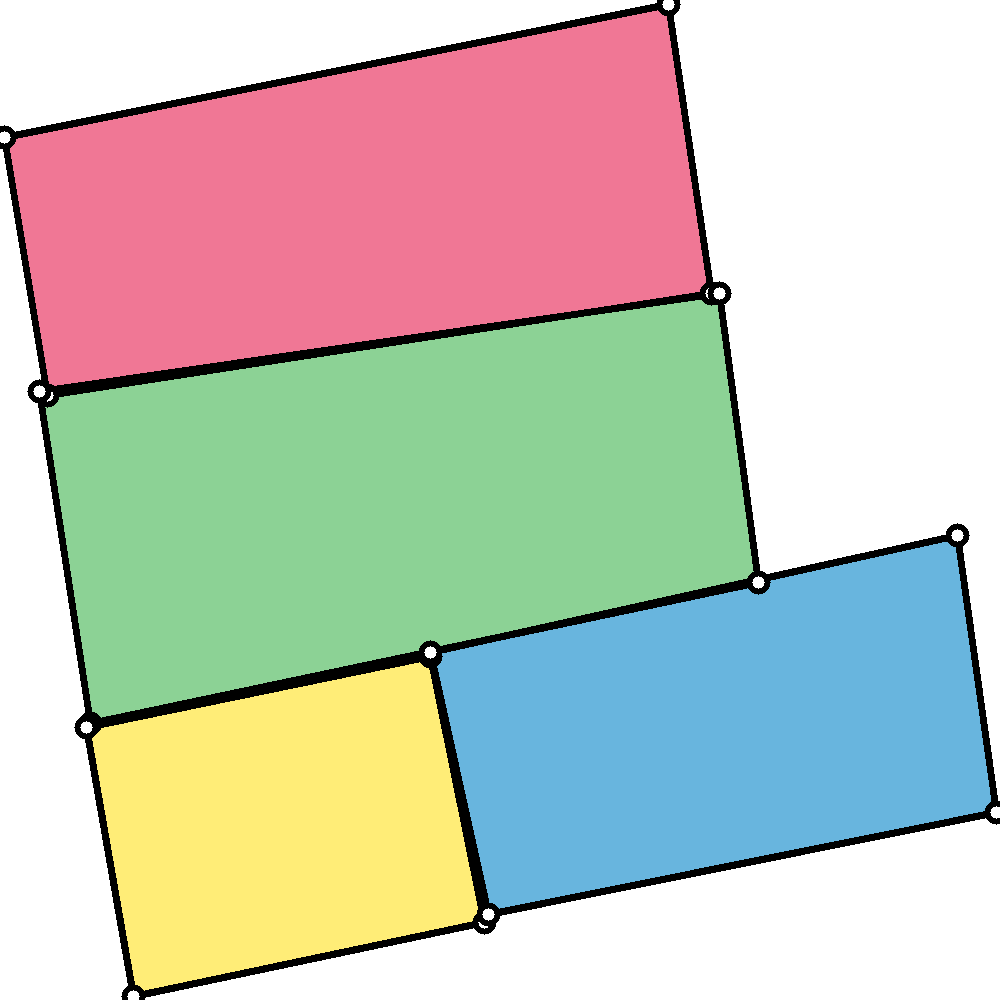} &
\includegraphics[width=0.15\linewidth]{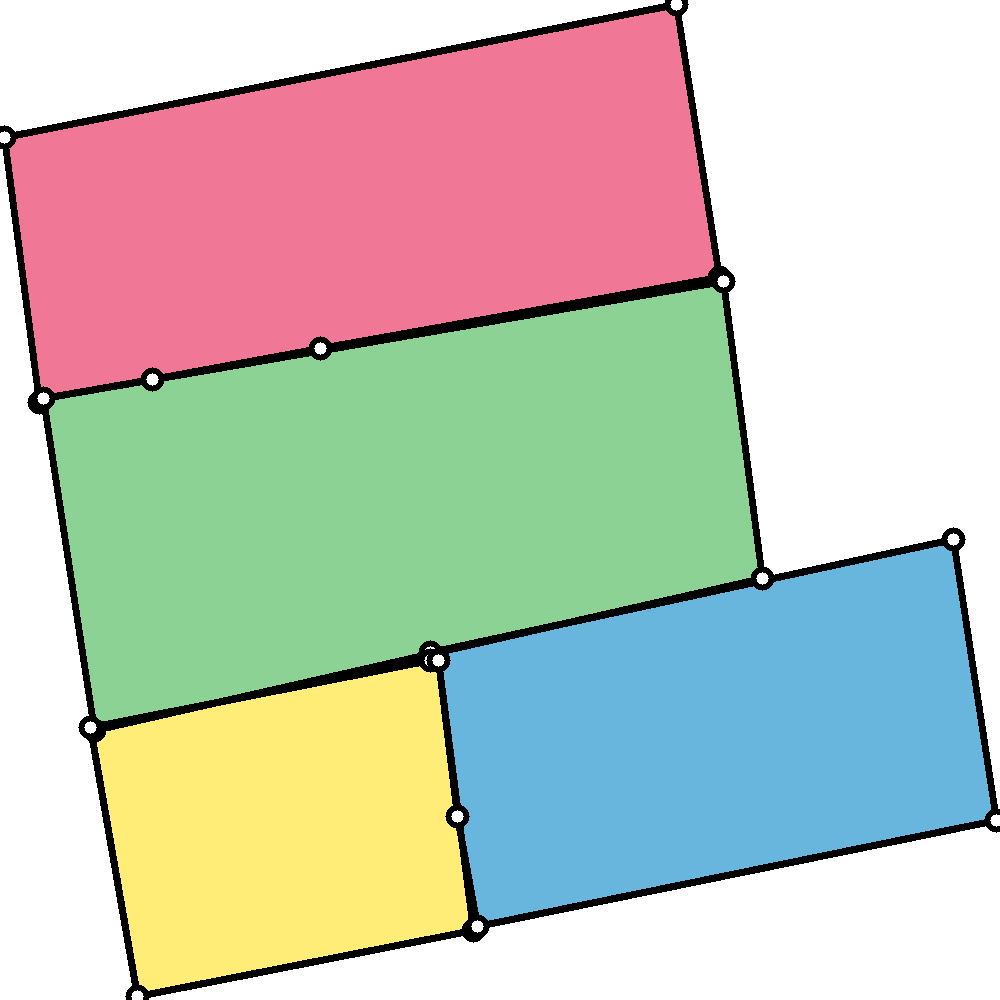} &
\includegraphics[width=0.15\linewidth]{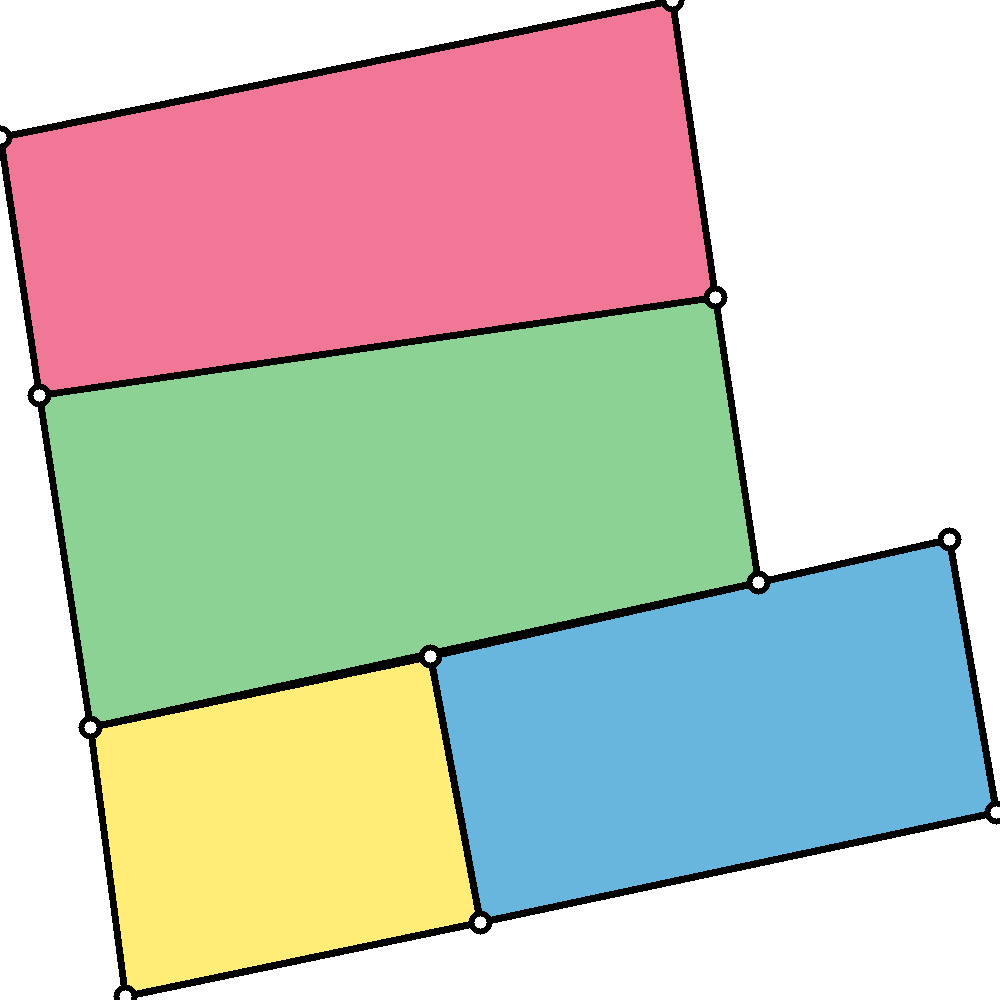} &
\includegraphics[width=0.15\linewidth]{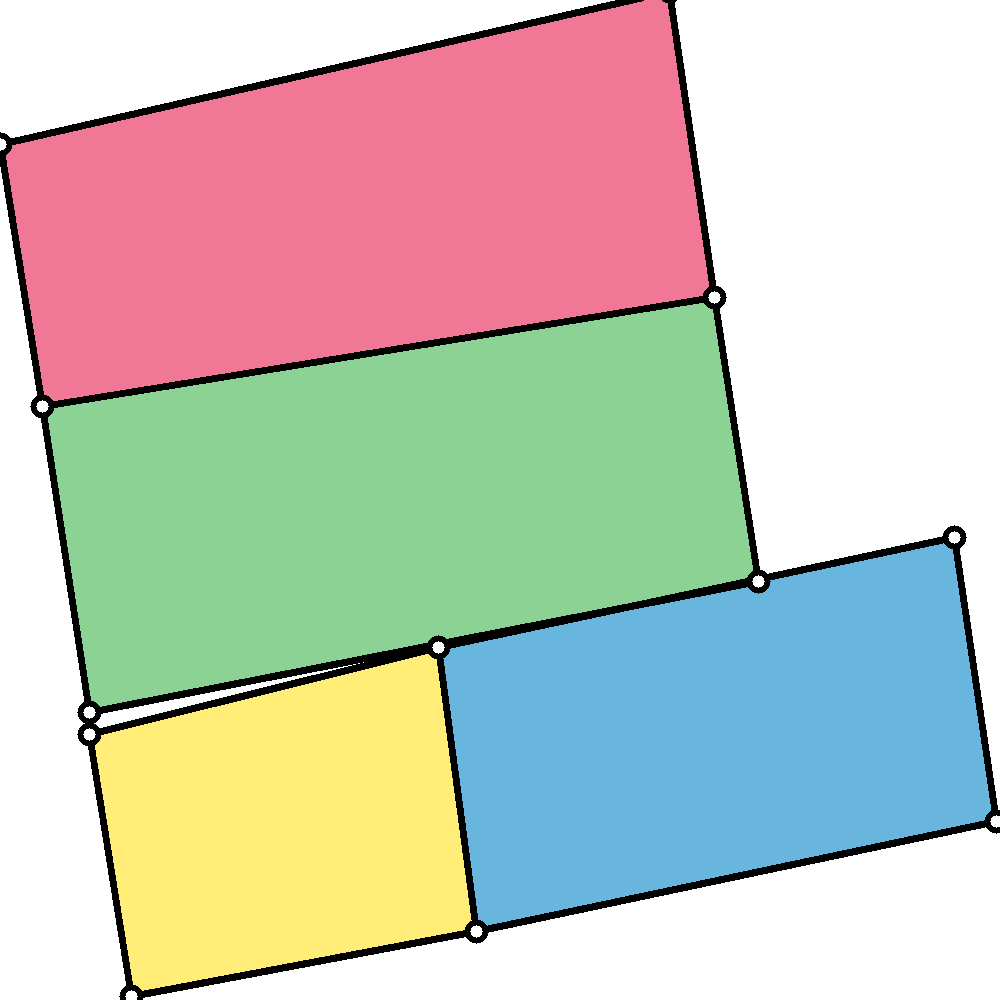} \\

Depth Map & RoomFormer \cite{yue2023roomformer} & FRI-Net \cite{Xu2024FRINetFR} & PolyRoom \cite{polyroom_eccv24} & CAGE \cite{liu2026cage} & Pix2Plan (ours) & Ground Truth\\
\end{tabular}
}
\caption{
\textbf{Qualitative Comparisons on the Building3D test set \cite{building3d_iccv23}.} Roof segment colors are assigned randomly and do not indicate any class labels. Building roof wireframes predicted by existing methods tend to be characterized by errors such as missing roof segments, overlapping polygons and redundant vertices. FRI-Net in particular struggles due to diagonal edges dominating this dataset. Pix2Plan predictions are largely free of such errors and form building roof wireframes in a tight layout. 
}
\label{fig:b3d_qual_examples}
\end{figure*}

\begin{table*}[t]
\caption{\textbf{Quantitative evaluation results on Structured3D~\cite{Structured3D} dataset.} Results of previous works are taken from \cite{yue2023roomformer, Xu2024FRINetFR, polyroom_eccv24, NEURIPS2023_SLIBOnet, liu2026cage}. \textbf{Bold} and \underline{underlined} indicate best and $2^{nd}$ best scores respectively.}
\setlength{\tabcolsep}{6pt}
\centering
\resizebox{0.75\textwidth}{!}
{
\begin{tabular}{@{}lllllllllll@{}}
\toprule
{} & {} & \multicolumn{3}{c}{Room}                   & \multicolumn{3}{c}{Corner}                 & \multicolumn{3}{c}{Angle}                   \\
\cmidrule(l){3-5} \cmidrule(l){6-8} \cmidrule(l){9-11}
Type & Method  & Prec.        & Rec.         & F1           & Prec.        & Rec.         & F1           & Prec.        & Rec.         & F1           \\ \midrule
\multirow{5}{*}{Single stage} & HAWP~\cite{HAWP}        & 77.7         & 87.6         & 82.3         & 65.8         & 77.0         & 70.9         & 59.9         & 69.7         & 64.4         \\
 & LETR~\cite{Xu_2021_CVPR_LETR}  & 94.5         & 90.0         & 92.2         & 79.7         & 78.2         & 78.9         & 72.5         & 71.3         & 71.9         \\
 & HEAT~\cite{chen2022heat}  & 96.9         & 94.0         & 95.4         & 81.7         & 83.2         & 82.5         & 77.6         & 79.0         & 78.3         \\
 & RoomFormer~\cite{yue2023roomformer}   & 97.9         & 96.7         & 97.3         & 89.1         & 85.3         & 87.2        & 83.0         & 79.5         & 81.2         \\ 
 & CAGE (ResNet-50)~\cite{liu2026cage}   & \textbf{99.6}         & \textbf{98.7}         & \textbf{99.2}         & \underline{93.9}         & \textbf{88.8}        & \textbf{91.3}         & \textbf{89.7}         & \textbf{84.9}         & \textbf{87.2}         \\
 & \textit{Pix2Plan (ours)}   & 97.0         & 95.8         & 96.4         & 87.8         & 84.1         & 85.9        & 76.1         & 73.0         & 74.5         \\ \midrule
\multirow{5}{*}{Two stage} & Floor-SP~\cite{cjc2019floorsp}   & 89.0          & 88.0          & 88.0          & 81.0           & 73.0           & 76.0           & 80.0           & 72.0           & 75.0           \\
 & MonteFloor~\cite{montefloor}  & 95.6         & 94.4         & 95.0         & 88.5         & 77.2         & 82.5         & 86.3         & 75.4         & 80.5         \\
 & FRI-Net~\cite{Xu2024FRINetFR}   & \underline{99.5}         & \textbf{98.7}         & \underline{99.1}         & 90.8         & 84.9         & 87.8        & \underline{89.6}         & \underline{84.3}         & \underline{86.9}         \\ 
 & SLIBO-Net~\cite{NEURIPS2023_SLIBOnet}   & 99.1         & \underline{97.8}         & 98.4         & 88.9         & 82.1         & 85.4         & 87.8         & 81.2         & 84.4         \\
 & PolyRoom~\cite{polyroom_eccv24} & 98.9 & 97.7 & 98.3 & \textbf{94.6} & \underline{86.1} & \underline{90.2} & 89.3 & 81.4 & 85.2 \\ \bottomrule

\end{tabular}}
\label{tab:quant_s3d_results}
\end{table*}

\begin{table*}[!t]
\caption{\textbf{Quantitative evaluation results on SceneCAD~\cite{avetisyan2020scenecad} dataset.} Results for CAGE~\cite{liu2026cage} were obtained after training on the SceneCAD dataset using hyperparameters specified in \cite{liu2026cage}. Results of other previous works are taken from \cite{yue2023roomformer, Xu2024FRINetFR, polyroom_eccv24, NEURIPS2023_SLIBOnet}. \textbf{Bold} and \underline{underlined} indicate best and $2^{nd}$ best scores respectively.
}
\setlength{\tabcolsep}{6pt}
\centering
\resizebox{0.6\textwidth}{!}
{
\begin{tabular}{@{}lllllllll@{}}
\toprule
                & & \multicolumn{1}{c}{Room}         & \multicolumn{3}{c}{Corner}                 & \multicolumn{3}{c}{Angle}                  \\
               \cmidrule(l){3-3} \cmidrule(l){4-6} \cmidrule(l){7-9}
Type & Method         & IoU          & Prec.        & Rec.         & F1           & Prec.        & Rec.         & F1           \\ \midrule
\multirow{3}{*}{Single stage} & HEAT~\cite{chen2022heat}           & 84.9         & 87.8         & 79.1         & 83.2         & 73.2         & 67.8         & 70.4         \\
 & RoomFormer~\cite{yue2023roomformer}    & 91.7         & 92.5        & 85.3         & 88.8         & 78.0         & \underline{73.7}         & 75.8 \\
 & CAGE (ResNet-50)~\cite{liu2026cage}    & 83.8         & 86.4        & 78.1         & 82.1         & 72.1         & 66.8         & 69.3 \\
& \textit{Pix2Plan (ours)} & 90.9         & 89.8        & 84.2         & 86.9         & 72.4         & 68.8         & 70.5 \\ \midrule
\multirow{3}{*}{Two stage} & Floor-SP~\cite{cjc2019floorsp}      & 91.6         & 89.4         & 85.8         & 87.6         & 74.3         & 71.9         & 73.1         \\
 & FRI-Net~\cite{Xu2024FRINetFR} & \underline{92.3}         & \underline{92.8}        & \underline{85.9}         & \underline{89.2}         & \underline{78.3}         & 73.6         & \underline{75.9} \\
 & PolyRoom~\cite{polyroom_eccv24}  & \textbf{92.8} & \textbf{96.8} & \textbf{86.1} & \textbf{91.2} & \textbf{81.7} & \textbf{74.5} & \textbf{78.0} \\ \bottomrule
\end{tabular}}
\label{tab:quant_scenecad_results}
\vspace{-10pt}
\end{table*}

\begin{figure*}[ht]
\centering
\resizebox{0.6\textwidth}{!}
{
\begin{tabular}{ccccc}

\includegraphics[width=0.15\linewidth]{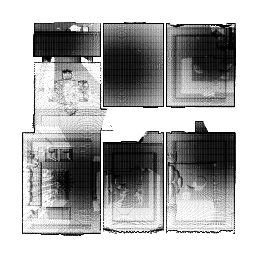} &
\includegraphics[width=0.15\linewidth]{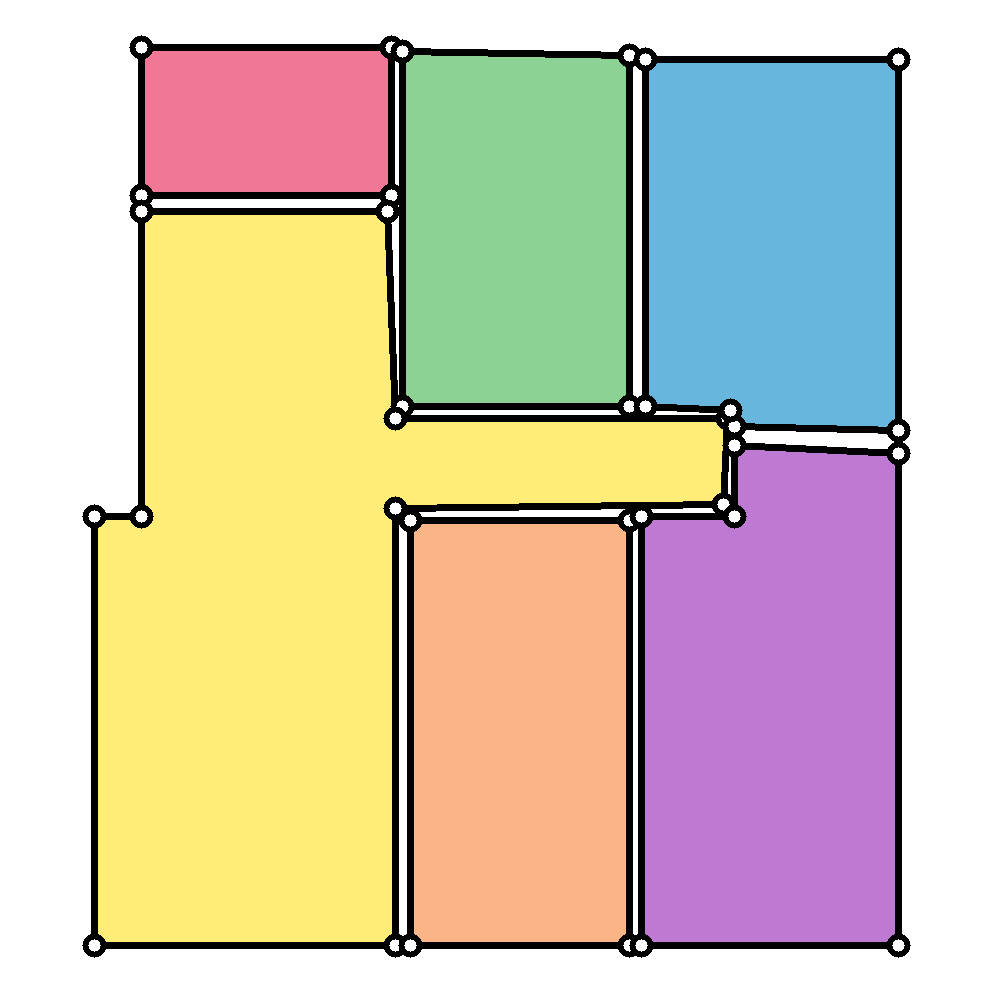} &
\includegraphics[width=0.15\linewidth]{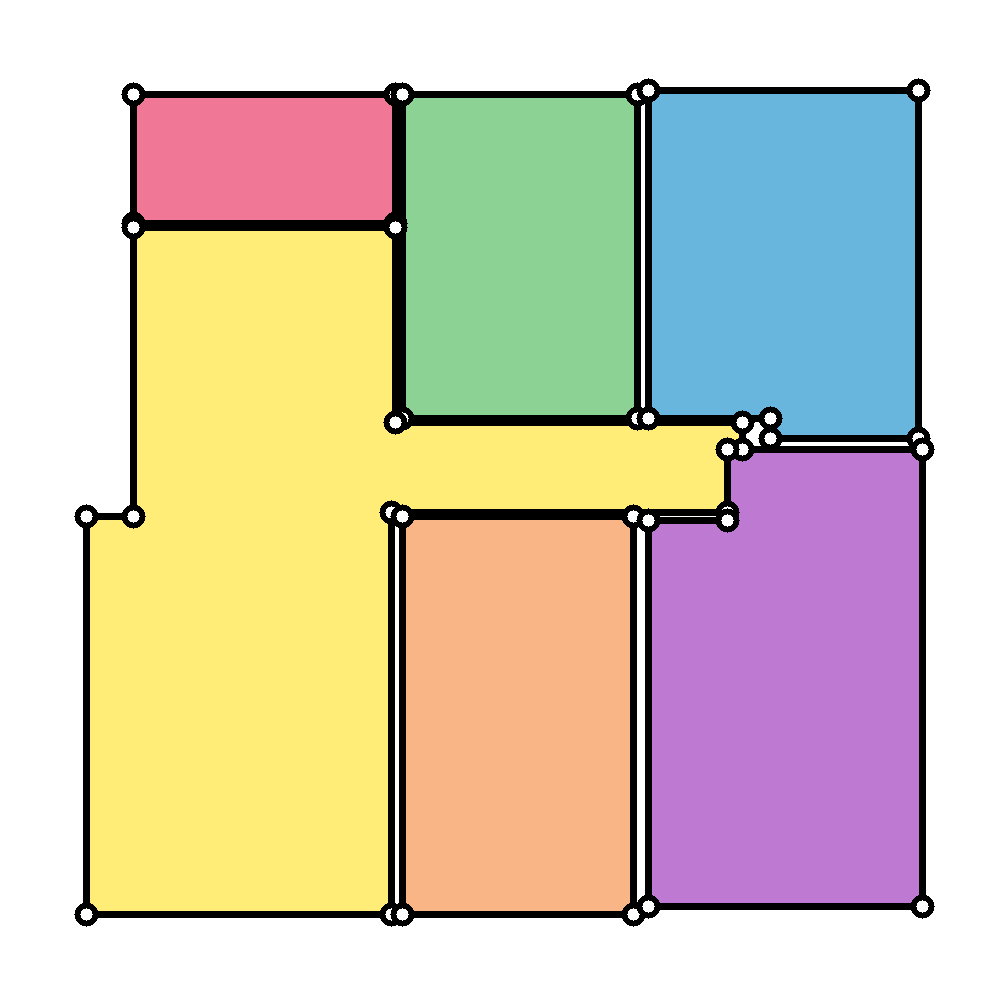} &
\includegraphics[width=0.15\linewidth]{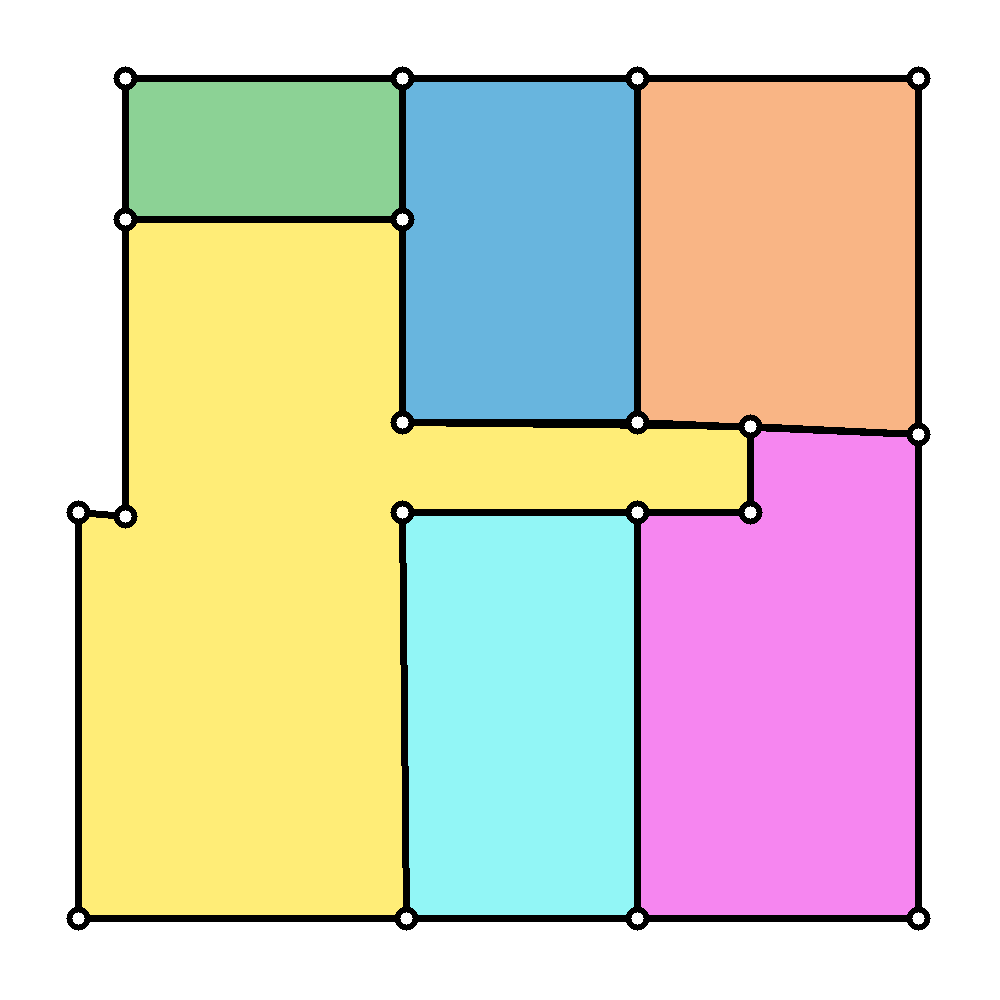} &
\includegraphics[width=0.15\linewidth]{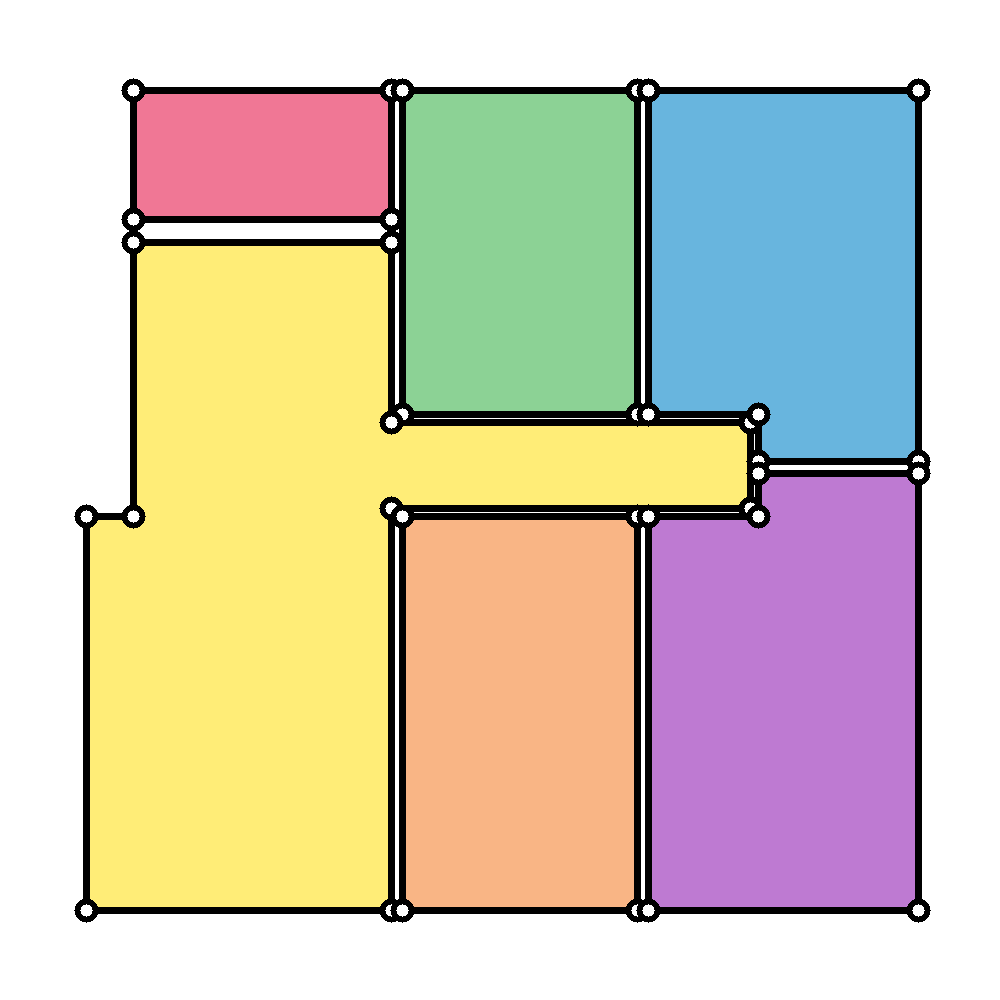}\\

\includegraphics[width=0.15\linewidth]{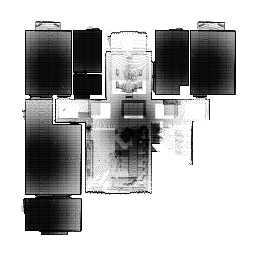} &
\includegraphics[width=0.15\linewidth]{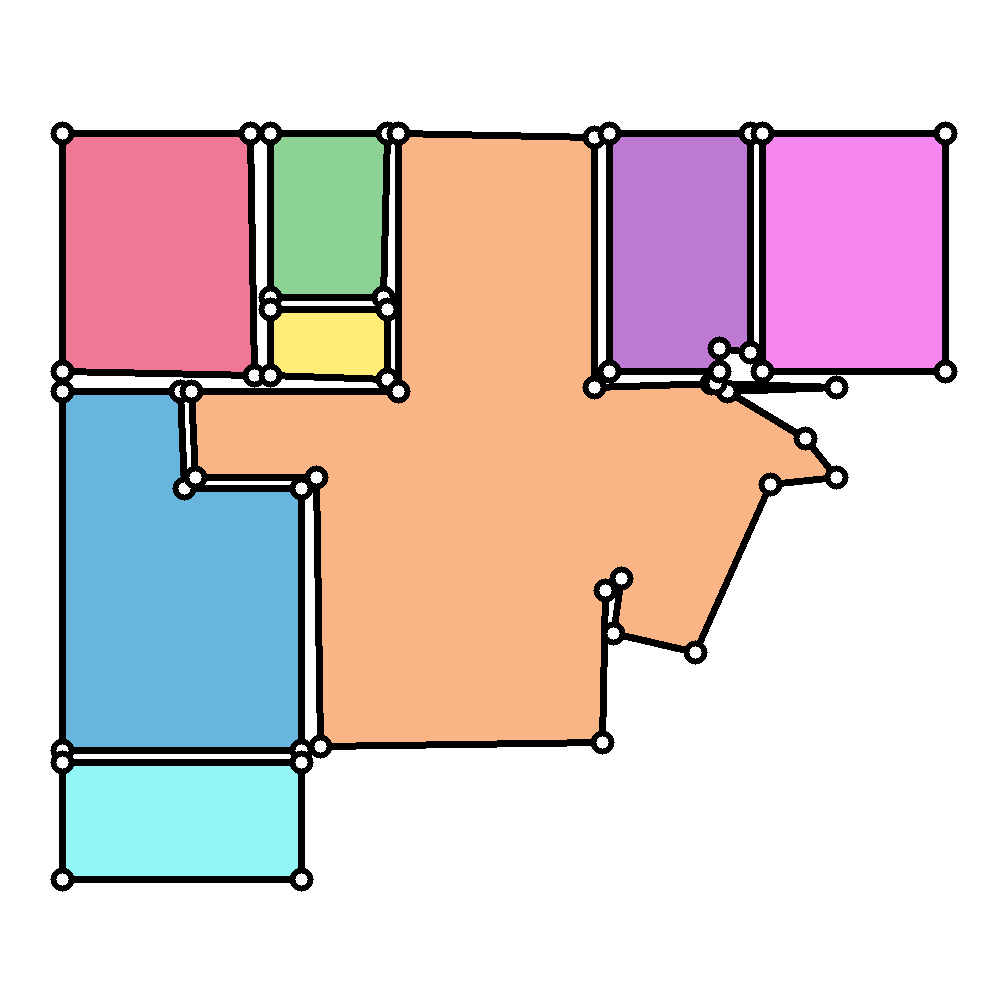} &
\includegraphics[width=0.15\linewidth]{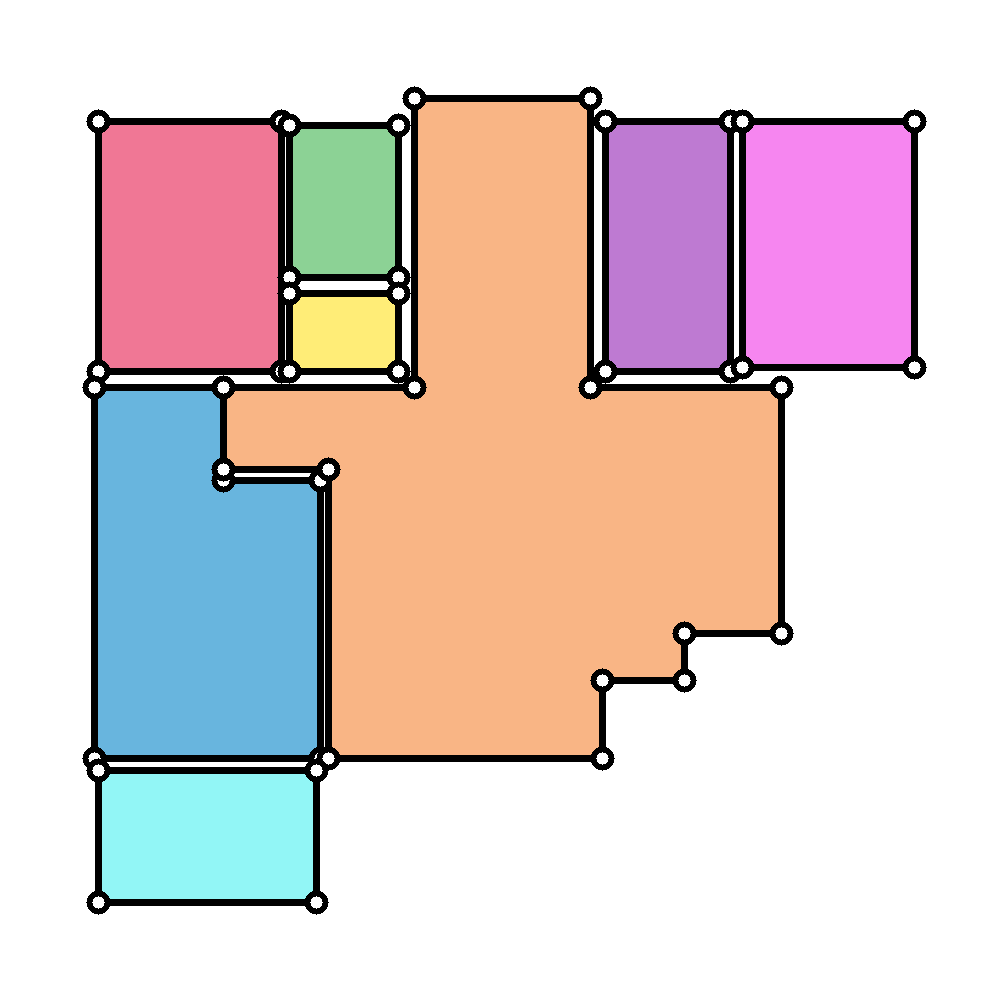} &
\includegraphics[width=0.15\linewidth]{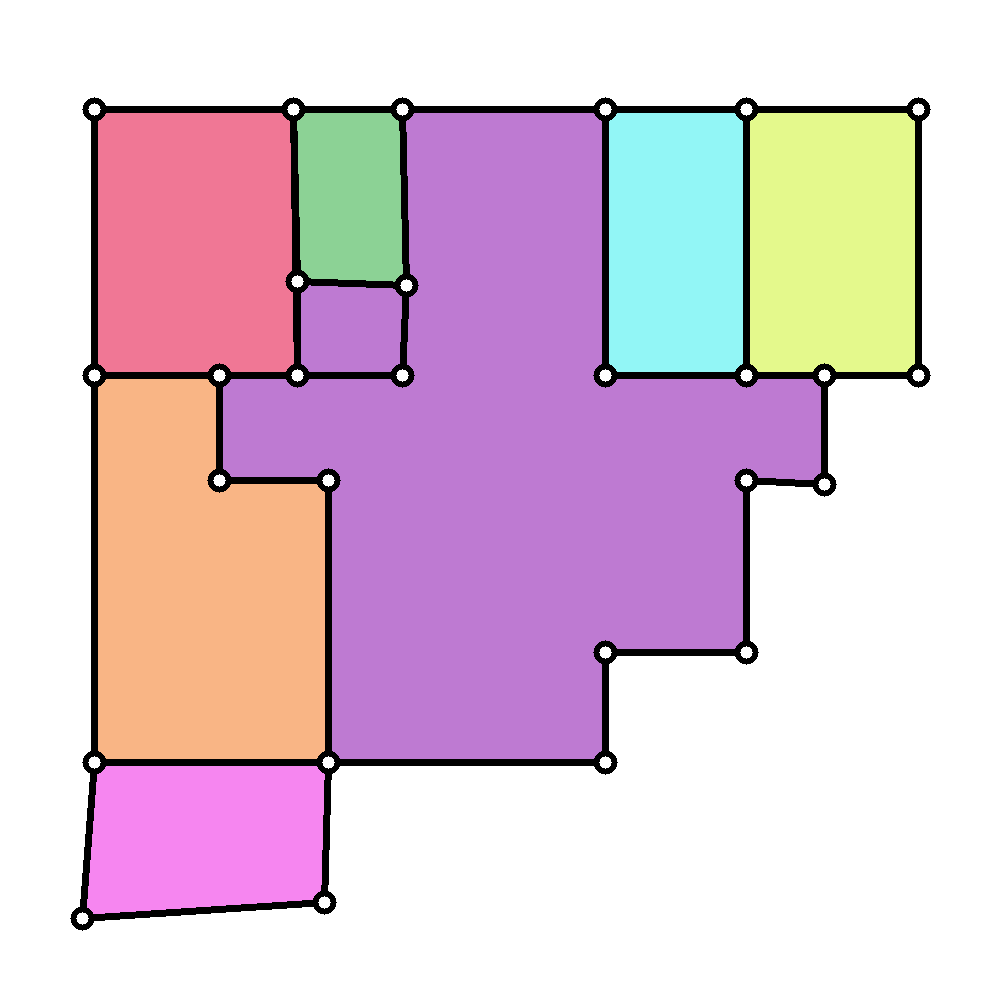} &
\includegraphics[width=0.15\linewidth]{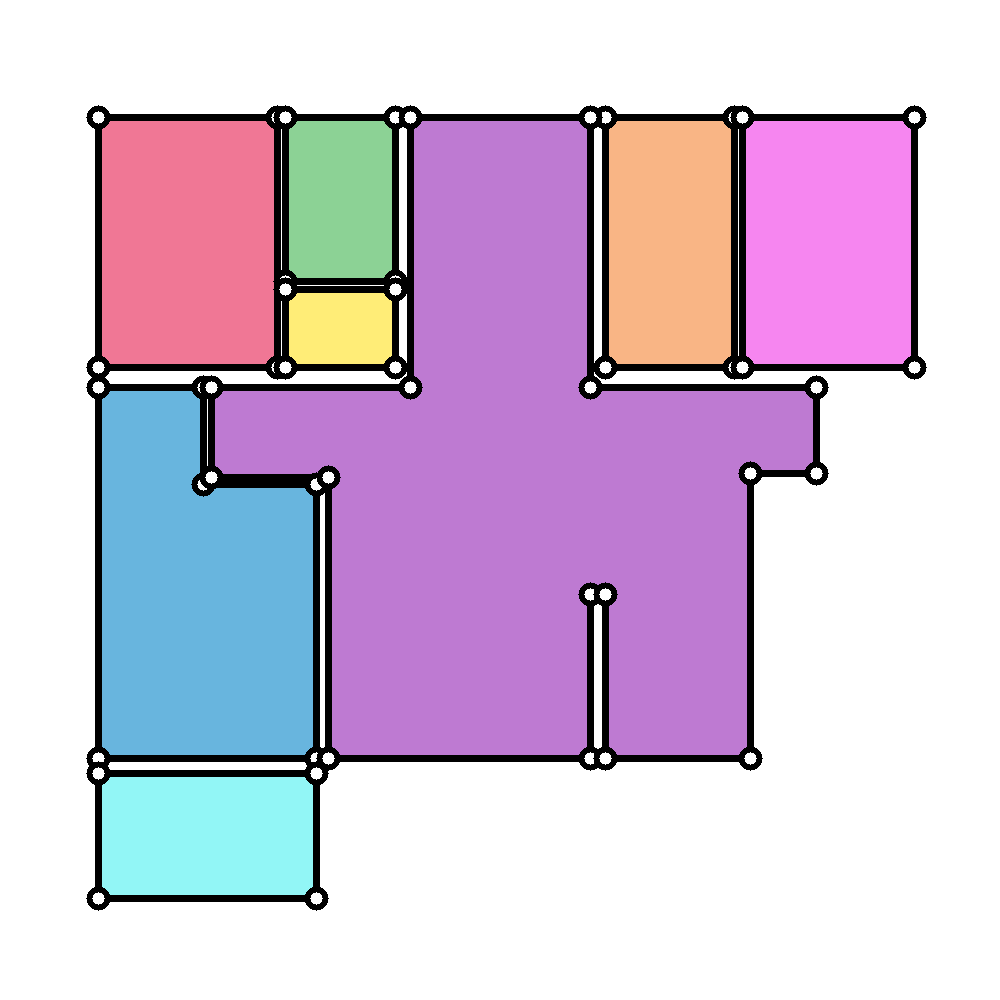}\\

\includegraphics[width=0.15\linewidth]{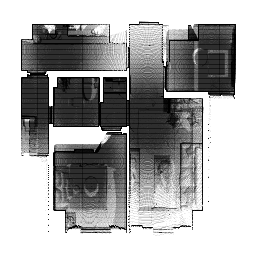} &
\includegraphics[width=0.15\linewidth]{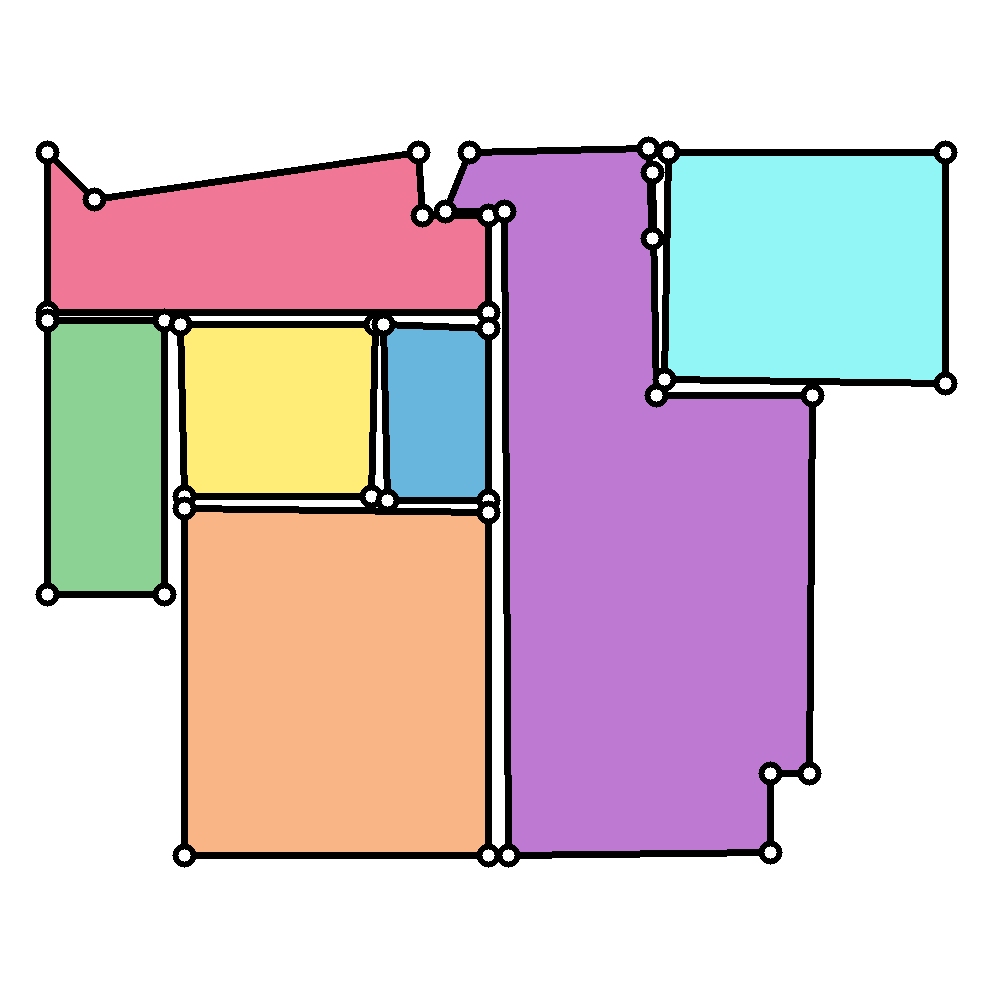} &
\includegraphics[width=0.15\linewidth]{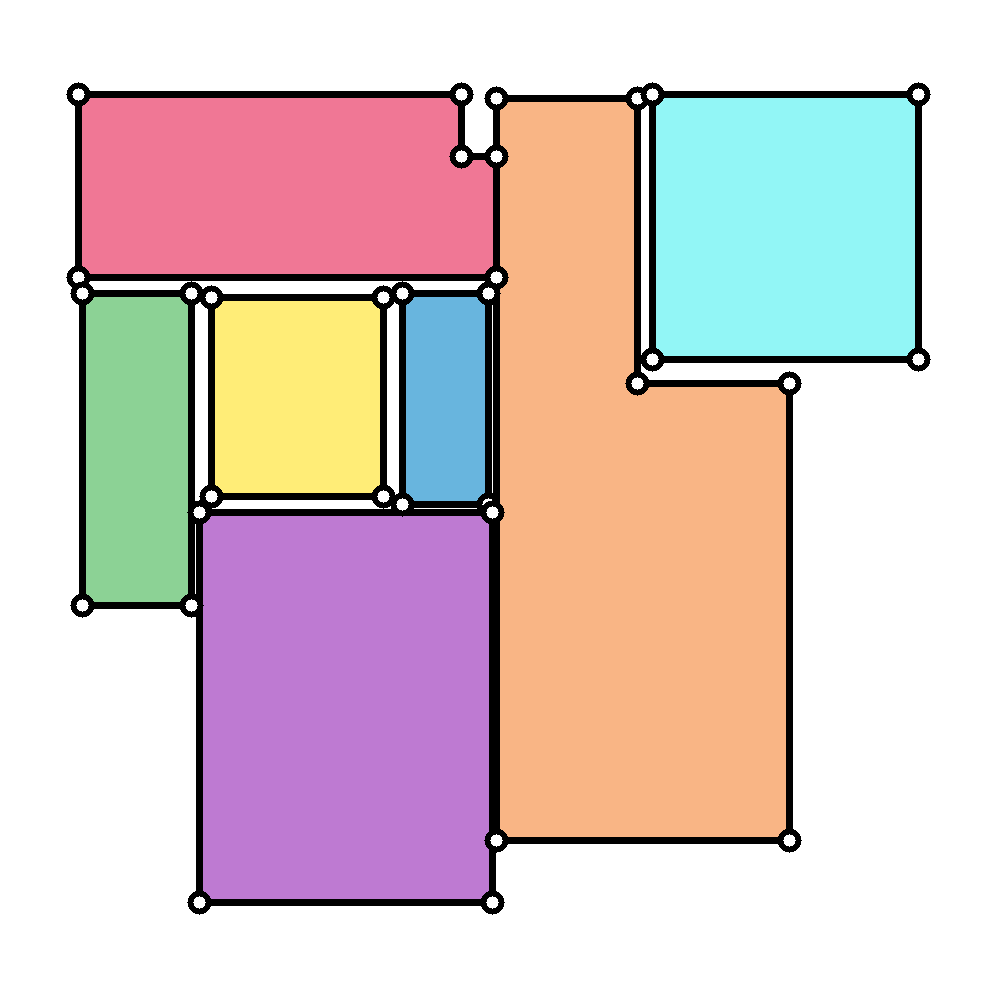} &
\includegraphics[width=0.15\linewidth]{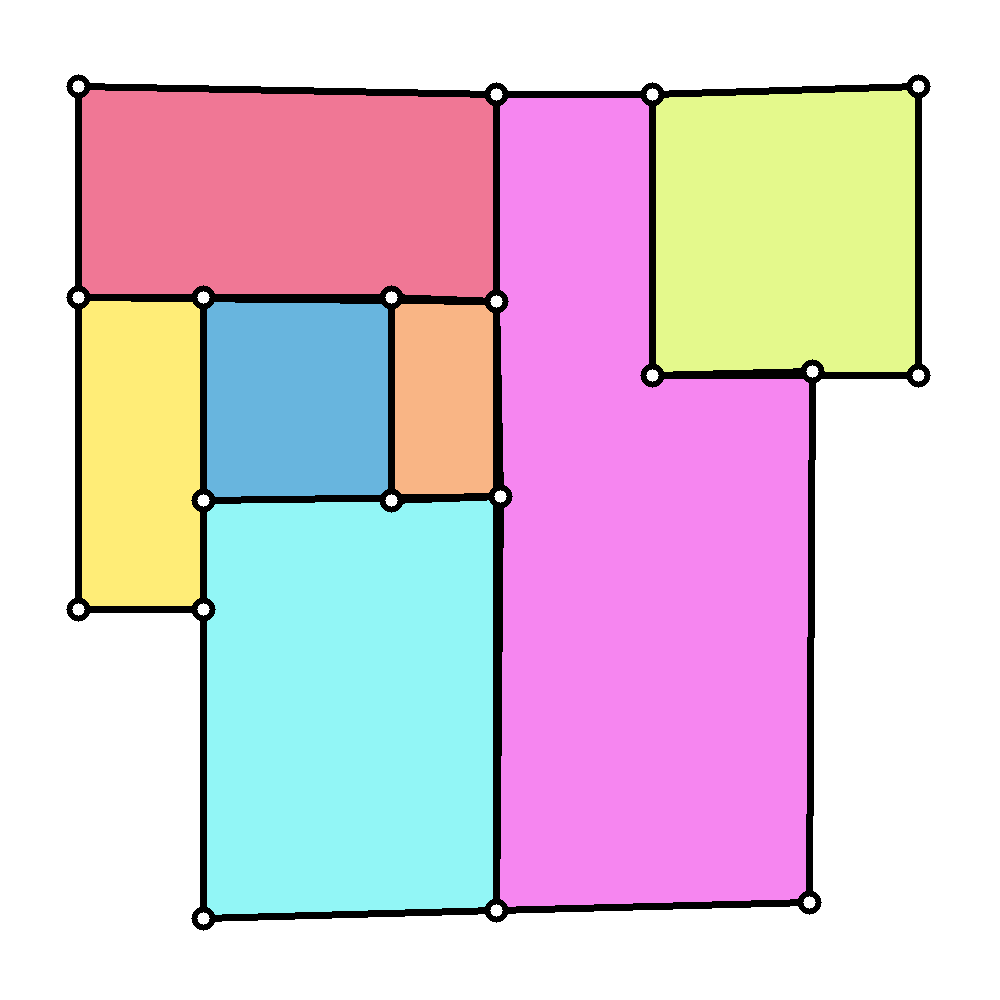} &
\includegraphics[width=0.15\linewidth]{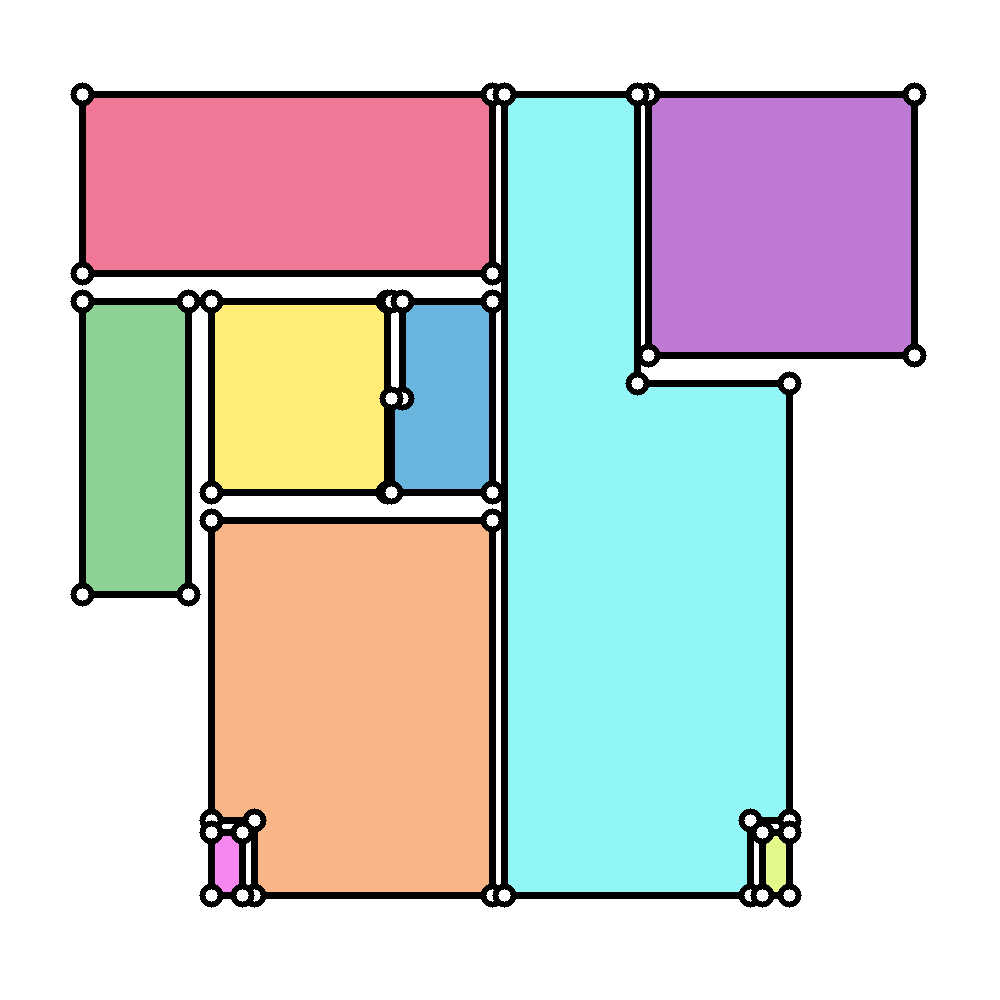}\\

\includegraphics[width=0.15\linewidth]{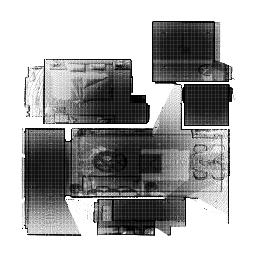} &
\includegraphics[width=0.15\linewidth]{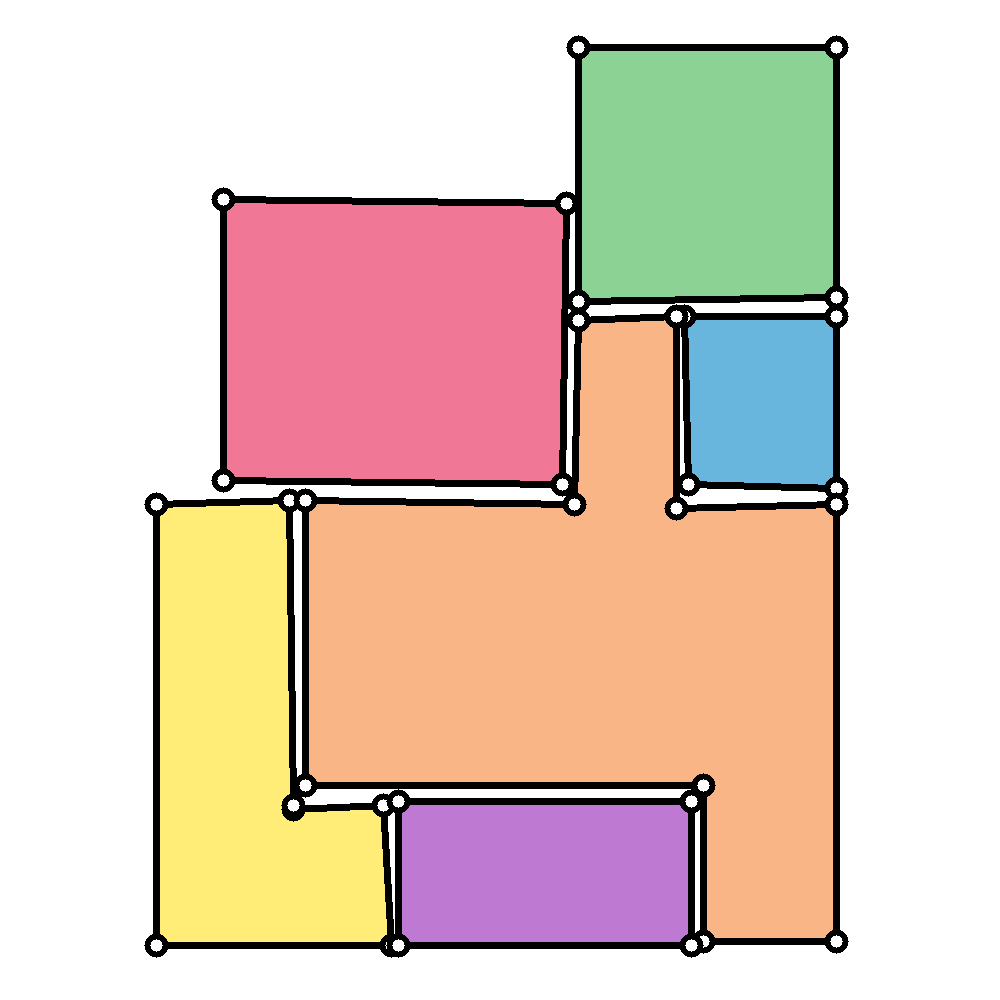} &
\includegraphics[width=0.15\linewidth]{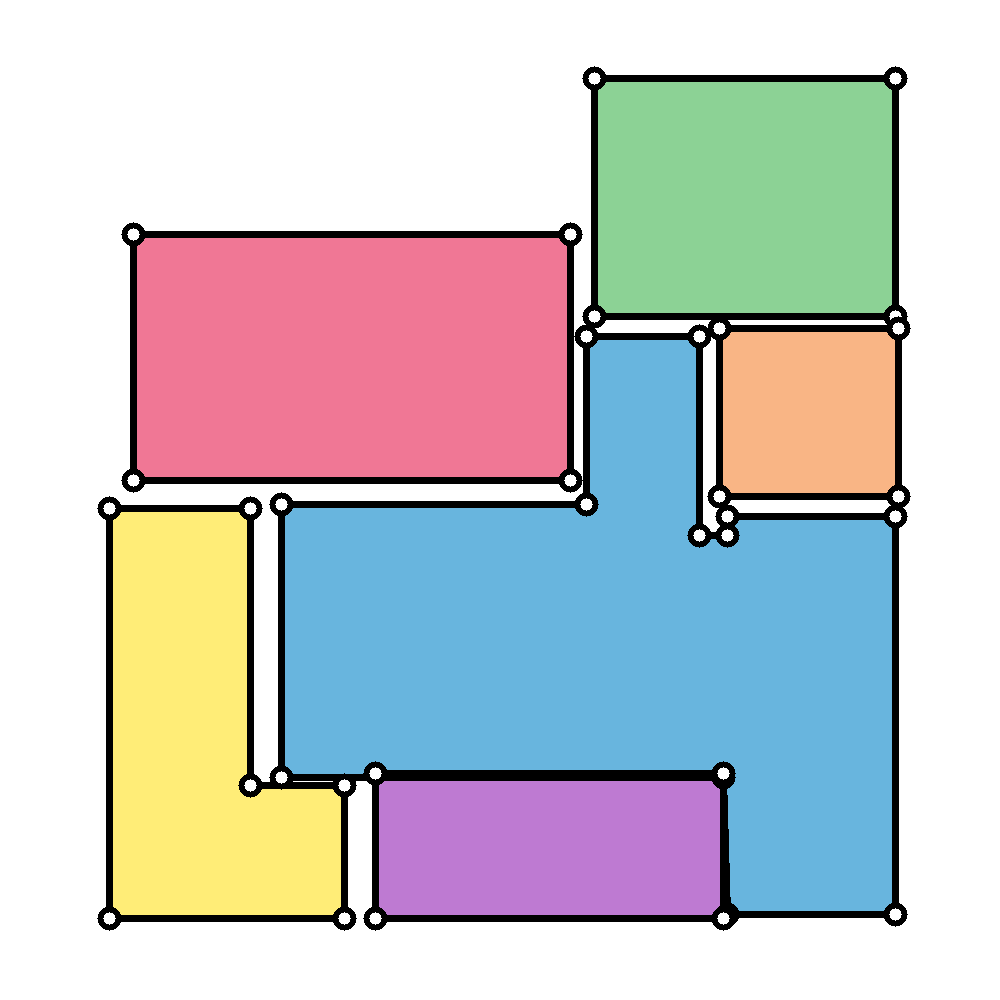} &
\includegraphics[width=0.15\linewidth]{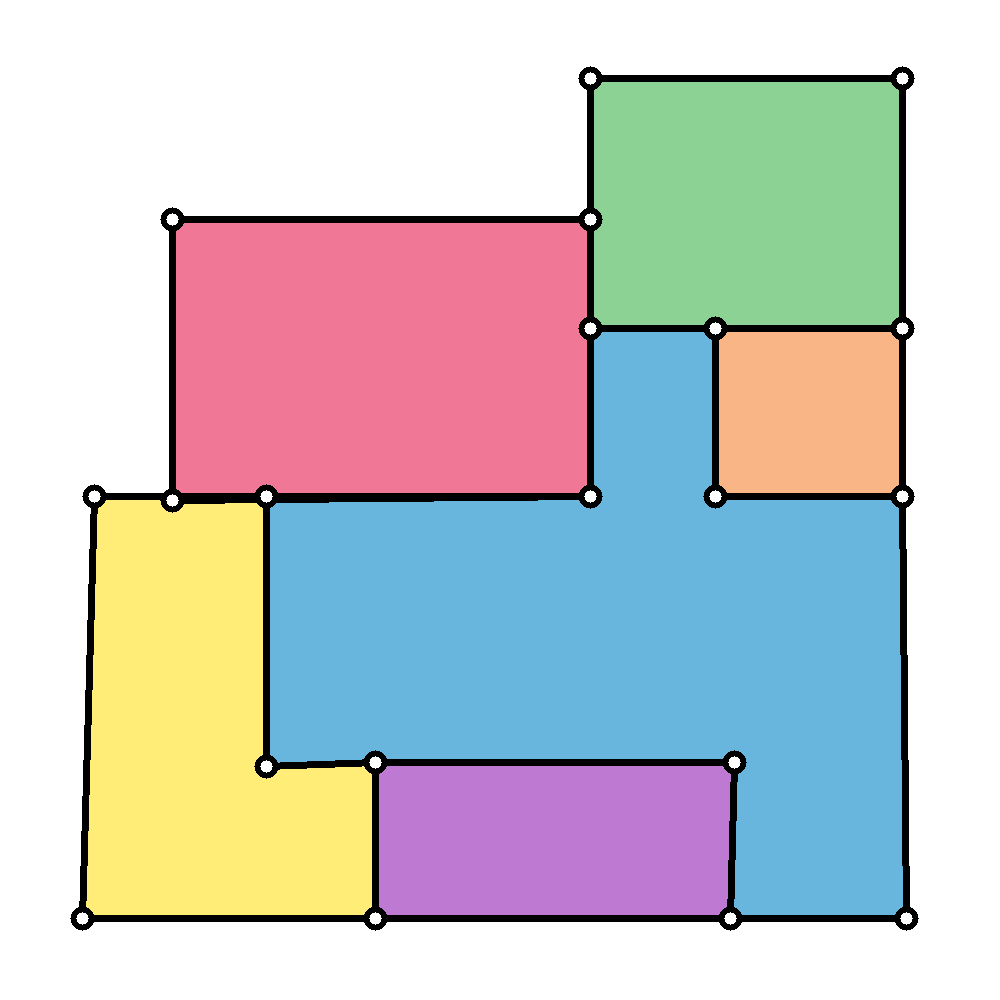} &
\includegraphics[width=0.15\linewidth]{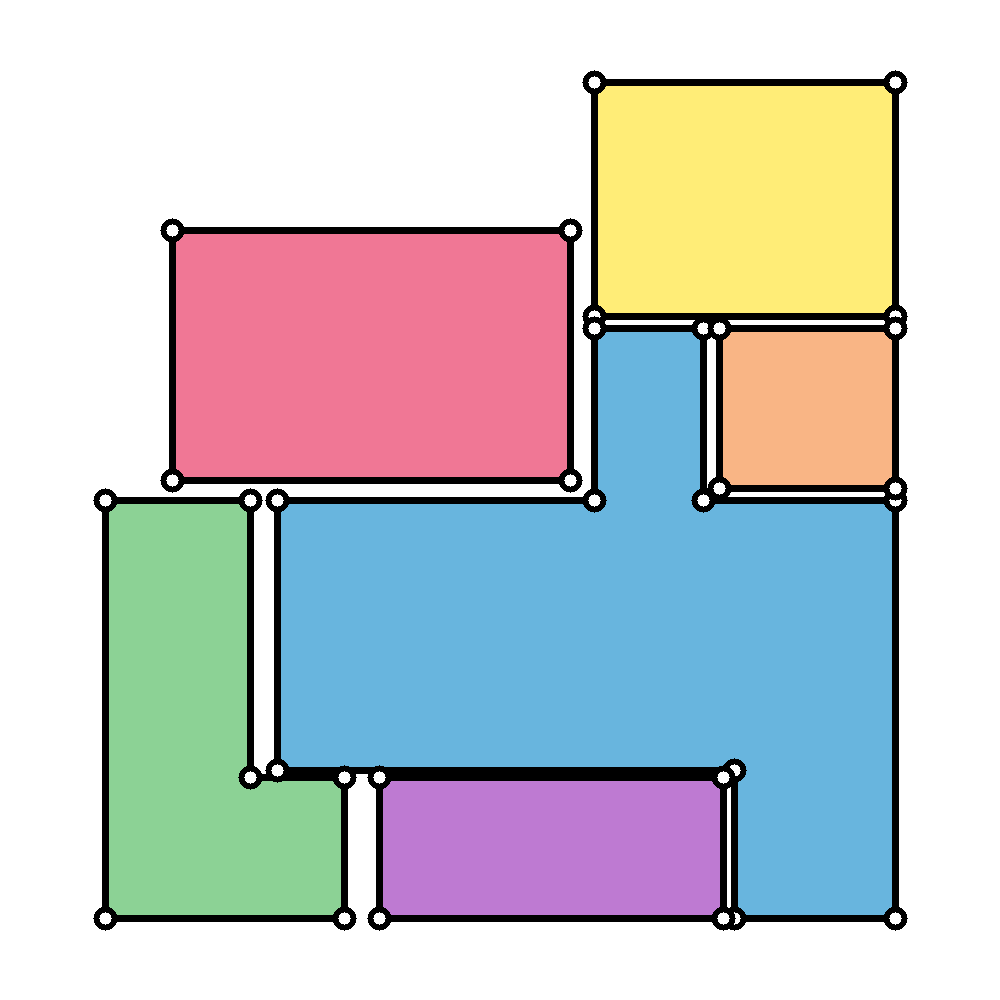}\\

Density Map &
RoomFormer \cite{yue2023roomformer} &
FRI-Net \cite{Xu2024FRINetFR} &
Pix2Plan (ours) &
Ground Truth\\
\end{tabular}}
\caption{
\textbf{Qualitative Comparisons on the Structured3D test set \cite{Structured3D}.} Room colors are assigned randomly and do not indicate any class labels. Existing methods tend to predict indoor floorplans with gaps between walls along with errors such as incorrect walls and missing room polygons. FRI-Net struggles with diagonal walls due to the assumption that axis-aligned walls dominate floorplan datasets. Pix2Plan predicts indoor floorplans in a tight layout without gaps between walls. 
}
\label{fig:s3d_qual_examples}
\end{figure*}

\begin{figure*}[ht]
\centering
\setlength{\tabcolsep}{1pt}
\resizebox{0.85\textwidth}{!}
{
\begin{tabular}{cccc}

\includegraphics[width=0.15\linewidth]{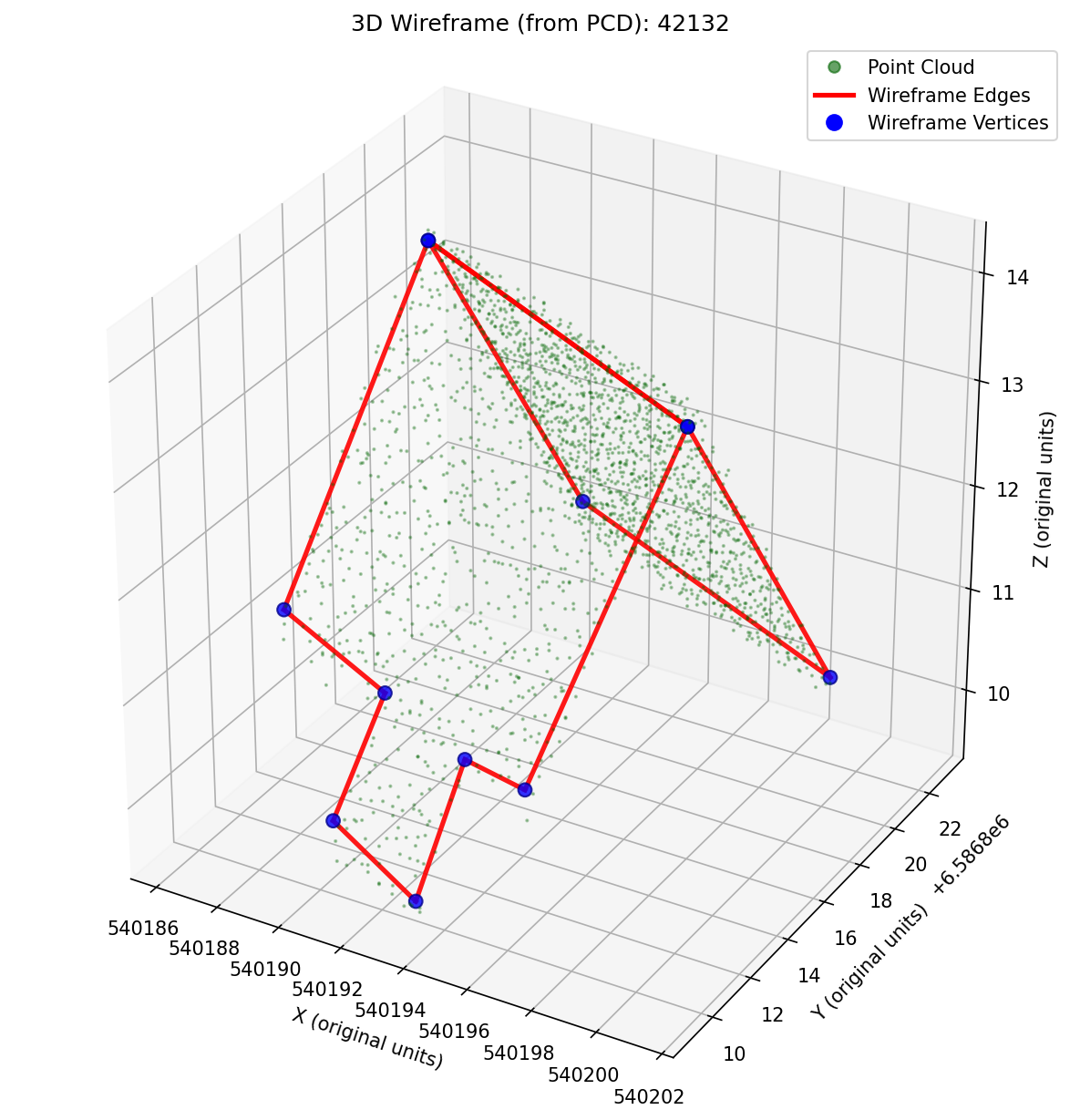} &
\includegraphics[width=0.15\linewidth]{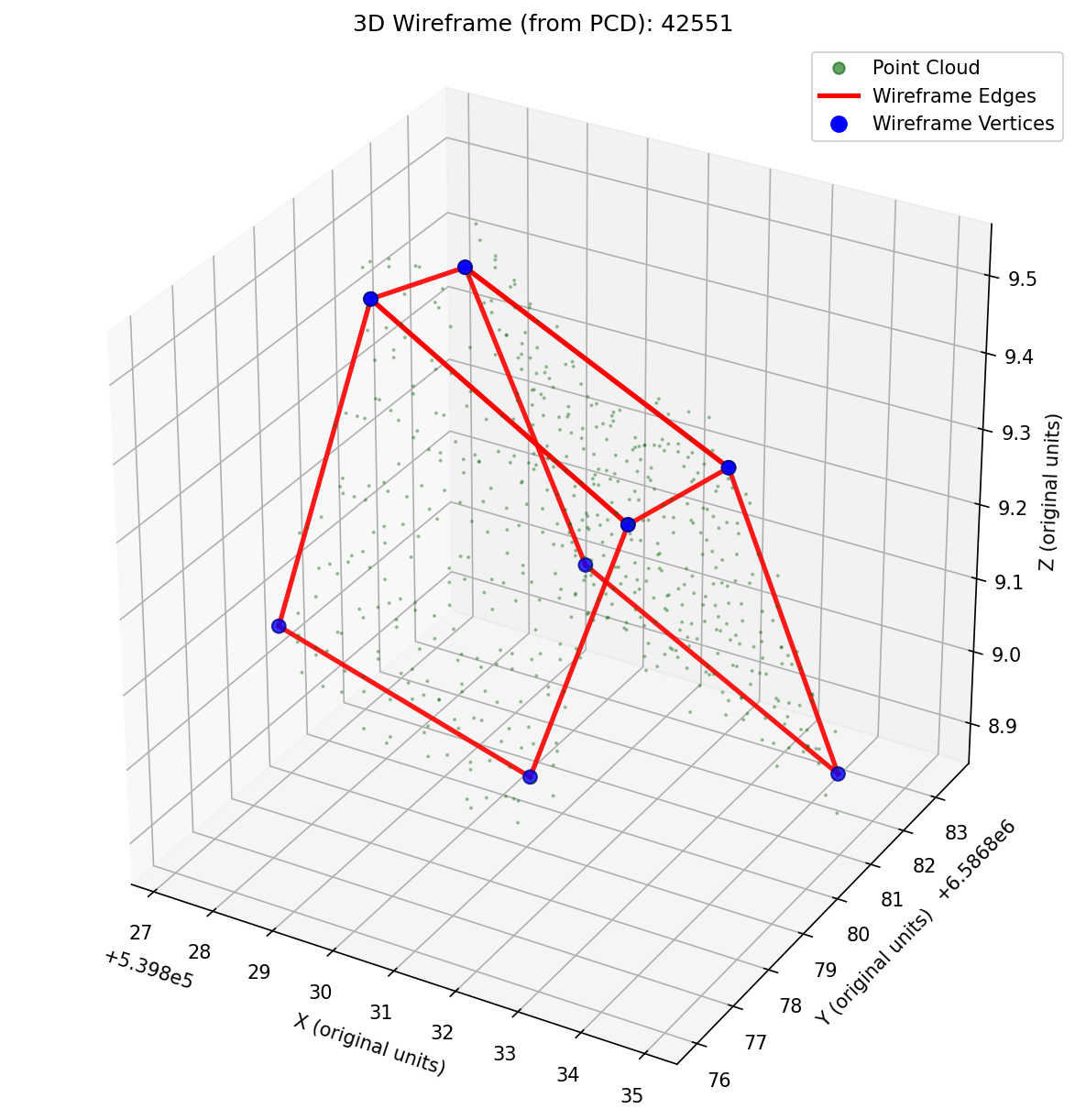} &
\includegraphics[width=0.15\linewidth]{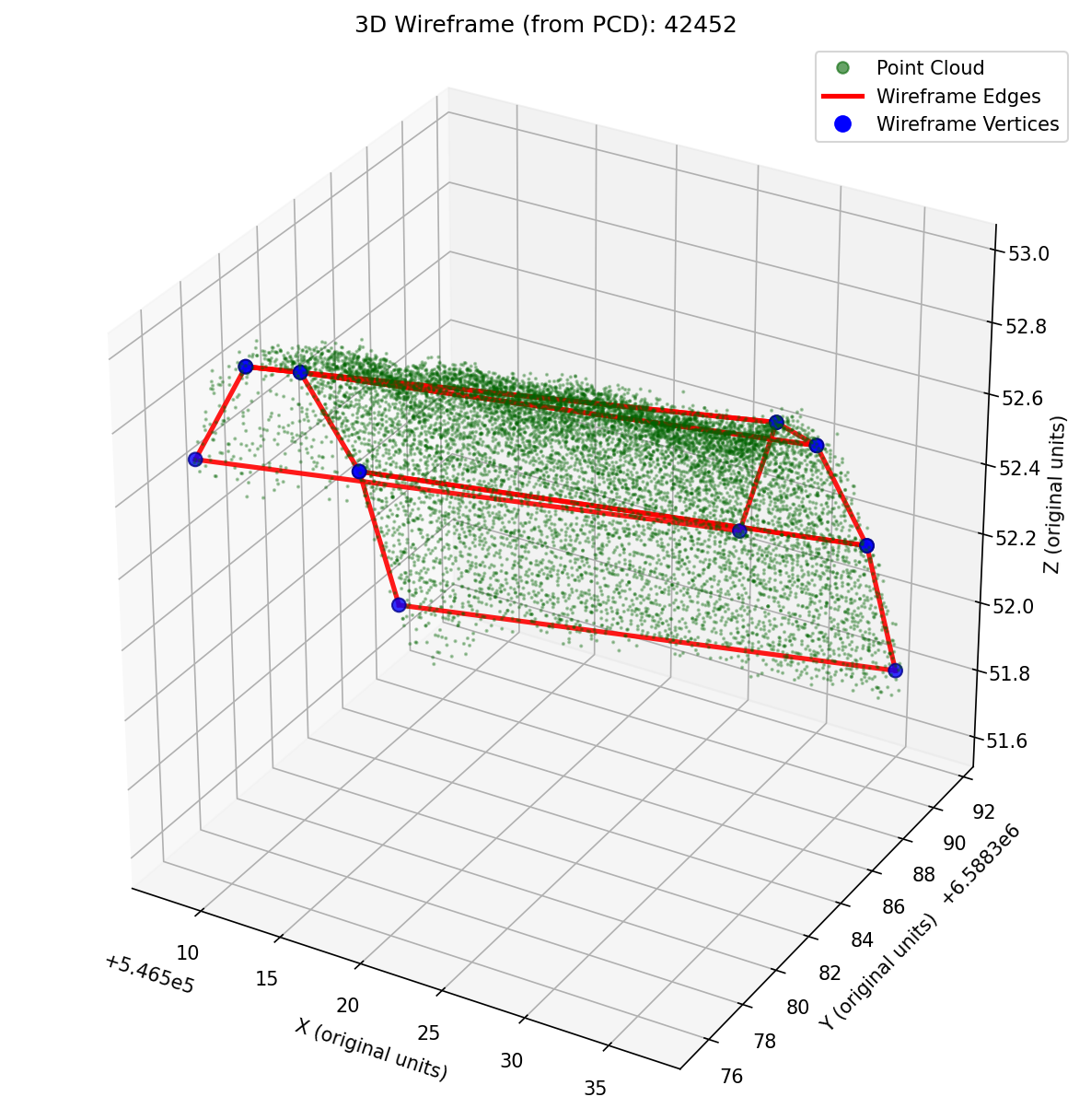} &
\includegraphics[width=0.15\linewidth]{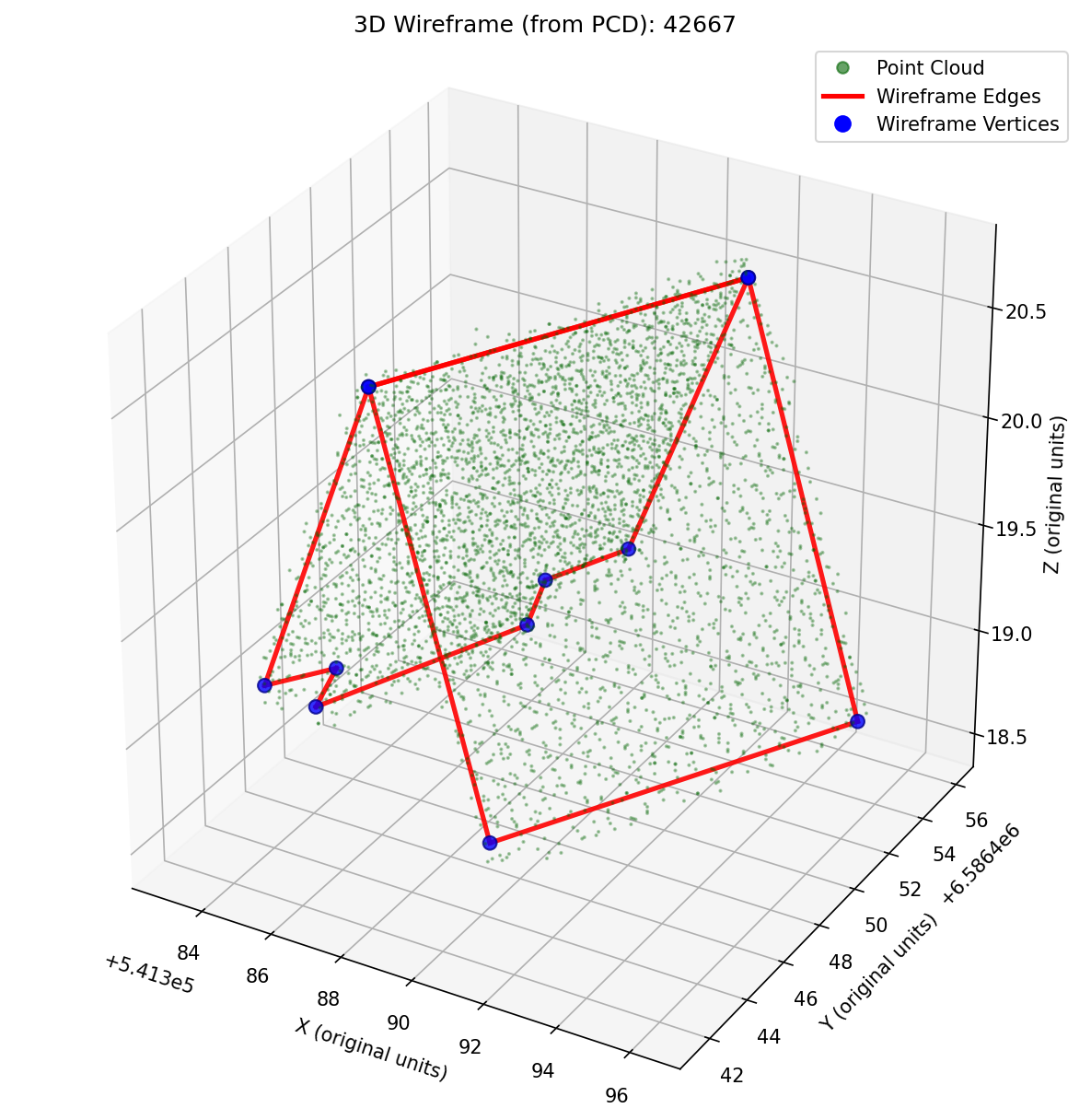}\\

\includegraphics[width=0.15\linewidth]{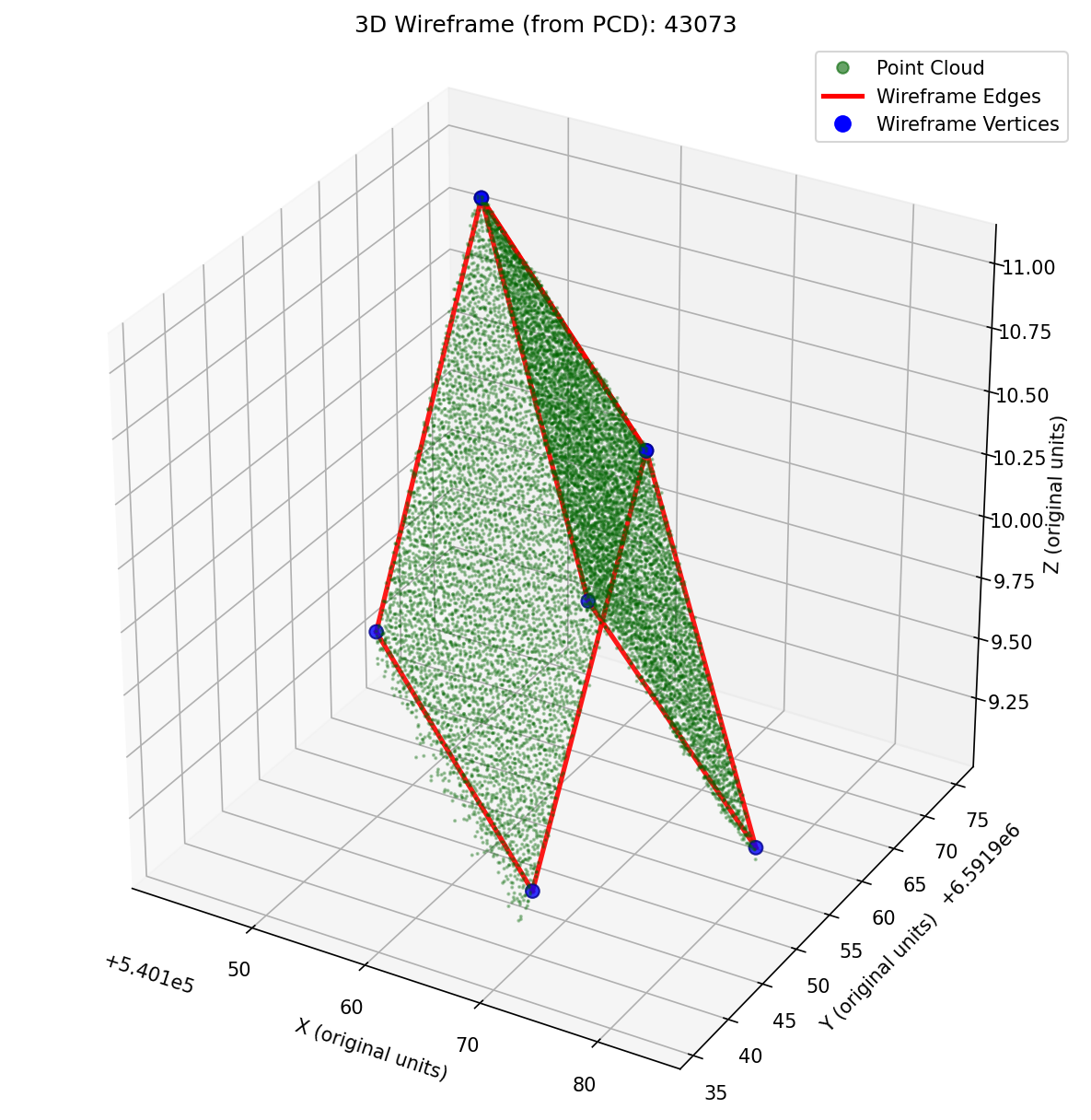} &
\includegraphics[width=0.15\linewidth]{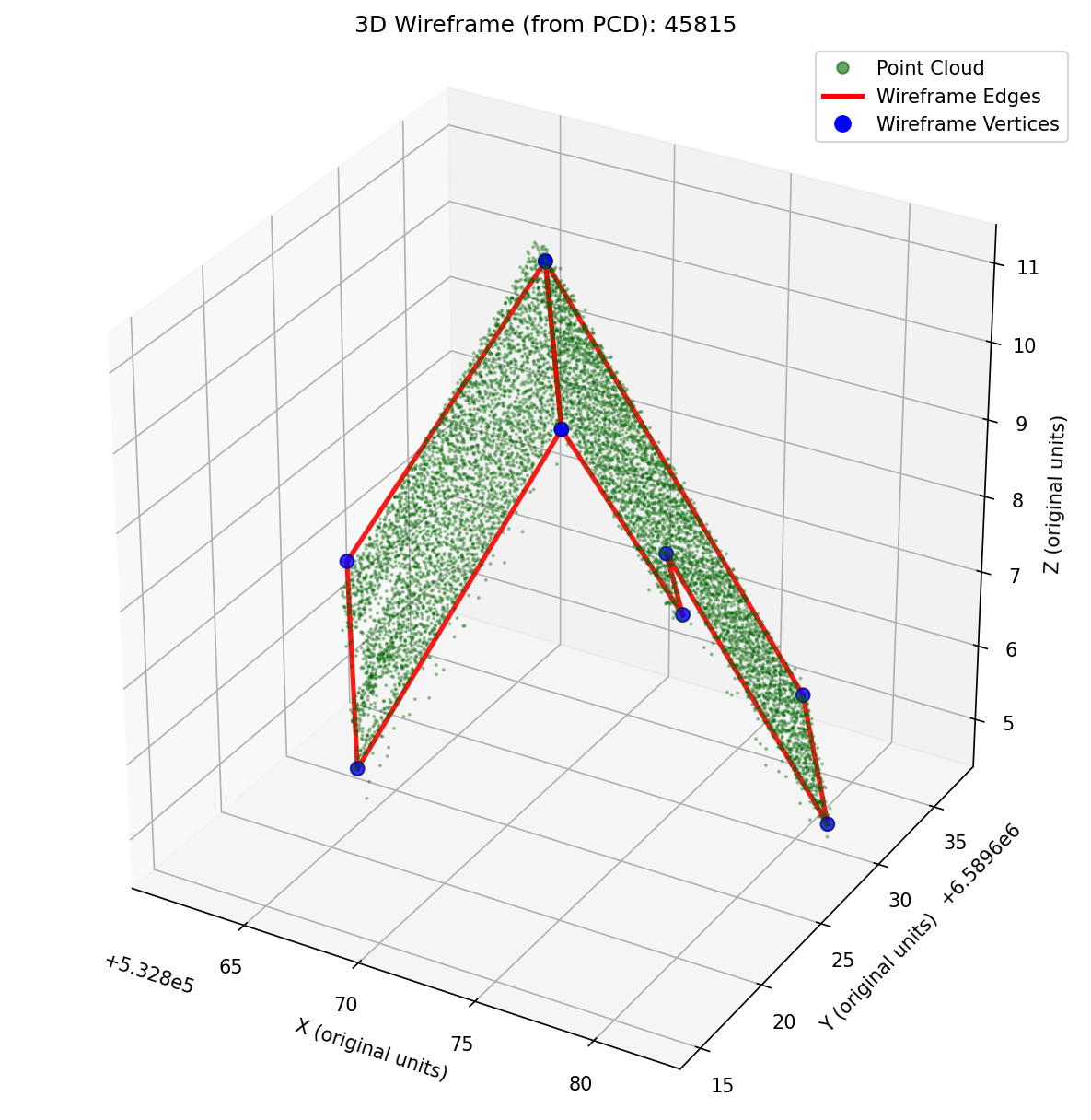} &
\includegraphics[width=0.15\linewidth]{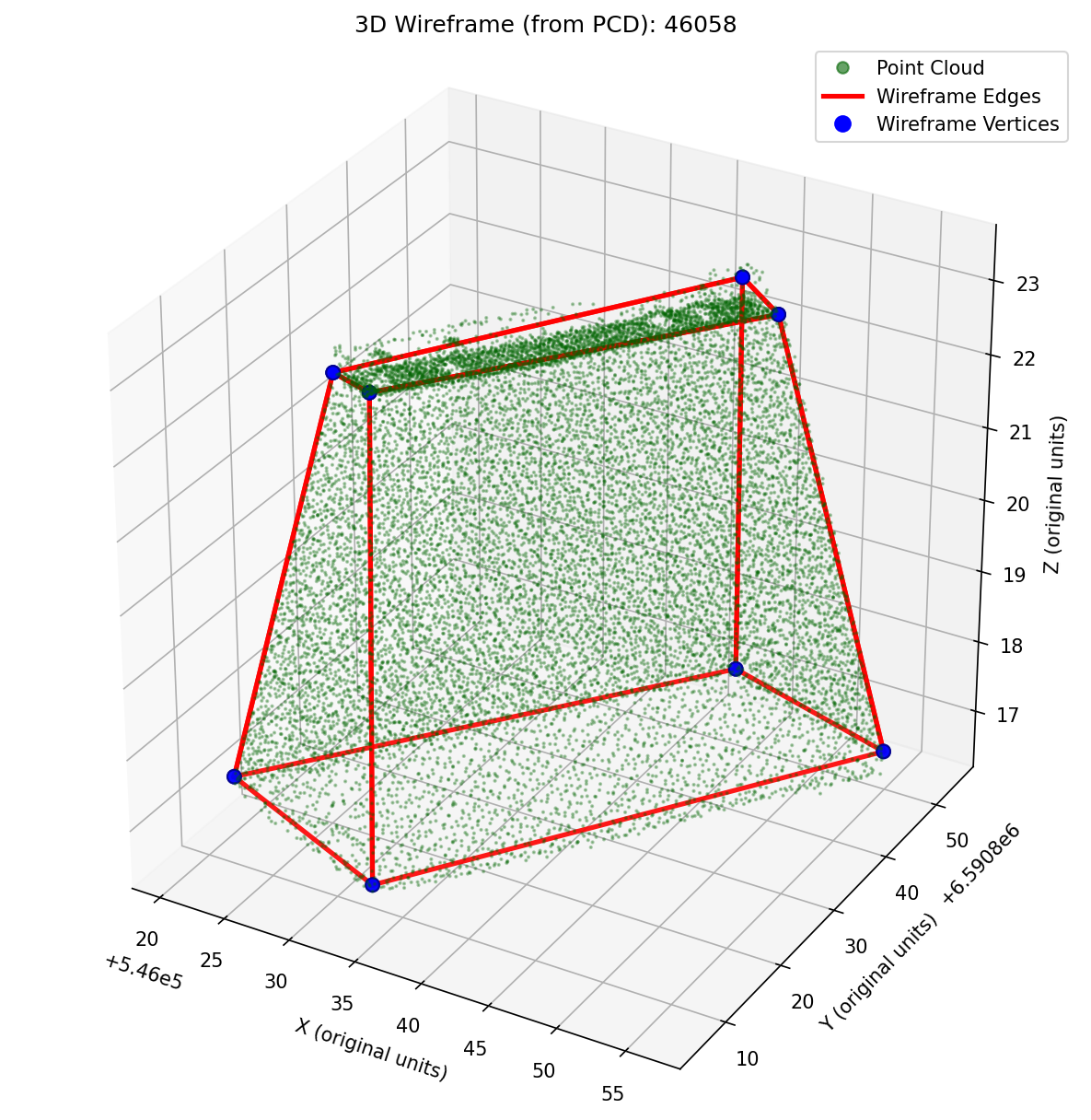} &
\includegraphics[width=0.15\linewidth]{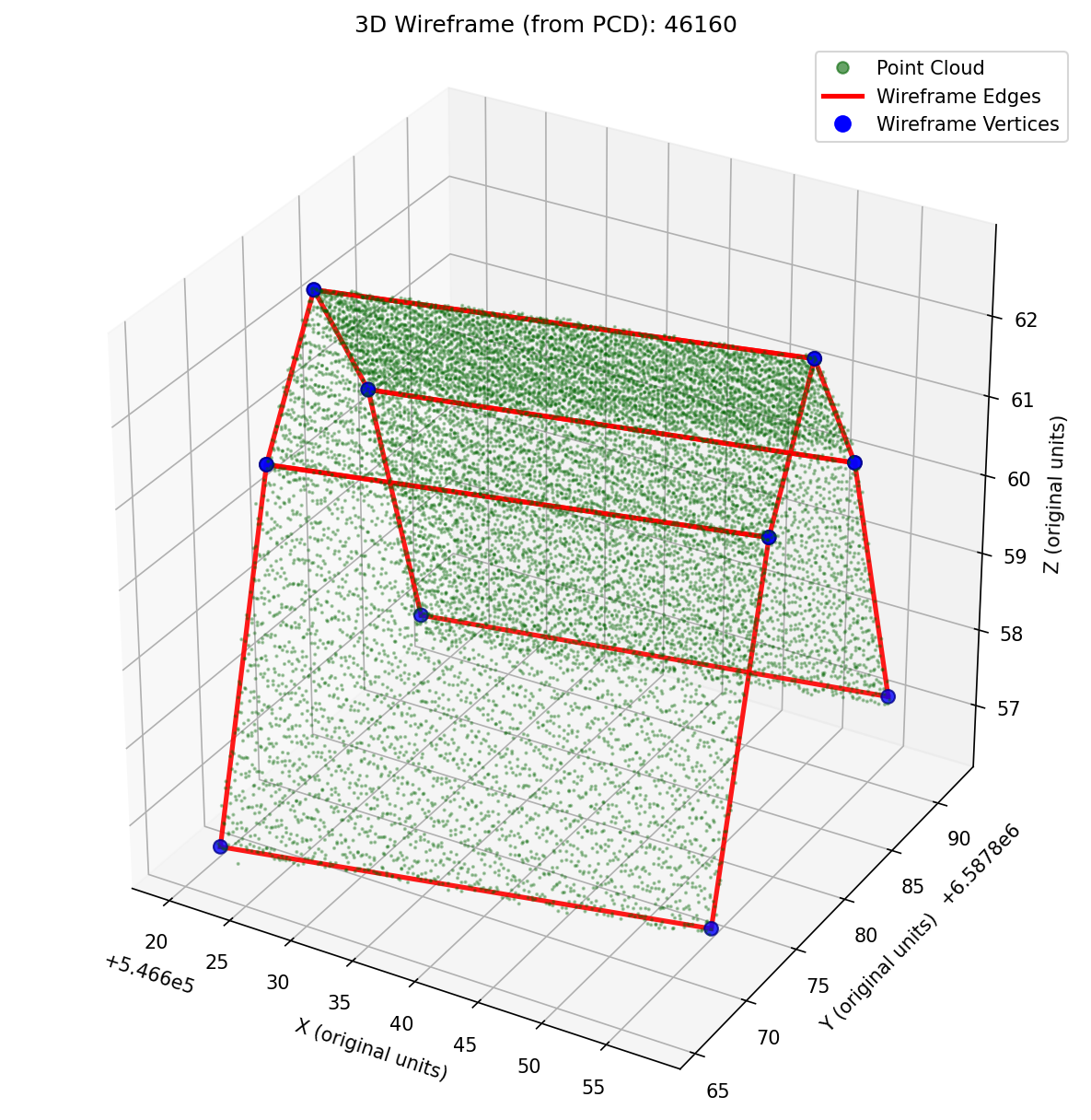}\\

\end{tabular}
}
\caption{
\textbf{Additional Qualitative Examples from the Building3D test set \cite{building3d_iccv23}}. The 2D wireframes predicted by Pix2Plan are lifted to 3D and overlaid upon the corresponding point clouds. It can be seen that the wireframes predicted by Pix2Plan are of high quality and suitable for reconstructing 3D wireframes of building roofs.
\vspace{-10pt}
}
\label{fig:b3d_qual_examples_pcd}
\end{figure*}

\noindent
\textbf{Comparisons:} Table~\ref{tab:quant_b3d_results} reports results on Building3D. Pix2Plan achieves the best roof IoU (65.0) and corner and angle F1 scores (52.5 and 45.4) and ties CAGE \cite{liu2026cage} on roof F1 (54.0), while CAGE retains slightly higher roof and corner recall and FRI-Net \cite{Xu2024FRINetFR} the highest roof precision. Qualitatively (Figure~\ref{fig:b3d_qual_examples}), RoomFormer \cite{yue2023roomformer} predictions exhibit missing roof segments and overlapping polygons, FRI-Net struggles with non-axis-aligned edges since its room-wise decoder favors axis-aligned lines, and PolyRoom \cite{polyroom_eccv24} still exhibits redundant vertices, overlapping roof segments, and gaps between polygons. Pix2Plan predictions are largely free of these errors and form tight-layout roof wireframes. Figure~\ref{fig:b3d_qual_examples_pcd} further shows Pix2Plan's 2D roof wireframes lifted to 3D and overlaid on the corresponding Building3D point clouds.
For indoor floorplan extraction (Tables~\ref{tab:quant_s3d_results} and~\ref{tab:quant_scenecad_results}), Pix2Plan is competitive with single-stage methods: it outperforms HAWP, LETR, and HEAT on Structured3D and HEAT and CAGE on SceneCAD, but trails RoomFormer and CAGE on Structured3D and RoomFormer on SceneCAD, most notably on angle metrics (\eg 74.5 vs.\ 81.2 and 87.2 angle F1 on Structured3D). Two-stage methods generally outperform single-stage methods on both datasets. Qualitatively (Figure~\ref{fig:s3d_qual_examples}), RoomFormer predictions exhibit angular errors and redundant vertices, FRI-Net again struggles with diagonal walls, and existing methods often leave gaps between adjacent walls, whereas Pix2Plan predicts floorplans in a tight layout.
We posit that matching polygon vertices to predicted junctions is particularly well suited to wireframe datasets such as Building3D, where adjacent roof segments share many edges and junctions, whereas floorplan benchmarks place more emphasis on room-level detection and polygon shape quality than on the planarity of the floorplan graph. We also hypothesize that snapping vertices to imperfectly localized junctions can perturb corner angles, contributing to the gap in angle metrics.

\noindent
\textbf{Ablations:} In the supplementary material, we ablate the junction decoder (JD) and the vertex-junction matching (JM) on Building3D. Removing the junction decoder and its losses entirely lowers roof, corner, and angle F1 from 54.0, 52.5, and 45.4 to 52.4, 51.2, and 44.2, respectively. Keeping the junction decoder but skipping the matching step at inference lowers them further to 51.8, 50.5, and 43.7. This indicates that the gains stem from combining junction prediction with vertex-junction matching rather than from the additional junction supervision alone. Averaged over three randomly seeded (shorter) training runs, the full model again outperforms both variants (roof F1 of $45.6 \pm 1.5$ vs.\ $41.3 \pm 3.9$ without JD) with lower variance across runs.

\noindent
\textbf{Limitations:} The primary cause of failure for Pix2Plan is the prediction of incomplete polygons or completely missing polygons. Examples of such failure cases are presented in the supplementary. This is a contributing factor to the lower performance compared to two-stage methods. One way this could be further improved is by adopting some of the pretraining strategies of two-stage methods, such as using the pretrained room-wise encoder as in FRI-Net \cite{Xu2024FRINetFR} or the room query initialization module used in PolyRoom \cite{polyroom_eccv24} to obtain high-quality initial polygon proposals. On the other hand, the relatively dated ResNet-50 \cite{resnet50} backbone could be replaced by more modern alternatives such as attention-based vision transformer \cite{dosovitskiy2021an} or ConvNext \cite{liu2022convnet} backbones for richer feature representations. Addressing these limitations is the focus of ongoing research.

\section{Conclusion}
\label{sec:conclusion}

In this paper, we present Pix2Plan, an end-to-end single-stage network that predicts building roof and indoor floorplan wireframes from top-down depth and density maps of 3D scans. By predicting both polygons and scene-level junctions and matching polygon vertices to junctions, Pix2Plan encourages a tight layout of the predicted wireframes, and ablations confirm that both components contribute to performance. Pix2Plan achieves the best roof IoU and corner and angle F1 scores for building roof extraction and remains competitive with single-stage methods for indoor floorplan extraction.

\section*{Acknowledgements}
This project has received funding from the EU H2020 Research and Innovation Programme and the Republic of Cyprus through the Deputy Ministry of Research, Innovation and Digital Policy (GA 739578). This project was also partly supported by the Natural Sciences and Engineering Research Council of Canada Grant RGPIN-2026-06934 (NSERC DG) and the MITACS Graduate Research Award IT34275.

{
    \small
    \bibliographystyle{ieeenat_fullname}
    \bibliography{main}
}
\clearpage
\maketitlesupplementary

In this supplementary section, we present additional hyperparameter details in Section \ref{sec:supp_implementation_details} and the results of the ablation experiments conducted for the junction decoder and vertex-junction matching of Pix2Plan in Section \ref{sec:supp_ablation}. We include discussions on the depth maps used in the Building3D experiments in Section \ref{sec:supp_b3d_depth_maps}. We also demonstrate some examples of the common failure cases of Pix2Plan in Section \ref{sec:supp_failure_cases}.
Finally, we present some additional qualitative examples for Pix2Plan in Section \ref{sec:supp_qual_examples}.

\section{Additional Implementation Details}
\label{sec:supp_implementation_details}

In this section we report additional hyperparameters used during training and inference of Pix2Plan across the various datasets in Table \ref{tab:supp_hyperparams}. To obtain tight-layout room/roof polygons, we snap each polygon vertex to its nearest junction vertex unconditionally.

\begin{table}[h]
\caption{\textbf{Pix2Plan hyperparameters.} Architecture, matching and loss
settings are shared across all three datasets; only the query counts and the
optimisation schedule are tuned per dataset. $M$ is the maximum number of
polygons per scene, $N$ the maximum number of vertices per polygon (so the
polygon decoder uses $M\!\cdot\!N$ two-level queries), and $J$ the number of
junction queries.}
\setlength{\tabcolsep}{4pt}
\centering
\small
\resizebox{\columnwidth}{!}{%
\begin{tabular}{@{}lccc@{}}
\toprule
Hyperparameter & Building3D & Structured3D & SceneCAD \\
\midrule
\multicolumn{4}{@{}l}{\textit{Backbone and transformer}} \\
Backbone                    & \multicolumn{3}{c}{ResNet-50} \\
Encoder / decoder layers    & \multicolumn{3}{c}{6 / 6} \\
Hidden dimension            & \multicolumn{3}{c}{256} \\
Attention heads             & \multicolumn{3}{c}{8} \\
Feature levels              & \multicolumn{3}{c}{4} \\
Input resolution            & \multicolumn{3}{c}{$256 \times 256$} \\
\midrule
\multicolumn{4}{@{}l}{\textit{Queries}} \\
Polygons $M$                        & 20   & 20  & 20  \\
Vertices per polygon $N$            & 50   & 40  & 40  \\
Polygon queries $M\!\cdot\!N$       & 1000 & 800 & 800 \\
Junction queries $J$                & 256  & 256 & 128 \\
\midrule
\multicolumn{4}{@{}l}{\textit{Optimisation}} \\
Optimiser                   & \multicolumn{3}{c}{AdamW} \\
Weight decay                & \multicolumn{3}{c}{$1 \times 10^{-4}$} \\
Learning rate               & $2\mathrm{e}{-4}$ & $2\mathrm{e}{-4}$ & $5\mathrm{e}{-5}$ \\
Backbone learning rate      & $2\mathrm{e}{-5}$ & $2\mathrm{e}{-5}$ & $2\mathrm{e}{-5}$ \\
Batch size                  & 16   & 16  & 24  \\
Epochs                      & 100  & 500 & 400 \\
LR drop (epoch)             & 80   & 400 & 320 \\
\midrule
\multicolumn{4}{@{}l}{\textit{Loss weights and snap threshold}} \\
$\lambda_{P_\text{cls}}$ / $\lambda_{P_\text{coord}}$ / $\lambda_{P_\text{ras}}$
                            & \multicolumn{3}{c}{$2$ / $5$ / $1$} \\
$\lambda_{J_\text{cls}}$ / $\lambda_{J_\text{coord}}$
                            & \multicolumn{3}{c}{$2$ / $5$} \\
Snap threshold $\tau$       & \multicolumn{3}{c}{$\infty$ (unconditionally snapped to nearest junction)} \\
\bottomrule
\end{tabular}}
\label{tab:supp_hyperparams}
\end{table}

\section{Ablation Experiments}
\label{sec:supp_ablation}

In this section, we report the quantitative and qualitative results of the ablation experiments for the novel Junction Decoder and Vertex-Junction Matching used in the Pix2Plan architecture. To ablate the junction decoder of the Pix2Plan architecture, we entirely remove the junction decoder and the corresponding junction losses from the pipeline. We simply use the polygons predicted by the polygon decoder for performing evaluations. This configuration is referred to as `Pix2Plan w/o JD' in Table \ref{tab:supp_quant_b3d_abl_results} and Figure \ref{fig:supp_abl_qual_examples}. On the other hand, to ablate the vertex-junction matching step of the architecture, we keep the junction decoder and simply skip the vertex-junction matching step during inference, using the polygons from the polygon decoder for evaluations. This configuration is referred to as `Pix2Plan w/o JM' in Table \ref{tab:supp_quant_b3d_abl_results} and Figure \ref{fig:supp_abl_qual_examples}. The full Pix2Plan architecture, including both the Junction Decoder and the Vertex-Junction Matching step, is referred to as `Pix2Plan (full)'.

From the results in Table \ref{tab:supp_quant_b3d_abl_results}, it can be observed that both `Pix2Plan w/o JD' and `Pix2Plan w/o JM' perform worse than the proposed `Pix2Plan (full)' configuration. This can be attributed to the fact that both the junction decoder and vertex-junction matching step are essential to recover tight-layout building roof wireframes. It should also be noted that when Pix2Plan is trained with the junction decoder and the vertex-junction matching step is skipped during inference, the performance is slightly worse than when removing the junction decoder altogether. This is probably due to the multi-task learning objective of learning both junctions and polygons in a scene causing the polygon decoder to perform slightly worse. Nonetheless, the full Pix2Plan architecture with both the junction decoder and the vertex-junction matching step outperforms the ablation baselines across all metrics. Thus it is clear that both the junction decoder and the vertex-junction matching step are essential for Pix2Plan's state-of-the-art performance.

In Figure \ref{fig:supp_abl_qual_examples}, we present some examples of building roof predictions from the various configurations of Pix2Plan used in the ablation experiments. It can be seen that the predictions made by `Pix2Plan w/o JD' and `Pix2Plan w/o JM' are both characterized by gaps between roof segments and excess vertices. `Pix2Plan (full)' on the other hand is able to consistently predict tight-layout building roof wireframes.

\begin{table*}[ht]
\caption{\textbf{Quantitative results of the ablation experiments on Building3D~\cite{building3d_iccv23} dataset.} `Pix2Plan w/o JD' denotes the version of Pix2Plan without the Junction Decoder. `Pix2Plan w/o JM' denotes the version of Pix2Plan without the Vertex-Junction Matching step. `Pix2Plan (full)' is the full architecture with both the Junction Decoder and Vertex-Junction Matching step. \textbf{Bold} and \underline{underlined} scores indicate best and second-best scores respectively.}
\setlength{\tabcolsep}{10pt}
\centering
\resizebox{\textwidth}{!}{
\begin{tabular}{lllllllllll}
\toprule
 {} &  \multicolumn{4}{c}{Roof} & \multicolumn{3}{c}{Corner}                 & \multicolumn{3}{c}{Angle}                   \\ \cmidrule(l){2-5} \cmidrule(l){6-8} \cmidrule(l){9-11}
Method  & IoU & Prec.        & Rec.         & F1           & Prec.        & Rec.         & F1           & Prec.        & Rec.         & F1           \\ \midrule
Pix2Plan w/o JD & \underline{64.7}         & \underline{44.3}         & \underline{64.1}         & \underline{52.4}         & \underline{43.0}         & \underline{63.3}        & \underline{51.2}         & \underline{37.9}         & \underline{53.1}         & \underline{44.2}         \\
Pix2Plan w/o JM & 64.2         & 44.1         & 62.7         & 51.8         & 42.7         & 61.8        & 50.5         & 37.7         & 52.2         & 43.7         \\ \midrule
Pix2Plan (full)   & \textbf{65.0}         & \textbf{45.4}         & \textbf{66.6}         & \textbf{54.0}         & \textbf{43.8}         & \textbf{65.6}        & \textbf{52.5}         & \textbf{38.7}         & \textbf{54.9}         & \textbf{45.4}         \\ \bottomrule
\end{tabular}}
\label{tab:supp_quant_b3d_abl_results}
\end{table*}

In addition to these ablation experiments, we also train and test each above-mentioned configuration three times using random seeds and average the metrics across these non-deterministic runs to obtain mean scores and standard deviation for each ablation configuration of Pix2Plan. We train `Pix2Plan w/o JD' and `Pix2Plan (full)' for 30 epochs with a learning rate drop after 24 epochs keeping all other hyperparameters the same as those specified in Table \ref{tab:supp_hyperparams}. For the `Pix2Plan w/o JM' configuration we evaluate using the `Pix2Plan (full)' checkpoints with only the junction matching step disabled. The results of these experiments are listed in Table \ref{tab:supp_quant_b3d_random_abl_results}. From these results, we can see that both sets of ablation experiments indicate the same trend highlighting the importance of both the junction decoder and the junction matching step for the performance of Pix2Plan. 

\begin{table*}[ht]
\caption{\textbf{Averaged results of randomly seeded ablation experiments on Building3D~\cite{building3d_iccv23} dataset.} `Pix2Plan w/o JD' denotes the version of Pix2Plan without the Junction Decoder. `Pix2Plan w/o JM' denotes the version of Pix2Plan without the Vertex-Junction Matching step. `Pix2Plan (full)' is the full architecture with both the Junction Decoder and Vertex-Junction Matching step. Each configuration trained three times with random seeds for 30 epochs. `Pix2Plan w/o JM' was an inference only configuration. \textbf{Bold} and \underline{underlined} scores indicate best and second-best scores respectively.}
\setlength{\tabcolsep}{3pt}
\centering
\resizebox{\textwidth}{!}{
\begin{tabular}{lllllllllll}
\toprule
 {} &  \multicolumn{4}{c}{Roof} & \multicolumn{3}{c}{Corner}                 & \multicolumn{3}{c}{Angle}                   \\ \cmidrule(l){2-5} \cmidrule(l){6-8} \cmidrule(l){9-11}
Method  & IoU & Prec.        & Rec.         & F1           & Prec.        & Rec.         & F1           & Prec.        & Rec.         & F1           \\ \midrule
Pix2Plan w/o JD & \underline{$44.6 \pm 4.6$}         & \underline{$37.4 \pm 3.2$}         & \underline{$46.2 \pm 5.0$}         & \underline{$41.3 \pm 3.9$}         & \underline{$36.8 \pm 3.1$}         & \underline{$44.7 \pm 4.8$}        & \underline{$40.3 \pm 3.7$}         & \underline{$32.7 \pm 2.2$}         & \underline{$39.3 \pm 3.5$}         & \underline{$35.7 \pm 2.7$}         \\
Pix2Plan w/o JM & $39.8 \pm 7.3$         & $35.0 \pm 6.2$         & $41.8 \pm 7.8$         & $38.1 \pm 6.9$         & $34.4 \pm 6.1$         & $40.4 \pm 7.2$        & $37.2 \pm 6.6$         & $30.7 \pm 4.8$         & $35.8 \pm 5.7$         & $33.0 \pm 5.2$         \\ \midrule
Pix2Plan (full)   & \textbf{49.6 $\pm$ 2.6}         & \textbf{40.4 $\pm$ 1.0}         & \textbf{52.3 $\pm$ 2.3}         & \textbf{45.6 $\pm$ 1.5}         & \textbf{39.9 $\pm$ 1.0}         & \textbf{50.6 $\pm$ 2.0}        & \textbf{44.6 $\pm$ 1.4}         & \textbf{35.4 $\pm$ 0.7}         & \textbf{44.2 $\pm$ 1.4}         & \textbf{39.3 $\pm$ 1.0}         \\ \bottomrule
\end{tabular}}
\label{tab:supp_quant_b3d_random_abl_results}
\end{table*}

\begin{figure*}[ht]
\centering
\setlength{\tabcolsep}{6pt}
{
\begin{tabular}{ccccc}

\includegraphics[width=0.15\linewidth]{figures/04_results/b3d/density_image/inverted/43607.png} &
\includegraphics[width=0.15\linewidth]{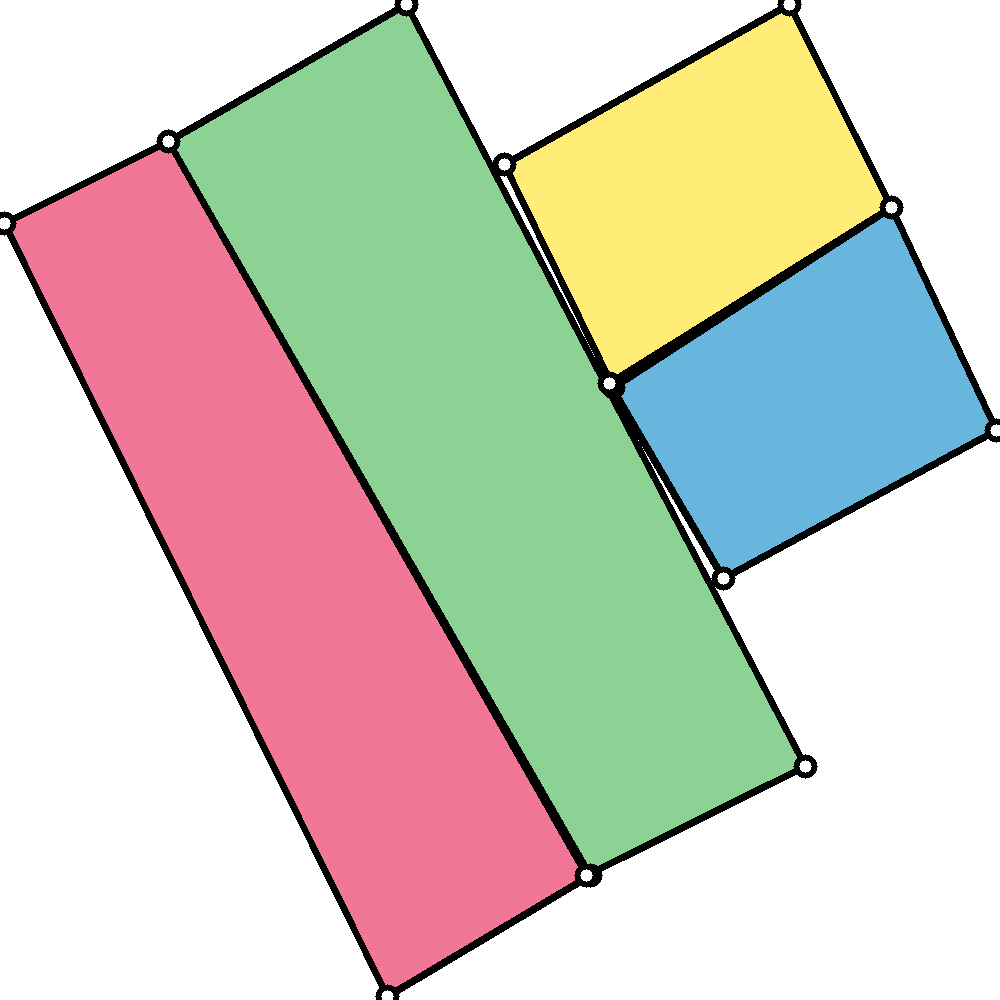} &
\includegraphics[width=0.15\linewidth]{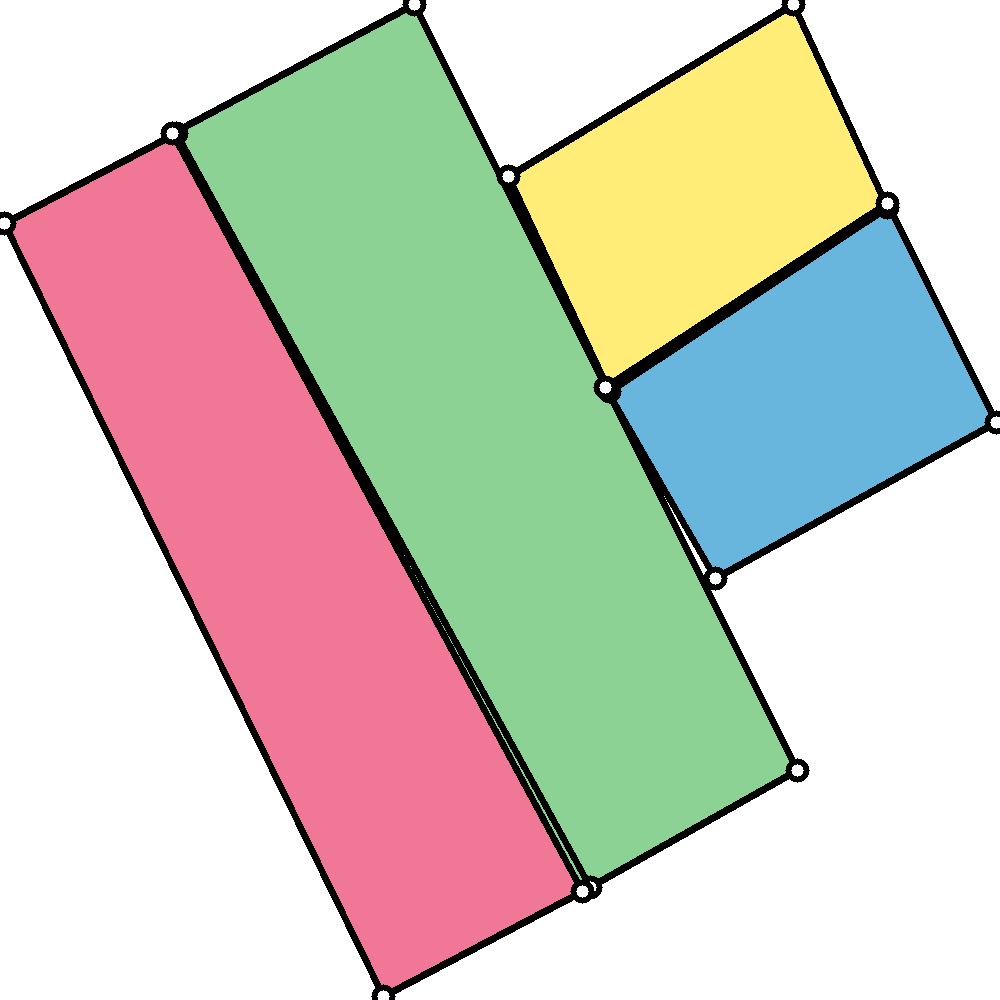} &
\includegraphics[width=0.15\linewidth]{figures/04_results/b3d/pix2plan/43607_pred_floorplan.png} &
\includegraphics[width=0.15\linewidth]{figures/04_results/b3d/ground_truth/43607_gt.png} \\

\includegraphics[width=0.15\linewidth]{figures/04_results/b3d/density_image/inverted/46224.png} &
\includegraphics[width=0.15\linewidth]{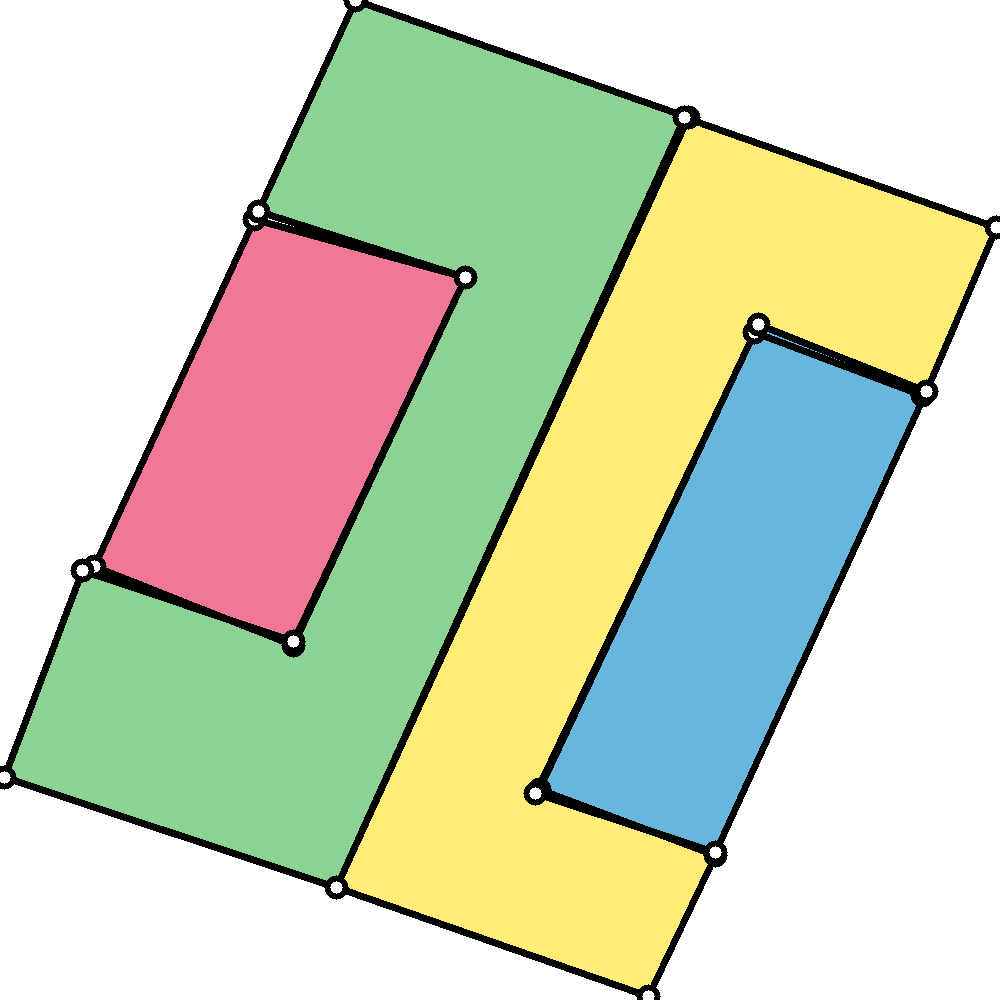} &
\includegraphics[width=0.15\linewidth]{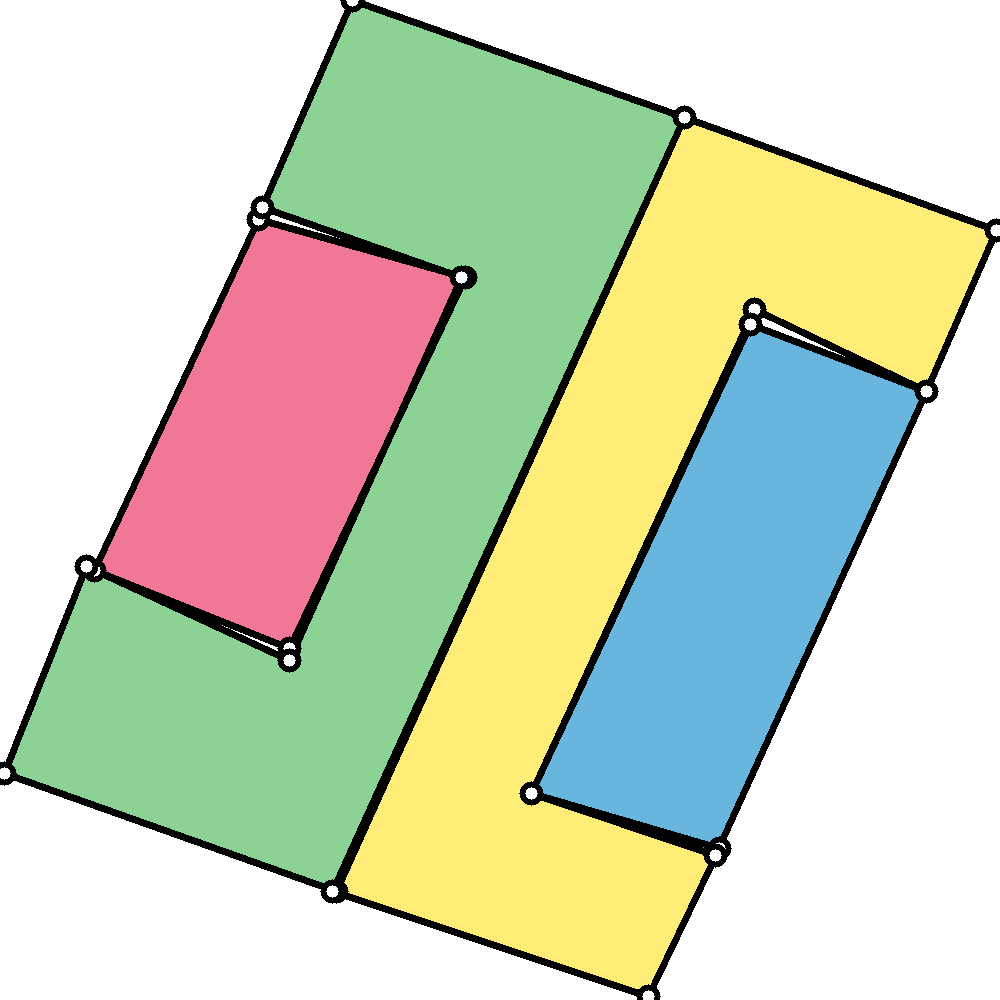} &
\includegraphics[width=0.15\linewidth]{figures/04_results/b3d/pix2plan/46224_pred_floorplan.png} &
\includegraphics[width=0.15\linewidth]{figures/04_results/b3d/ground_truth/46224_gt.png} \\

\includegraphics[width=0.15\linewidth]{figures/04_results/b3d/density_image/inverted/47078.png} &
\includegraphics[width=0.15\linewidth]{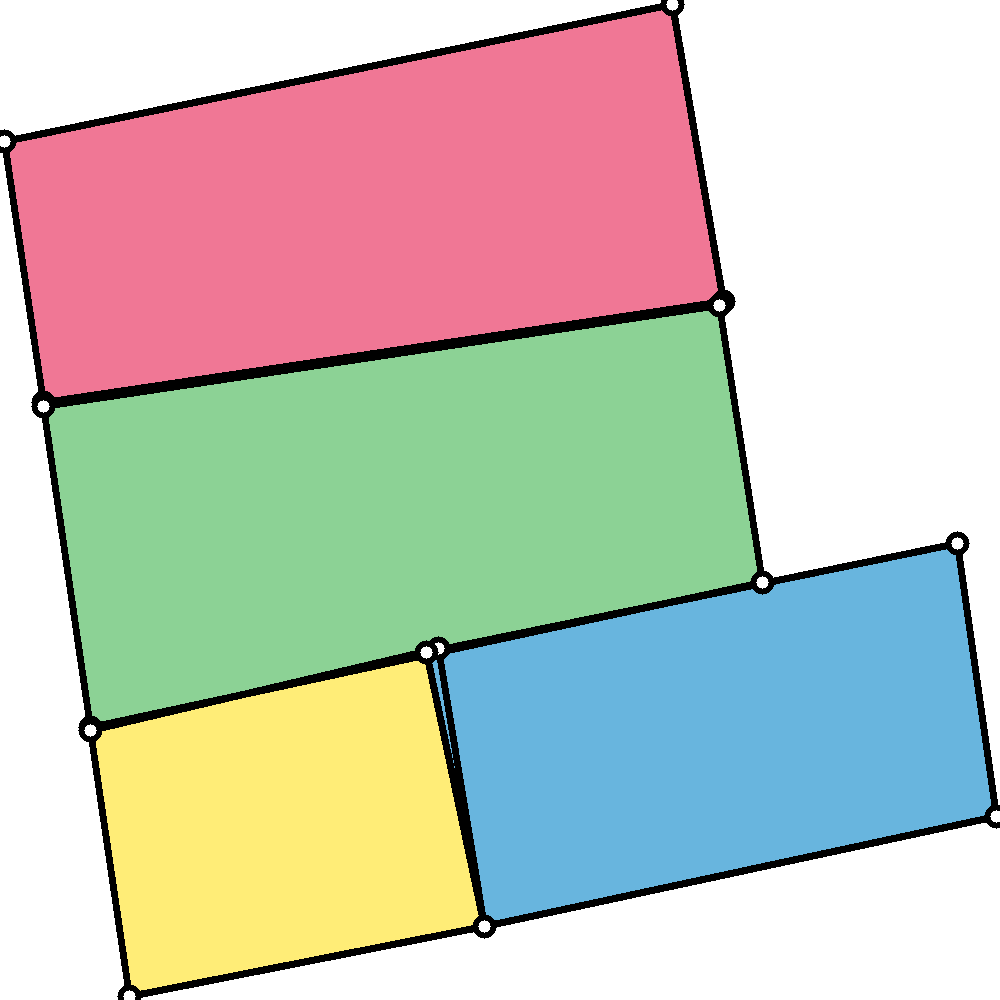} &
\includegraphics[width=0.15\linewidth]{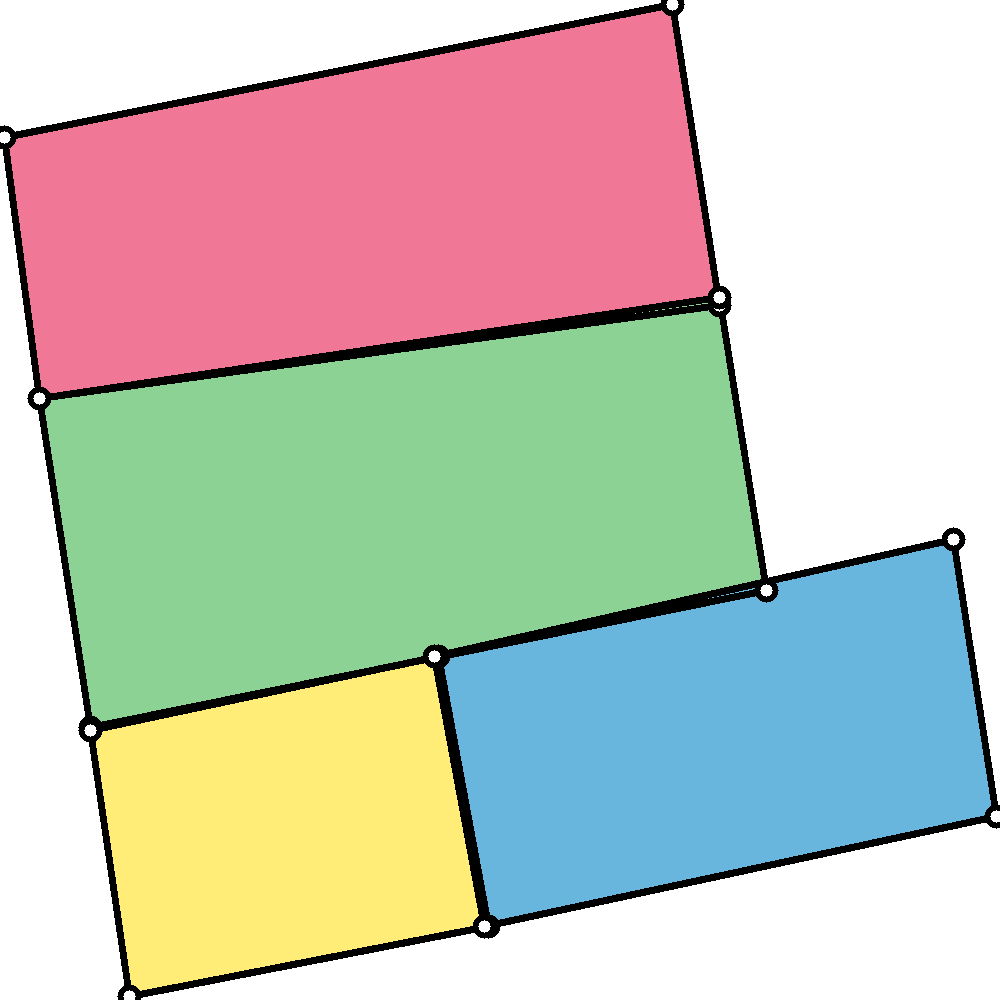} &
\includegraphics[width=0.15\linewidth]{figures/04_results/b3d/pix2plan/47078_pred_floorplan.png} &
\includegraphics[width=0.15\linewidth]{figures/04_results/b3d/ground_truth/47078_gt.png} \\

Depth Map & Pix2Plan w/o JD & Pix2Plan w/o JM & Pix2Plan (ours) & Ground Truth\\
\end{tabular}
}
\caption{
\textbf{Qualitative results of the ablation experiments on Building3D~\cite{building3d_iccv23} dataset.} `Pix2Plan w/o JD' denotes the version of Pix2Plan without the Junction Decoder. `Pix2Plan w/o JM' denotes the version of Pix2Plan without the Vertex-Junction Matching step. `Pix2Plan (full)' is the full architecture with both the Junction Decoder and Vertex-Junction Matching step. Roof segment colors are assigned randomly and do not indicate any class labels.
\label{fig:supp_abl_qual_examples}
}
\end{figure*}

\section{Building3D Depth Maps}
\label{sec:supp_b3d_depth_maps}

In our experiments on the Building3D dataset, we derive the input depth maps for each sample directly from the ground truth wireframes in the dataset. We do this to demonstrate how baseline methods and Pix2Plan perform in a best-case scenario where high-quality depth maps are present. However, this does not reflect real-world scenarios since depth maps derived from raw point clouds can be noisy. Therefore, to test the performance of Pix2Plan in such scenarios, we train and test RoomFormer \cite{yue2023roomformer}, CAGE \cite{liu2026cage} and Pix2Plan on the same custom split of Building3D described in Section \ref{sec:datasets_used} with the exception of replacing the wireframe-derived input depth maps with noisy depth maps obtained directly from the raw point clouds. We report the results of these experiments in Table \ref{tab:supp_quant_b3d_pc_results} where we can see that Pix2Plan outperforms RoomFormer and CAGE on roof precision, recall, and F1, while trailing on roof IoU and performing competitively on corner and angle metrics.

\begin{table*}[t]
\caption{\textbf{Quantitative evaluation results on Building3D~\cite{building3d_iccv23} dataset with noisy input depth maps derived from point clouds.} \textbf{Bold} and \underline{underlined} indicate best and $2^{nd}$ best scores respectively.}
\setlength{\tabcolsep}{6pt}
\centering
{
\begin{tabular}{@{}llllllllllll@{}}
\toprule
{} & {} &  \multicolumn{4}{c}{Roof}                   & \multicolumn{3}{c}{Corner}                 & \multicolumn{3}{c}{Angle}                   \\ \cmidrule(l){3-6} \cmidrule(l){7-9} \cmidrule(l){10-12}
Type & Method  & IoU & Prec.        & Rec.         & F1           & Prec.        & Rec.         & F1           & Prec.        & Rec.         & F1           \\ \midrule
\multirow{3}{*}{Single stage} & RoomFormer~\cite{yue2023roomformer}   & \textbf{39.4}         & 33.6         & 38.1         & 35.7         & 31.2         & 34.6        & 32.8         & 26.9         & 29.2         & 28.0         \\ 

 & CAGE~\cite{liu2026cage}   & \underline{39.3}         & \underline{33.7}         & \underline{40.8}         & \underline{36.9}         & \underline{31.3}         & \textbf{38.7}        & \textbf{34.6}         & \textbf{27.5}         & \textbf{32.3}         & \textbf{29.7}         \\

 & \textit{Pix2Plan (ours)}   & 37.1         & \textbf{35.8}         & \textbf{41.1}         & \textbf{38.3}         & \textbf{32.9}         & \underline{36.6}        & \textbf{34.6}         & \underline{27.2}         & \underline{29.6}         & \underline{28.3}         \\ \bottomrule

\end{tabular}}
\label{tab:supp_quant_b3d_pc_results}
\end{table*}

\section{Failure Cases}
\label{sec:supp_failure_cases}

\begin{figure*}[ht]
\centering
\setlength{\tabcolsep}{6pt}
{
\begin{tabular}{lccc}

\multirow{2}{*}{Building3D \cite{building3d_iccv23}} &
\includegraphics[width=0.15\linewidth]{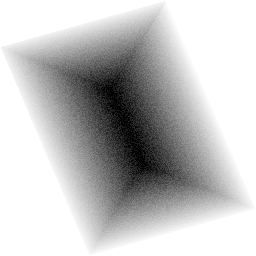} &
\includegraphics[width=0.15\linewidth]{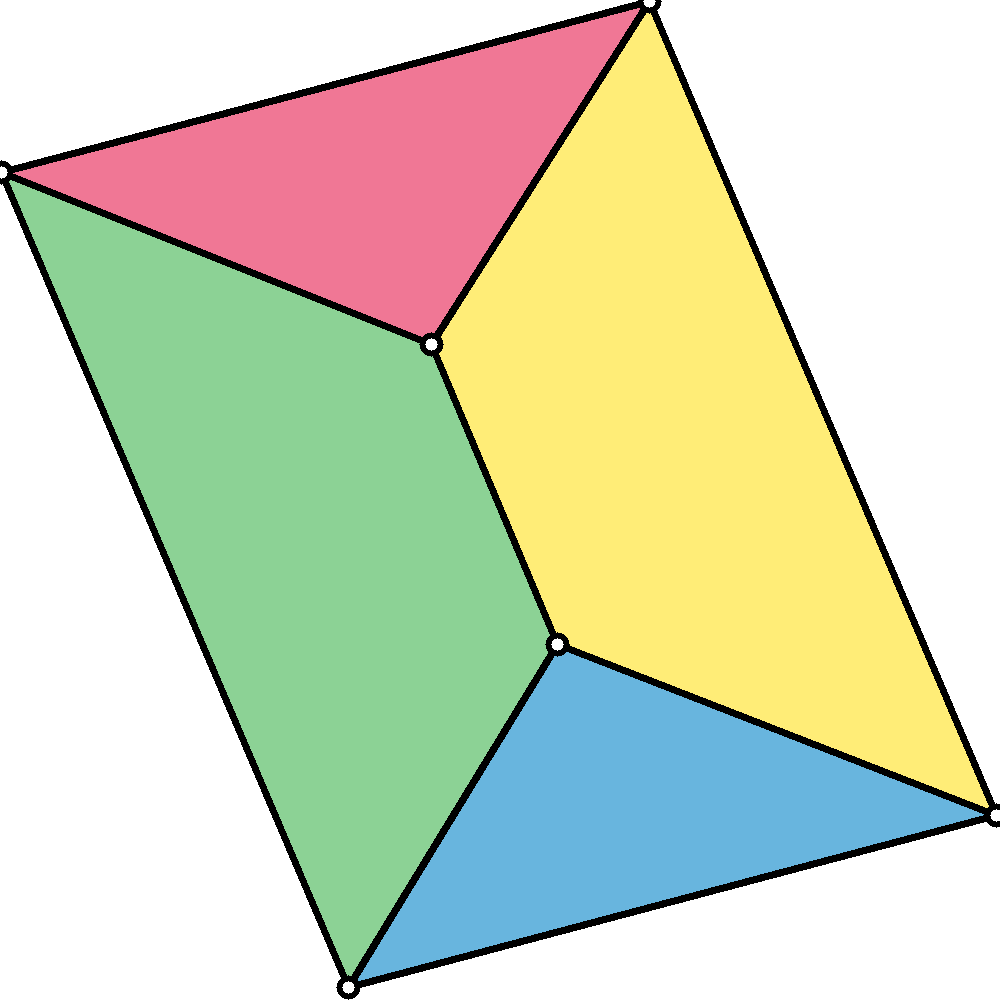} &
\includegraphics[width=0.15\linewidth]{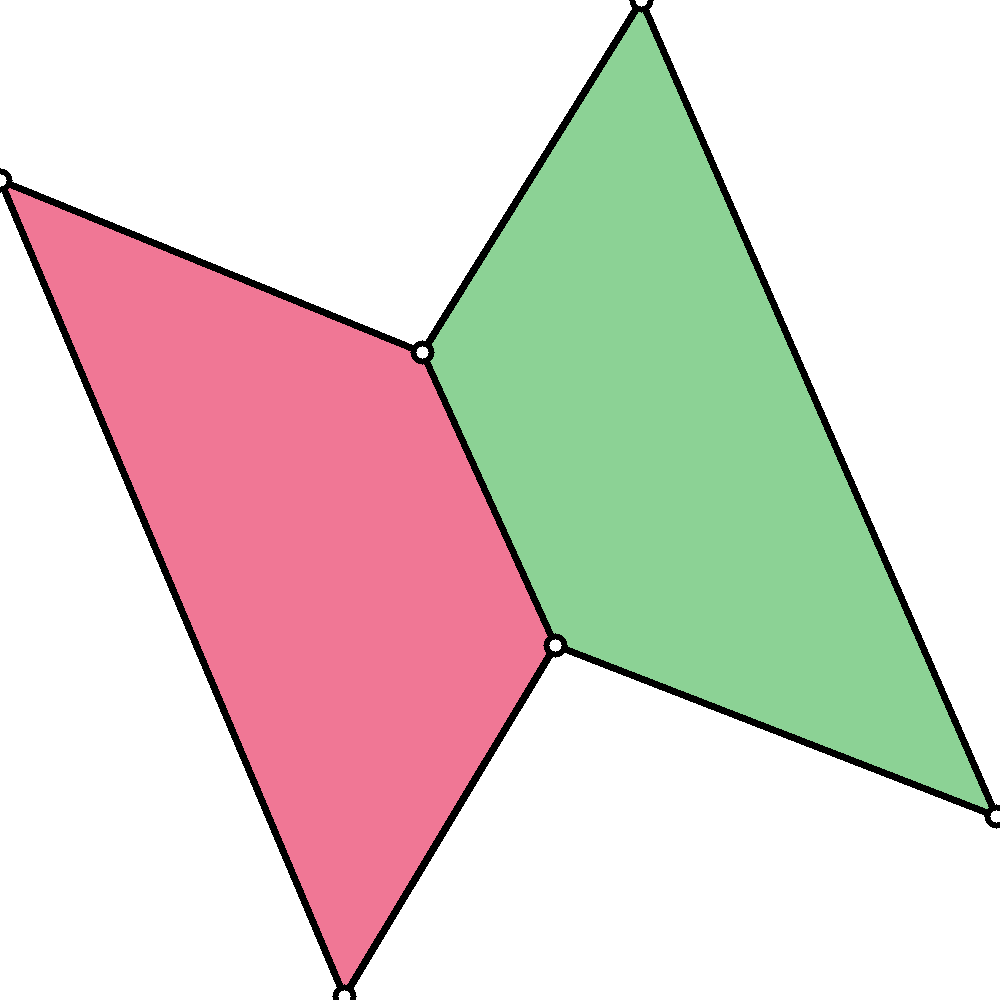}\\

 & 
\includegraphics[width=0.15\linewidth]{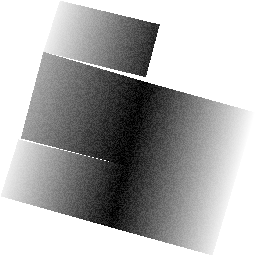} &
\includegraphics[width=0.15\linewidth]{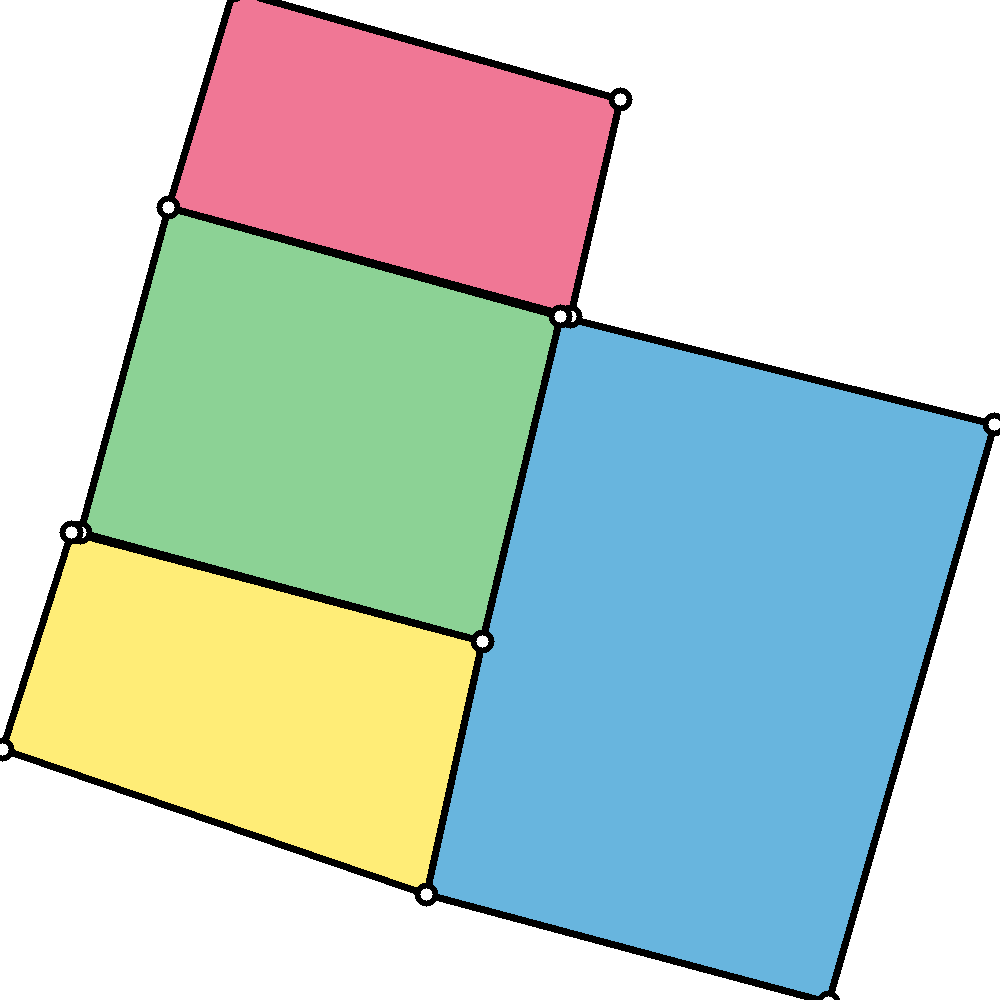} &
\includegraphics[width=0.15\linewidth]{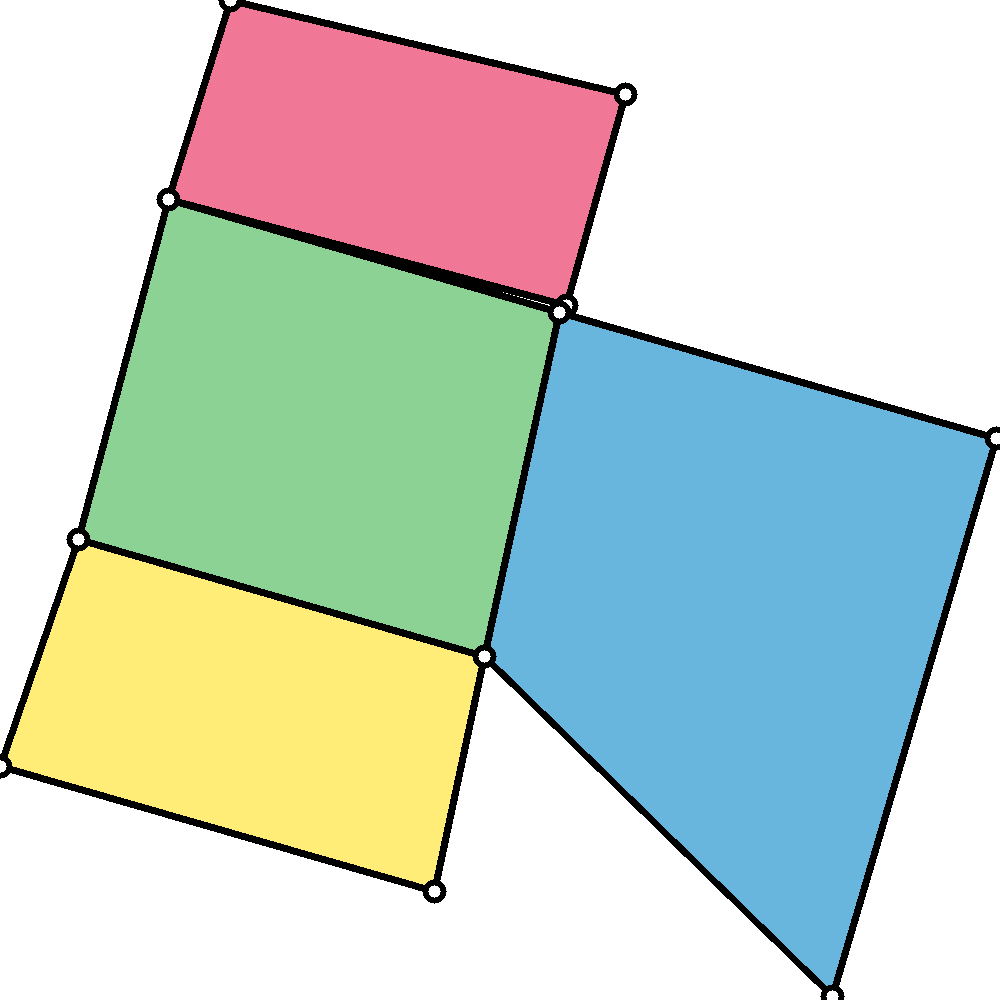}\\ \midrule

\multirow{2}{*}{Structured3D \cite{Structured3D}} &
\includegraphics[width=0.15\linewidth]{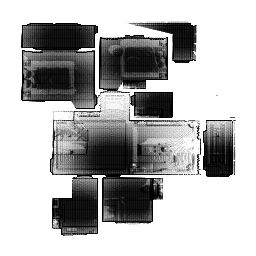} &
\includegraphics[width=0.15\linewidth]{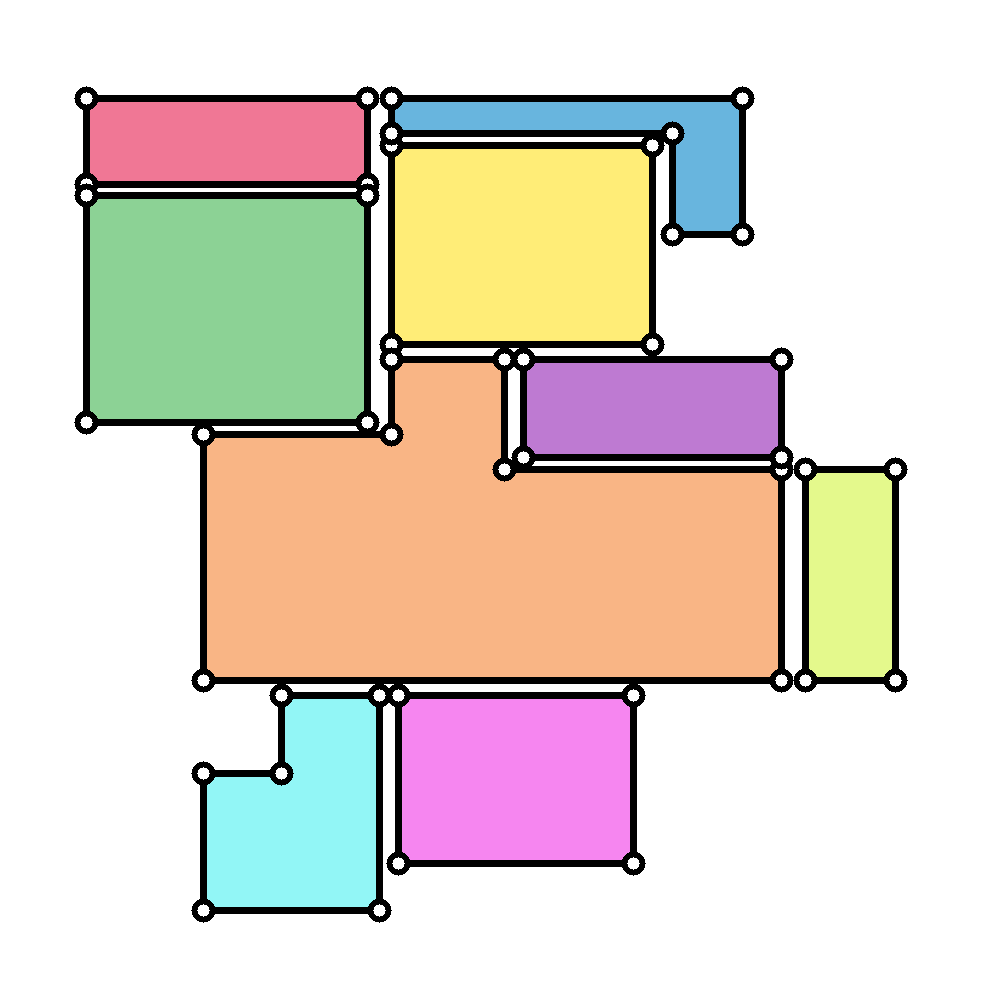} &
\includegraphics[width=0.15\linewidth]{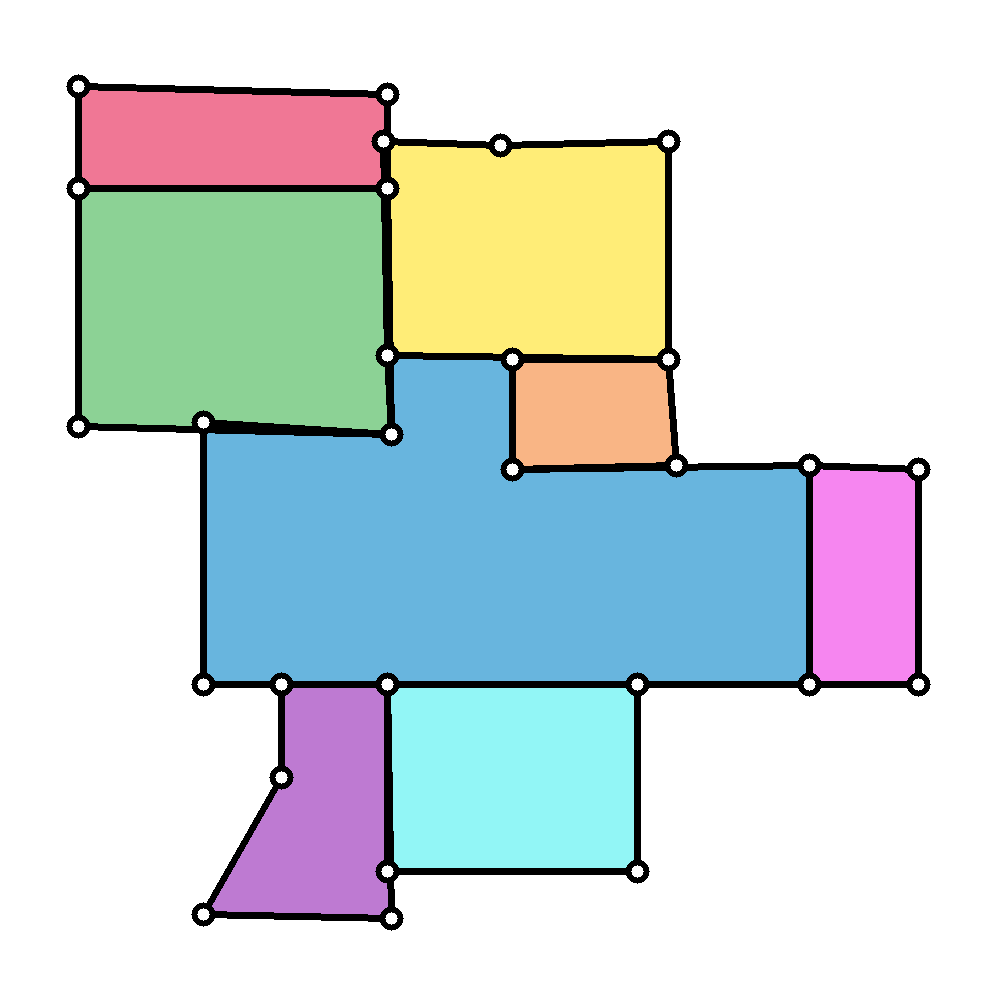}\\

 & 
\includegraphics[width=0.15\linewidth]{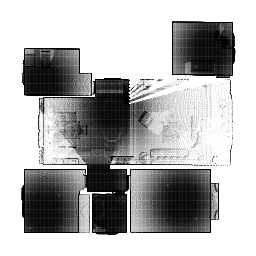} &
\includegraphics[width=0.15\linewidth]{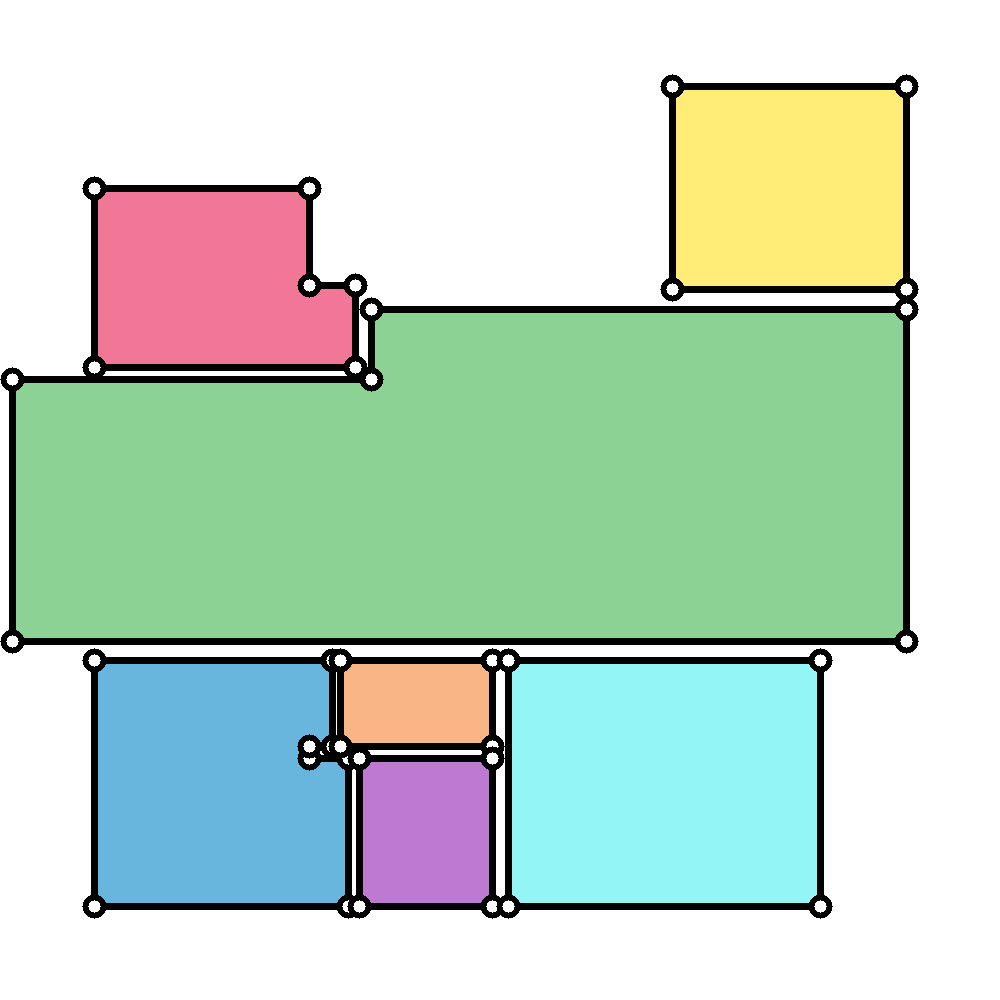} &
\includegraphics[width=0.15\linewidth]{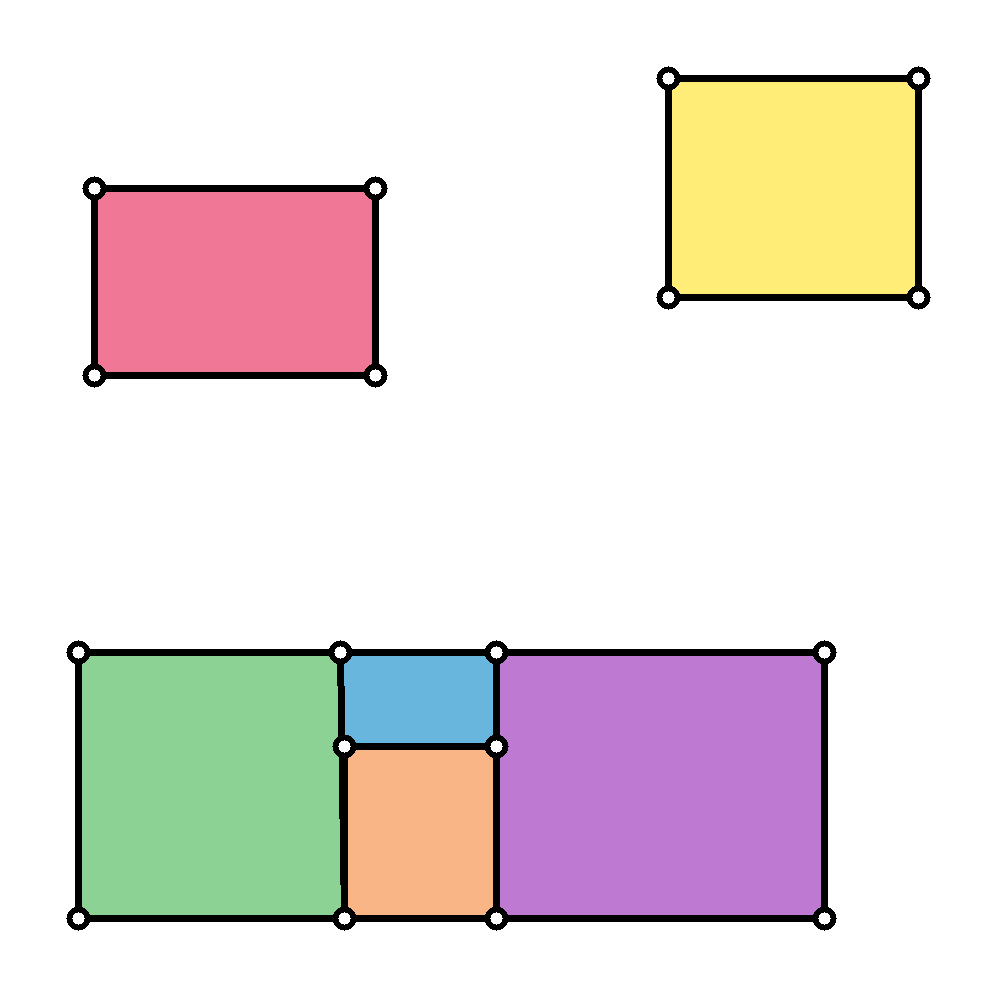}\\ \midrule

\multirow{2}{*}{SceneCAD \cite{avetisyan2020scenecad}} &
\includegraphics[width=0.15\linewidth]{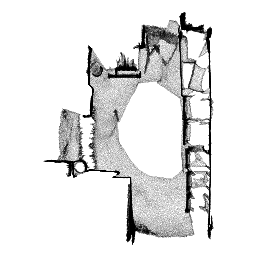} &
\includegraphics[width=0.15\linewidth]{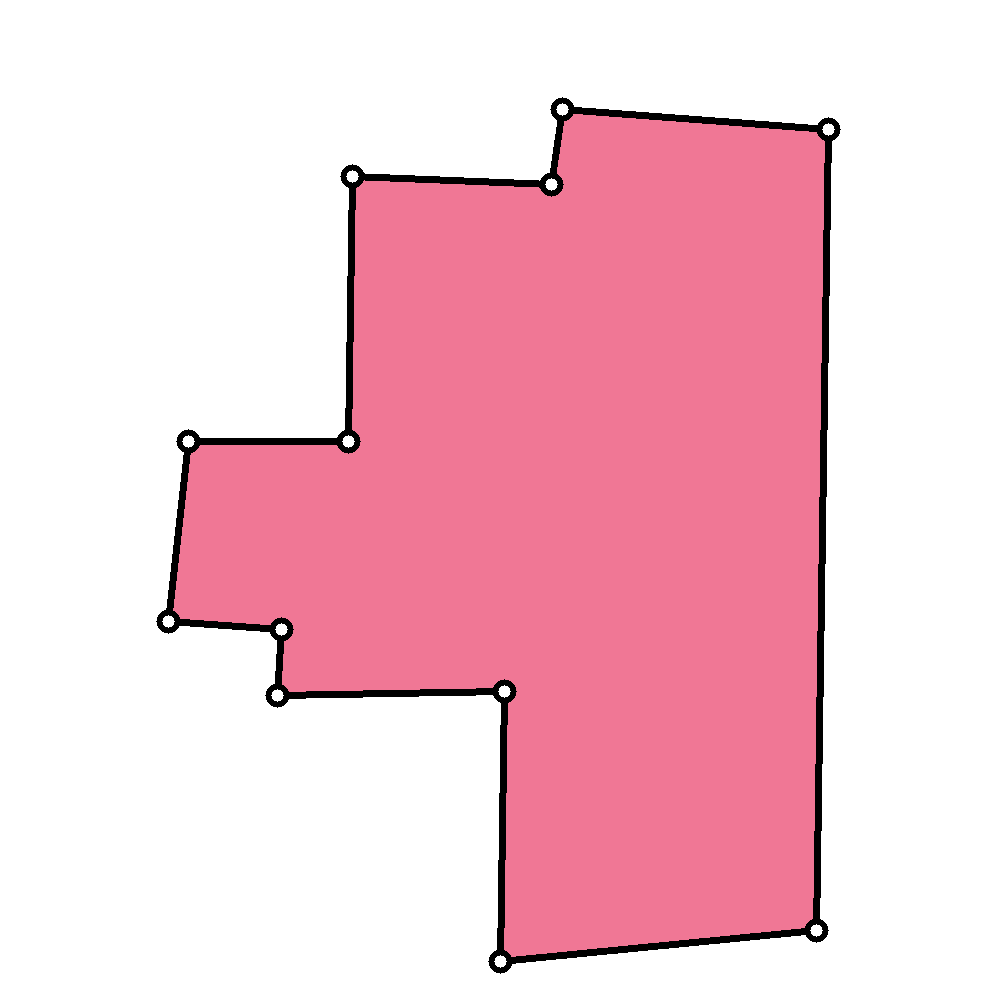} &
\includegraphics[width=0.15\linewidth]{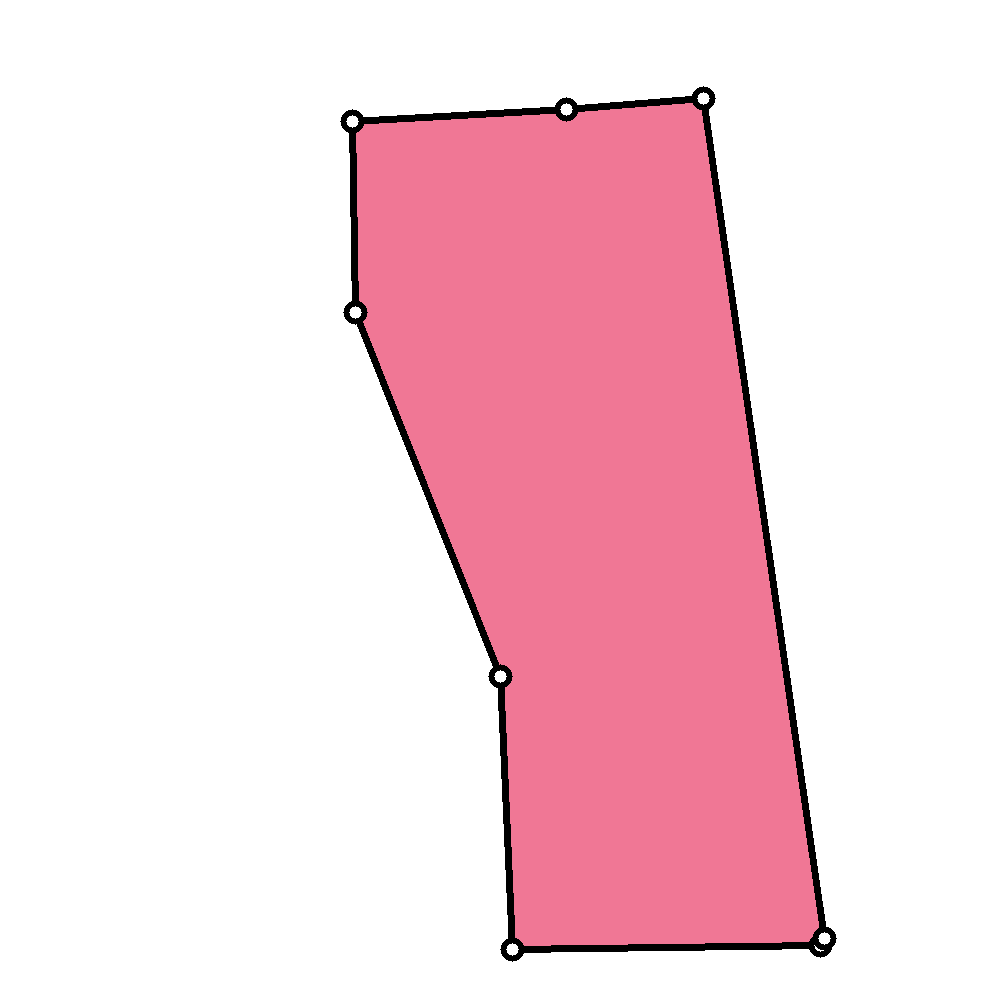}\\

 & 
\includegraphics[width=0.15\linewidth]{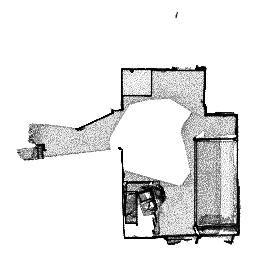} &
\includegraphics[width=0.15\linewidth]{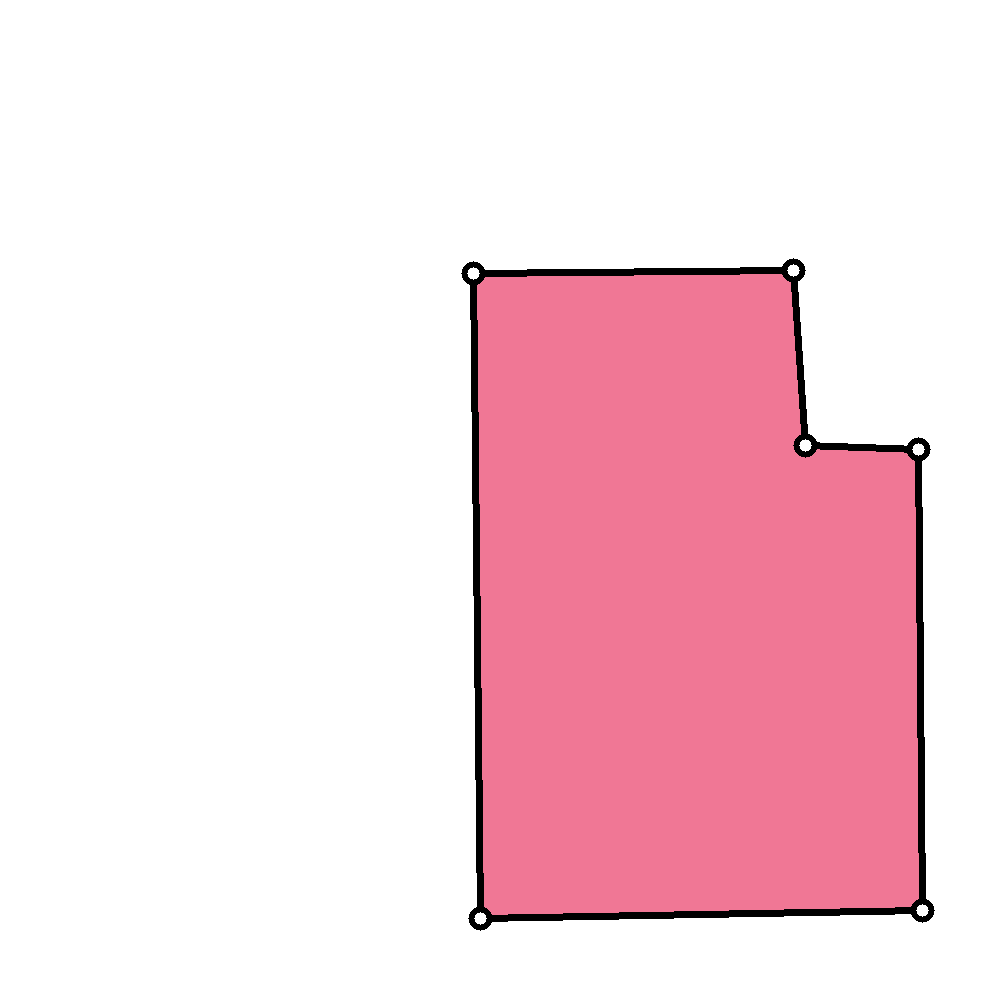} &
\includegraphics[width=0.15\linewidth]{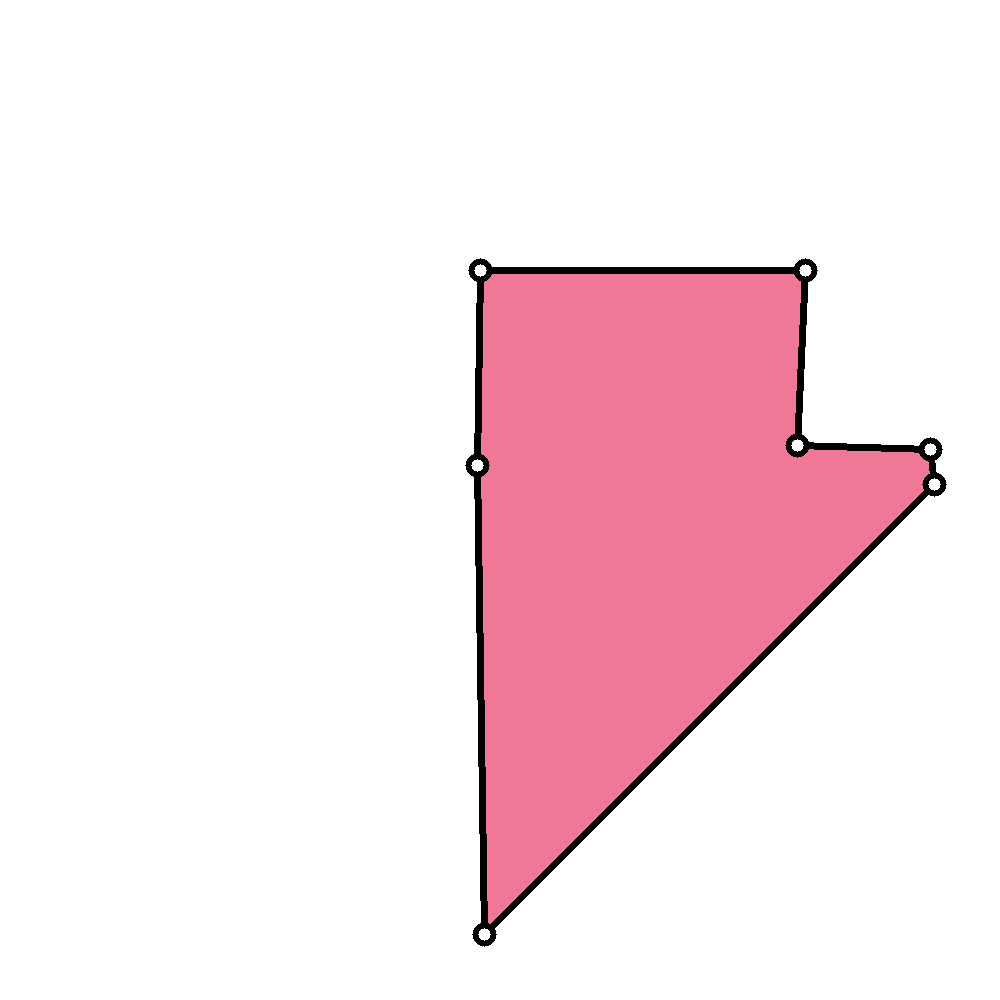}\\

 & 
Density Map &
Ground Truth &
Pix2Plan (ours)\\
\end{tabular}}
\caption{
\textbf{Qualitative examples of failure cases of Pix2Plan on various datasets.} The most common modes of failure are when the network partially or completely misses roof/room polygons.
\label{fig:supp_b3d_s3d_scenecad_failures}
}
\end{figure*}

In Figure \ref{fig:supp_b3d_s3d_scenecad_failures}, we demonstrate some examples of Pix2Plan's failure cases across all datasets. It can be seen that the most common mode of failure is when the network partially or completely misses roof/room polygons. The case of completely missing polygons can be attributed to the polygon decoder while the case of missing vertices or junctions could be due to the performance bottleneck in either the polygon decoder or the junction decoder. Although these errors indicate a detection bottleneck in the polygon and junction decoders, it should be noted that similar modes of failure are also common in preceding methods such as RoomFormer \cite{yue2023roomformer}, FRI-Net \cite{Xu2024FRINetFR} and PolyRoom \cite{polyroom_eccv24}. Despite these errors, it should also be noted that Pix2Plan achieves state-of-the-art performance for the task of building roof wireframe extraction and matches the state-of-the-art single-stage methods for the task of indoor floorplan extraction.

\section{Additional Qualitative Examples}
\label{sec:supp_qual_examples}

\begin{figure*}[ht]
\centering
\setlength{\tabcolsep}{2pt}
\resizebox{0.9\textwidth}{!}
{
\begin{tabular}{ccccccc}

\includegraphics[width=0.15\linewidth]{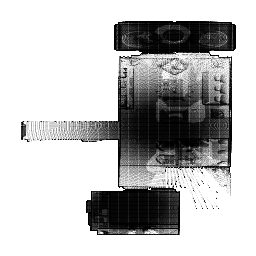} &
\includegraphics[width=0.15\linewidth]{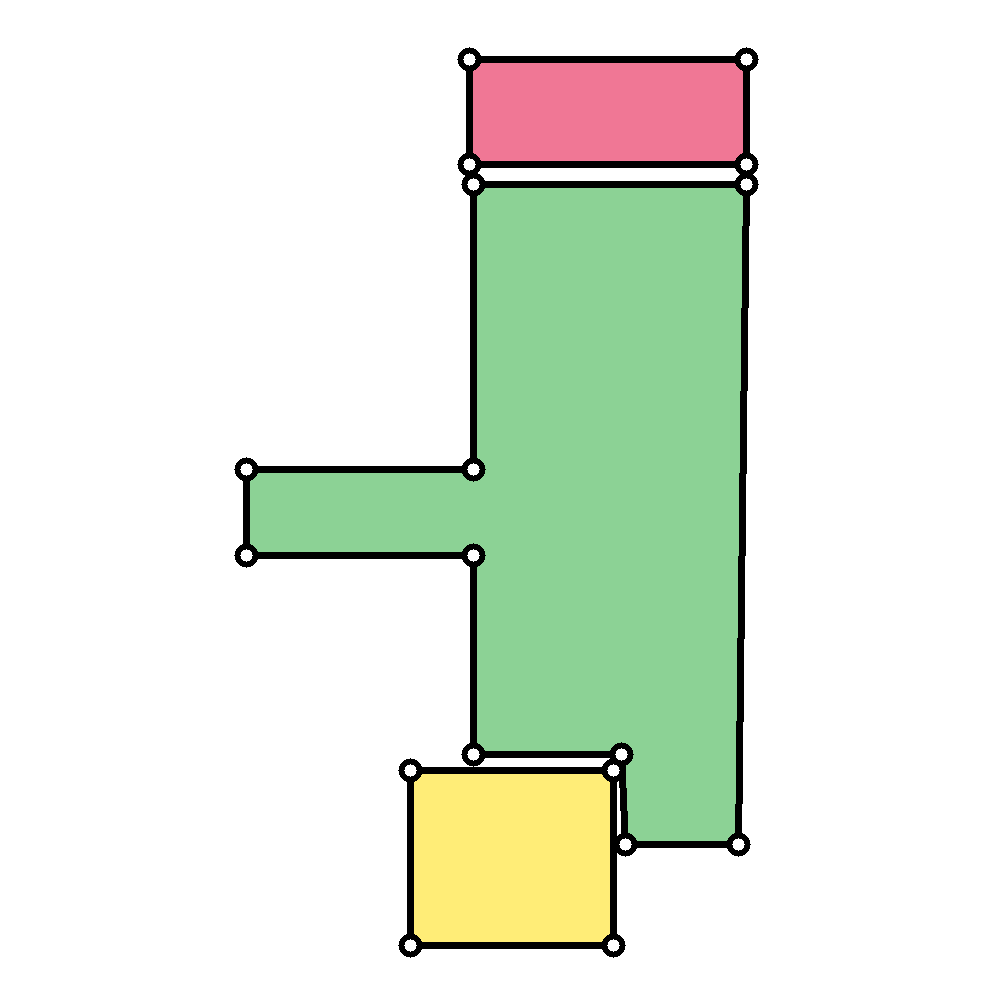} &
\includegraphics[width=0.15\linewidth]{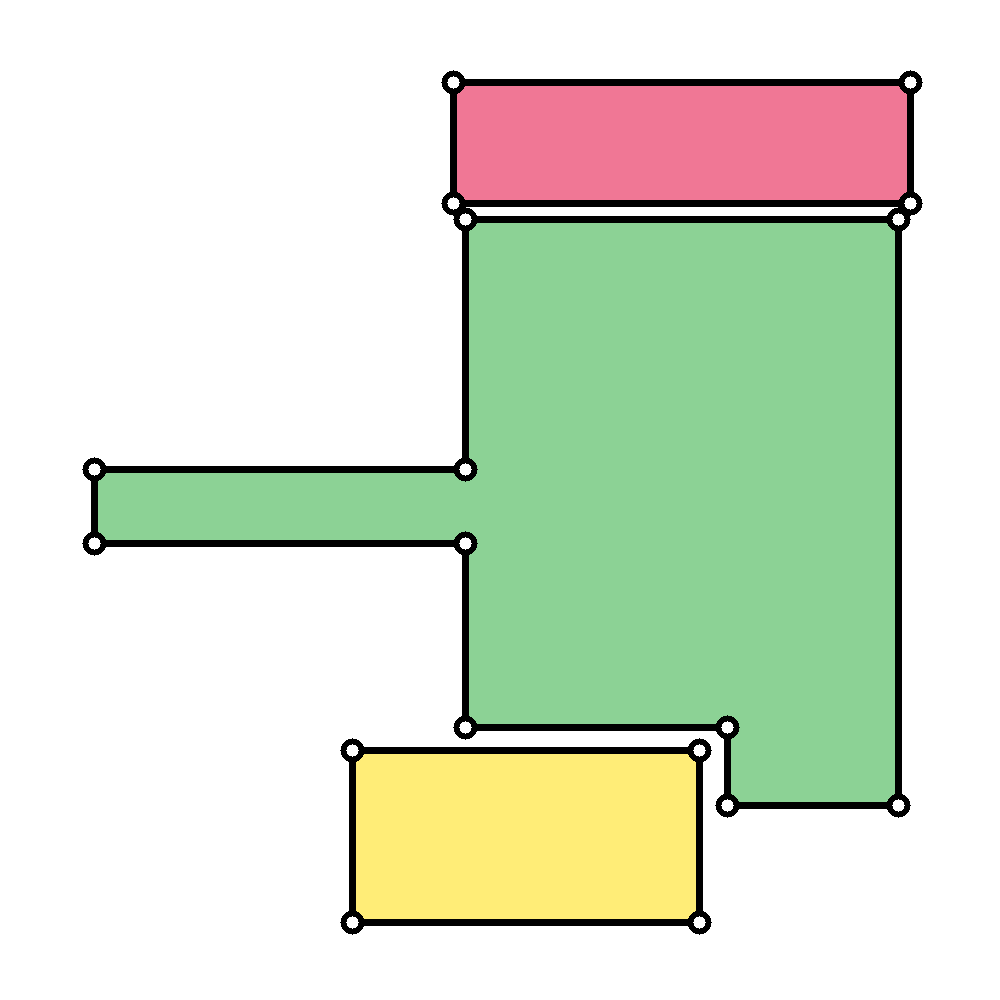} &
\includegraphics[width=0.15\linewidth]{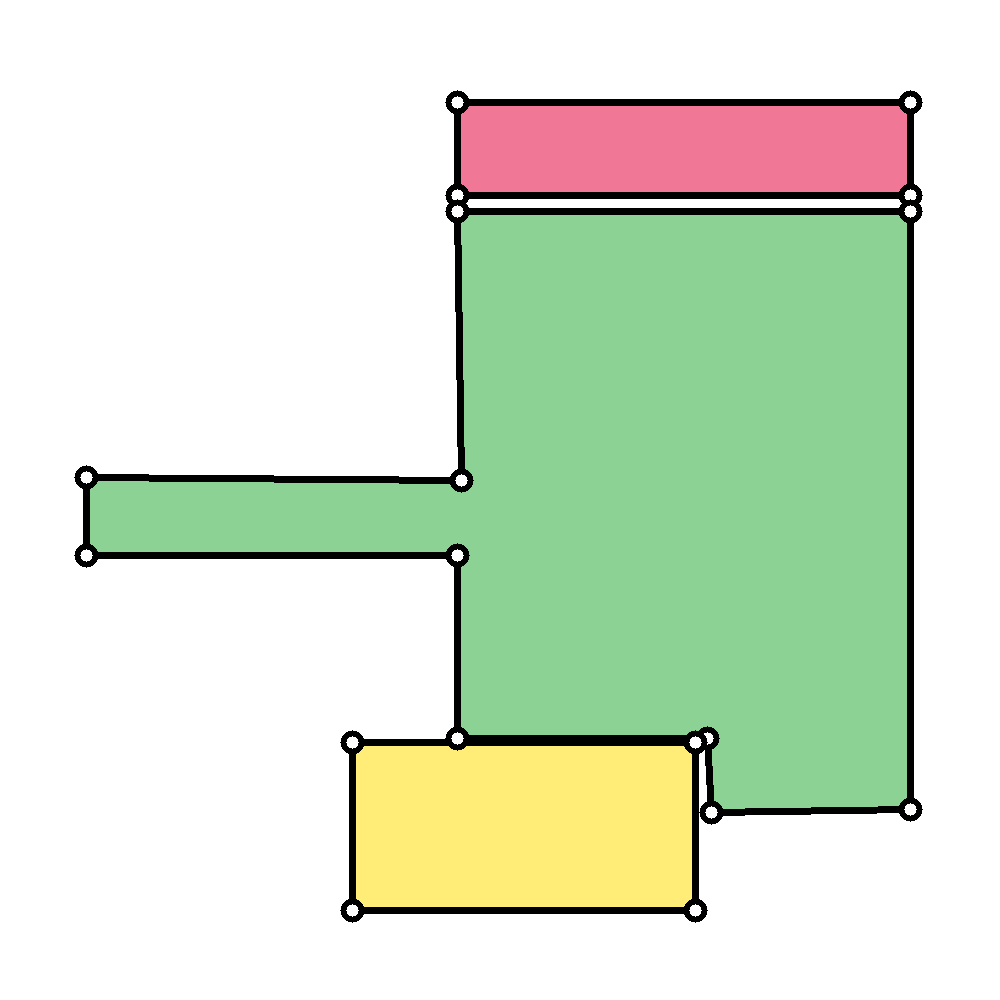} &
\includegraphics[width=0.15\linewidth]{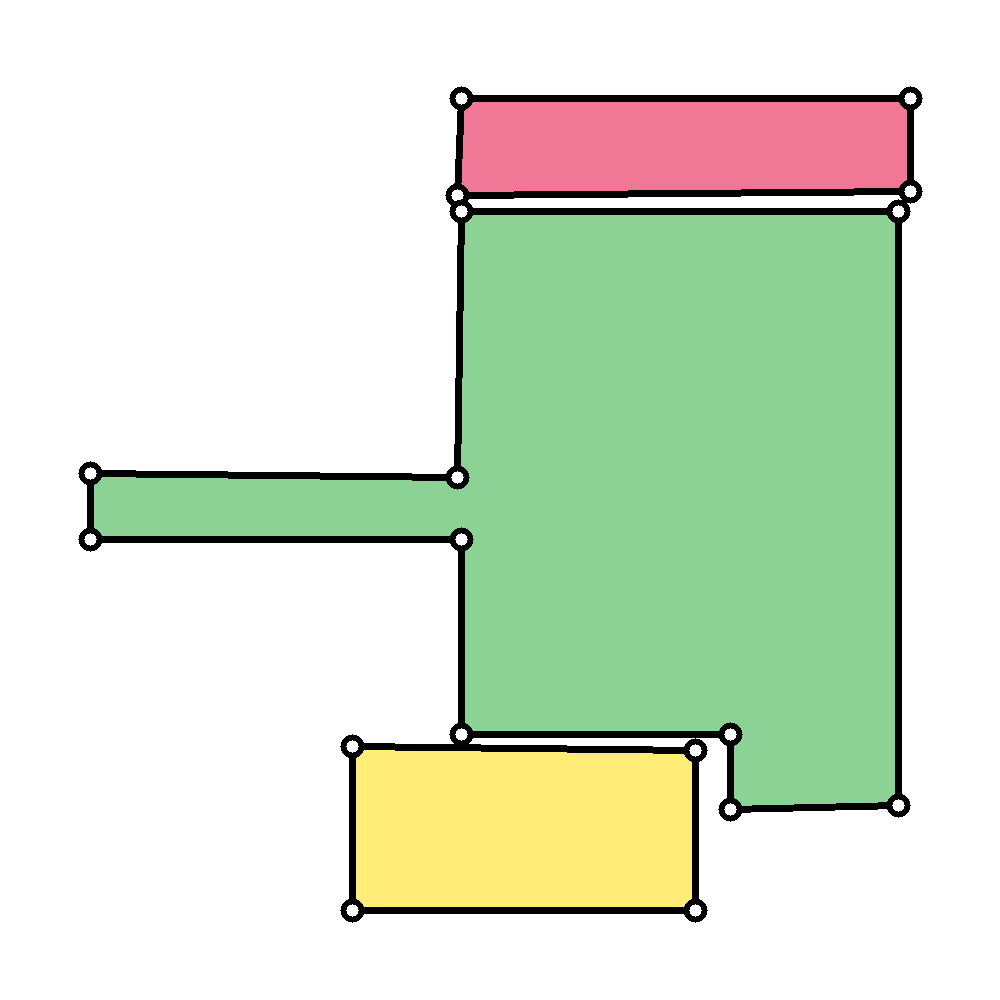} &
\includegraphics[width=0.15\linewidth]{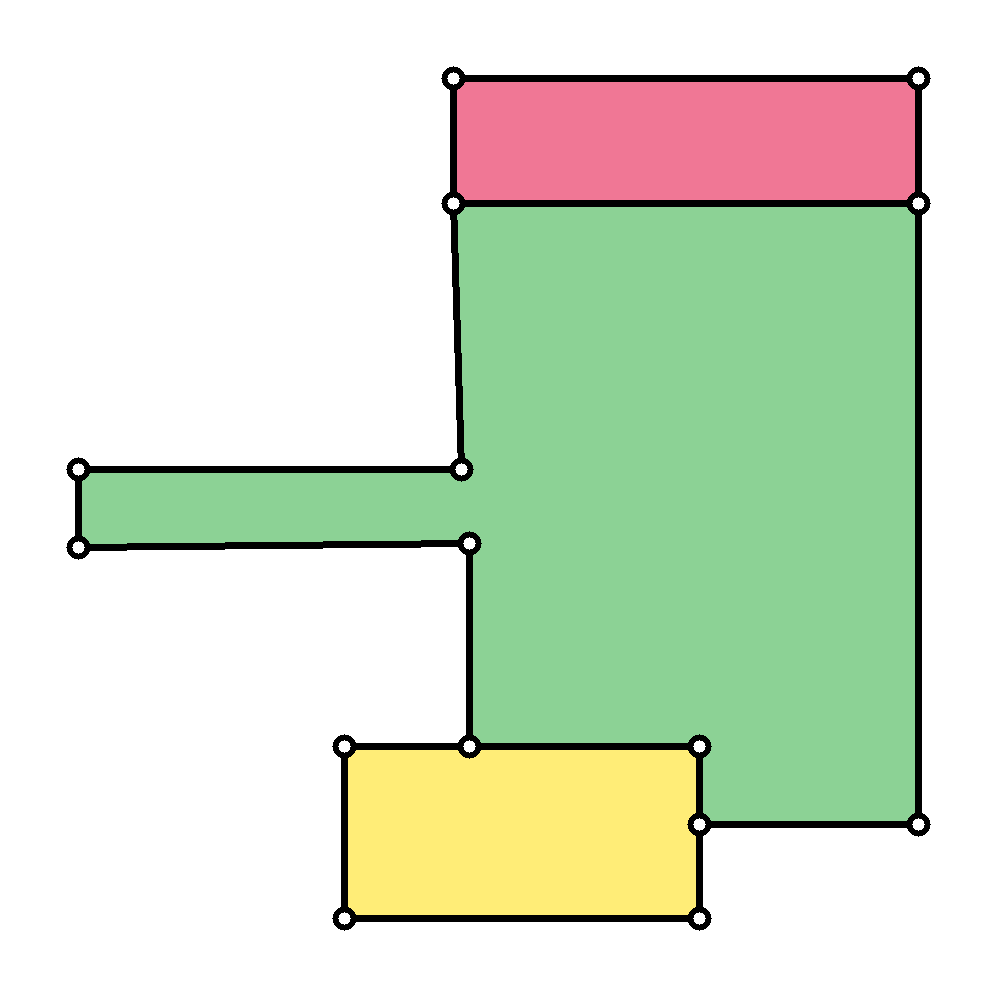} &
\includegraphics[width=0.15\linewidth]{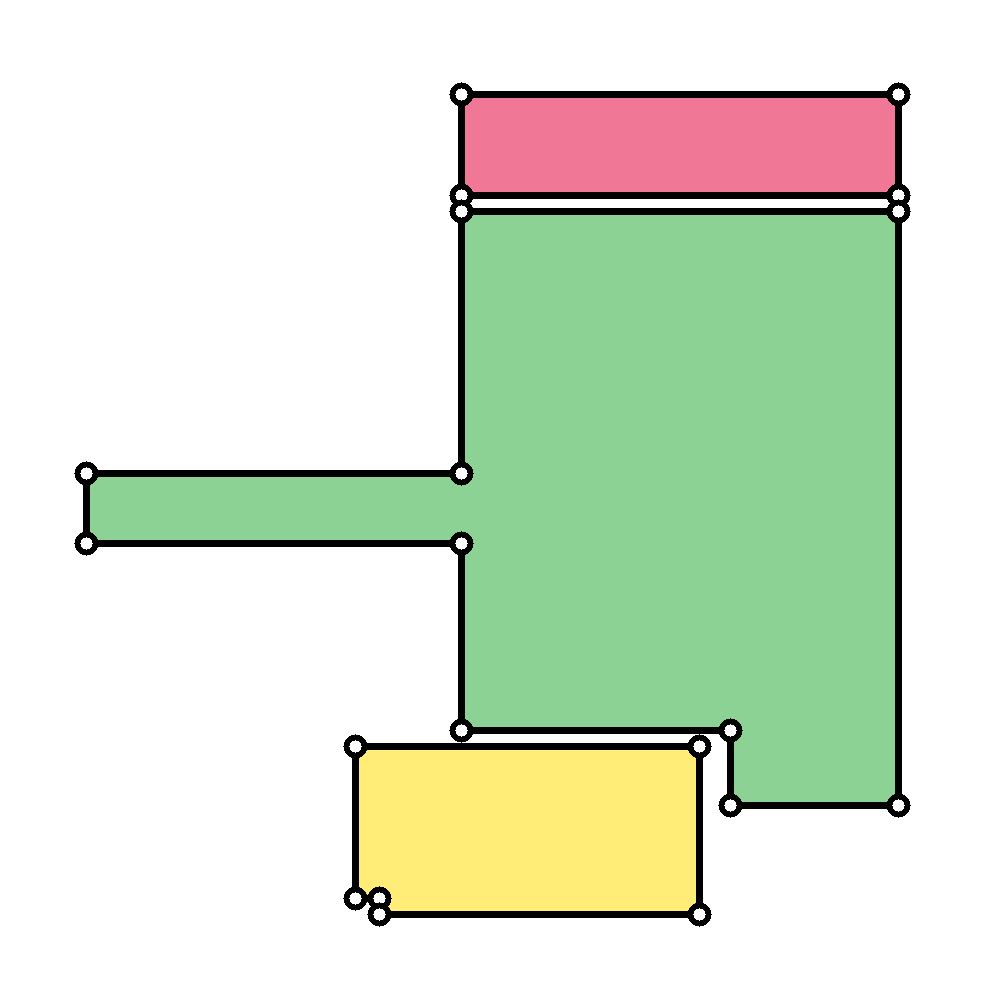}\\

\includegraphics[width=0.15\linewidth]{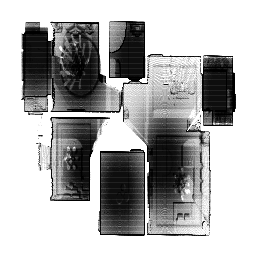} &
\includegraphics[width=0.15\linewidth]{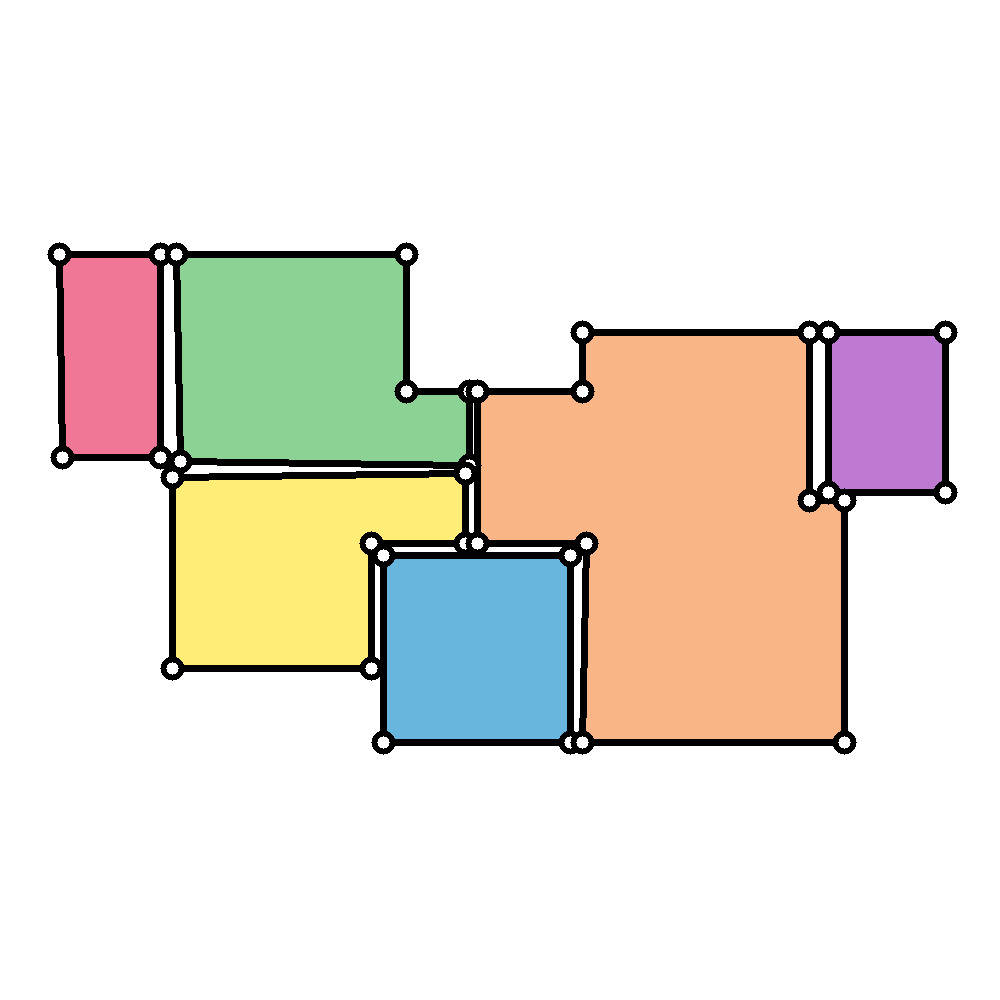} &
\includegraphics[width=0.15\linewidth]{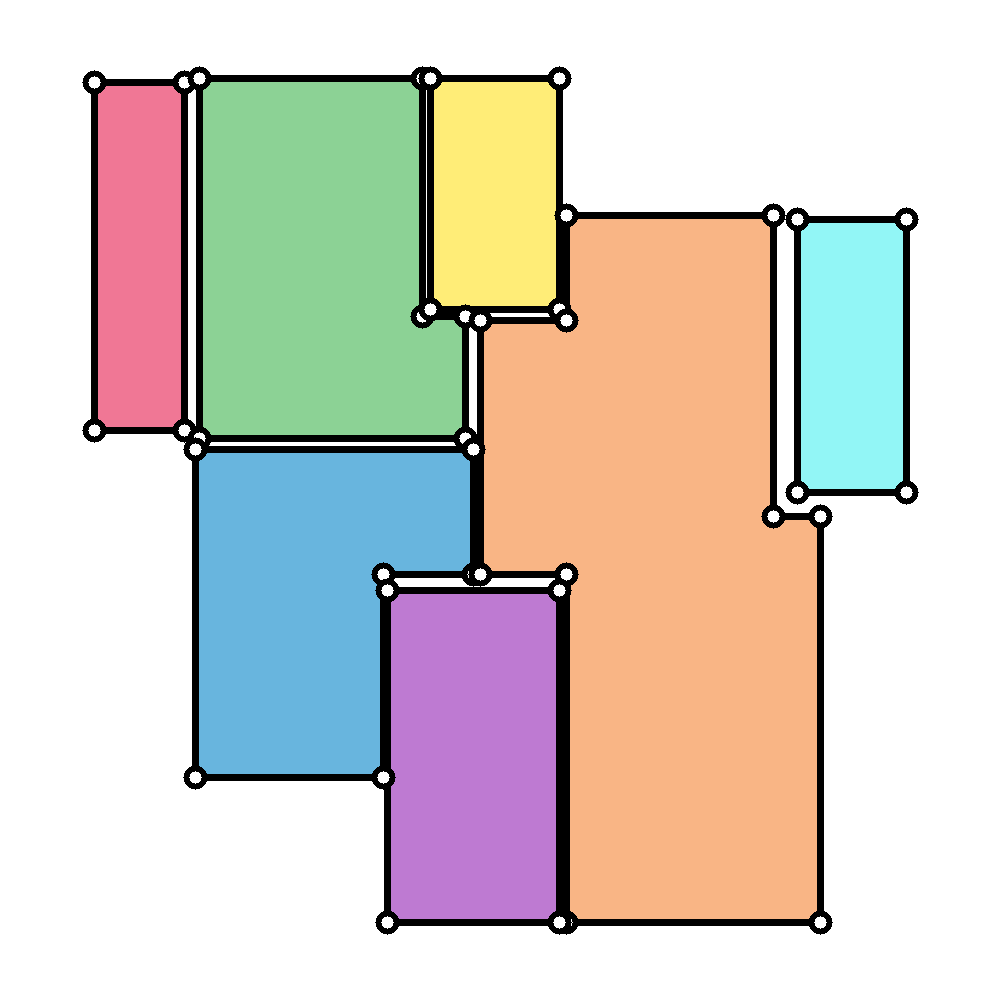} &
\includegraphics[width=0.15\linewidth]{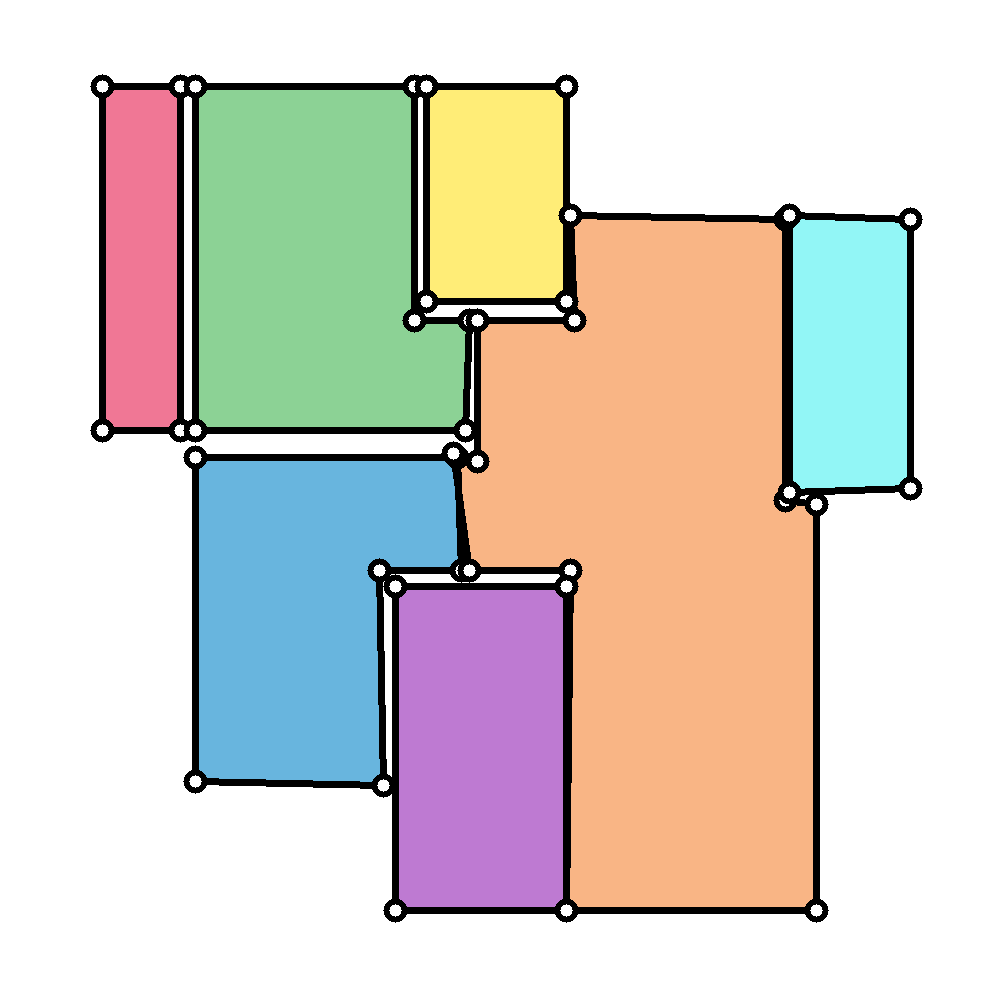} &
\includegraphics[width=0.15\linewidth]{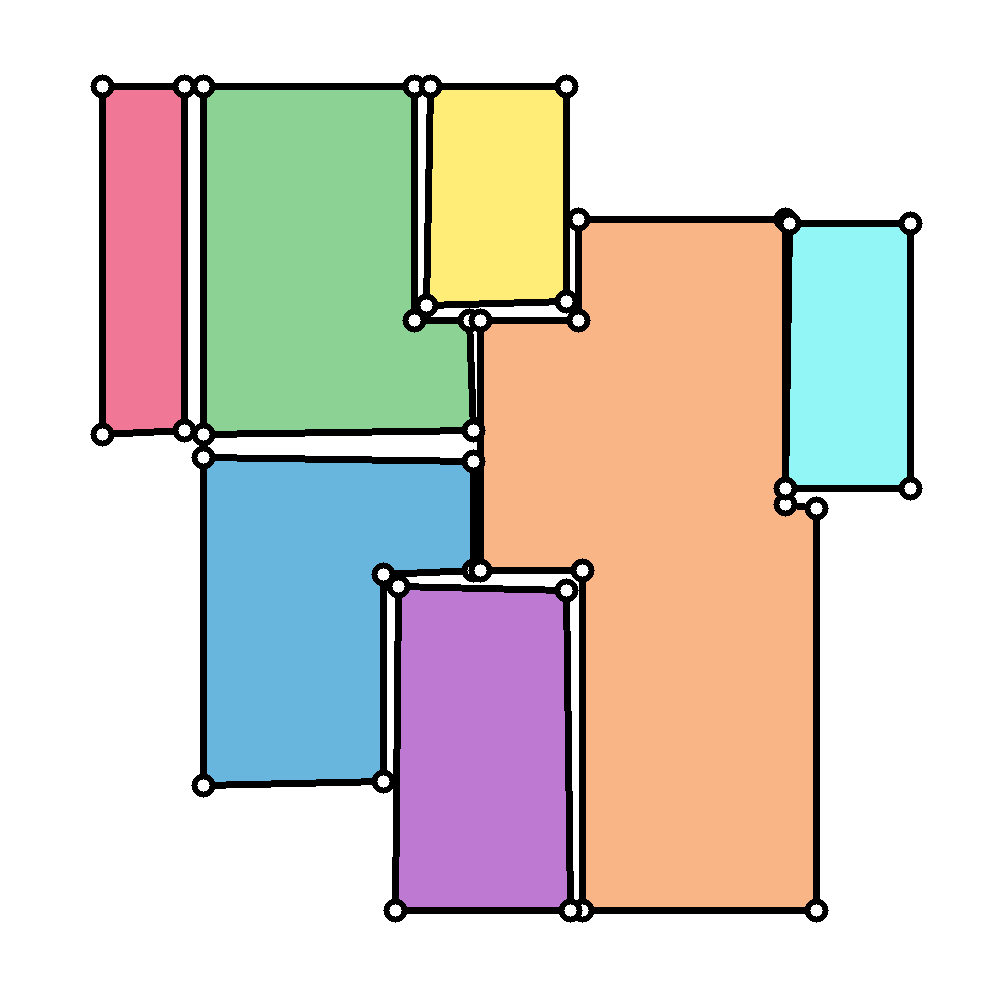} &
\includegraphics[width=0.15\linewidth]{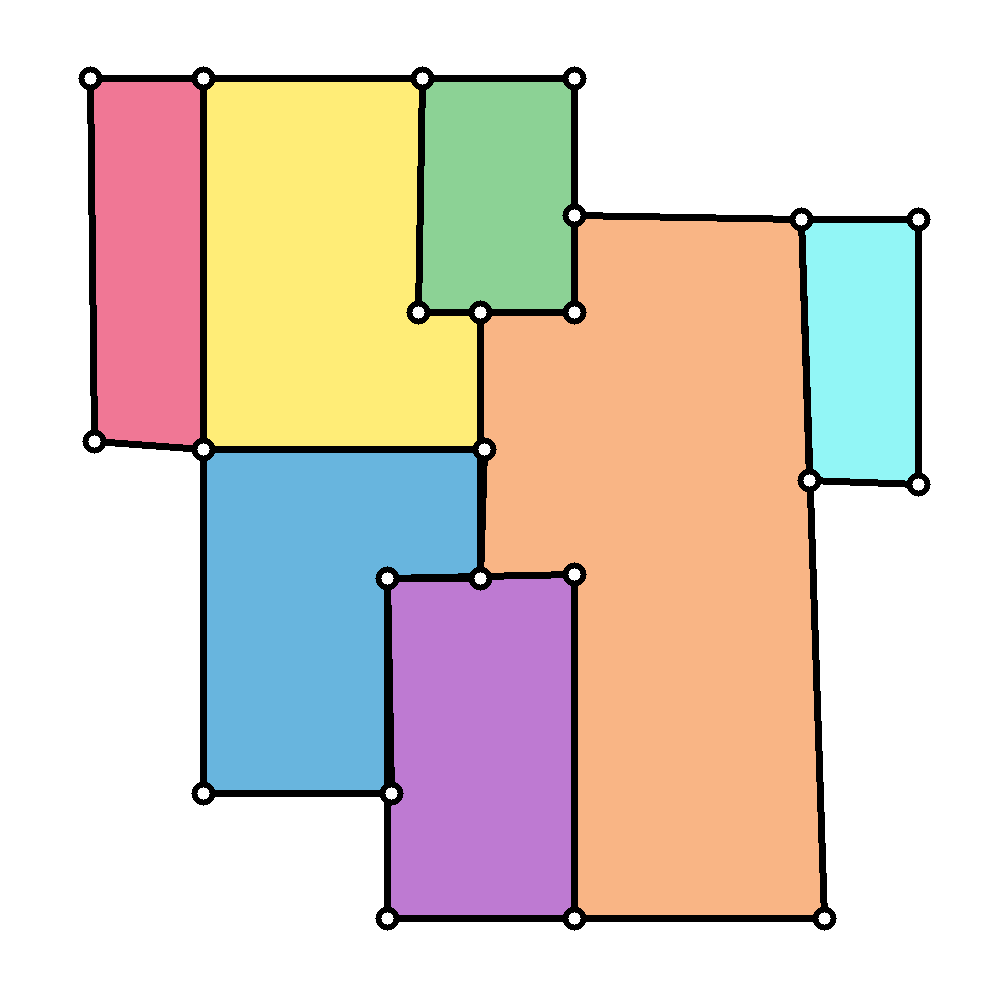} &
\includegraphics[width=0.15\linewidth]{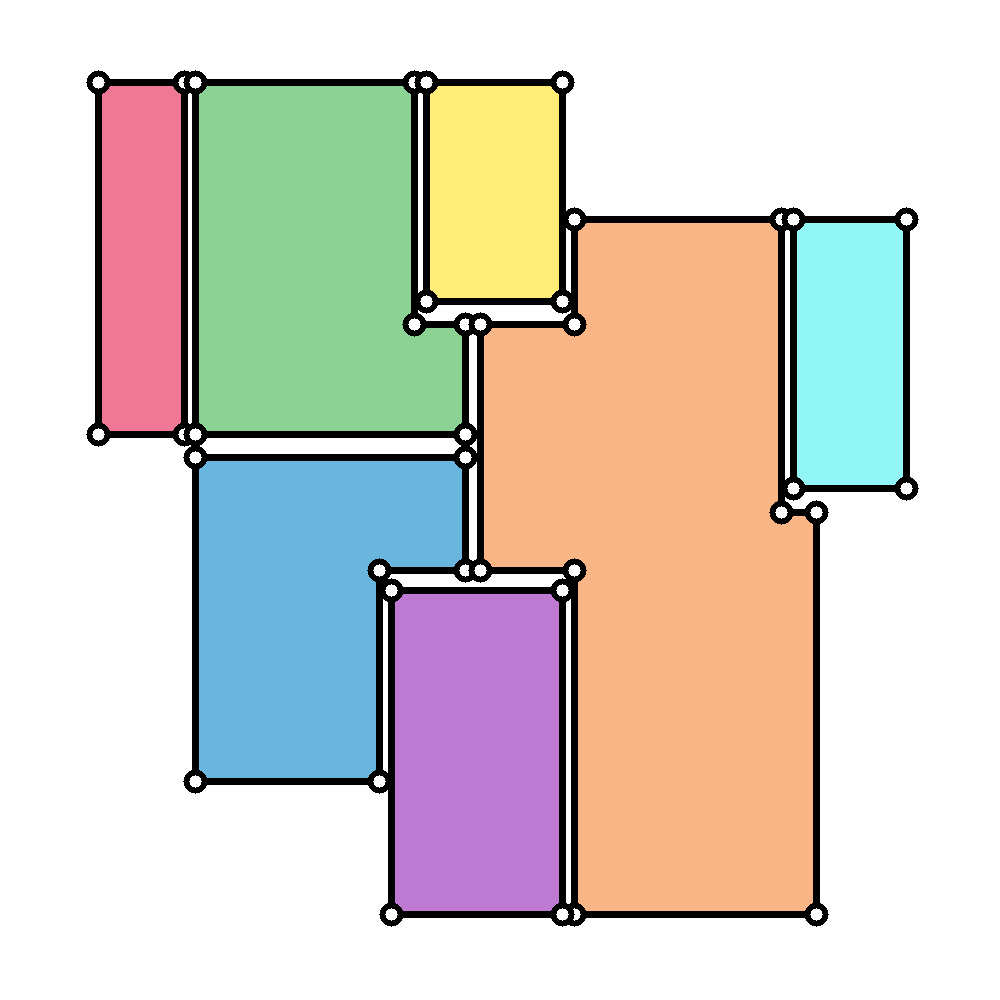}\\

\includegraphics[width=0.15\linewidth]{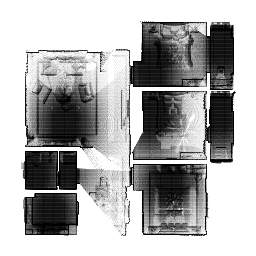} &
\includegraphics[width=0.15\linewidth]{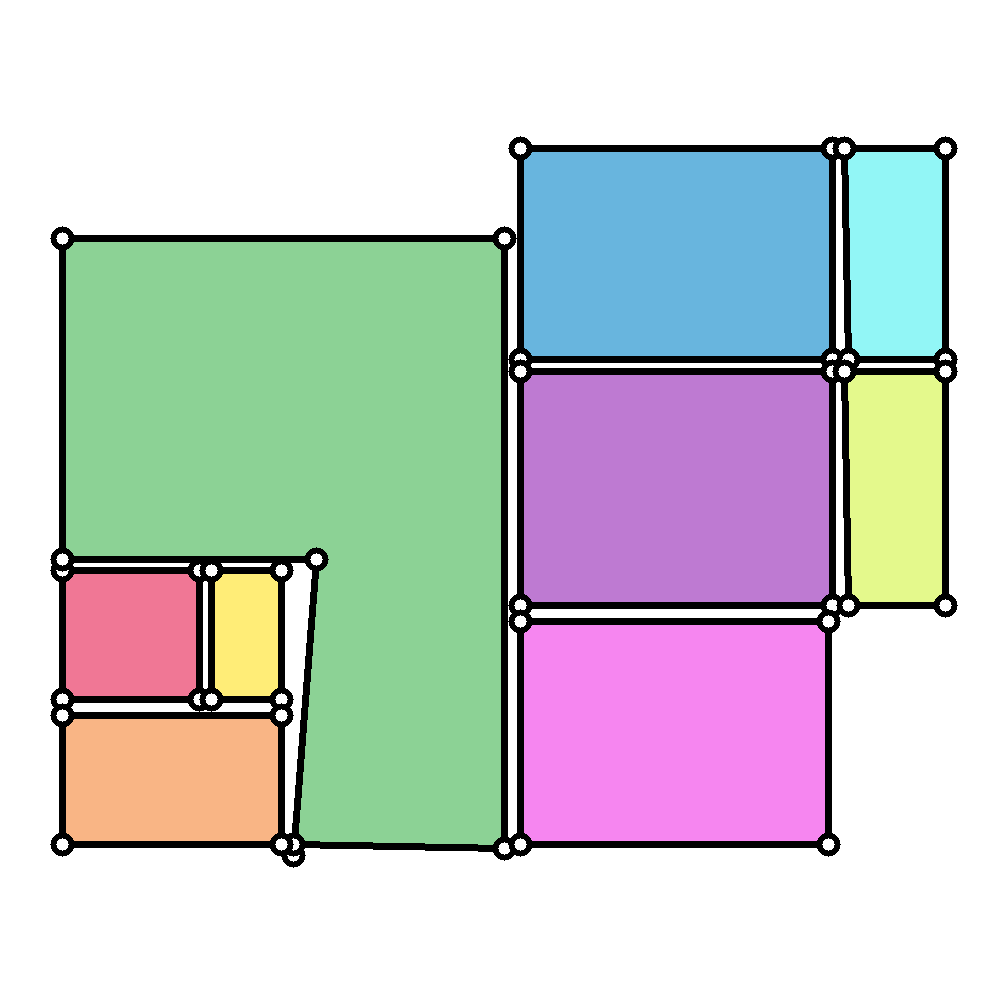} &
\includegraphics[width=0.15\linewidth]{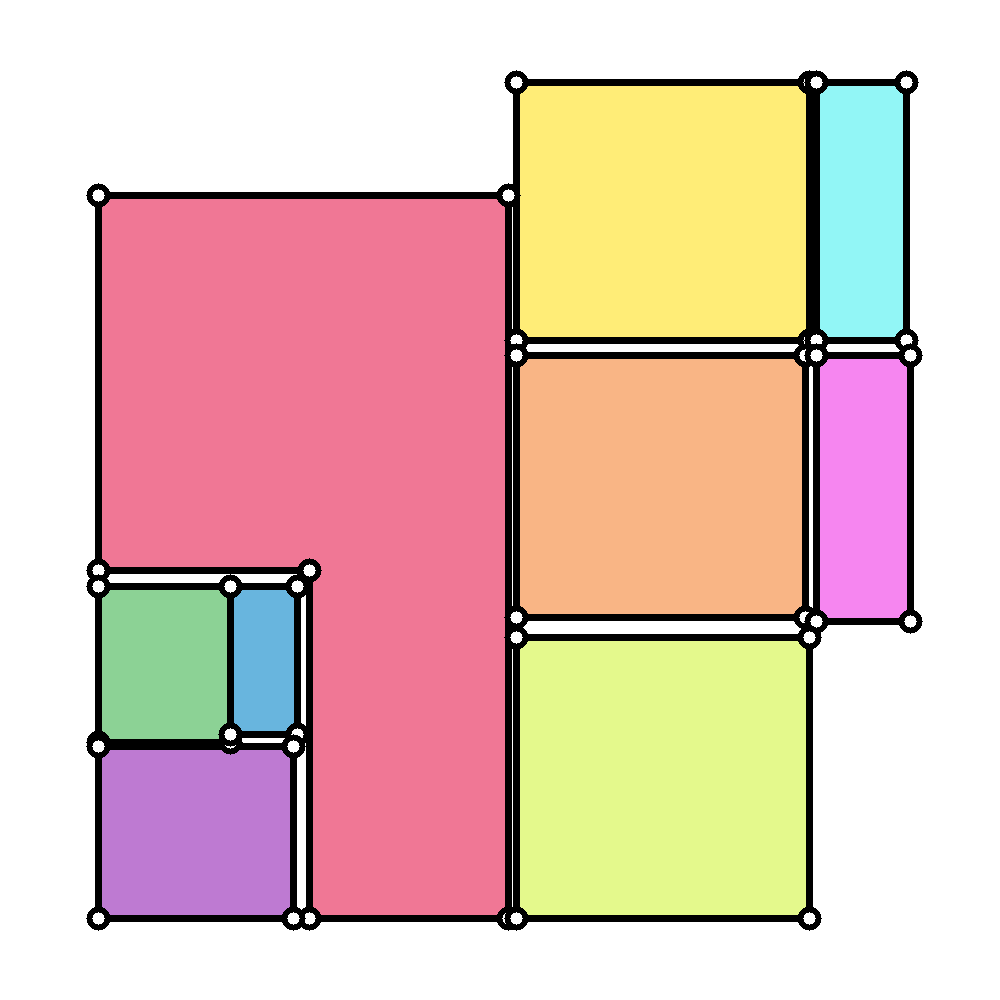} &
\includegraphics[width=0.15\linewidth]{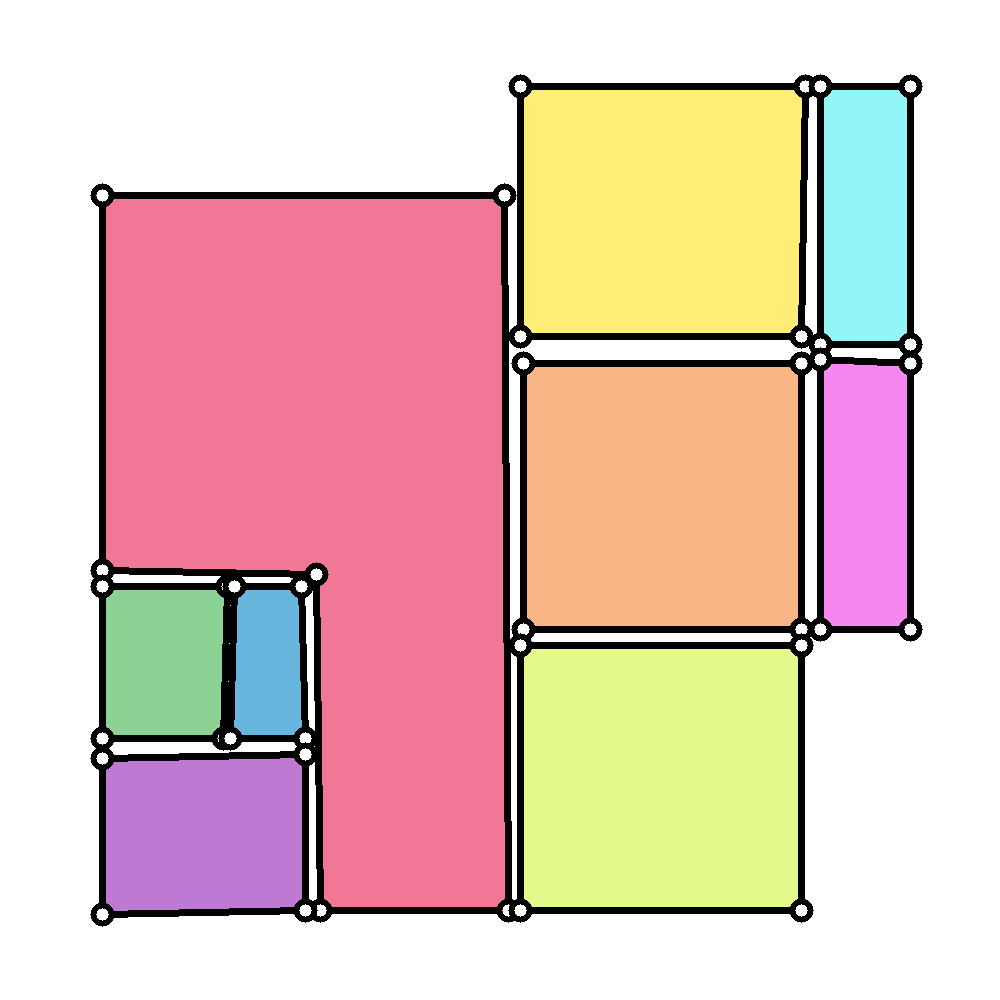} &
\includegraphics[width=0.15\linewidth]{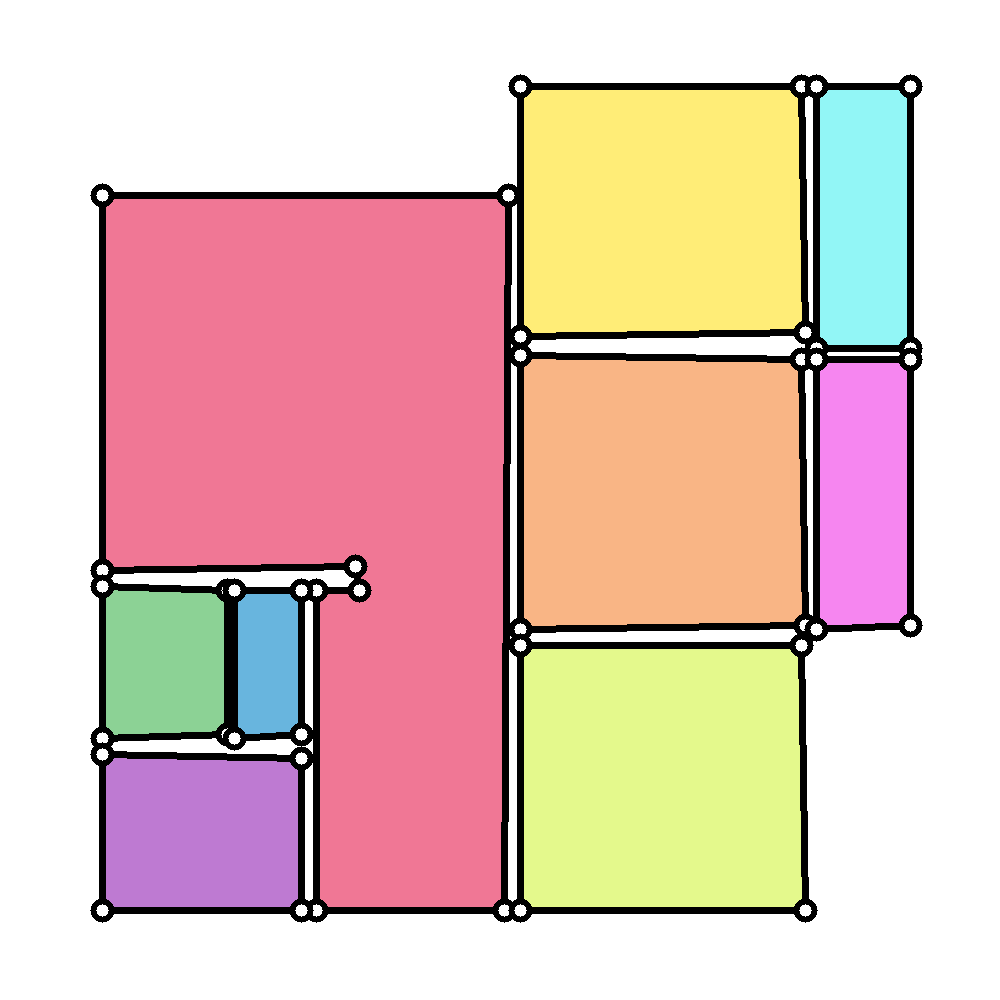} &
\includegraphics[width=0.15\linewidth]{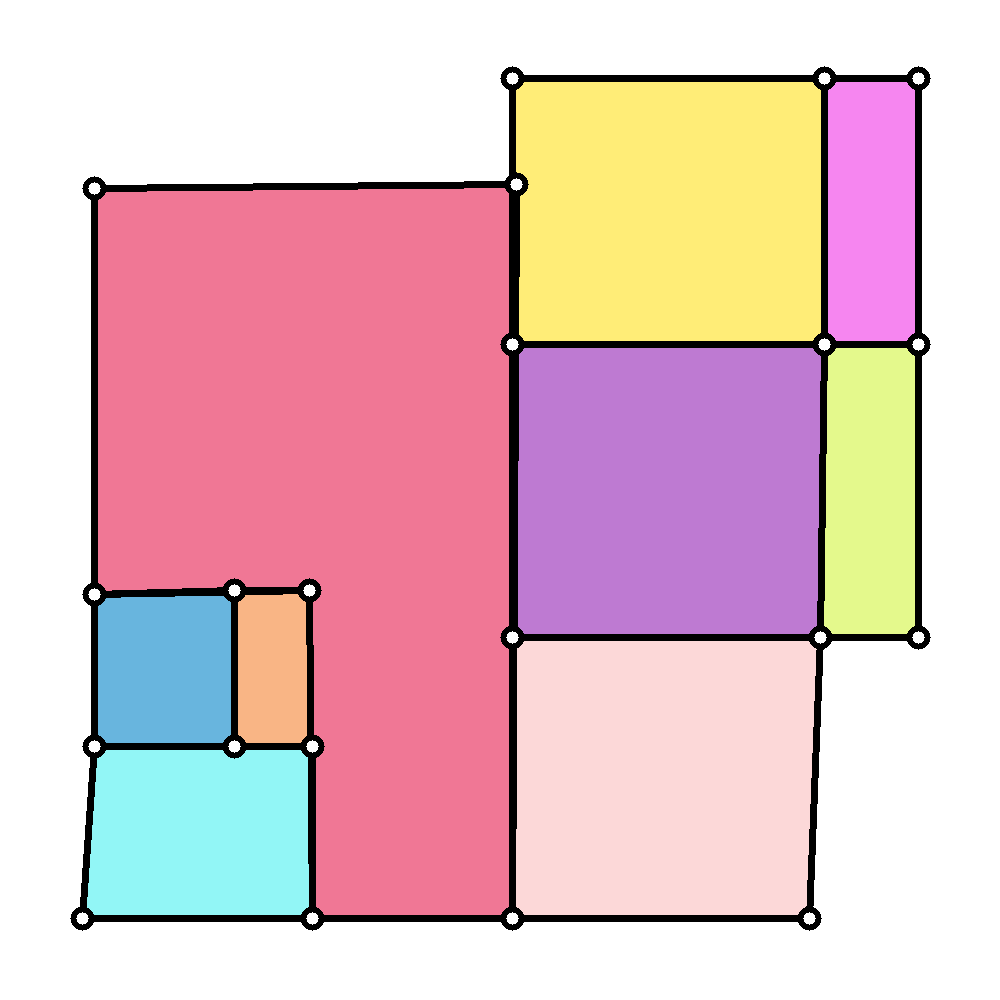} &
\includegraphics[width=0.15\linewidth]{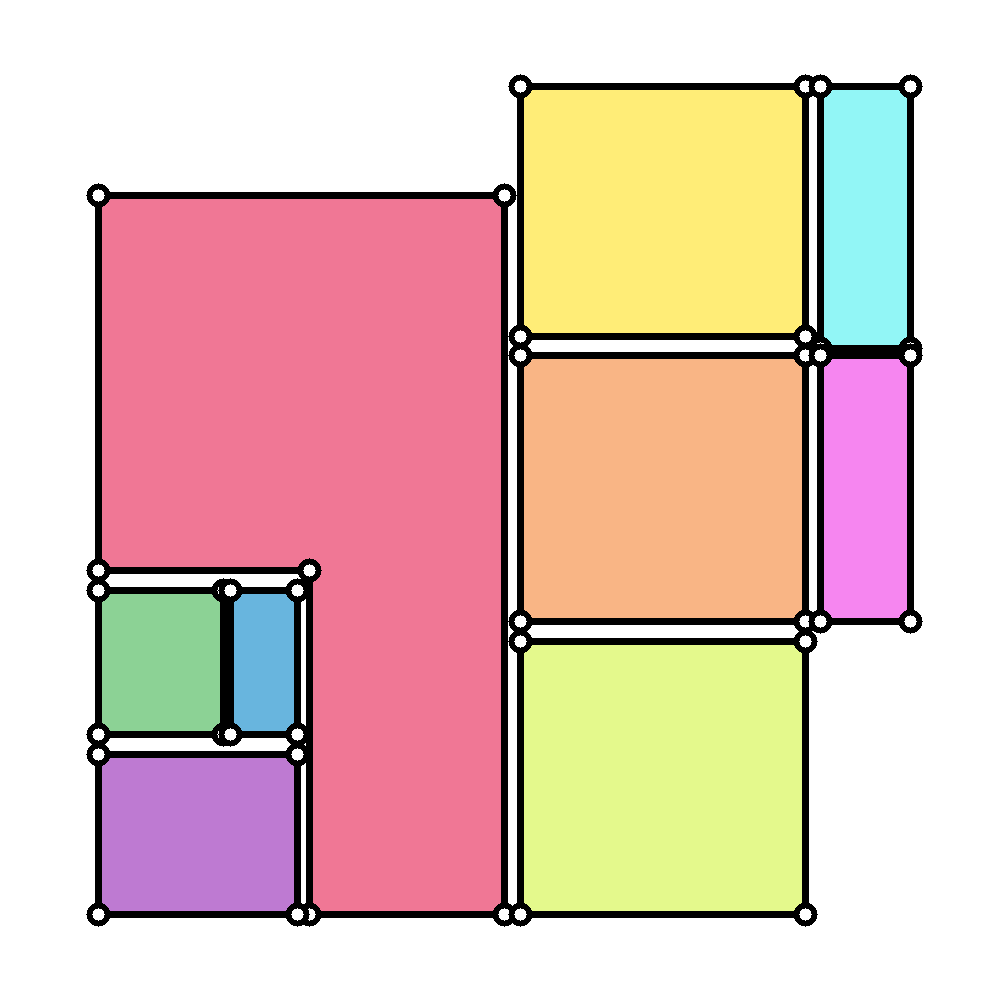}\\

\includegraphics[width=0.15\linewidth]{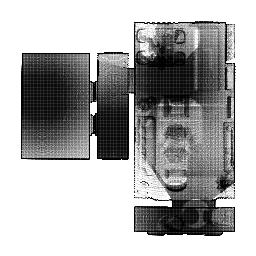} &
\includegraphics[width=0.15\linewidth]{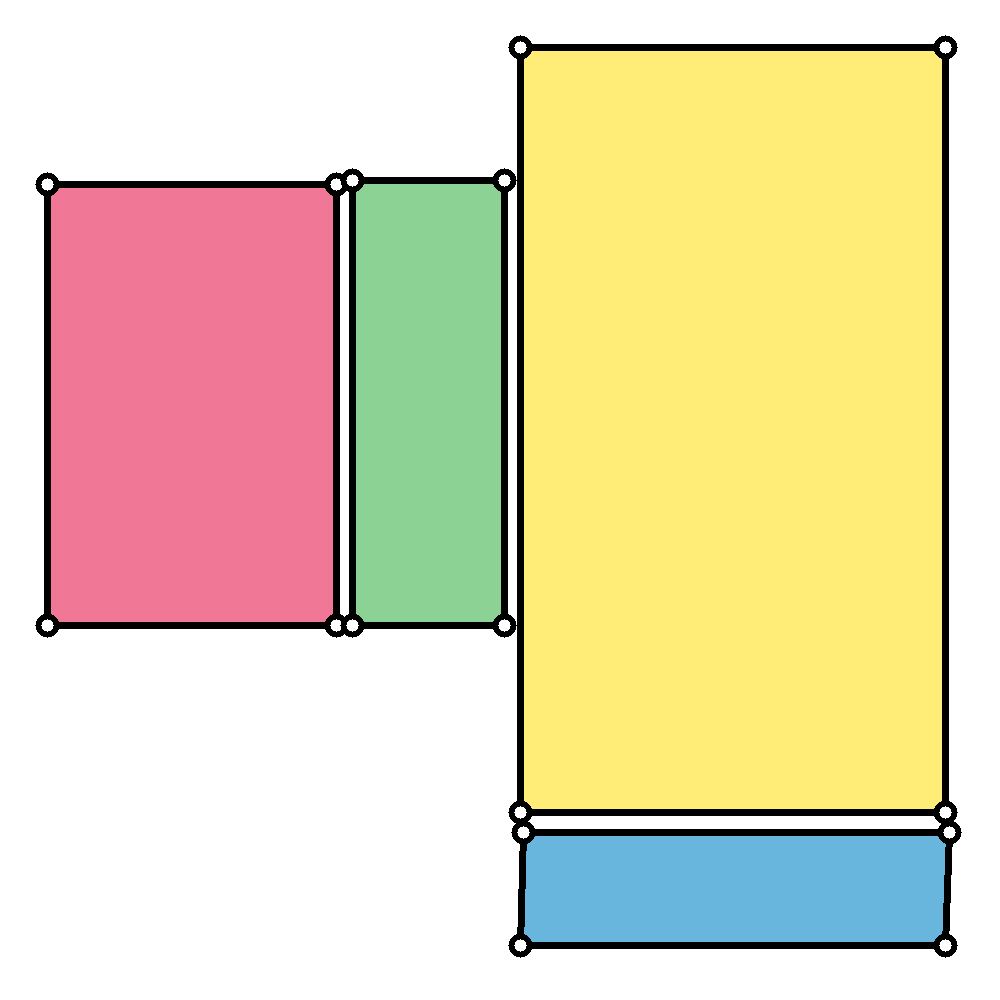} &
\includegraphics[width=0.15\linewidth]{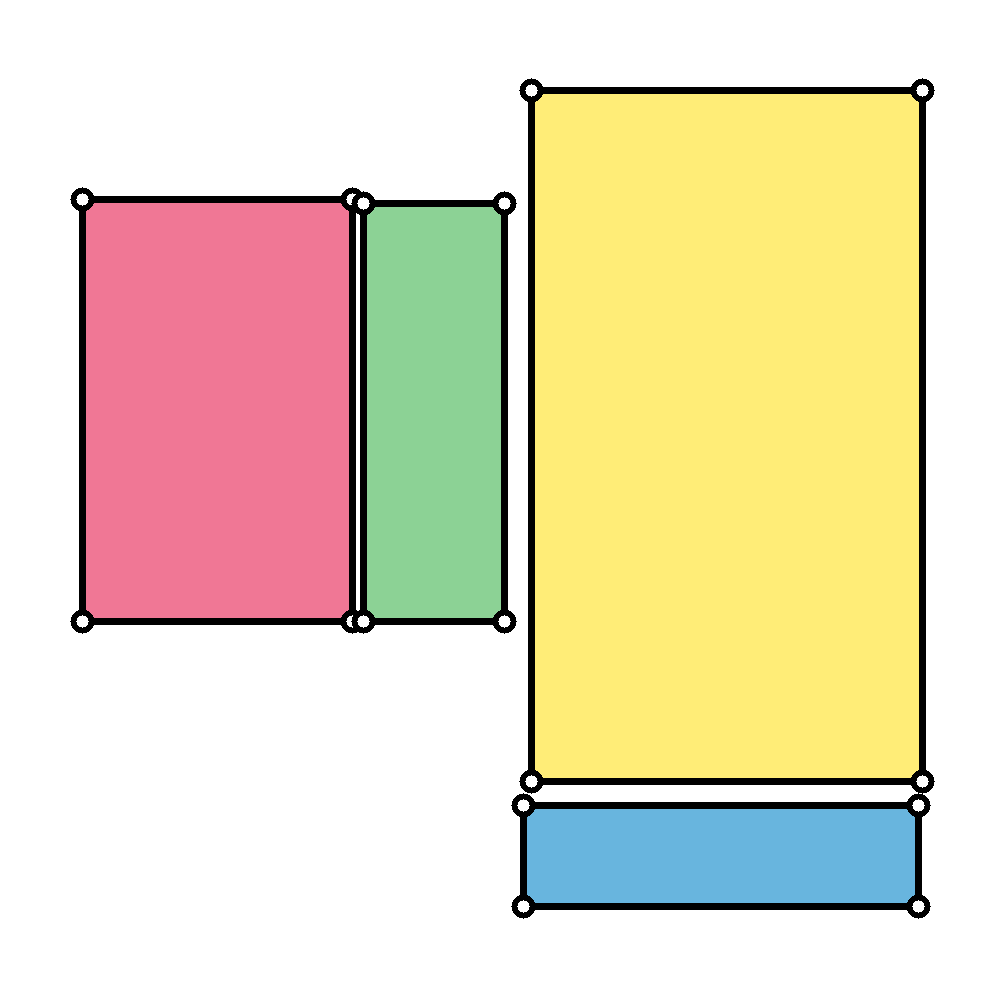} &
\includegraphics[width=0.15\linewidth]{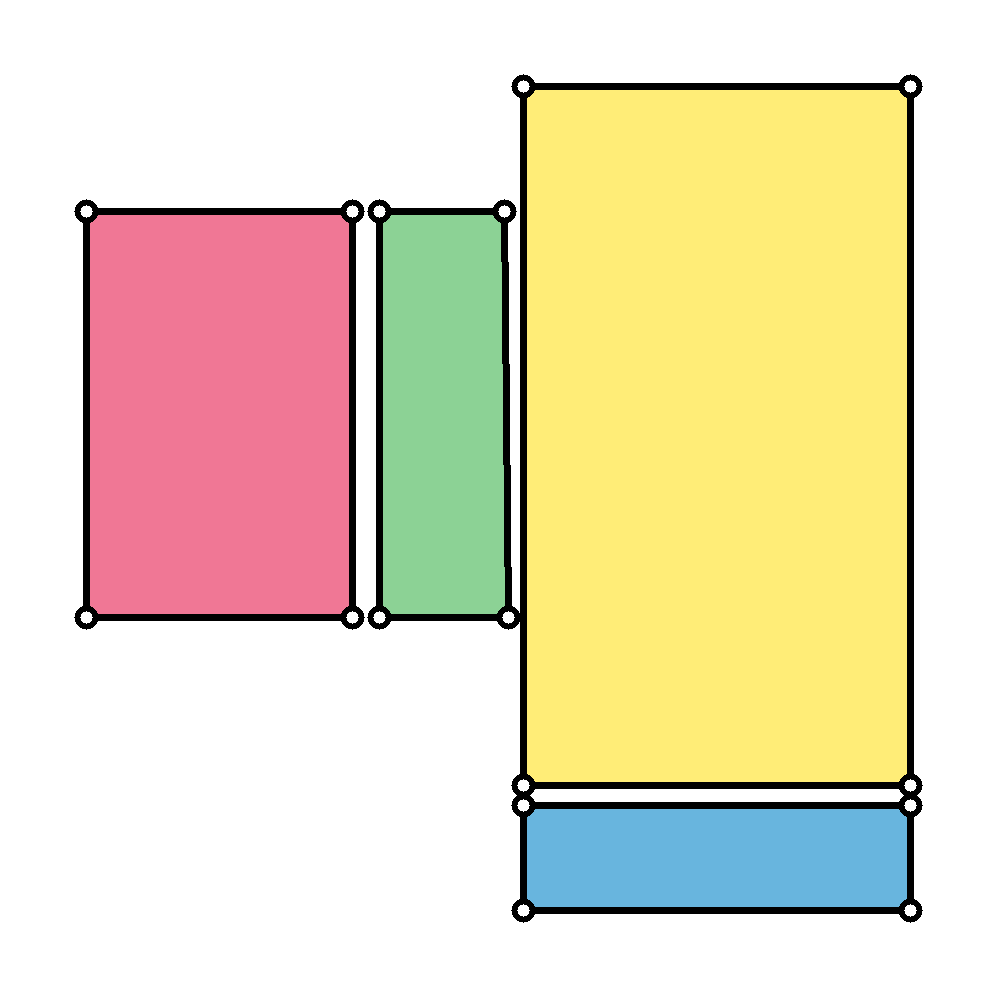} &
\includegraphics[width=0.15\linewidth]{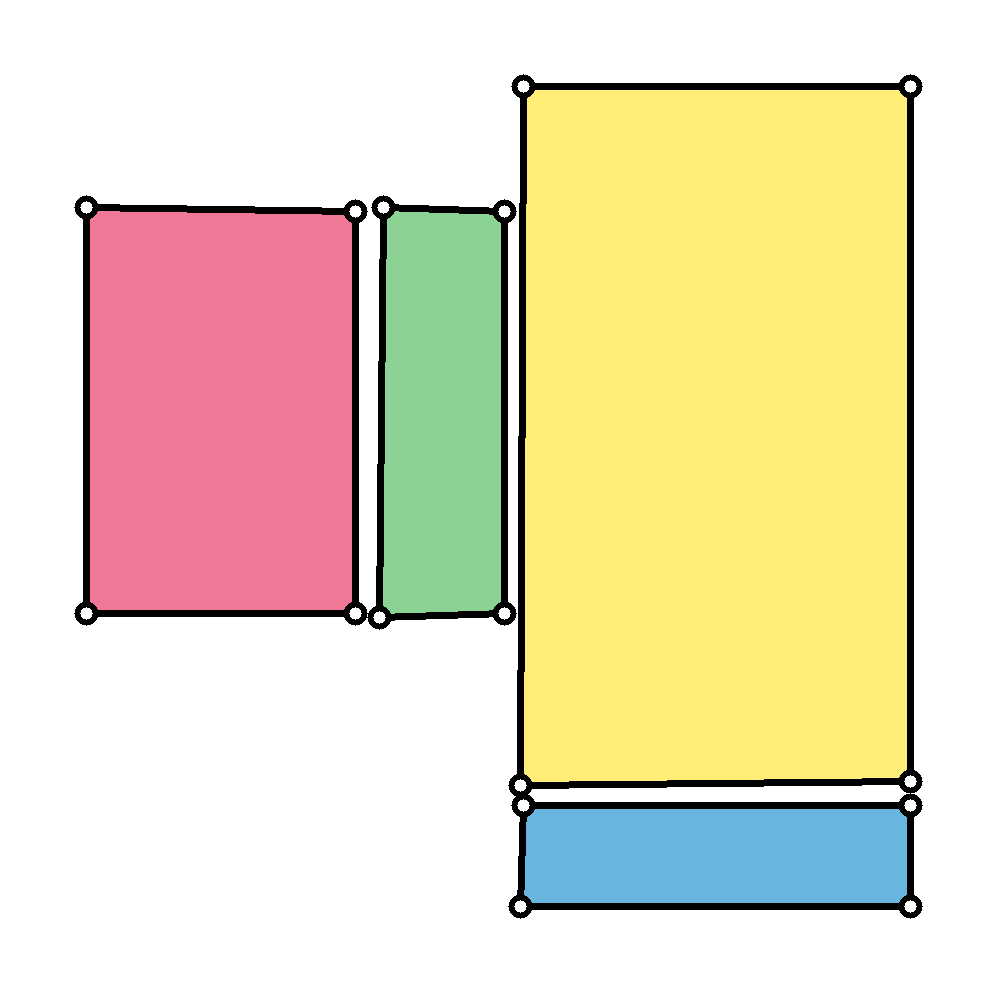} &
\includegraphics[width=0.15\linewidth]{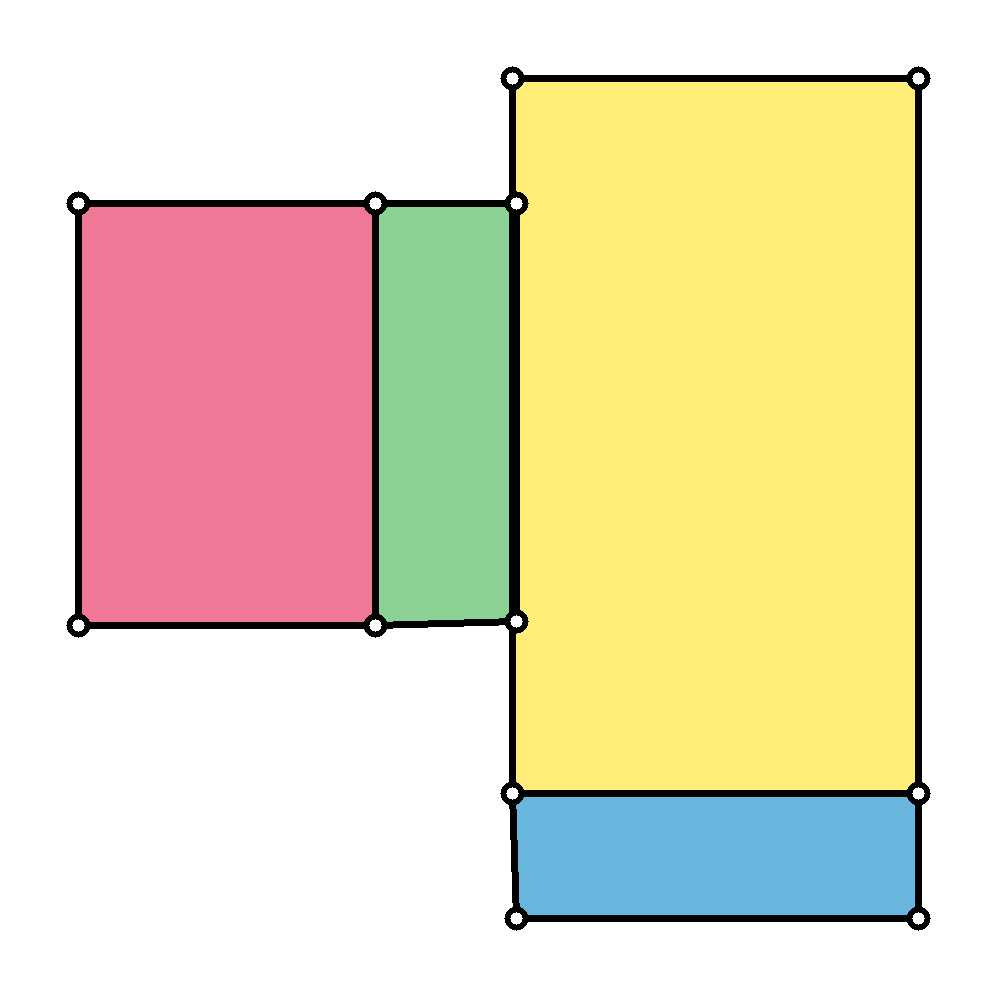} &
\includegraphics[width=0.15\linewidth]{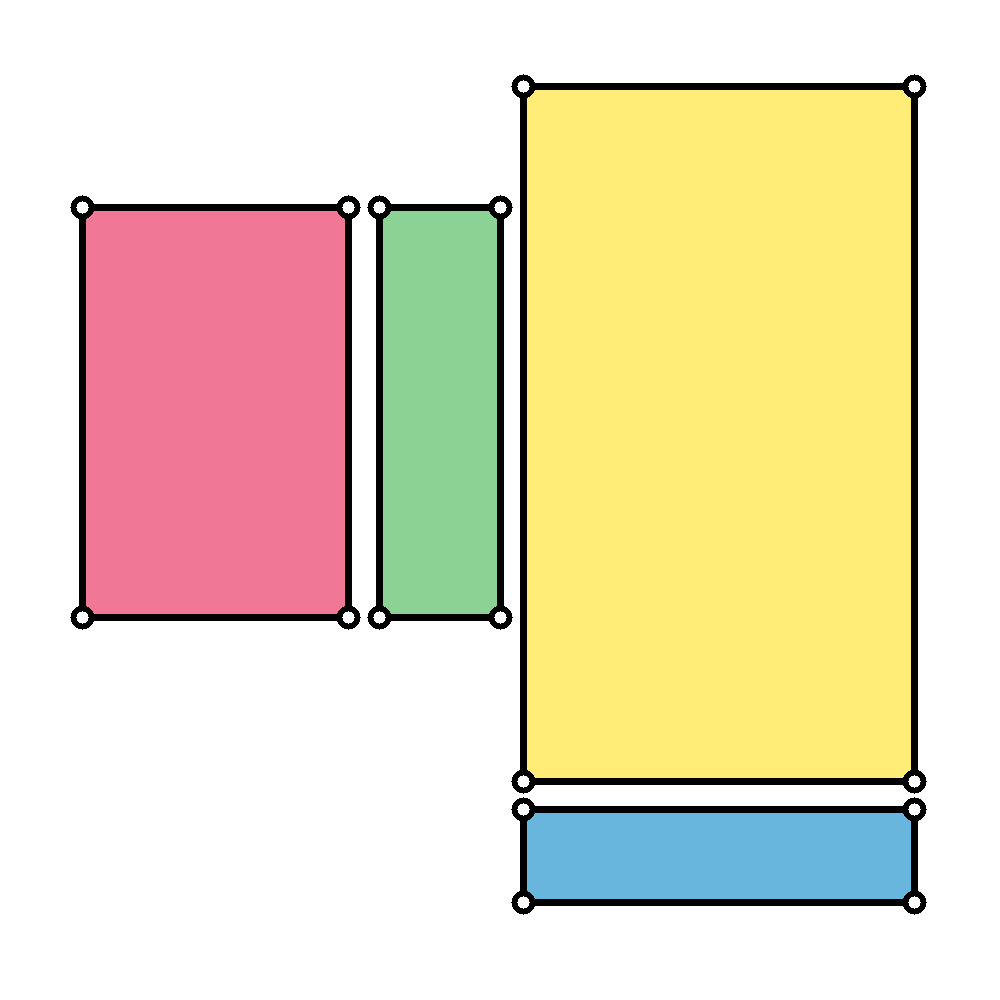}\\

Density Map &
RoomFormer \cite{yue2023roomformer} &
FRI-Net \cite{Xu2024FRINetFR} &
PolyRoom \cite{polyroom_eccv24} &
CAGE \cite{liu2026cage} &
Pix2Plan (ours) &
Ground Truth\\
\end{tabular}}
\caption{
\textbf{Qualitative Comparisons on the Structured3D test set \cite{Structured3D}.} Room colors are assigned randomly and do not indicate any class labels. Existing methods tend to predict indoor floorplans with gaps between walls along with errors such as incorrect walls and missing room polygons. FRI-Net struggles with diagonal walls due the assumption that axis-aligned walls dominating floorplan datasets. Pix2Plan is able to predict accurate indoor floorplans in a tight layout without gaps between walls. 
}
\label{fig:supp_s3d_qual_examples_2}
\end{figure*}

\begin{figure*}[ht]
\centering
\resizebox{0.8\linewidth}{!}
{
\begin{tabular}{ccccccc}

\includegraphics[width=0.15\linewidth]{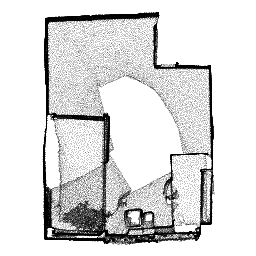} &
\includegraphics[width=0.15\linewidth]{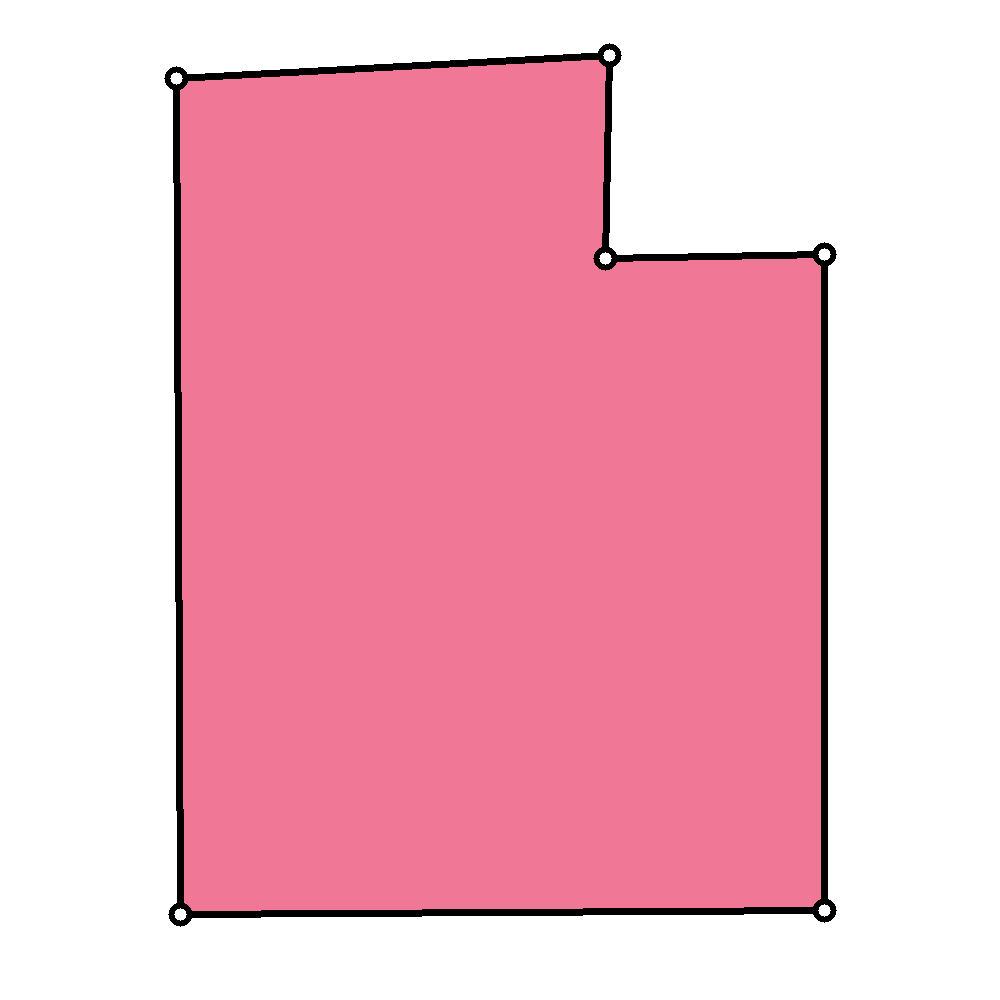} &
\includegraphics[width=0.15\linewidth]{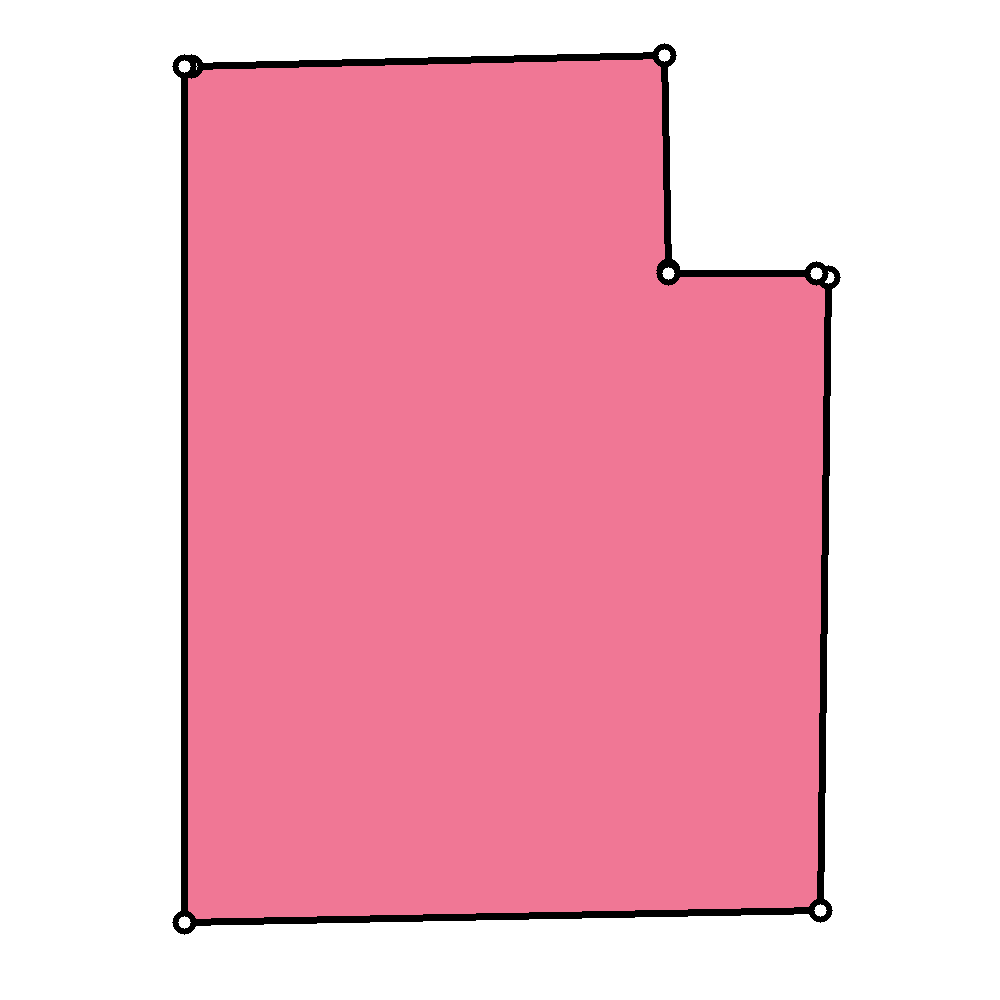} &
\includegraphics[width=0.15\linewidth]{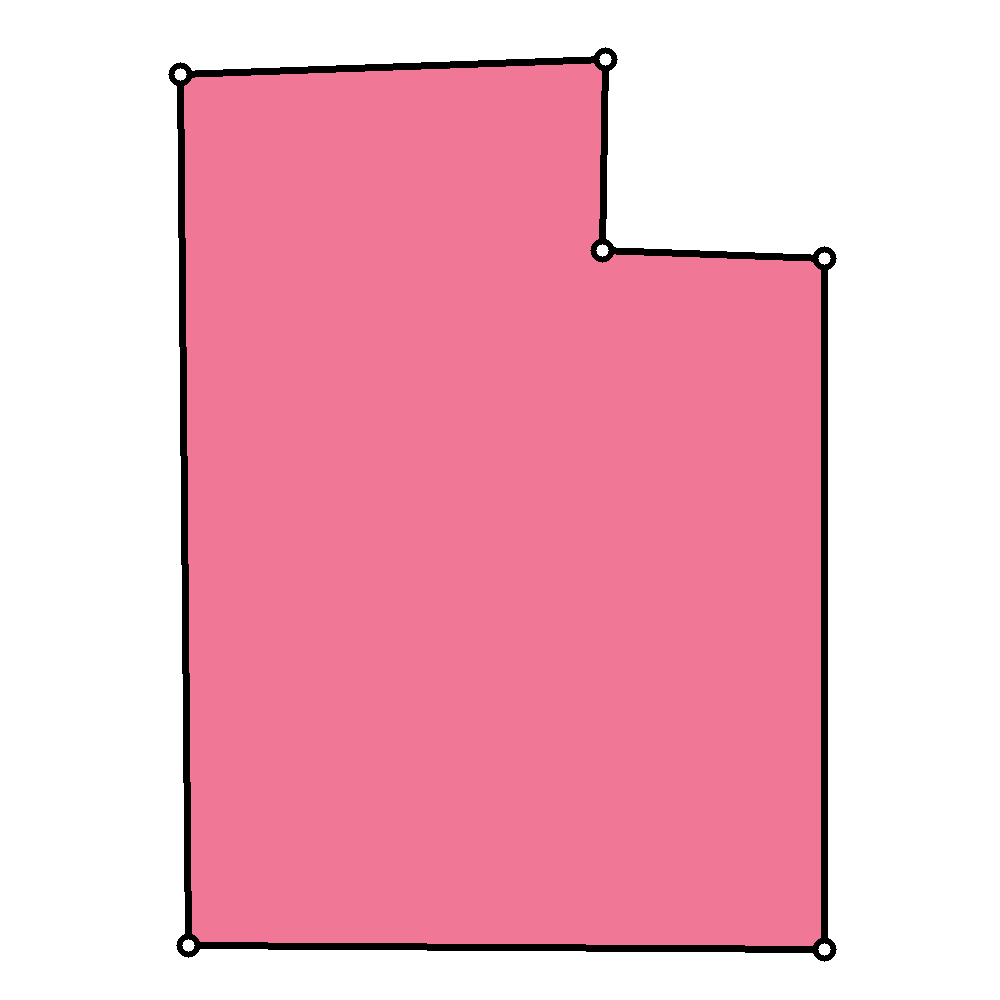} &
\includegraphics[width=0.15\linewidth]{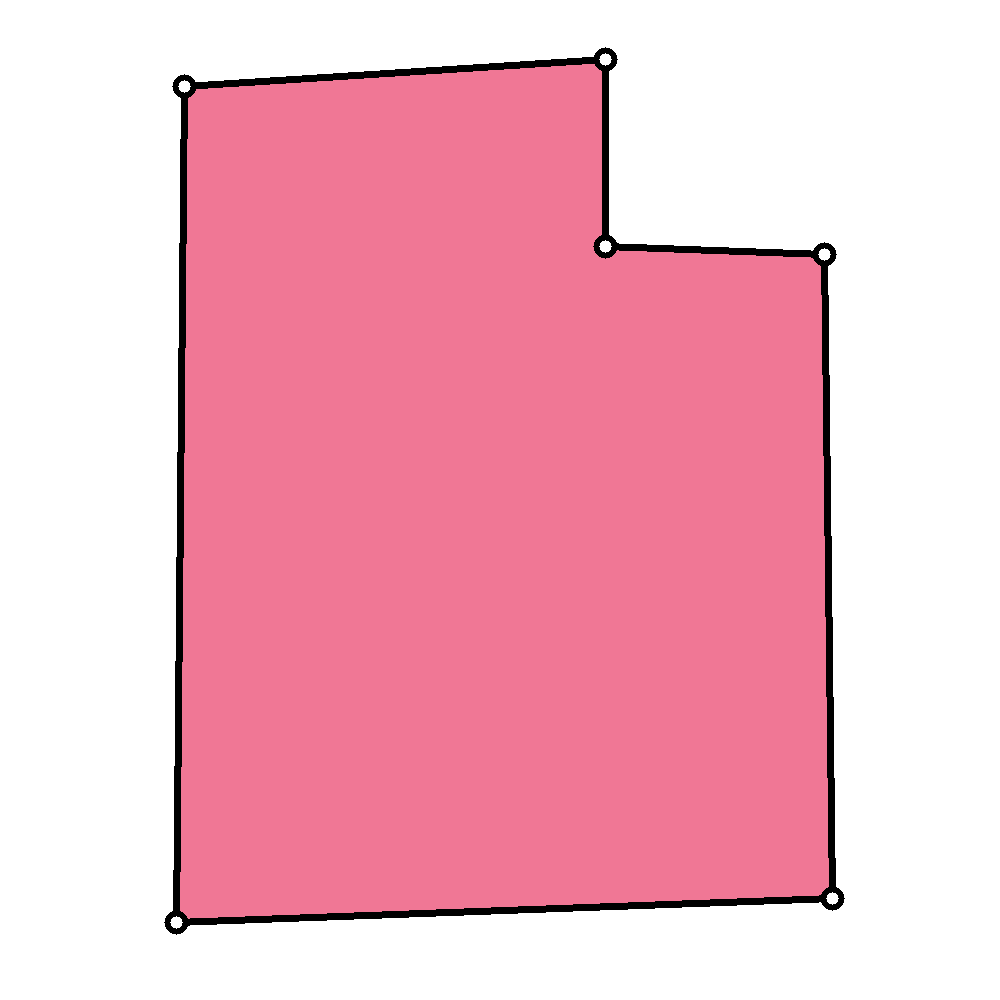} &
\includegraphics[width=0.15\linewidth]{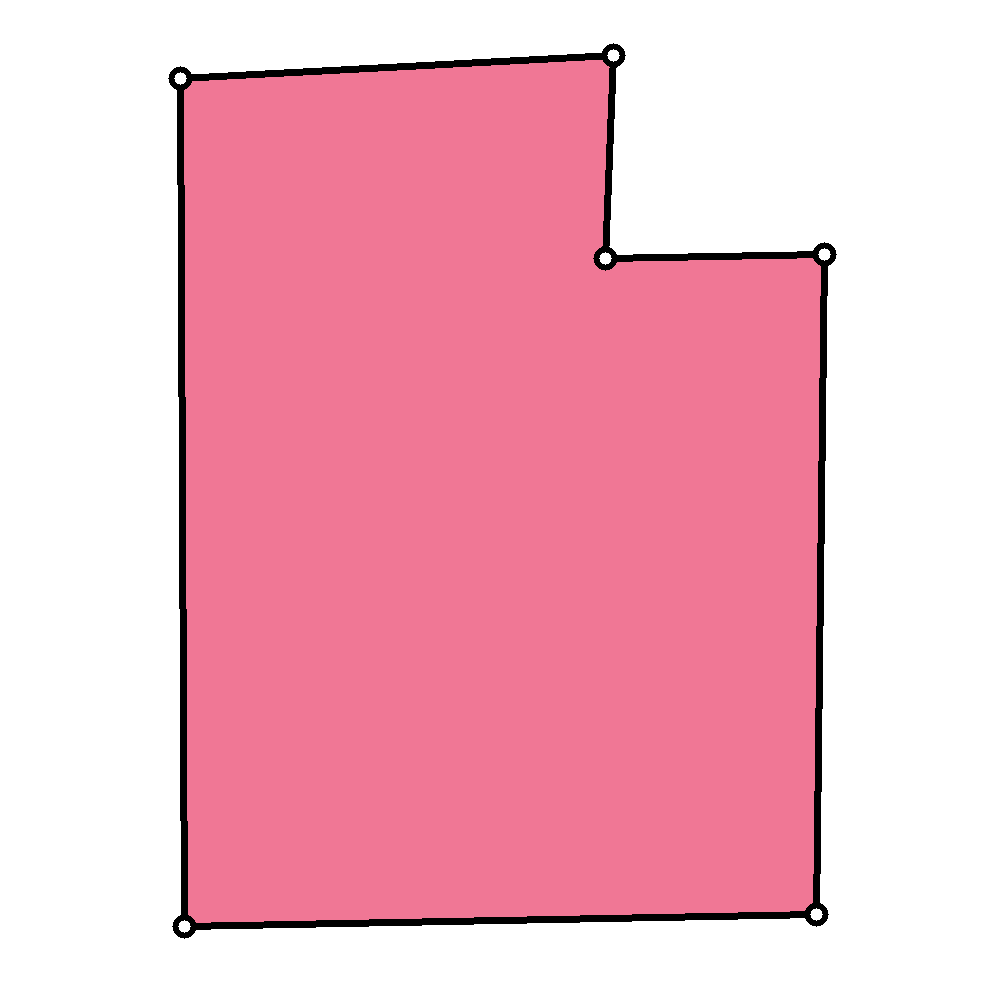} &
\includegraphics[width=0.15\linewidth]{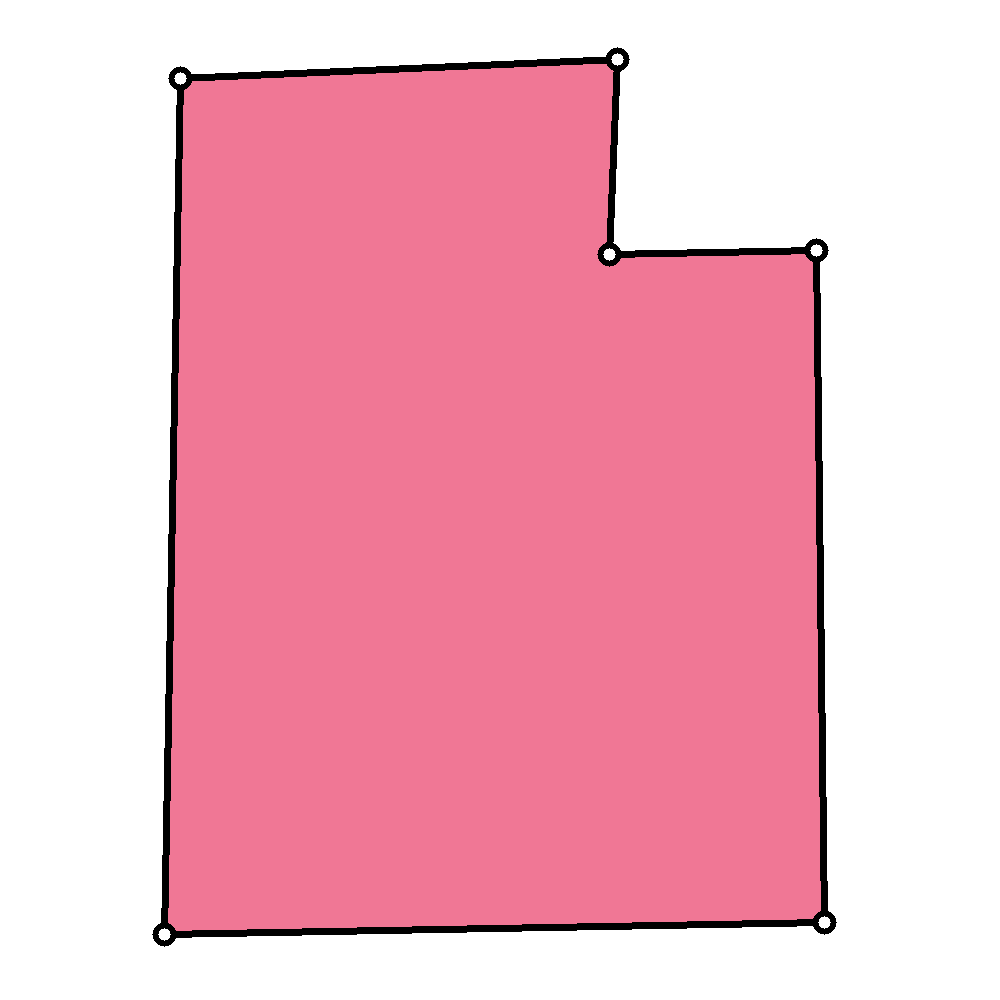} \\

\includegraphics[width=0.15\linewidth]{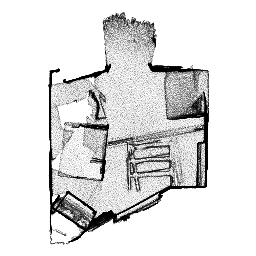} &
\includegraphics[width=0.15\linewidth]{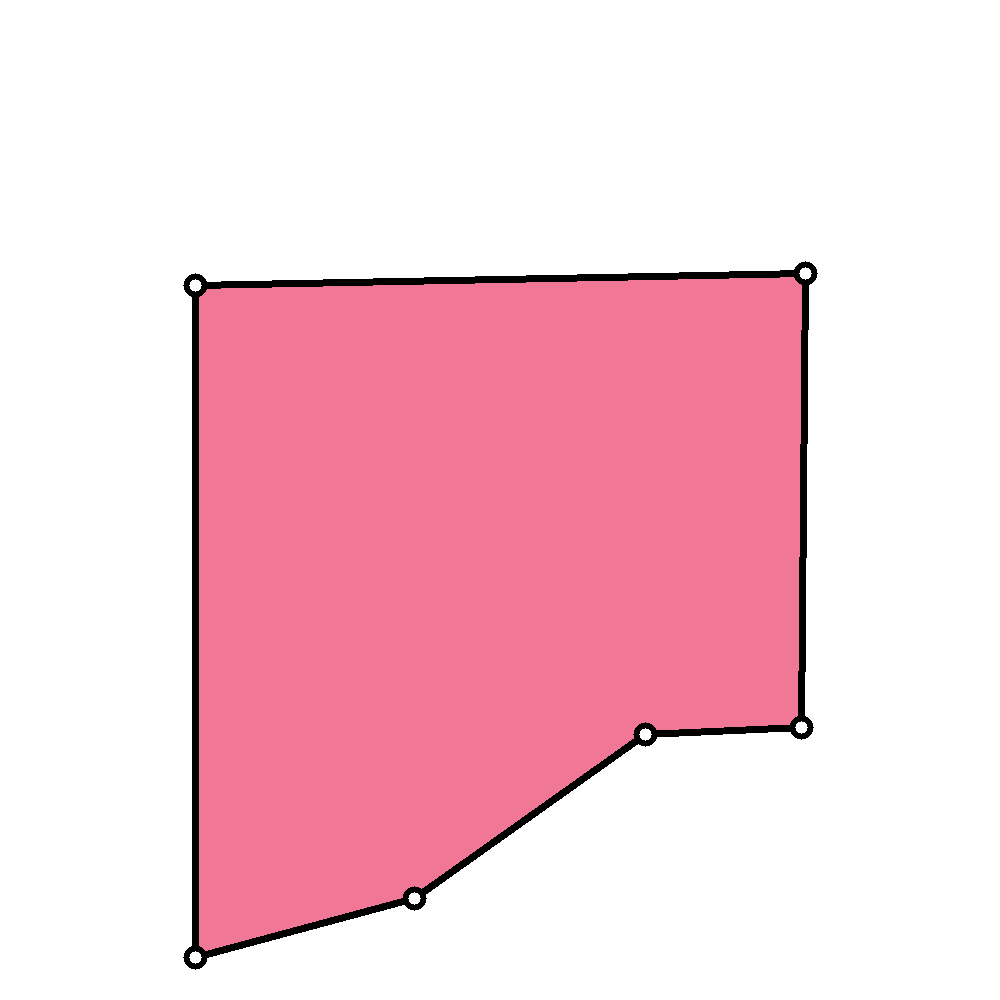} &
\includegraphics[width=0.15\linewidth]{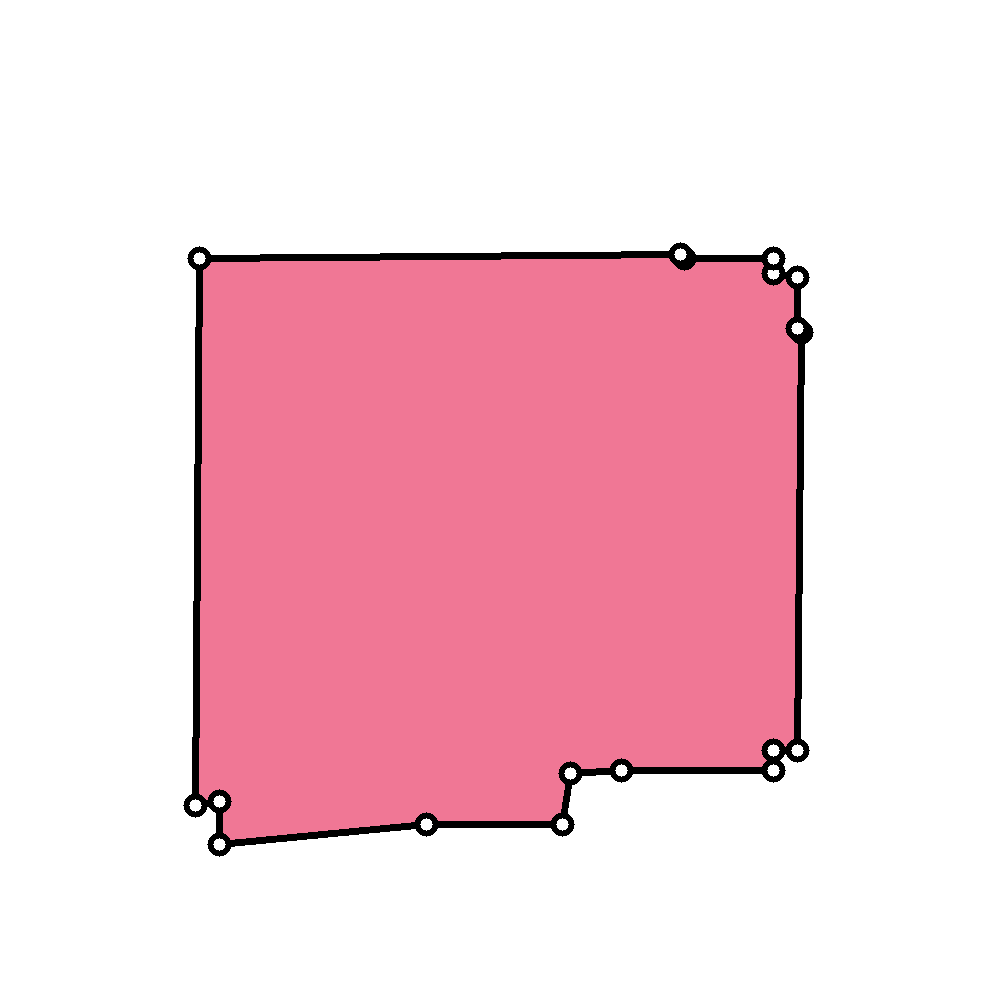} &
\includegraphics[width=0.15\linewidth]{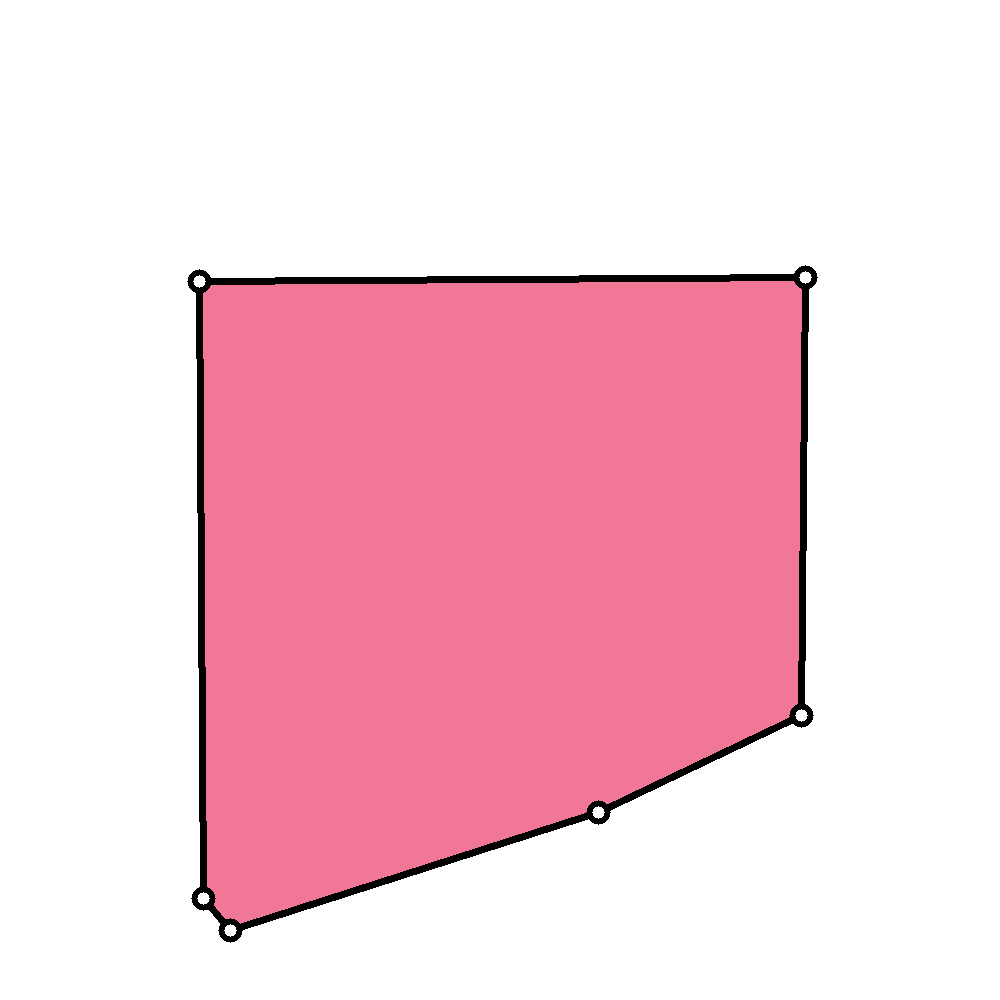} &
\includegraphics[width=0.15\linewidth]{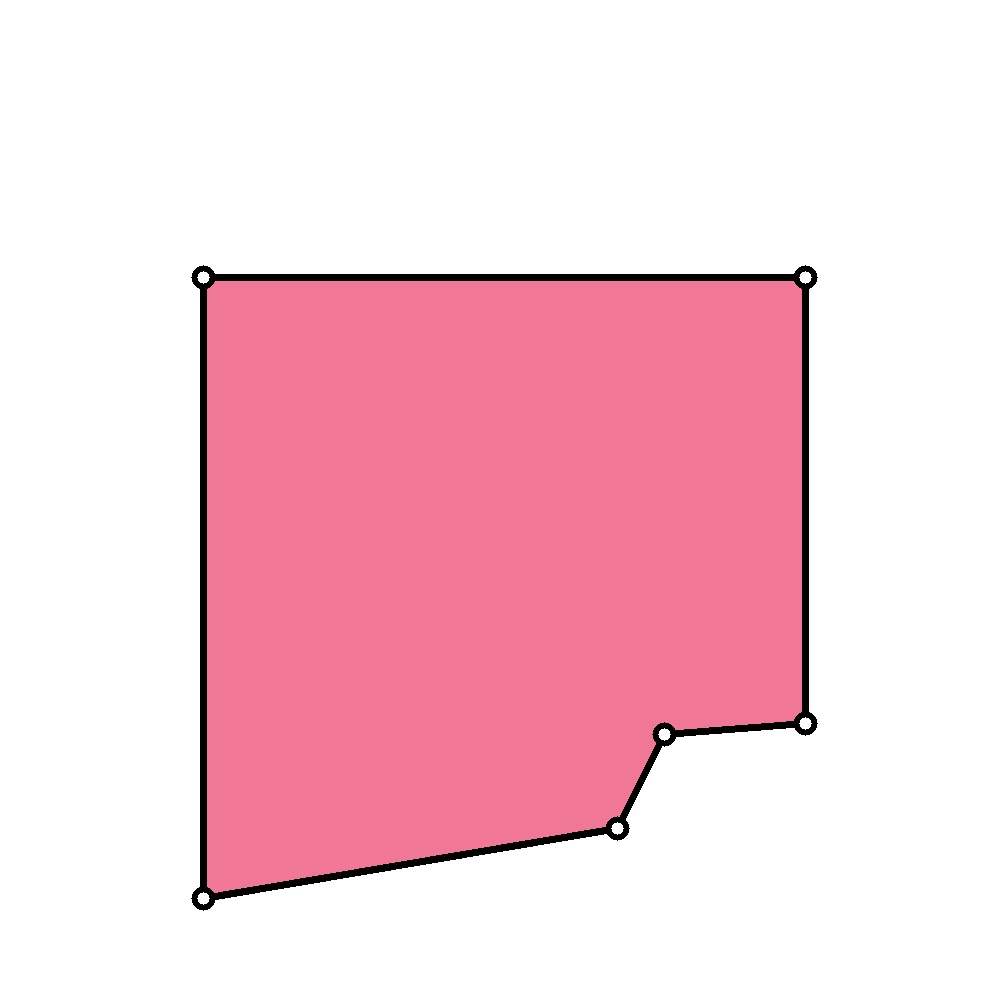} &
\includegraphics[width=0.15\linewidth]{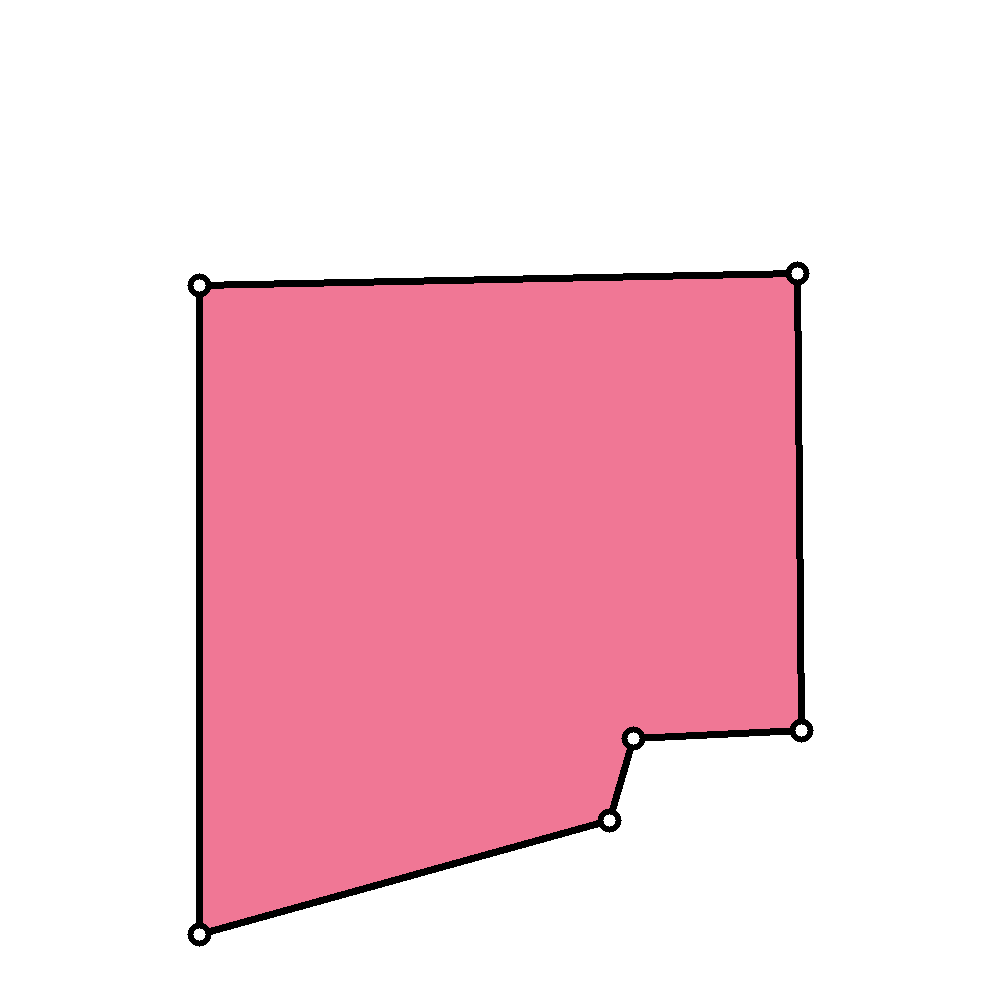} &
\includegraphics[width=0.15\linewidth]{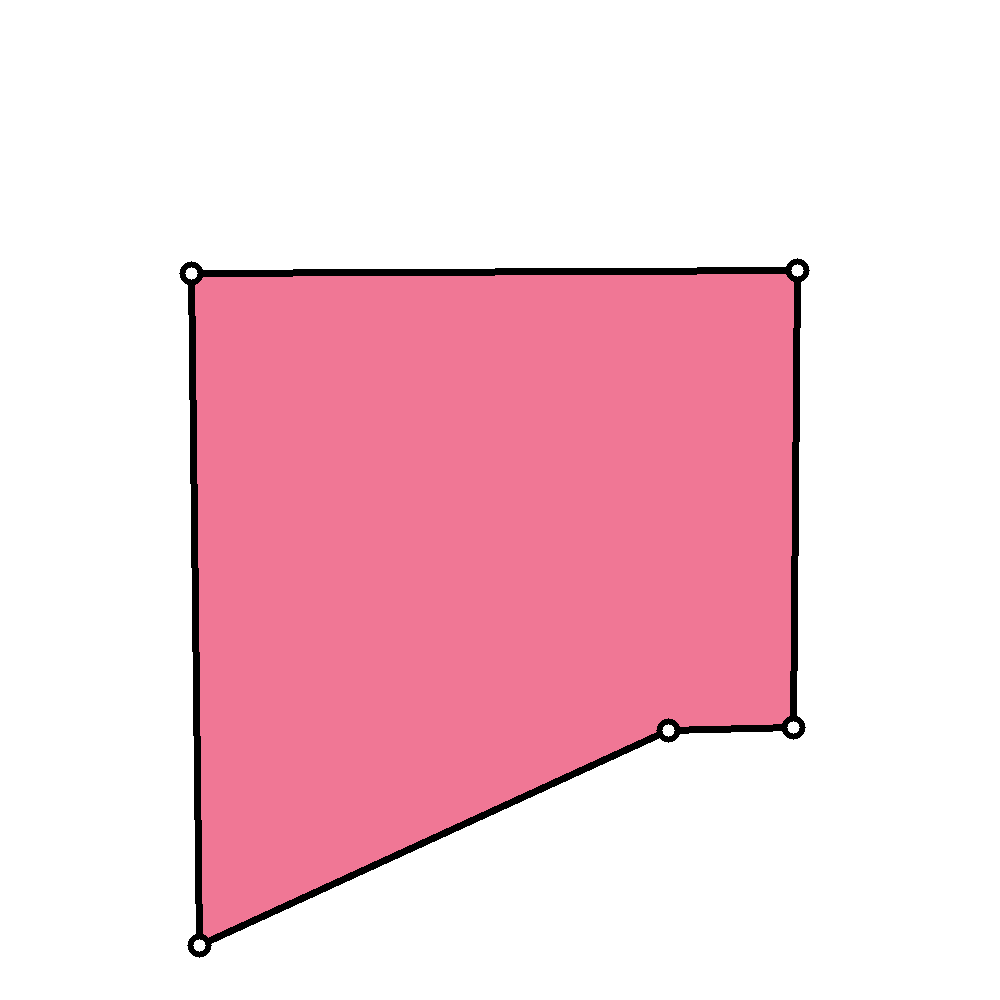} \\

\includegraphics[width=0.15\linewidth]{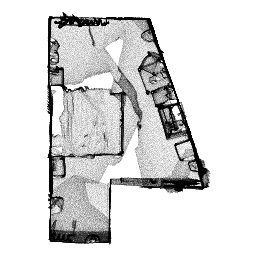} &
\includegraphics[width=0.15\linewidth]{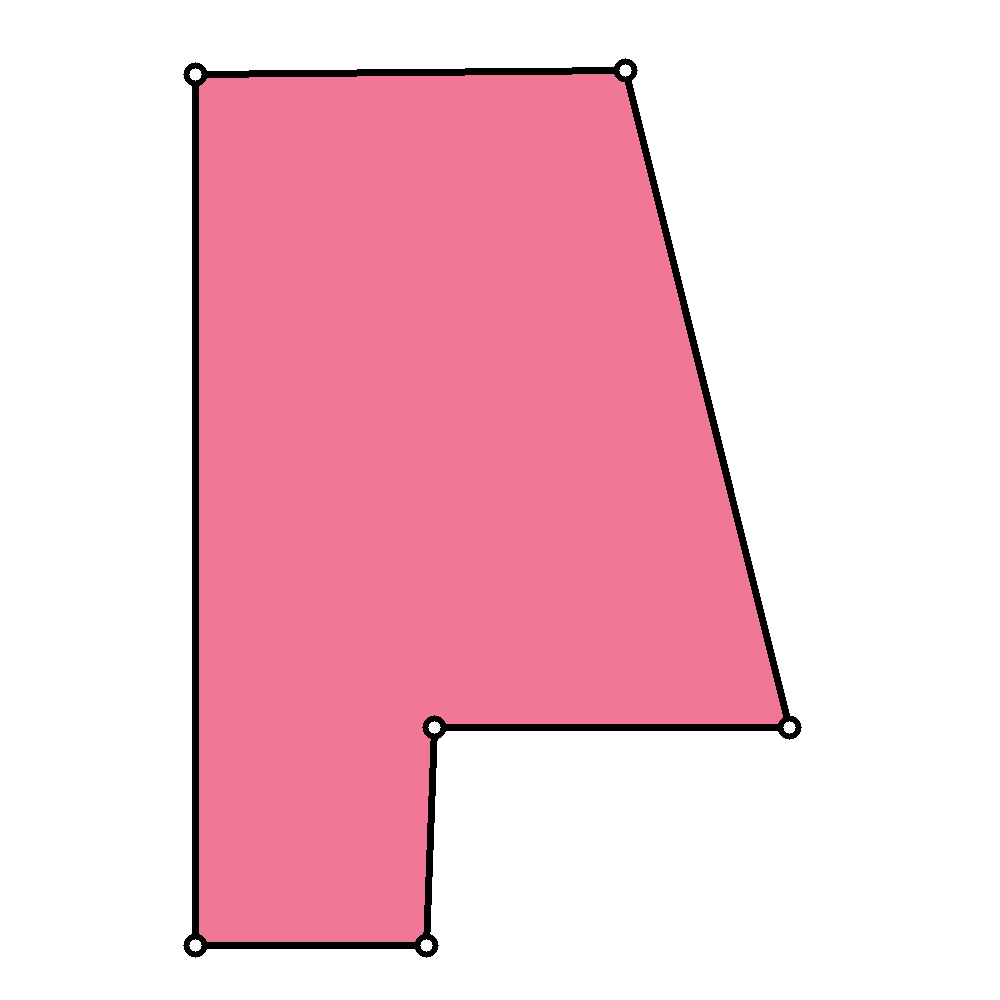} &
\includegraphics[width=0.15\linewidth]{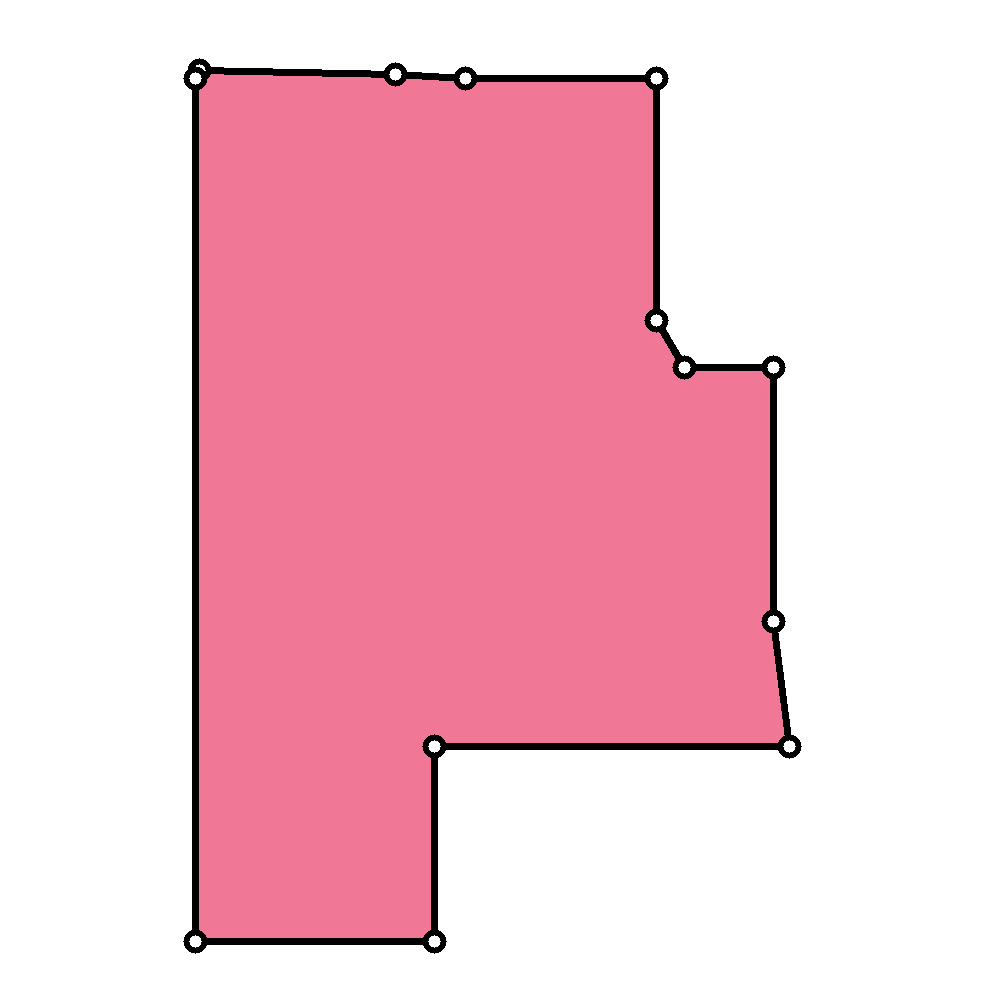} &
\includegraphics[width=0.15\linewidth]{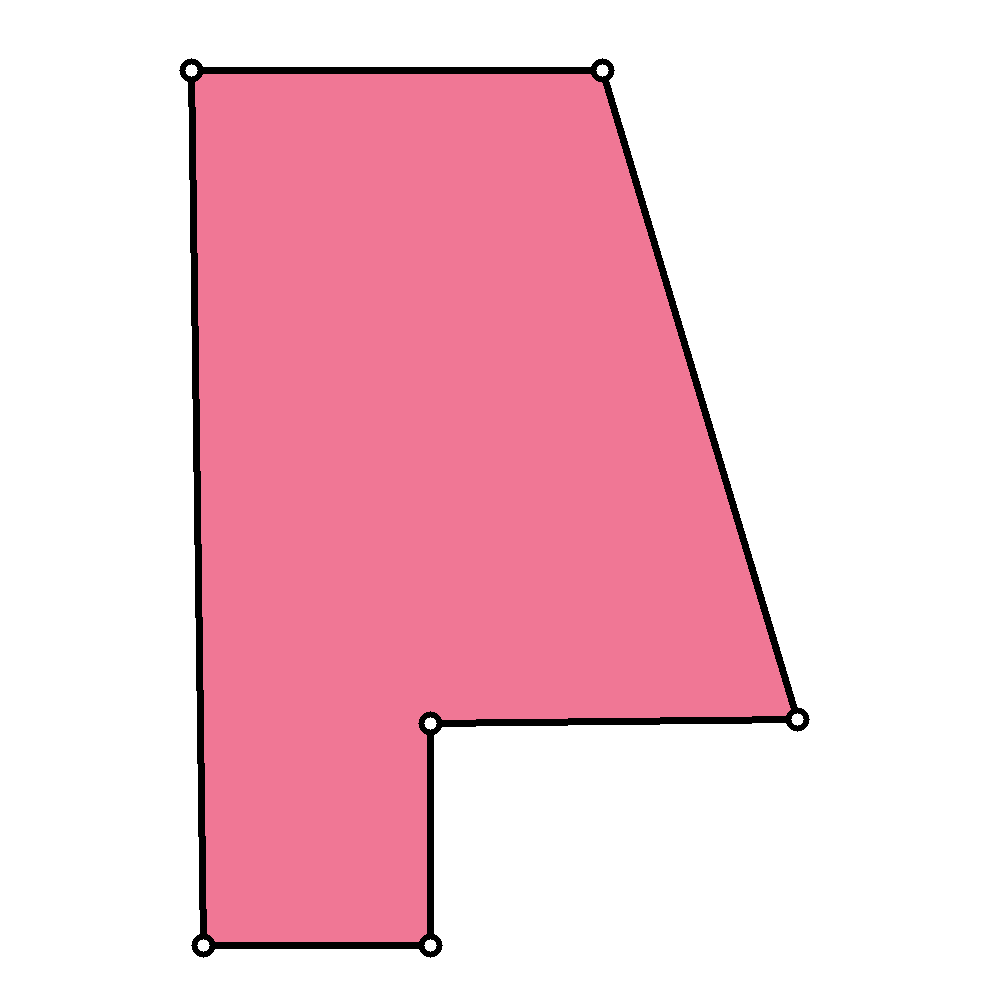} &
\includegraphics[width=0.15\linewidth]{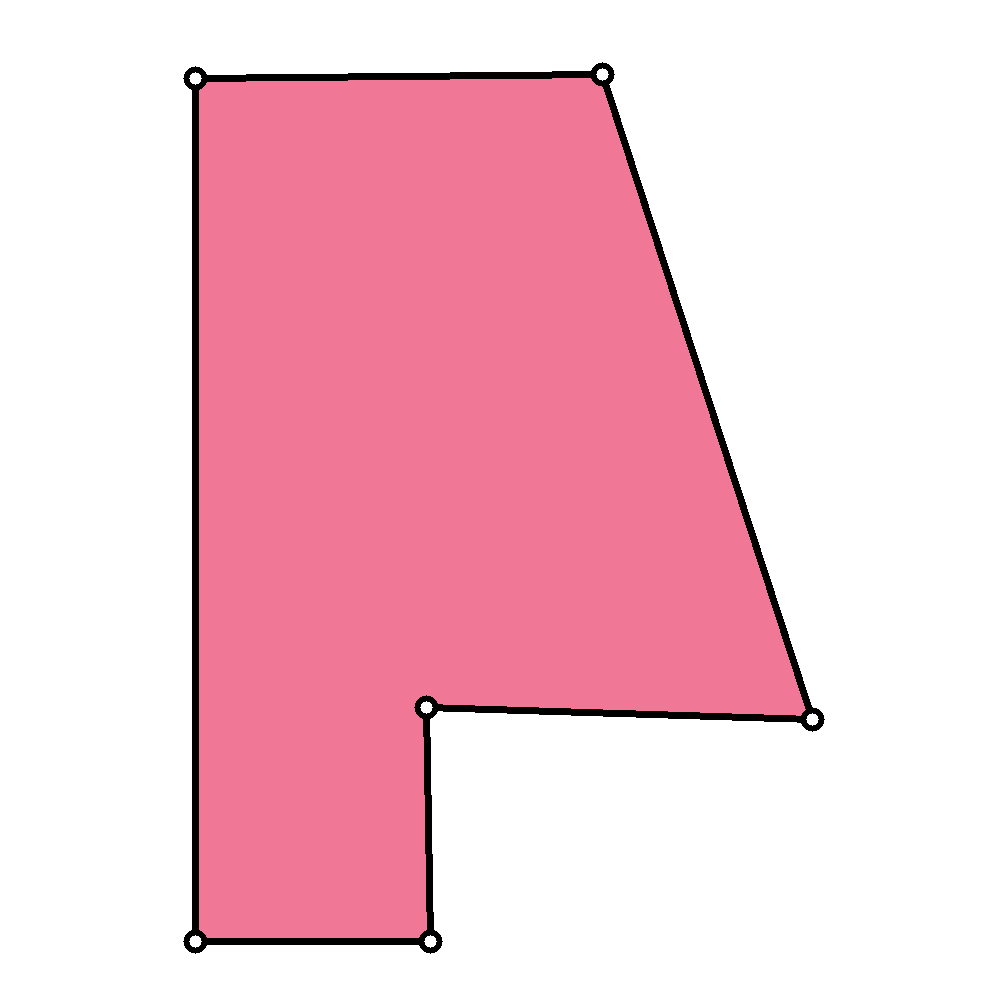} &
\includegraphics[width=0.15\linewidth]{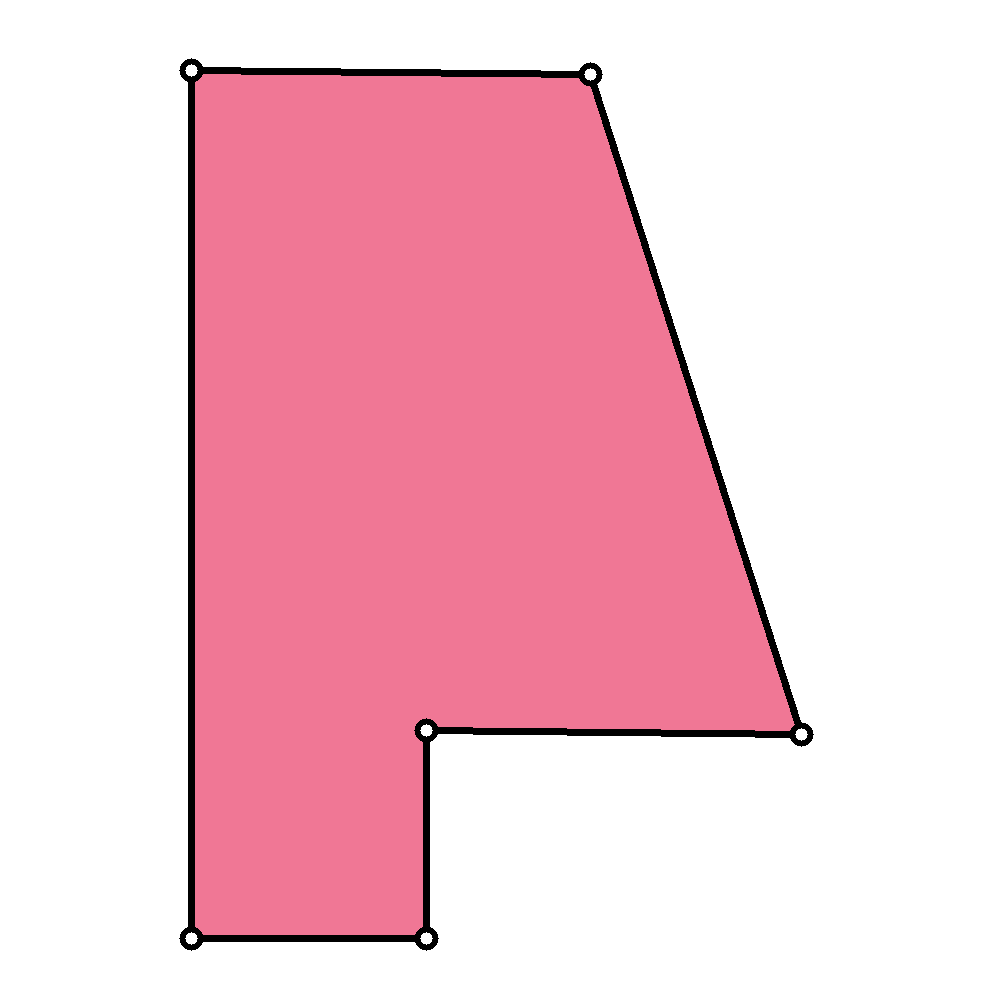} &
\includegraphics[width=0.15\linewidth]{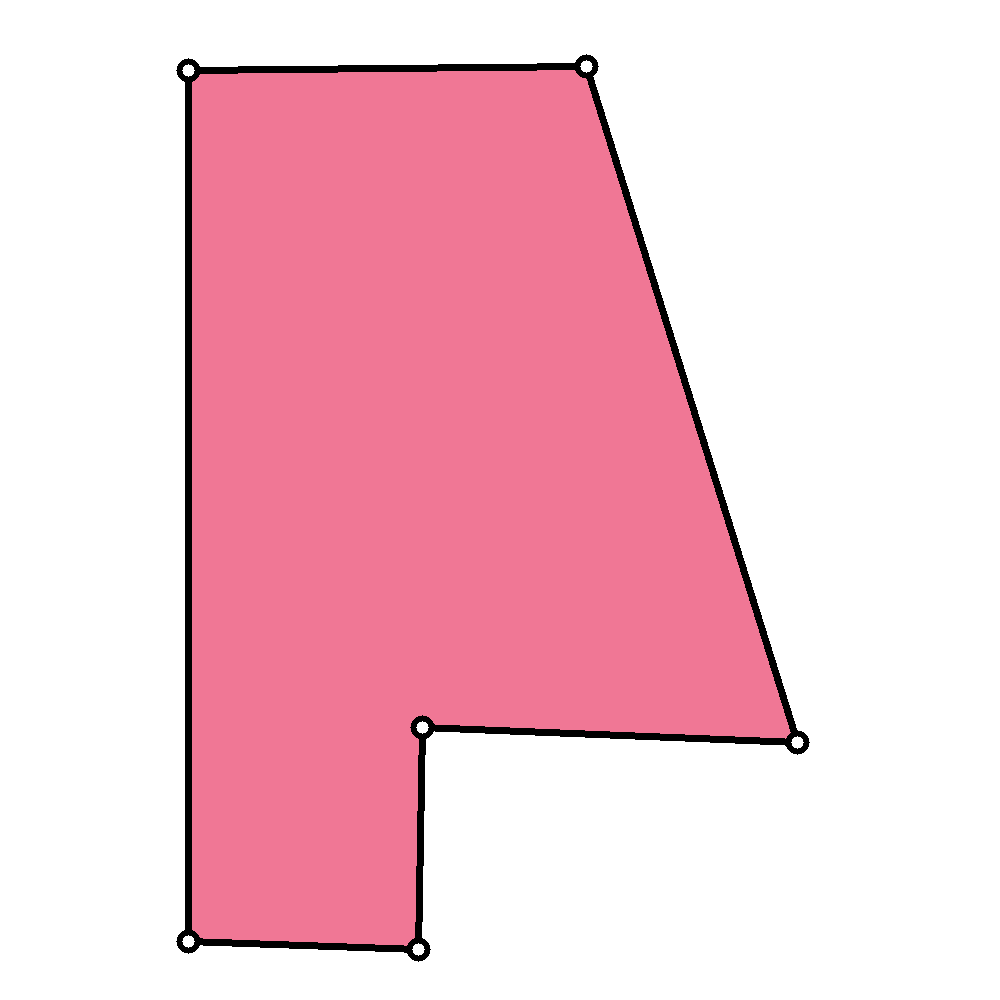} \\

\includegraphics[width=0.15\linewidth]{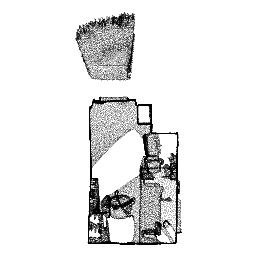} &
\includegraphics[width=0.15\linewidth]{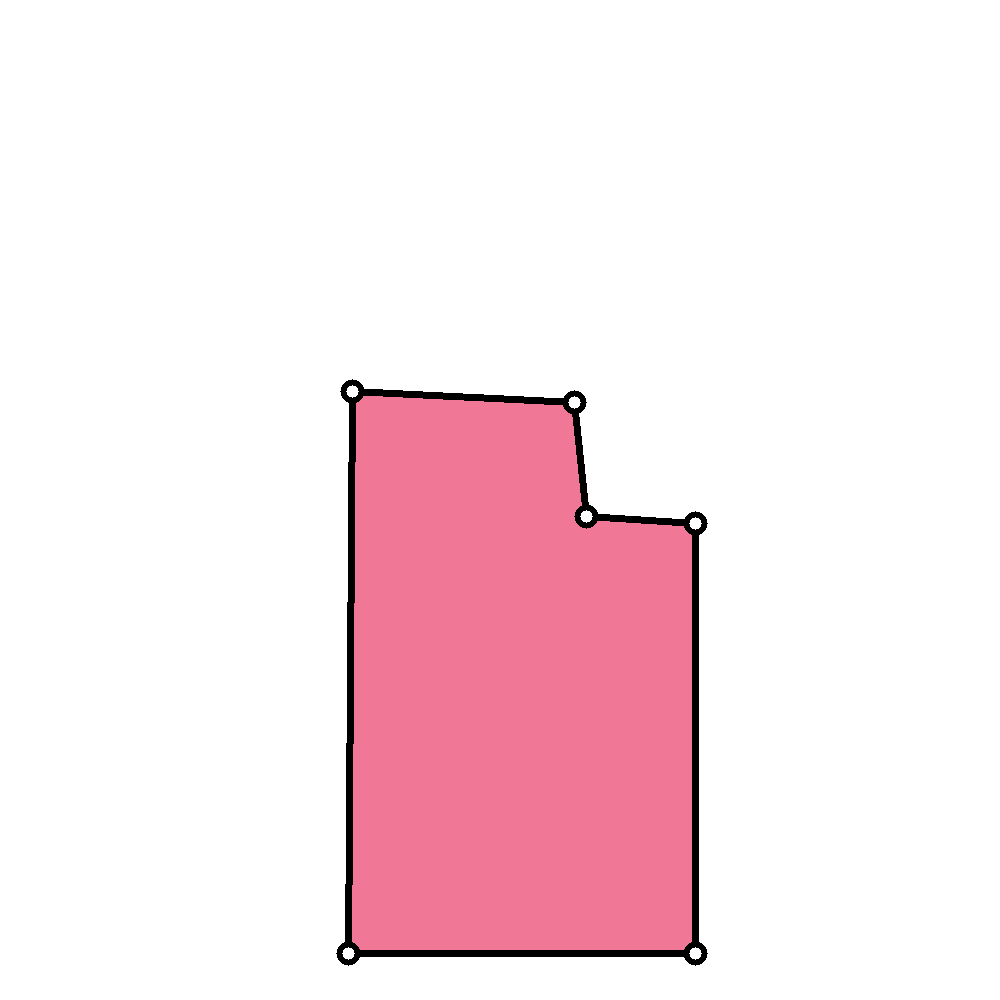} &
\includegraphics[width=0.15\linewidth]{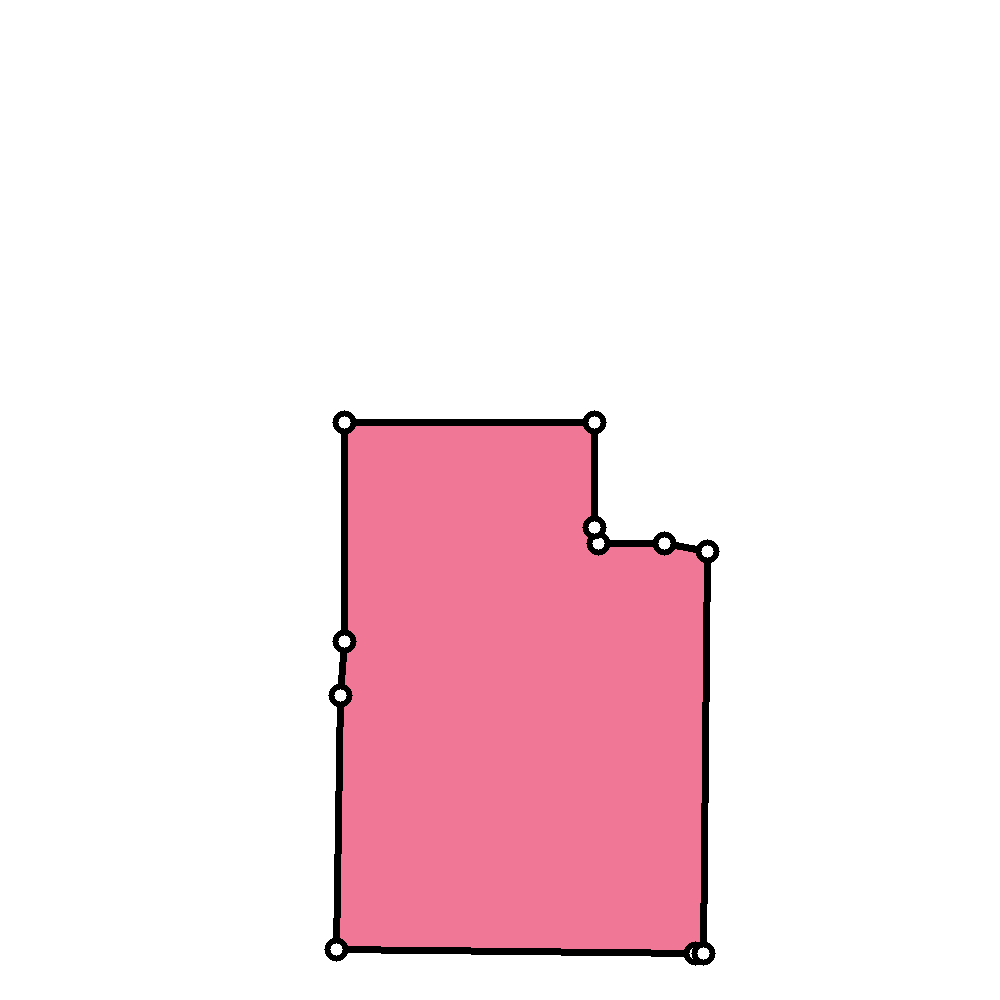} &
\includegraphics[width=0.15\linewidth]{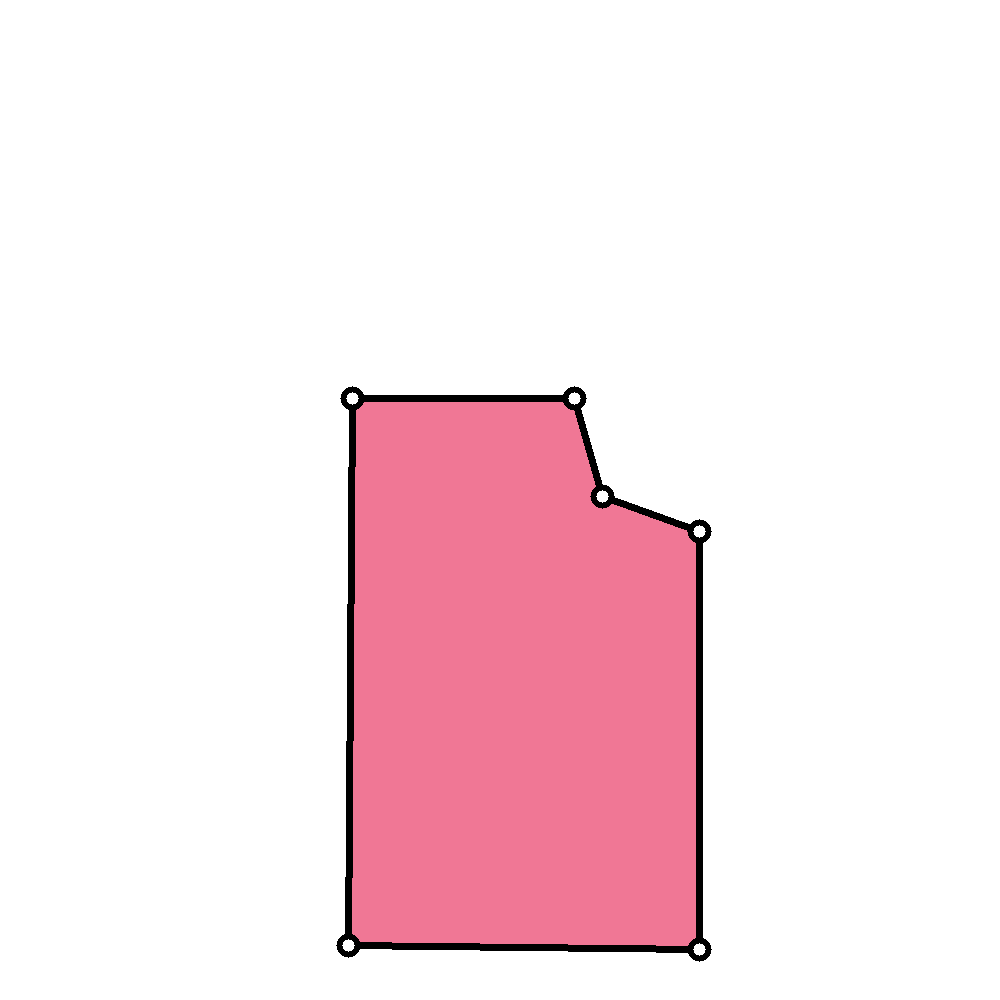} &
\includegraphics[width=0.15\linewidth]{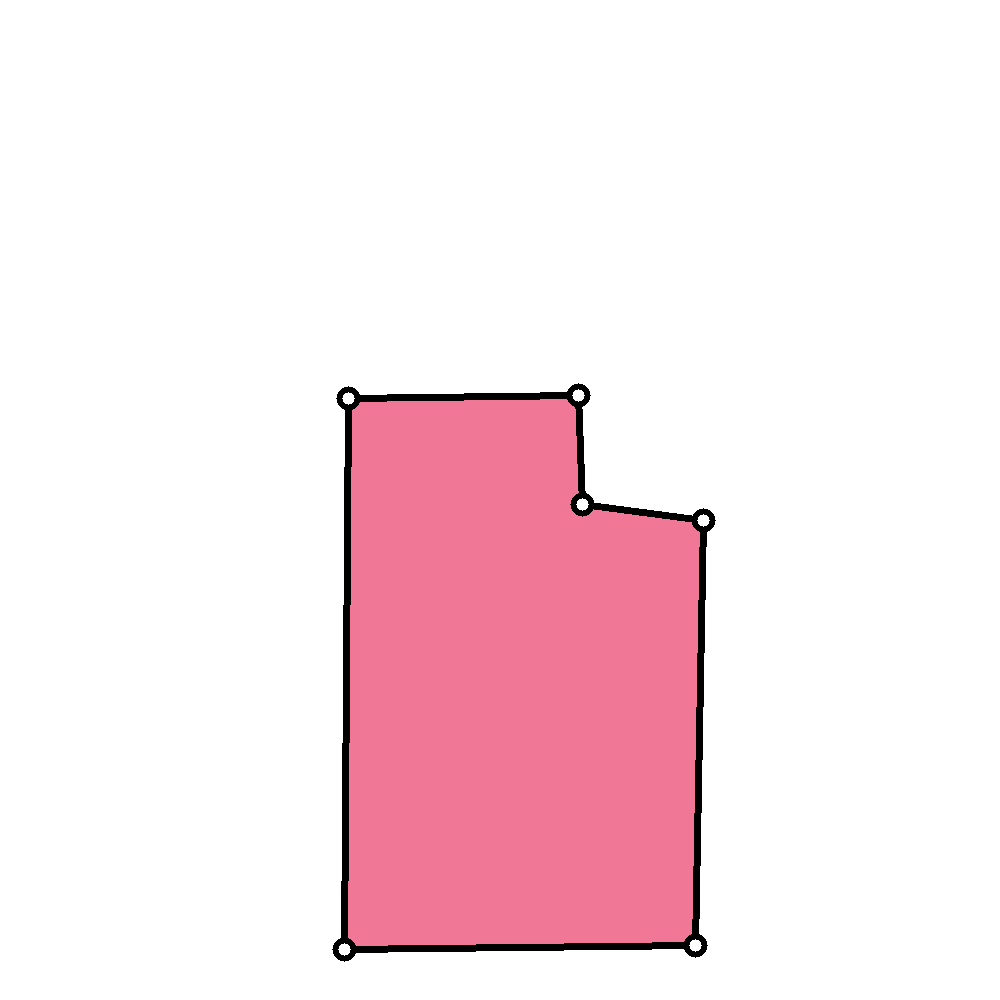} &
\includegraphics[width=0.15\linewidth]{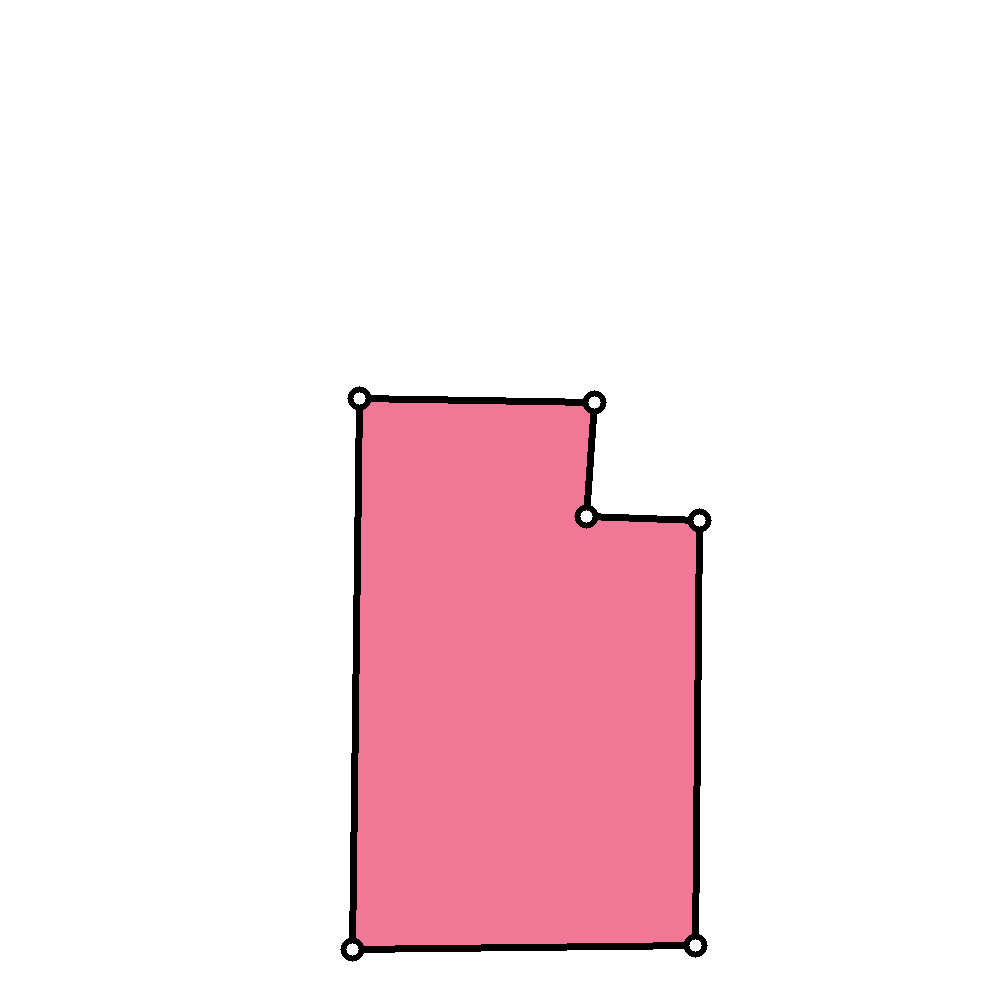} &
\includegraphics[width=0.15\linewidth]{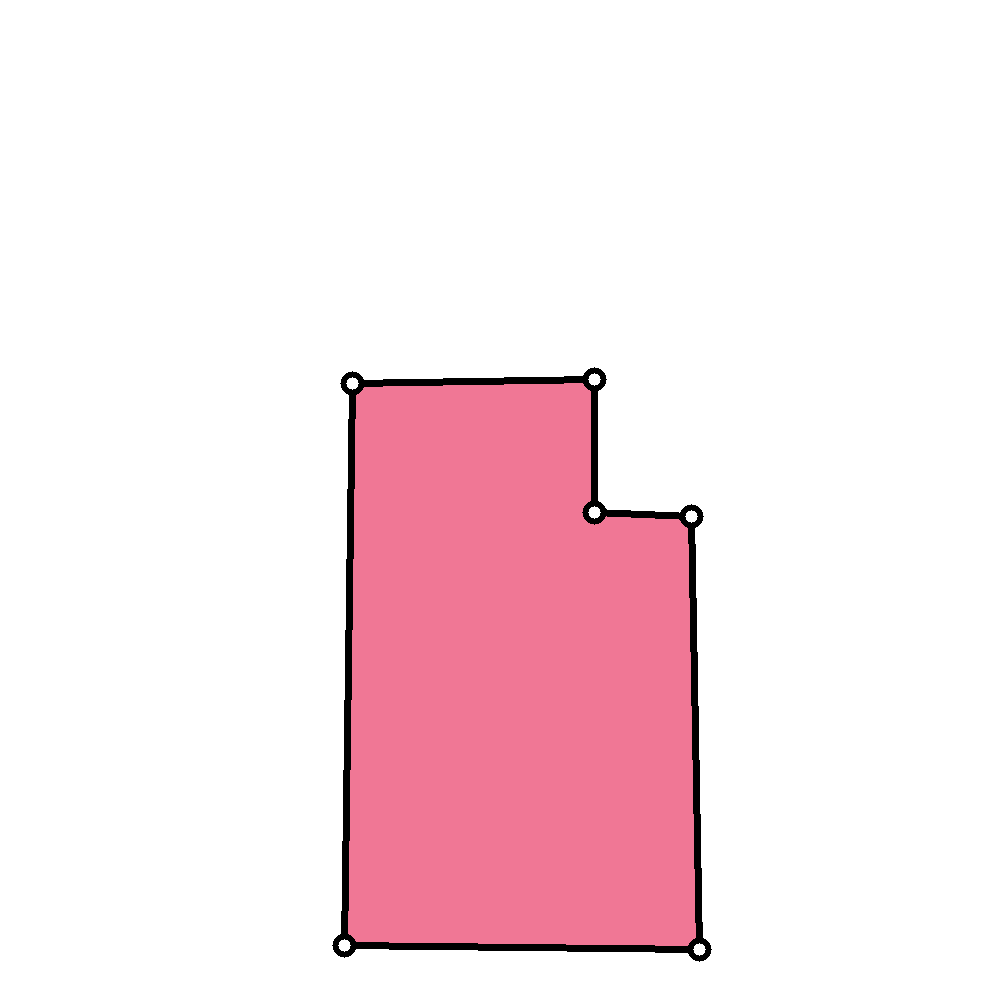} \\

\begin{tabular}{@{}c@{}}Density\\Map\end{tabular} &
\begin{tabular}{@{}c@{}}RoomFormer\\ \cite{yue2023roomformer}\end{tabular} &
\begin{tabular}{@{}c@{}}FRI-Net\\ \cite{Xu2024FRINetFR}\end{tabular} &
\begin{tabular}{@{}c@{}}PolyRoom\\ \cite{polyroom_eccv24}\end{tabular} &
\begin{tabular}{@{}c@{}}CAGE\\ \cite{liu2026cage}\end{tabular} &
\begin{tabular}{@{}c@{}}Pix2Plan\\(ours)\end{tabular} &
\begin{tabular}{@{}c@{}}Ground\\Truth\end{tabular}
\end{tabular}}
\caption{
\textbf{Qualitative Comparisons on the SceneCAD validation set \cite{avetisyan2020scenecad}.} Room segment colors are assigned randomly and do not indicate any class labels.
\label{fig:scenecad_qual_examples}
}
\end{figure*}

\begin{figure*}[ht]
\centering
\resizebox{\textwidth}{!}{
\begin{tabular}{cccccc}

\includegraphics[width=0.15\linewidth]{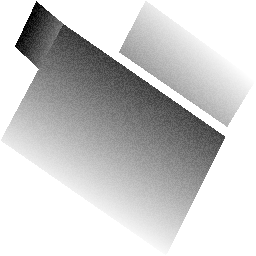} &
\includegraphics[width=0.15\linewidth]{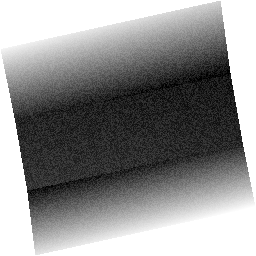} &
\includegraphics[width=0.15\linewidth]{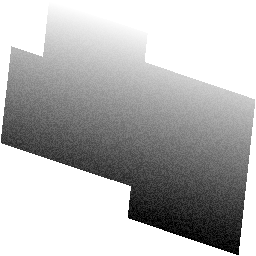} &
\includegraphics[width=0.15\linewidth]{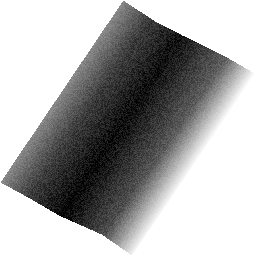} &
\includegraphics[width=0.15\linewidth]{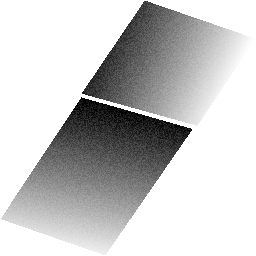} &
\includegraphics[width=0.15\linewidth]{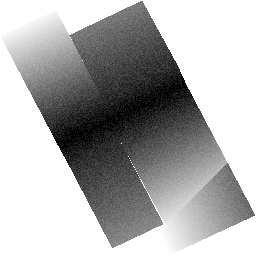}\\

\includegraphics[width=0.15\linewidth]{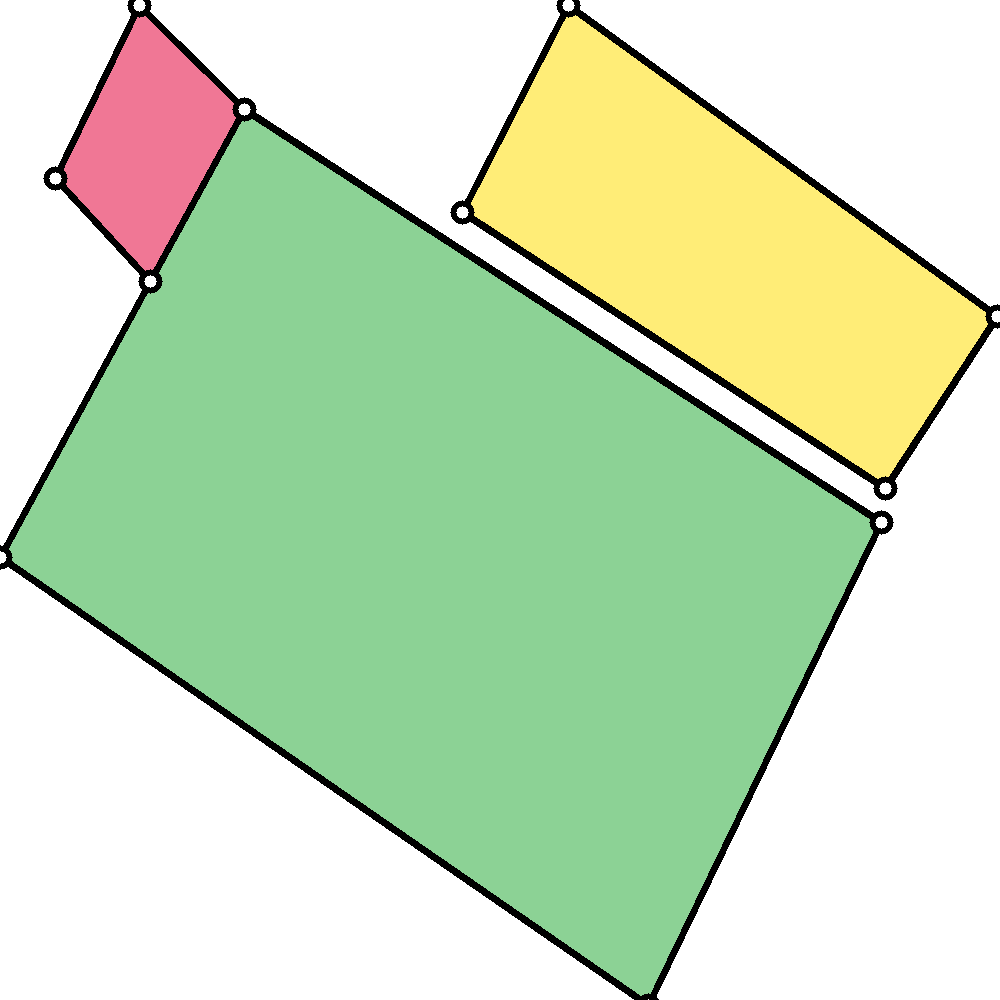} &
\includegraphics[width=0.15\linewidth]{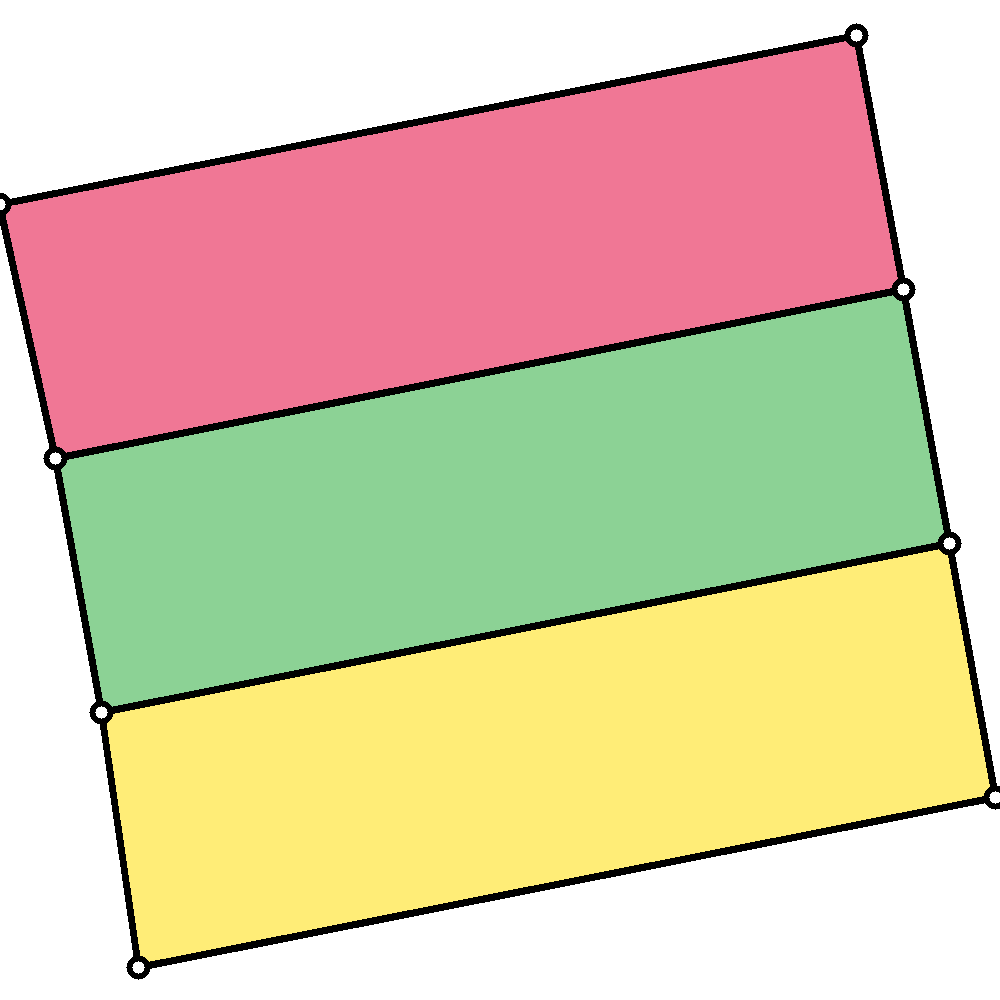} &
\includegraphics[width=0.15\linewidth]{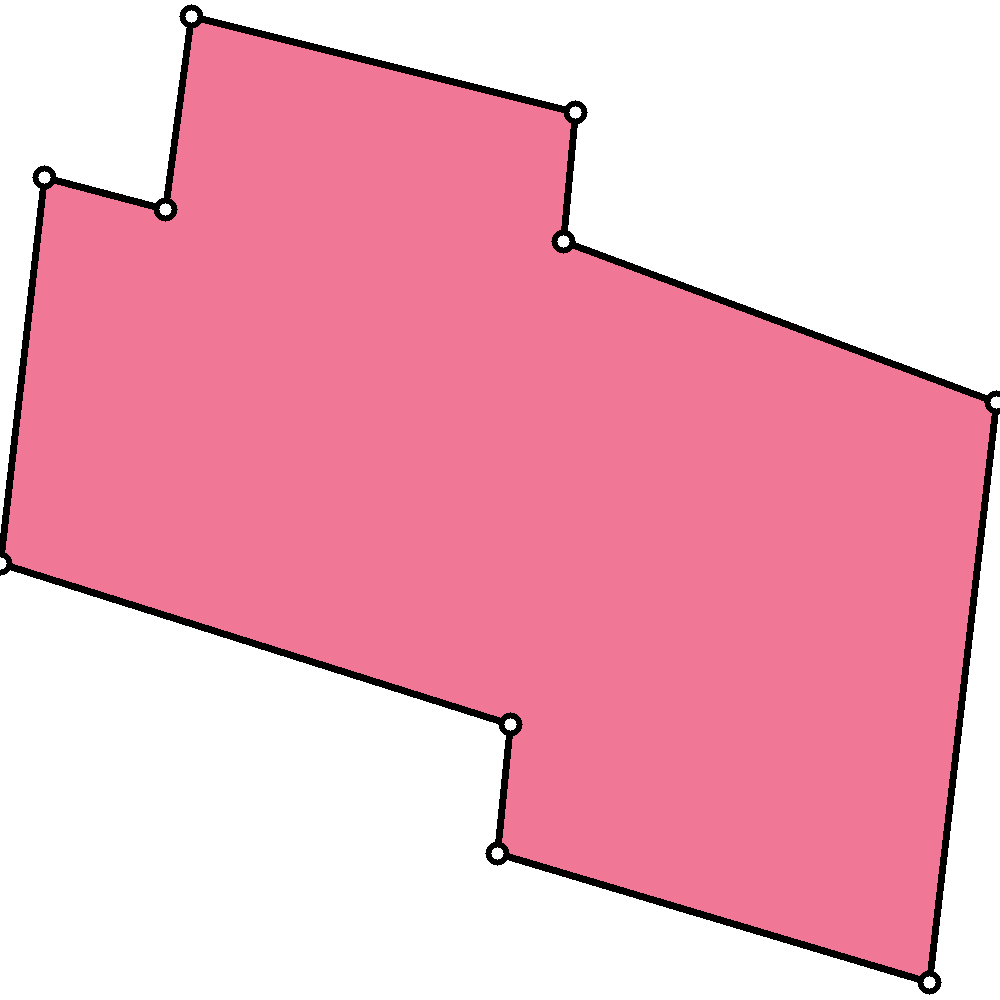} &
\includegraphics[width=0.15\linewidth]{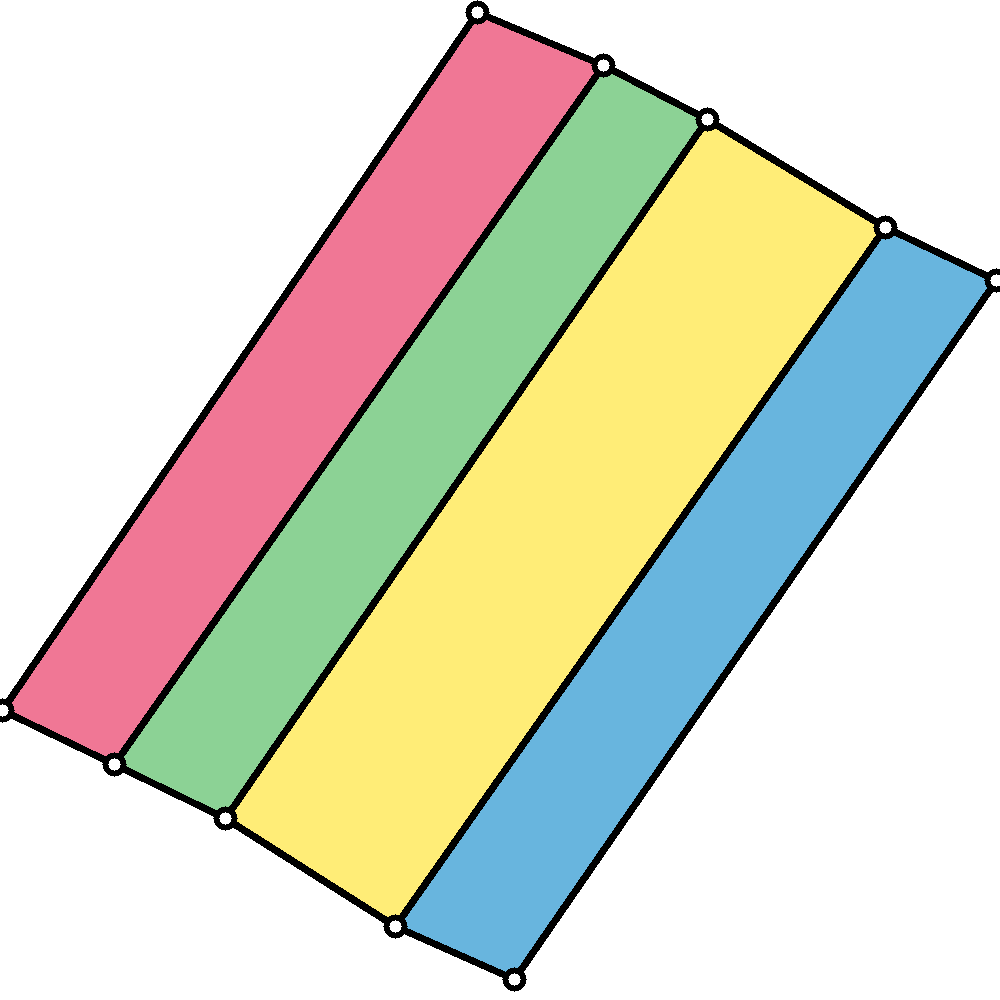} &
\includegraphics[width=0.15\linewidth]{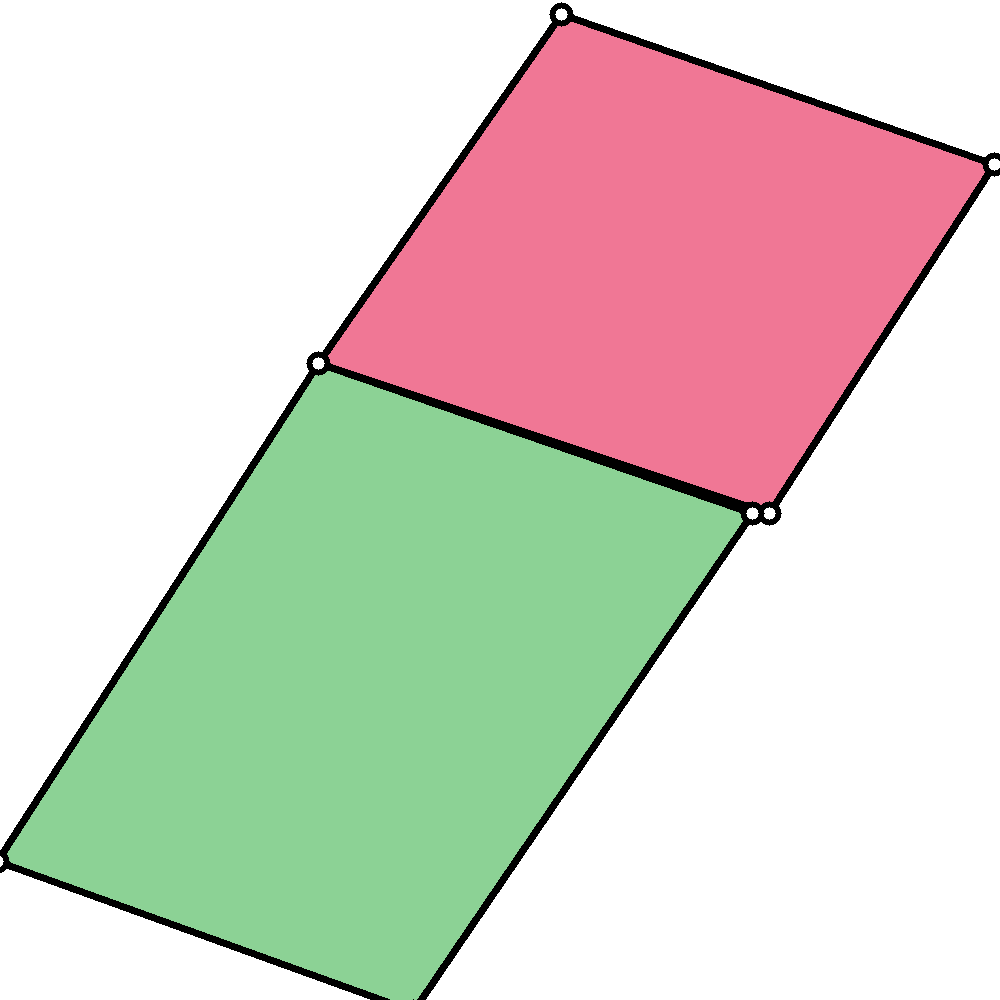} &
\includegraphics[width=0.15\linewidth]{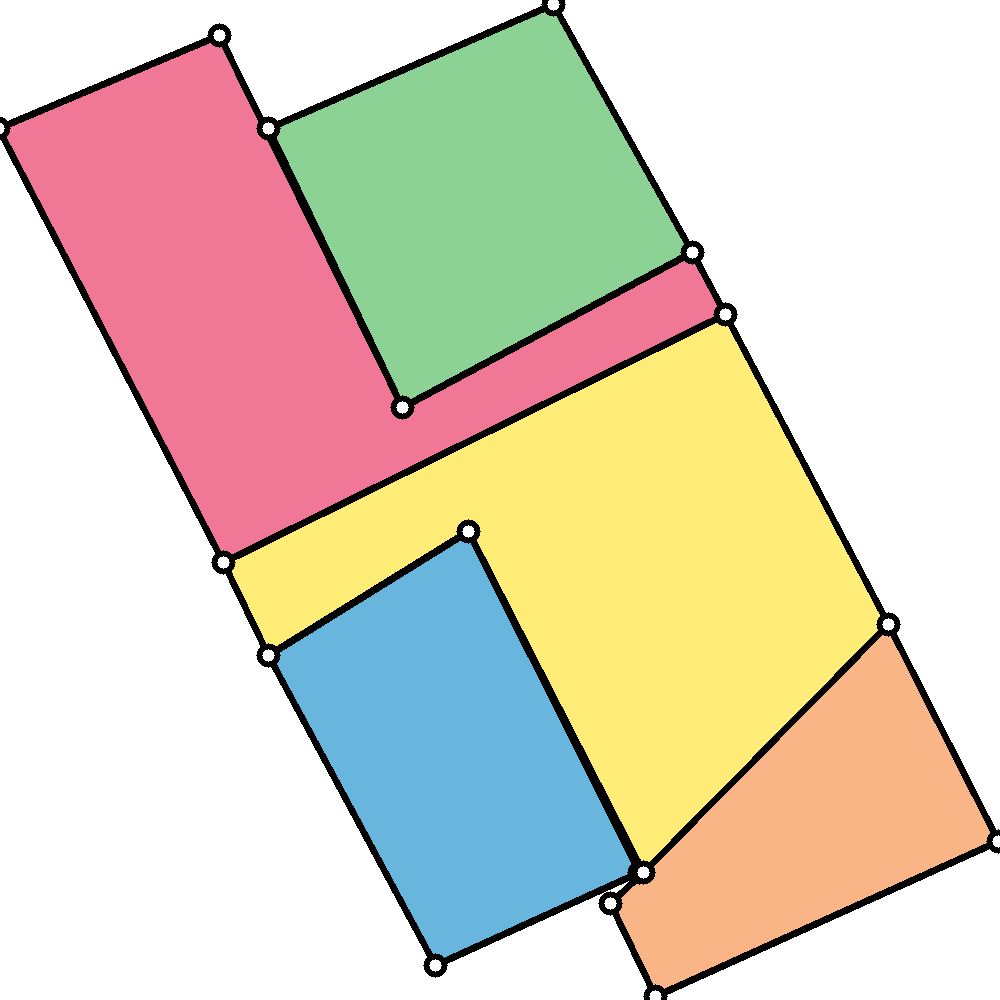}\\

\includegraphics[width=0.15\linewidth]{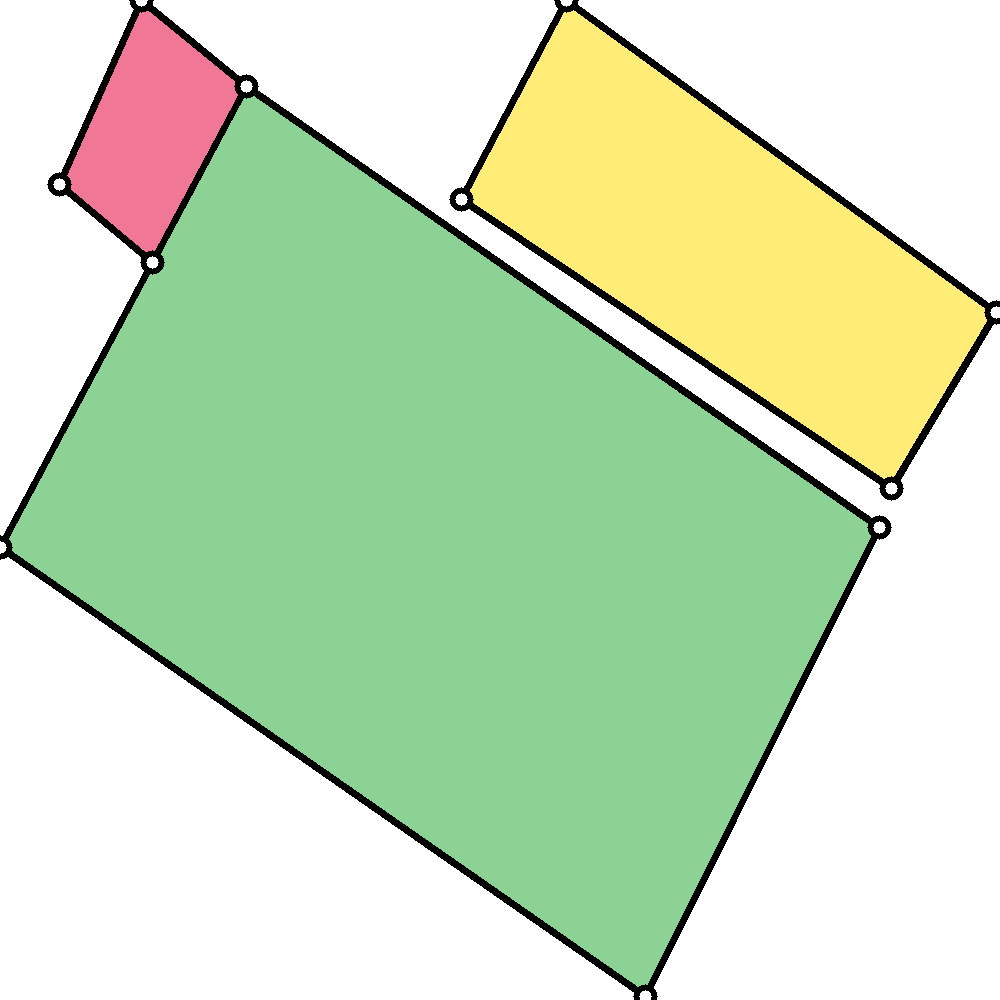} &
\includegraphics[width=0.15\linewidth]{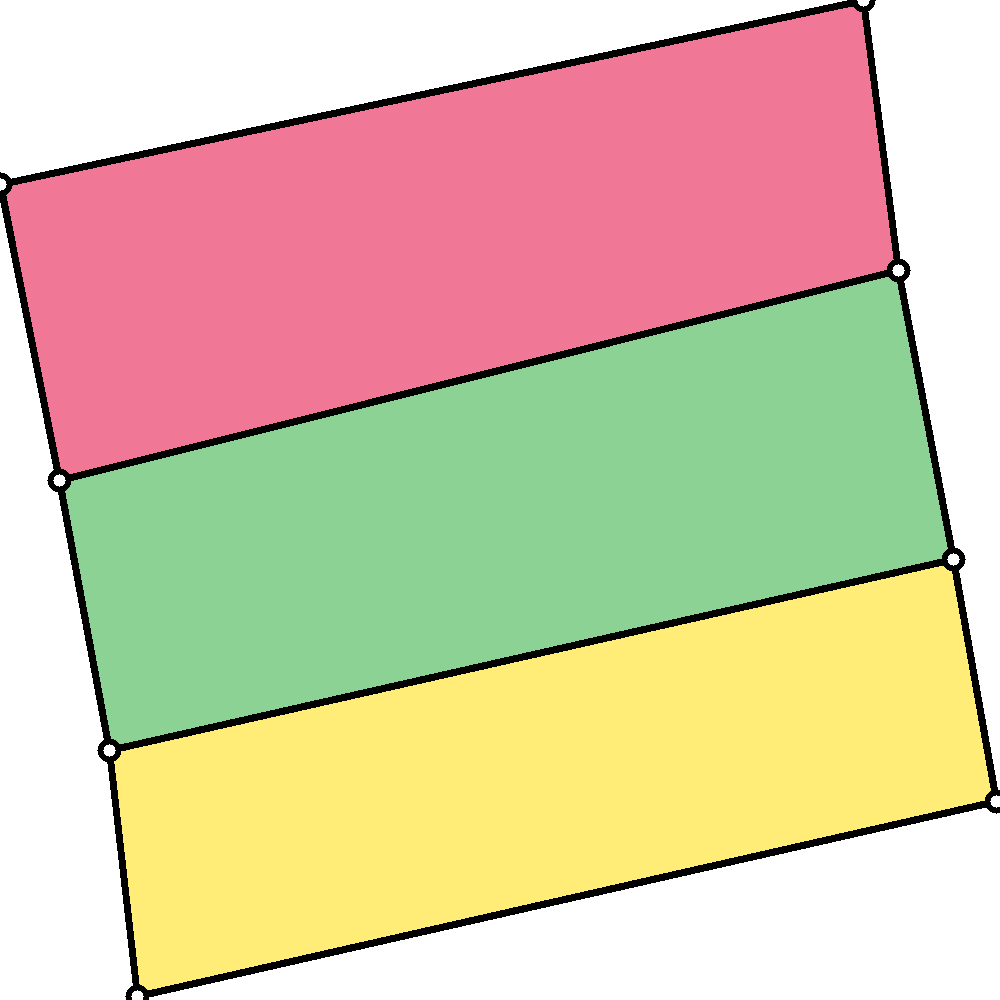} &
\includegraphics[width=0.15\linewidth]{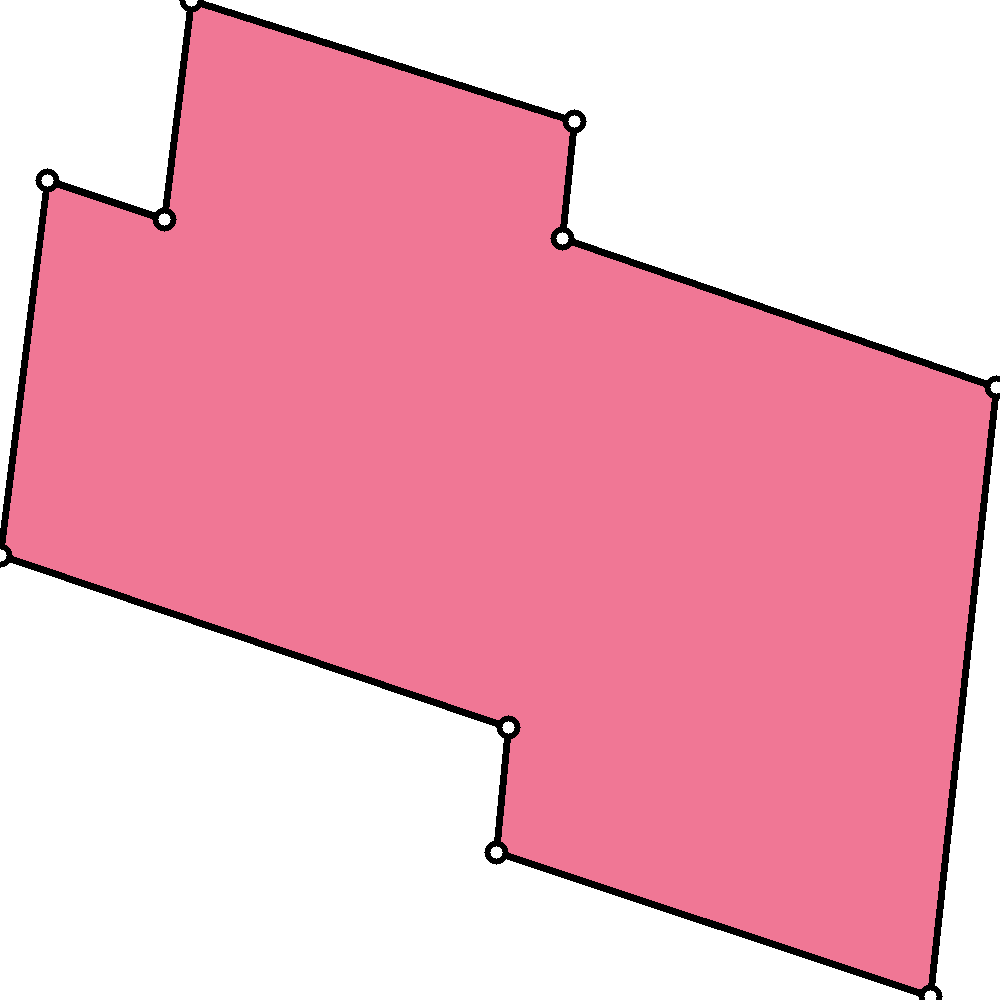} &
\includegraphics[width=0.15\linewidth]{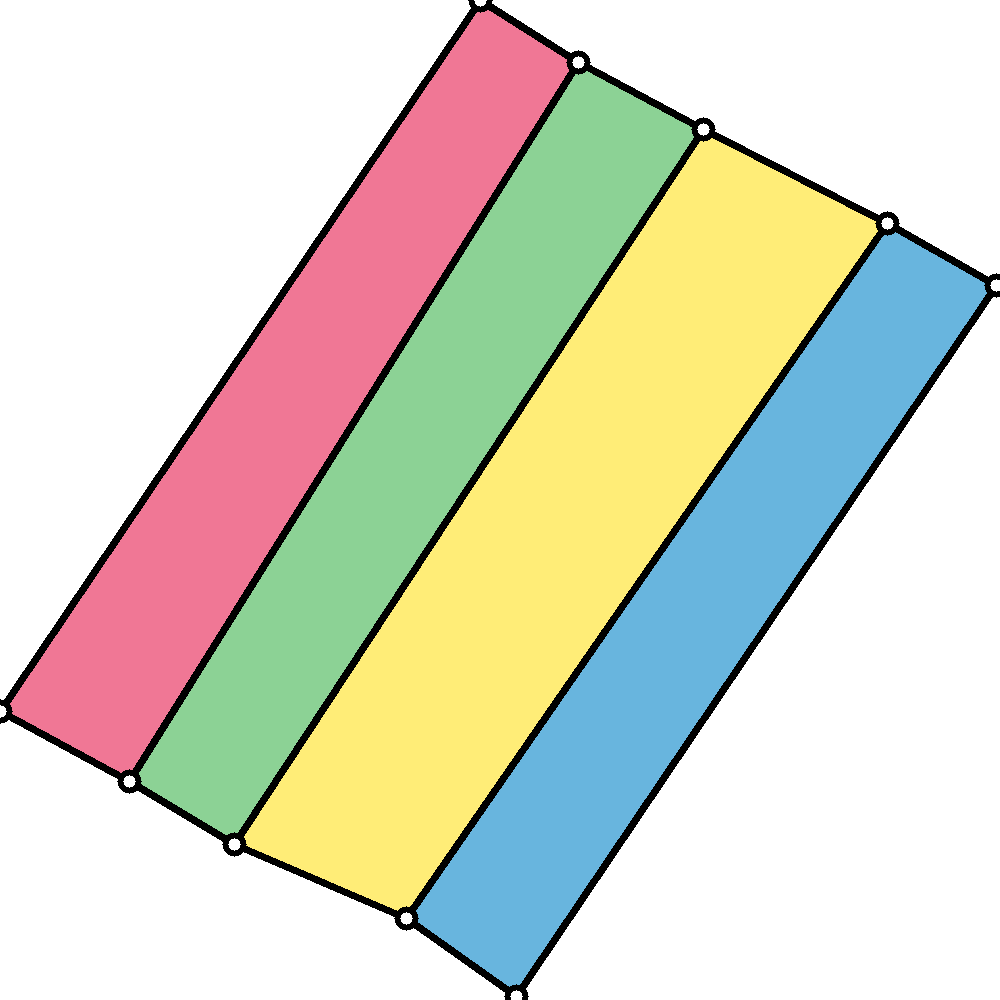} &
\includegraphics[width=0.15\linewidth]{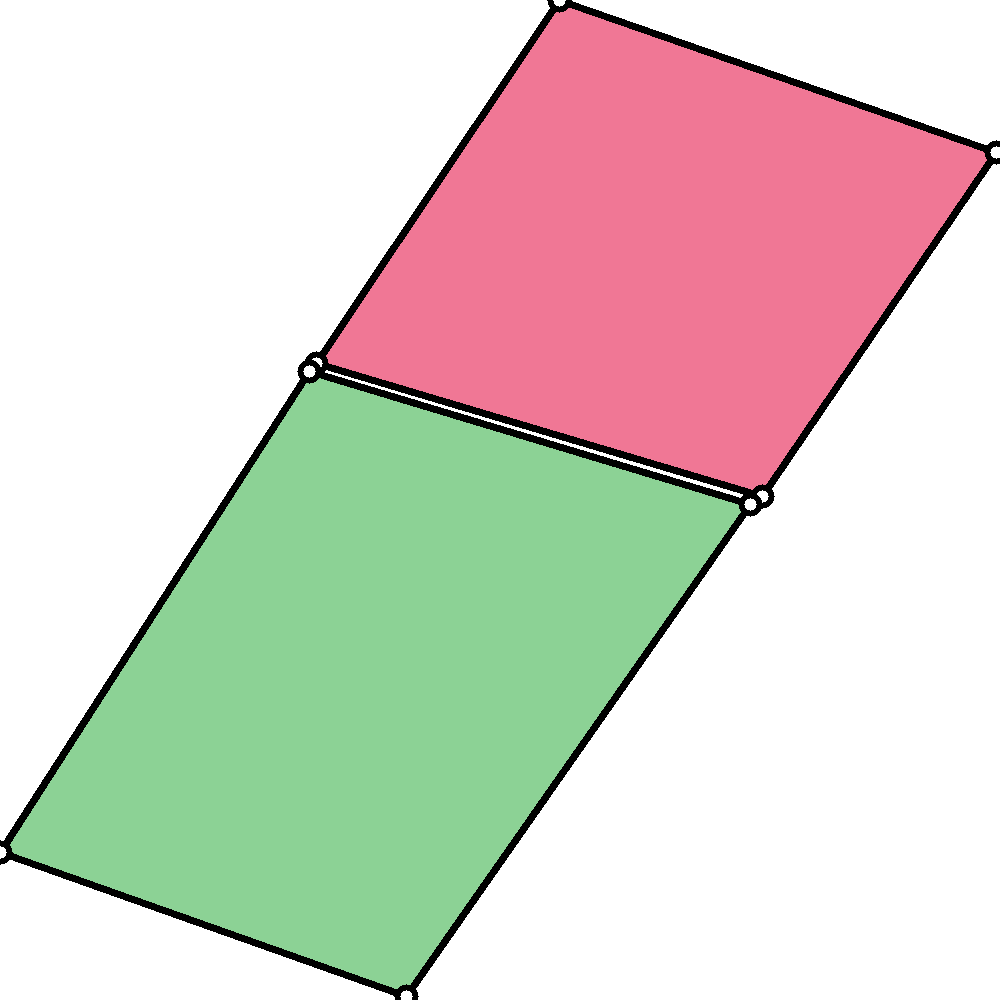} &
\includegraphics[width=0.15\linewidth]{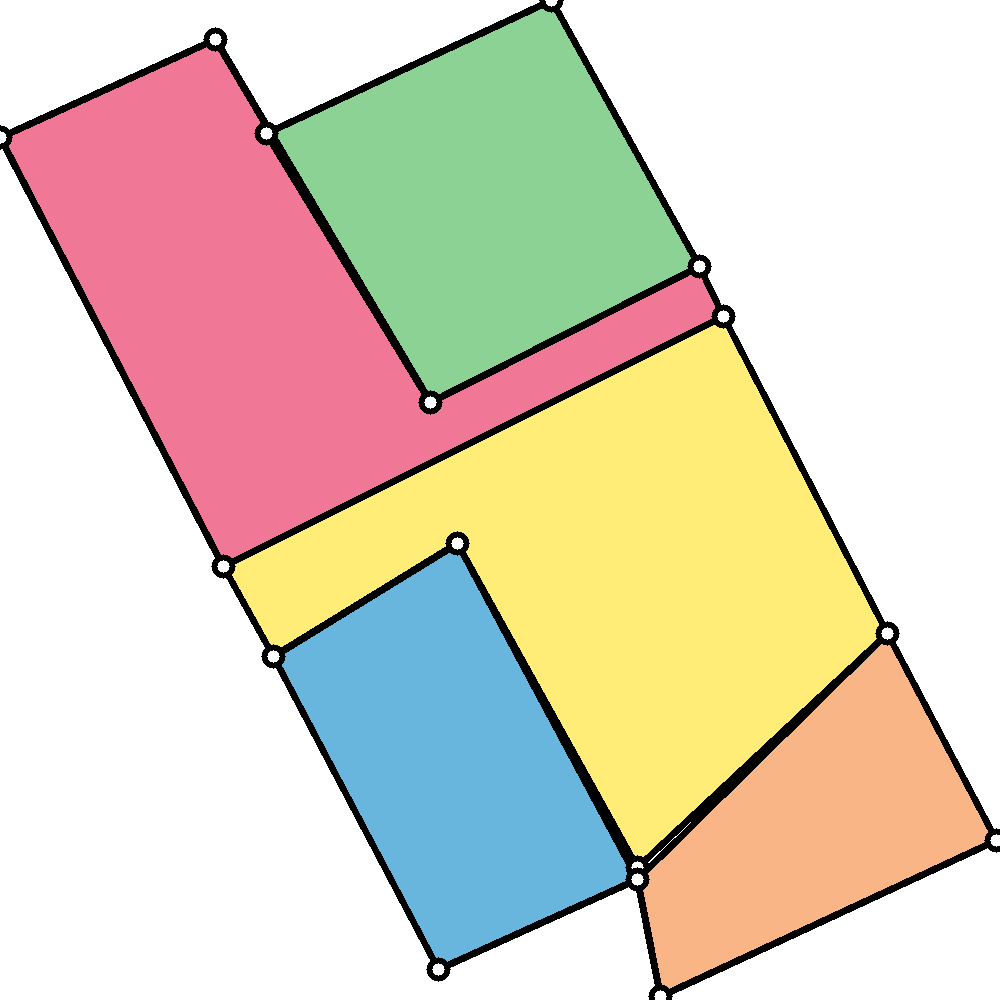}\\

\end{tabular}}
\caption{
\textbf{Qualitative examples of building roof wireframes predicted by Pix2Plan on the Building3D \cite{building3d_iccv23} test set.} The first row depicts the input depth maps, second row depicts the corresponding ground truth building roof wireframe, and the third row showcases Pix2Plan's building roof predictions. Pix2Plan is able to consistently predict accurate building roof wireframes in a tight layout.
\label{fig:supp_b3d_additional_examples}
}
\end{figure*}

\begin{figure*}[ht]
\centering
\resizebox{0.7\textwidth}{!}{
\begin{tabular}{lcccc}

\multirow{4}{*}{Structured3D \cite{Structured3D}} &
\includegraphics[width=0.15\linewidth]{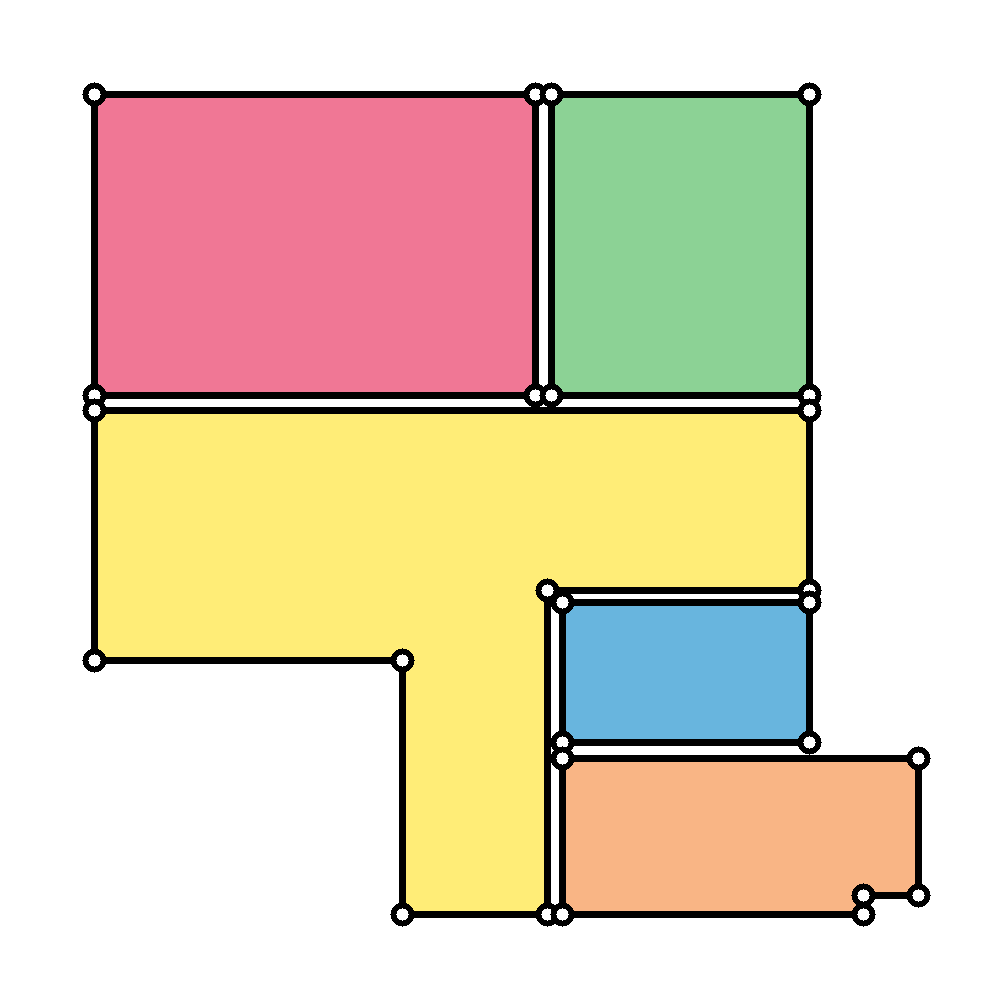} &
\includegraphics[width=0.15\linewidth]{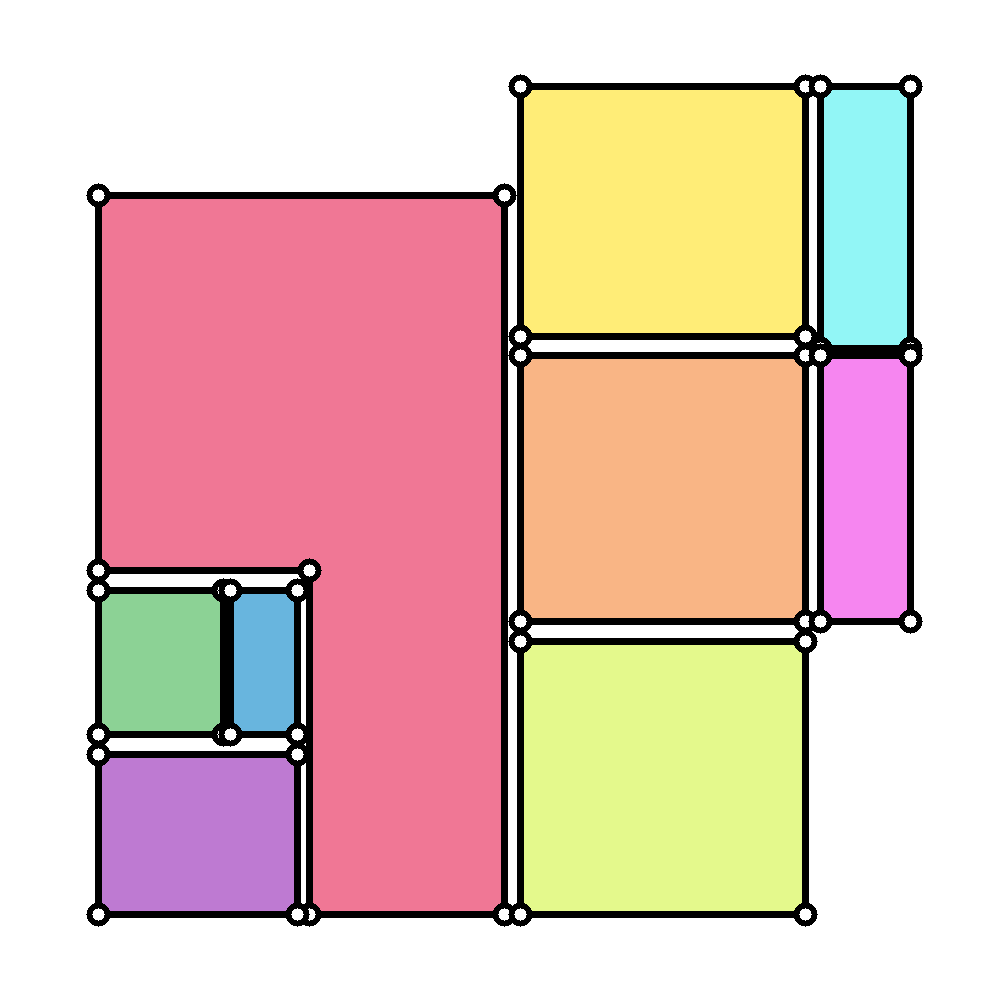} &
\includegraphics[width=0.15\linewidth]{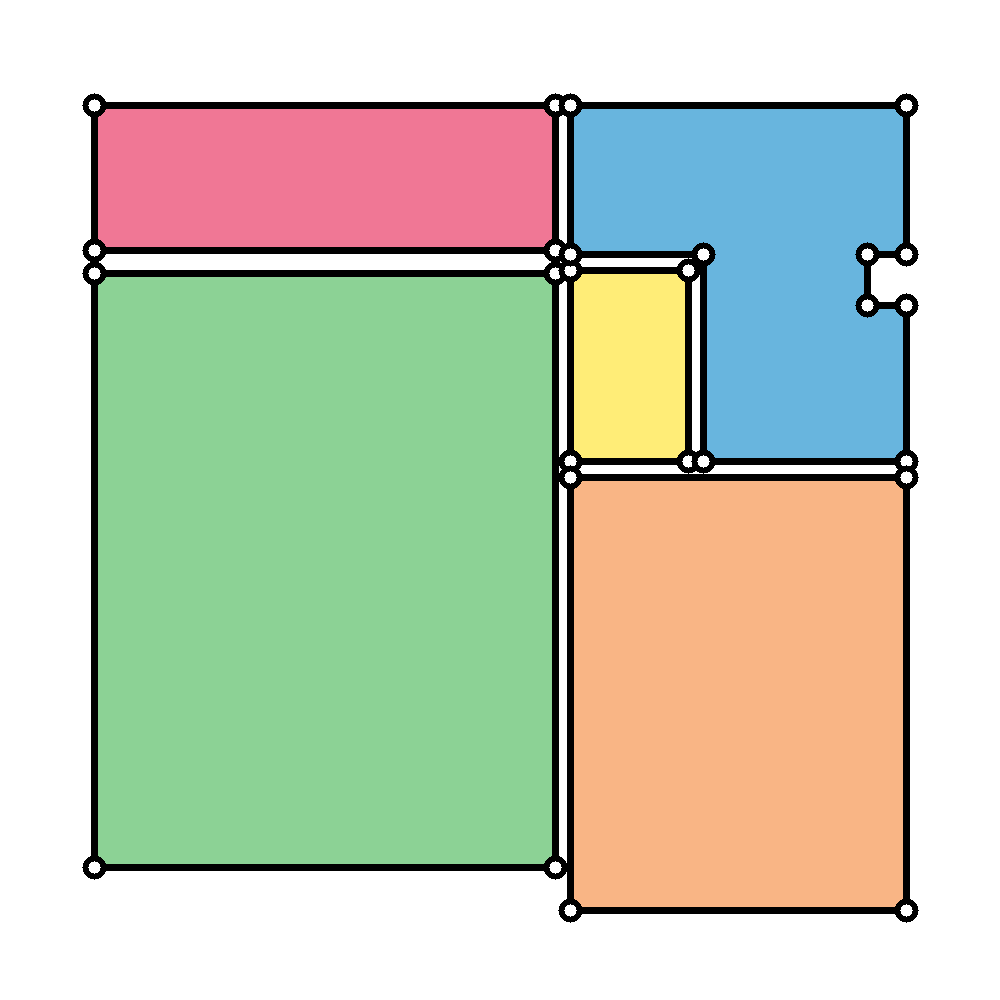}\\

 &
\includegraphics[width=0.15\linewidth]{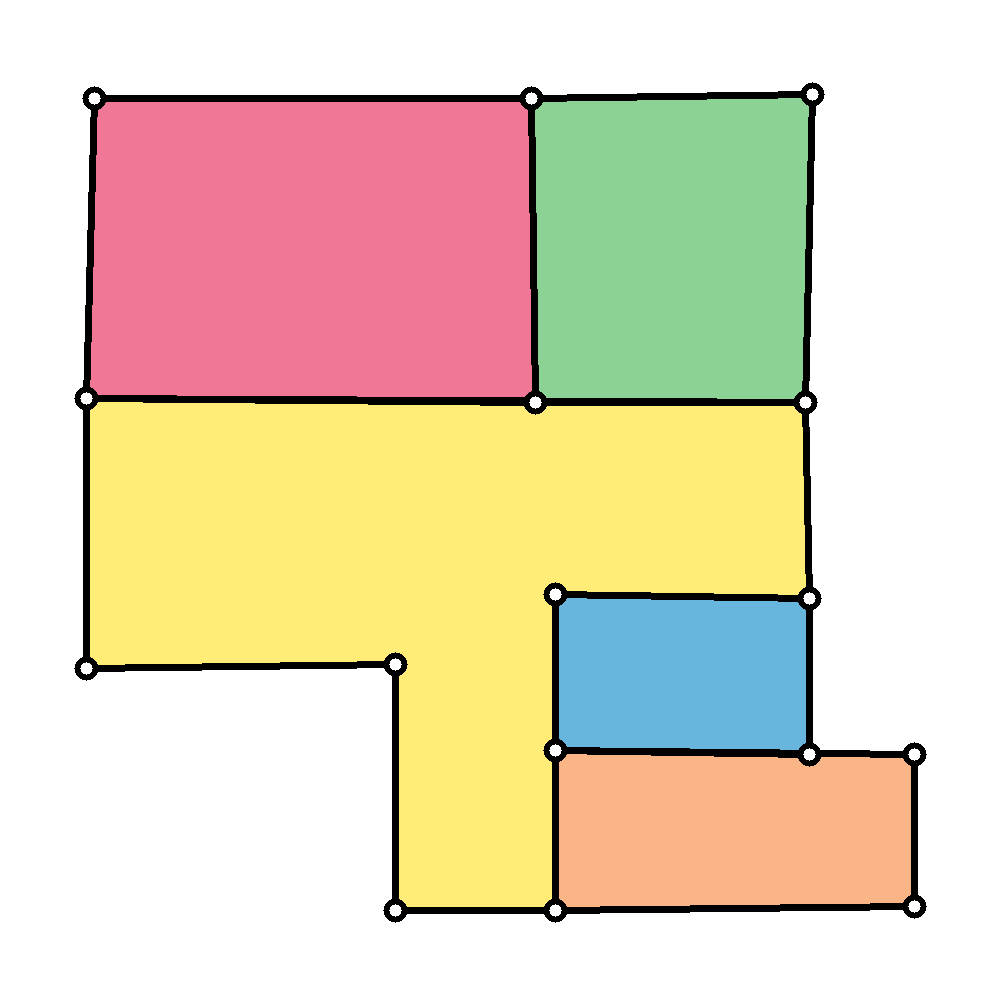} &
\includegraphics[width=0.15\linewidth]{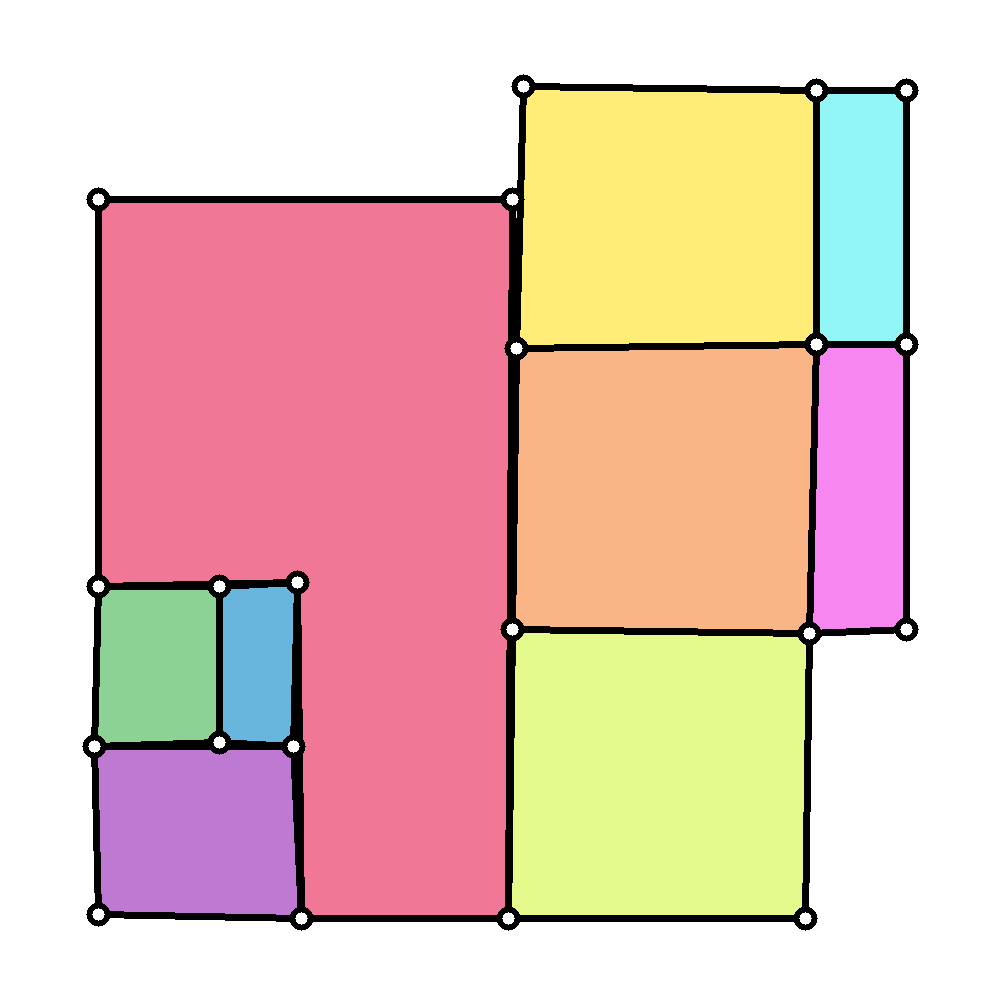} &
\includegraphics[width=0.15\linewidth]{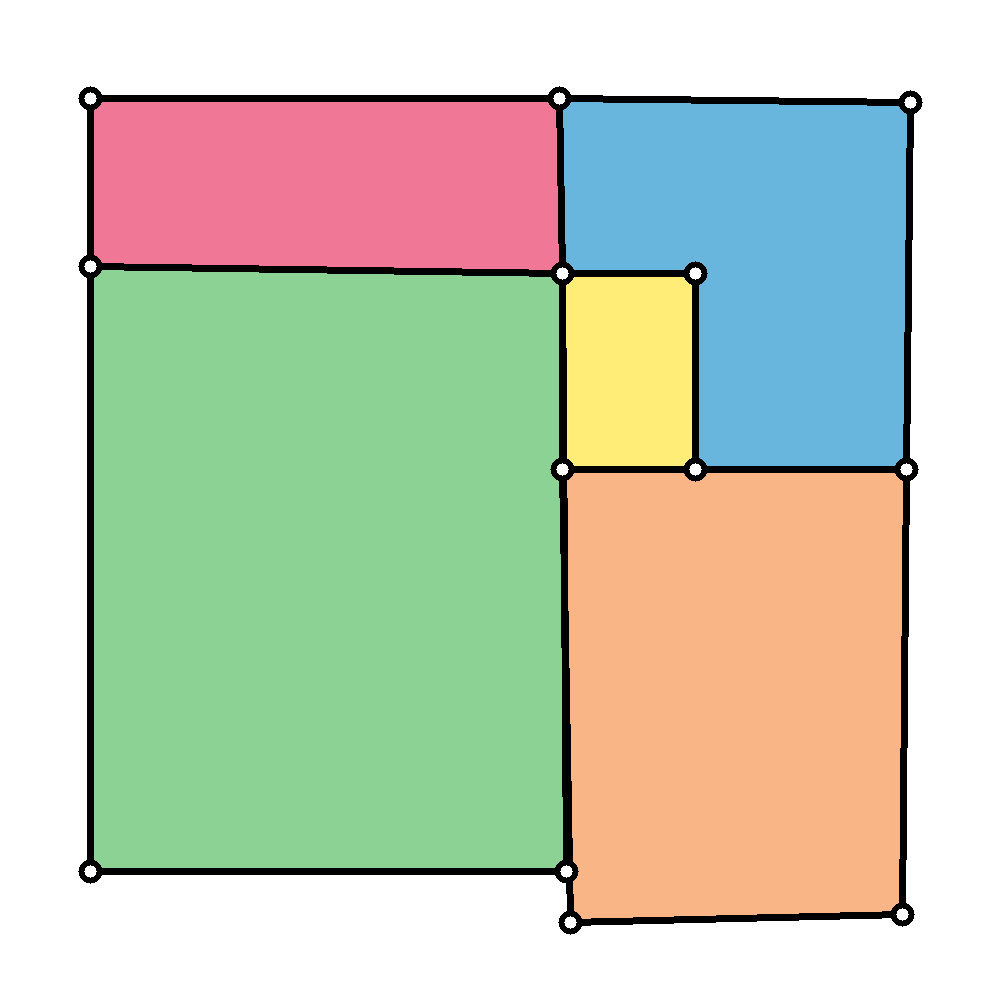}\\ \midrule

\multirow{4}{*}{SceneCAD \cite{avetisyan2020scenecad}} &
\includegraphics[width=0.15\linewidth]{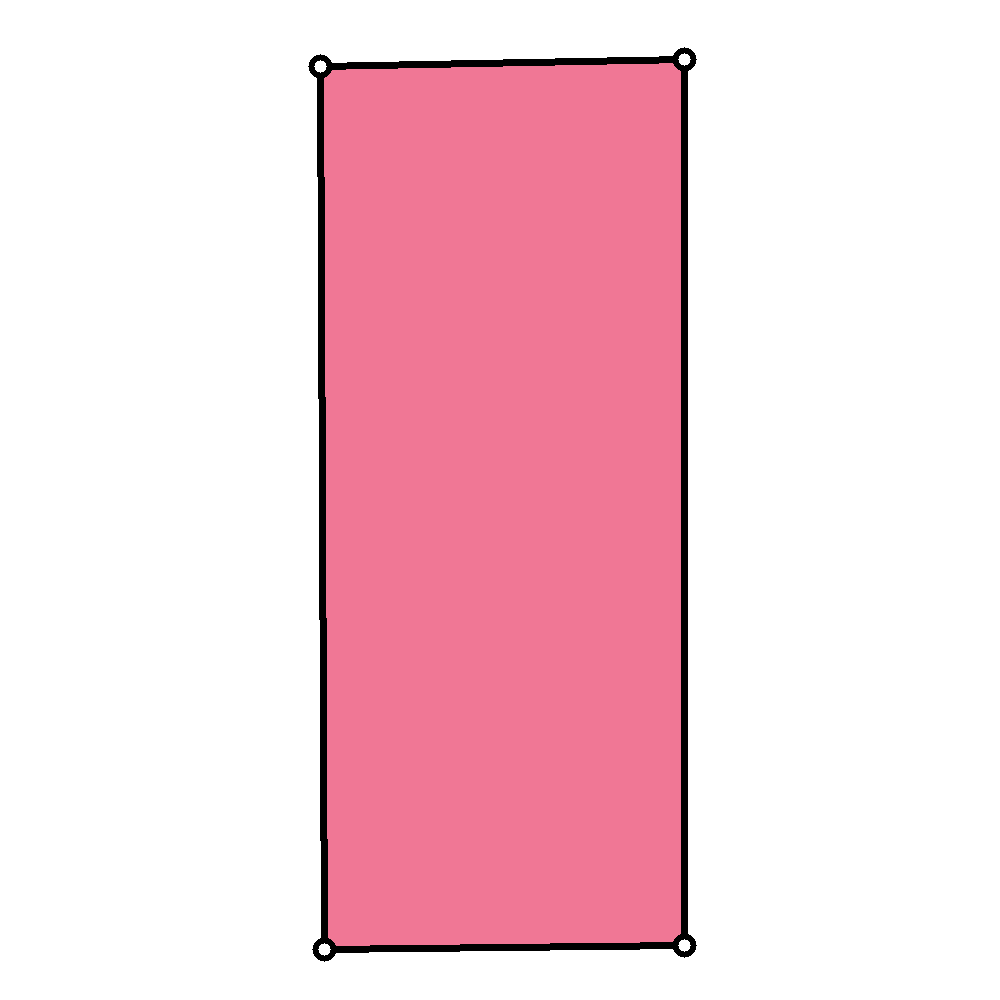} &
\includegraphics[width=0.15\linewidth]{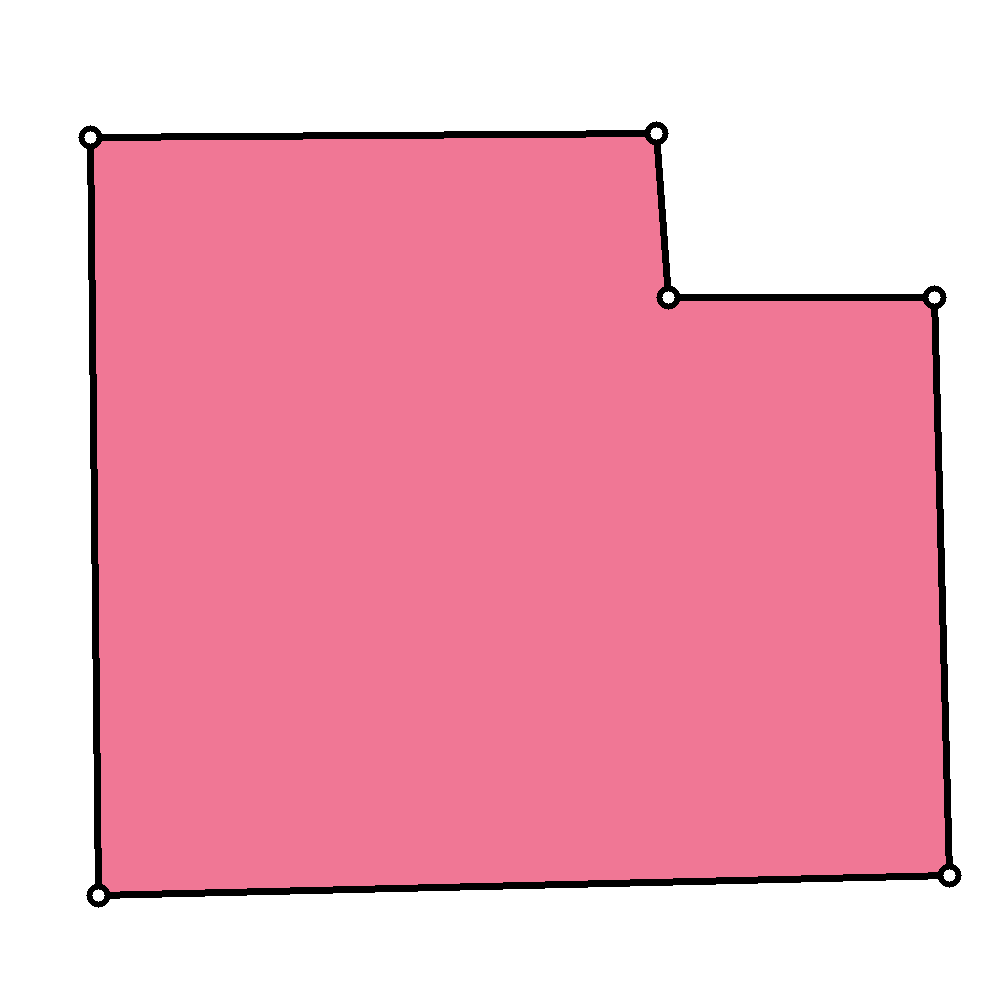} &
\includegraphics[width=0.15\linewidth]{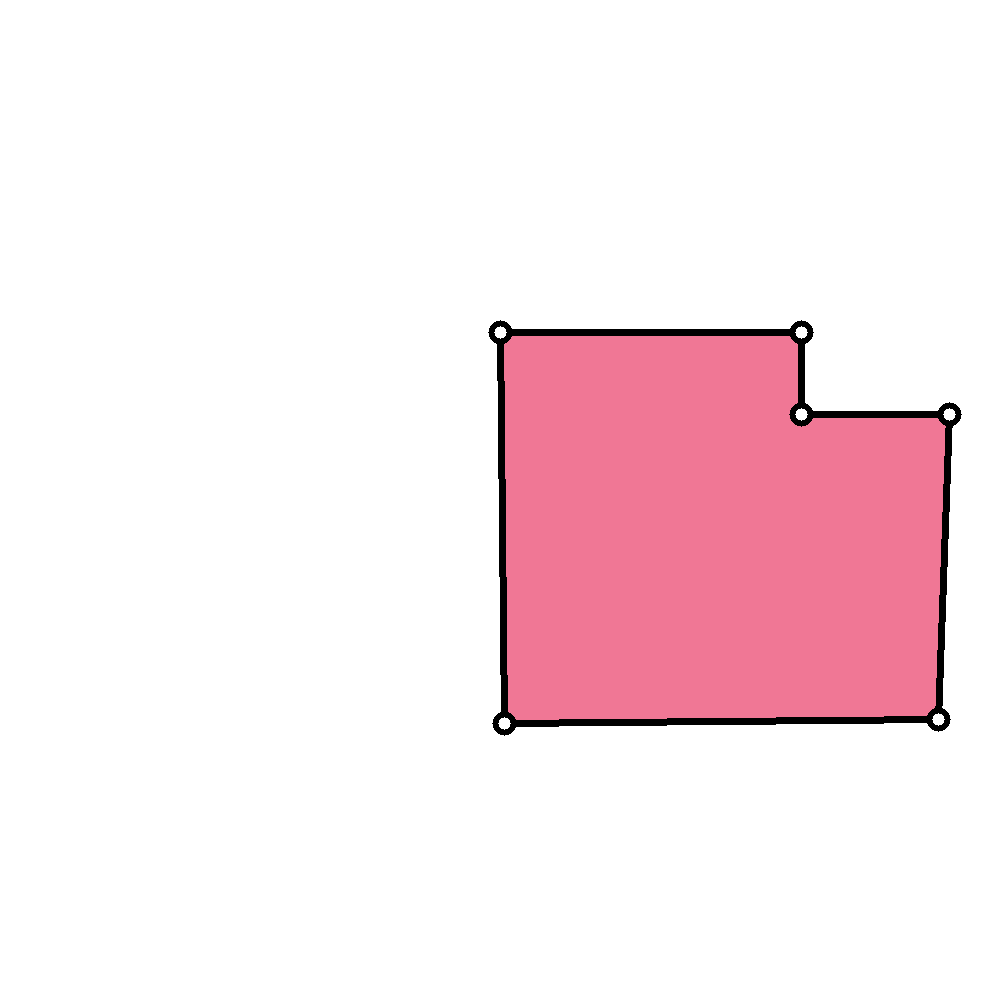}\\

 &
\includegraphics[width=0.15\linewidth]{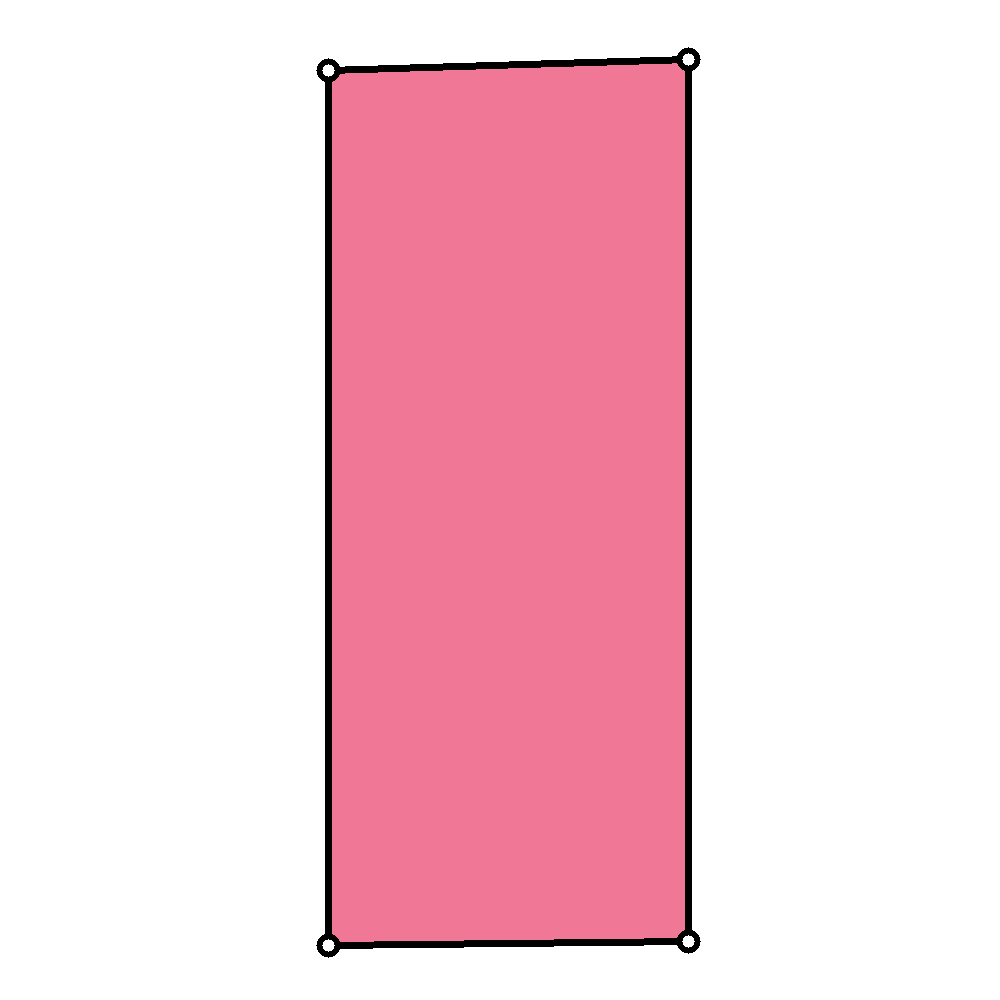} &
\includegraphics[width=0.15\linewidth]{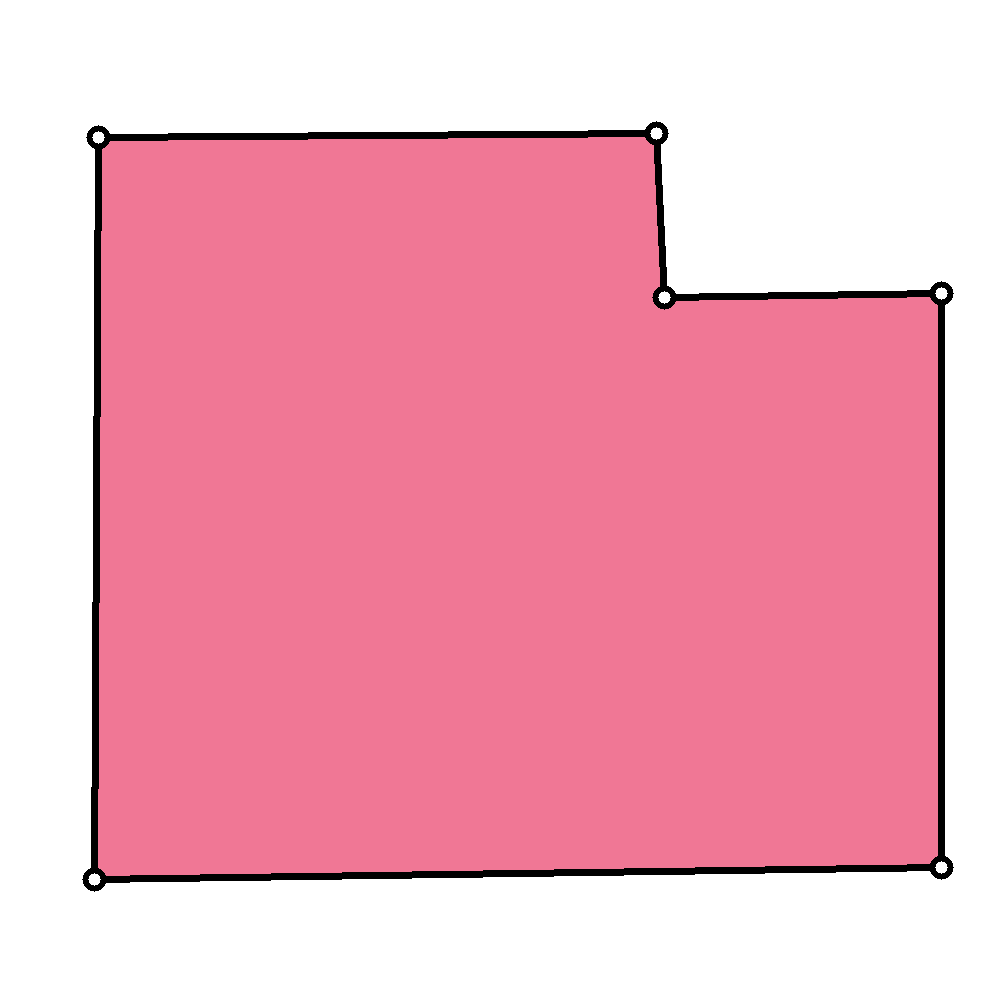} &
\includegraphics[width=0.15\linewidth]{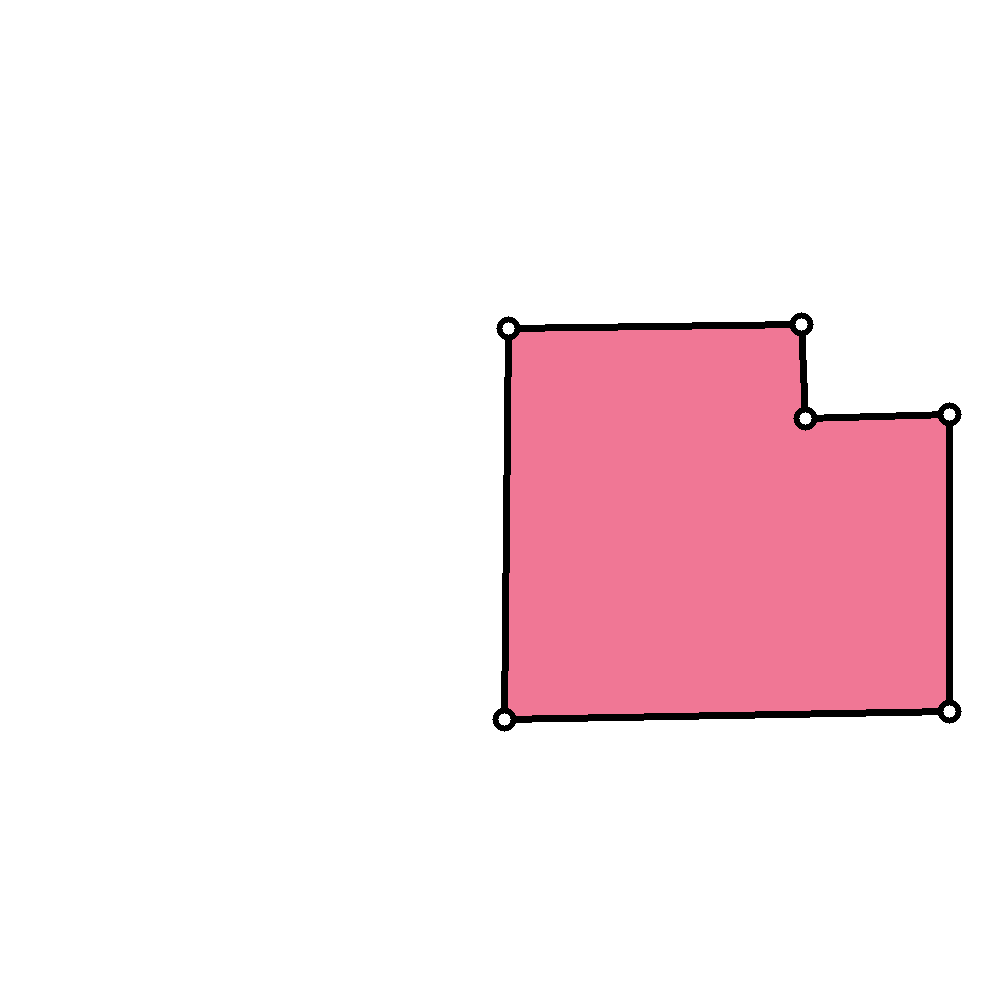}\\

\end{tabular}}
\caption{
\textbf{Qualitative examples of indoor floorplans predicted by Pix2Plan on the Structured3D \cite{Structured3D} test set and the SceneCAD \cite{avetisyan2020scenecad} validation set.} For each dataset, the first row depicts the ground truth indoor floorplan and the second row showcases Pix2Plan's floorplan predictions. Pix2Plan is able to consistently predict accurate indoor floorplans in a tight layout.
\label{fig:supp_s3d_scenecad_additional_examples}
}
\end{figure*}

In this section, we illustrate additional qualitative examples of building roof wireframes and indoor floorplans predicted by Pix2Plan in Figures  \ref{fig:supp_s3d_qual_examples_2}, \ref{fig:scenecad_qual_examples}, \ref{fig:supp_b3d_additional_examples}, and \ref{fig:supp_s3d_scenecad_additional_examples}.

\end{document}